%% file: main.tex
\newif\ifcompsoc
\compsoctrue
\documentclass[10pt,journal,compsoc]{IEEEtran}
\usepackage{amsmath,amssymb,amsfonts}
\usepackage{graphicx}
\ifcompsoc
  \usepackage[caption=false,font=normalsize,labelfont=sf,textfont=sf]{subfig}
\else
  \usepackage[caption=false,font=footnotesize]{subfig}
\fi
\usepackage{booktabs,multirow,array}
\usepackage[table]{xcolor}
\usepackage{nicematrix}
\usepackage{tikz}
\usepackage{xurl}
\usepackage[nocompress]{cite}
\usepackage{bibunits}
\makeatletter
\renewcommand{\@bibunitname}{\jobname-bu\the\@bibunitauxcnt}
\makeatother
\usepackage{balance}
\usepackage{microtype}
\usepackage{mathtools}
\usepackage{tabularx}
\usepackage{float}
\usepackage{stfloats}
\usepackage{cuted}
\usepackage{multicol}
\usepackage{pifont}
\usepackage{xspace}
\usepackage[skins]{tcolorbox}
\tcbuselibrary{breakable}
\newcommand{\caerTick}{\ensuremath{\checkmark}}
\newcommand{\caerCross}{\ensuremath{\times}}
\newcolumntype{C}{>{\centering\arraybackslash}p{0.137\columnwidth}}
\newcolumntype{R}[1]{>{\centering\arraybackslash}p{#1}}
\newcommand{\nameface}[1]{#1}
\DeclareRobustCommand{\sysname}{\nameface{RightCall}\xspace}
\DeclareRobustCommand{\pdtr}{\nameface{PDTR}\xspace}
\DeclareRobustCommand{\caer}{\nameface{CAER}\xspace}
\DeclareRobustCommand{\Analyst}{\nameface{Analyst}\xspace}
\DeclareRobustCommand{\Planner}{\nameface{Planner}\xspace}
\DeclareRobustCommand{\Worker}{\nameface{Worker}\xspace}
\DeclareRobustCommand{\Evaluator}{\nameface{Evaluator}\xspace}
\DeclareRobustCommand{\Summarizer}{\nameface{Summarizer}\xspace}
\DeclareRobustCommand{\Embedder}{\nameface{Embedder}\xspace}
\newcommand{\finding}[1]{\smallskip\noindent\textbf{#1}}
\newsavebox{\comparisonTableBox}
\NewDocumentEnvironment{widecomparison}{m m m +b}{%
  \sbox{\comparisonTableBox}{\begin{tabular}{@{}#3@{}}#4\end{tabular}}%
  \setlength{\tabcolsep}{\dimexpr\tabcolsep+
    (\wd\comparisonTableBox*100/#1-\wd\comparisonTableBox-2\tabcolsep)/
    \numexpr2*#2\relax\relax}%
  \resizebox{\textwidth}{!}{%
    \begin{tabular}{#3}#4\end{tabular}}%
}{}
\usepackage[hidelinks,bookmarksnumbered=true,bookmarksopen=true]{hyperref}
\hypersetup{pdfauthor={Zhipeng Chen, Yumeng Liu, Ge Gao, Ruixi Zhou, Keliang Chen, Ke Yu, Jun Liu, Yi-Zhe Song, and Ke Li},pdftitle={RightCall: Routing Agentic Vision by Track Record, Not Tool Descriptions},linktocpage=true}
\makeatletter
\AtBeginDocument{%
  \renewcommand{\bibcite}[2]{%
    \global\@namedef{b@#1\@extra@b@citeb}{%
      \hyper@@link[cite]{}{cite.#1\@extra@b@citeb}{#2}}%
  }%
}
\newcommand{\setupappendixreferences}{%
  \renewcommand{\@extra@b@citeb}{.appendix}%
  \renewcommand{\citeform}[1]{A##1}%
  \renewcommand{\@biblabel}[1]{[A##1]}%
  \renewcommand{\refname}{Appendix References}%
  \@startbibunitorrelax
  {\let\@auxout\@bibunitaux\bstctlcite{compactrefs}}%
}
\makeatother

\renewcommand{\tablename}{Table}
\makeatletter
\let\RC@makecaption\@makecaption
\long\def\@makecaption#1#2{%
  \ifx\@captype\@IEEEtablestring
    \begingroup
      \normalfont\ifcompsoc\sffamily\fi\footnotesize
      \par\raggedright
      \@IEEEtabletopskipstrut
      \noindent #1.\nobreakspace #2\par
      \addvspace{0.5\baselineskip}%
    \endgroup
    \@IEEEtablecaptionsepspace
  \else
    \RC@makecaption{#1}{#2}%
  \fi}
\makeatother
\usepackage[T1]{fontenc}
\newif\ifmarked
\markedtrue
\definecolor{advisororange}{HTML}{E87500}
\definecolor{chgblue}{rgb}{0.00,0.20,0.78}
\colorlet{BLUE}{blue}
\ifmarked
  \DeclareRobustCommand{\chg}[1]{\textcolor{.}{#1}}
  \DeclareRobustCommand{\sysname}{\textcolor{.}{\nameface{RightCall}}\xspace}
  \DeclareRobustCommand{\sysnameplain}{\nameface{RightCall}\xspace}
\else
  \DeclareRobustCommand{\chg}[1]{#1}
\fi
\makeatletter
\newcommand{\RCreference}[3]{%
  \@namedef{RC@main@#1}{#2}%
  \@namedef{RC@app@#1}{#3}}
\input{reference_format.tex}
\def\RC@full{full}
\def\RC@fmt@venue#1\emph#2#3\@nil{#1\emph{\textcolor{.}{#2}}#3}
\def\RC@fmt@pages#1pp. #2\@nil{\RC@fmt@venue#1\@nil\textcolor{.}{pp. #2}}
\def\RC@fmt@month#1pp. #2, #3 #4\@nil{#1pp. #2, \textcolor{.}{#3} #4}
\def\RC@fmt@web#1[Online]#2\@nil{#1{\color{.}[Online]#2}}
\def\RC@fmt@book#1\emph#2#3Academic Press#4\@nil{%
  #1\emph{#2}\textcolor{.}{#3}Academic Press#4}
\def\RC@fmt@pub#1\@nil{\space\textcolor{.}{\ignorespaces#1\unskip}}
\long\def\RC@paper#1``#2''#3\par{%
  #1``#2''%
  \ifcsname RC@fmt@\RC@style\endcsname
    \csname RC@fmt@\RC@style\endcsname#3\@nil
  \else#3\fi\par}
\newcommand{\chgmarkrefs}[1]{%
  \useOriginalUrlSetting
  \def\UrlBigBreaks{\do\:\do\-}%
  \Urlmuskip=0mu plus 1mu minus 0.25mu\relax
  \let\RC@bibitem\bibitem
  \let\RC@biblabel\@biblabel
  \def\@biblabel##1{%
    \ifx\RC@style\RC@full\textcolor{.}{\RC@biblabel{##1}}%
    \else\RC@biblabel{##1}\fi}%
  \long\def\bibitem##1##2\par{%
    \def\RC@style{plain}
    \ifmarked\ifcsname RC@#1@##1\endcsname
      \expandafter\let\expandafter\RC@style\csname RC@#1@##1\endcsname
    \fi\fi
    \RC@bibitem{##1}%
    \begingroup
      \ifx\RC@style\RC@full\color{.}\fi
      \ifx\RC@style\RC@revised\color{.}\fi
      \in@{``}{##2}%
      \ifin@\RC@paper##2\par\else##2\par\fi
    \endgroup}}
\makeatother
\newcommand{\vuterabstract}{%
Vision is turning agentic: rather than answer in one pass, a multimodal model plans, calls specialist vision tools, and reasons over what they return. The premise is that more specialists make a more capable agent. We show that it can fail. Given the same 9B backbone and 59 tools, two recent frameworks, OctoTools and ToolScope, average \emph{below} the backbone alone; and the backbone, picking among ten tools per function from their descriptions, \textcolor{.}{retains only 39--69\% of the attainable quality in our stress test -- less than the best fixed tool in three of four functions.} A description says what a tool is for, not whether it will work on the image at hand. We present \chg{RightCall, which routes by \emph{track record}} instead. Toolsets separate \emph{what} is needed, which the language model decides, from \emph{which} tool should do it, which Performance-Driven Tool Routing (PDTR) predicts for every call from the image \textcolor{.}{and task}, with tool profiles fitted to executed outcomes. Context-Adaptive Experience Retrieval (CAER) ranks past executions by the procedure a task is expected to need, not only by its wording. PDTR retains 91--99\% of the attainable quality across four perception functions; from 4 to 40 tools, its retention \emph{rises} from \textcolor{.}{72\%} to \textcolor{.}{91\%} at constant prompt cost, while selection from descriptions falls to \textcolor{.}{54--57\%}. Across OCRBench~v2, CV-Bench and VRT-Bench, \chg{RightCall} averages \textcolor{.}{75.3\%}: 11.0 points above its backbone and \textcolor{.}{16.3} above OctoTools, at about one-eighth of its tokens. On VISTAQA, which scores answers with their pixel-level evidence, it surpasses GPT-5.4 Thinking paired with SAM~3 (50.5 vs.\ 45.5 GROVE).
Our code is available at \href{https://github.com/FelixChan9527/RightCall}{https://github.com/FelixChan9527/RightCall}.}
\newcommand{\vuterkeywords}{%
\textcolor{.}{Agentic vision, experience retrieval, model routing, multimodal agents, tool selection, visual reasoning.}}
\begin{document}
\title{\chg{RightCall}: Routing Agentic Vision\\ by \chg{Track Record}, Not Tool Descriptions}
\author{\vspace{-0.5\baselineskip}Zhipeng Chen, Yumeng Liu, Ge Gao, Ruixi Zhou, Keliang Chen,\\
Ke Yu, Jun Liu, Yi-Zhe Song,~\IEEEmembership{\textcolor{.}{Senior Member,~IEEE}}, and Ke Li\vspace{-0.5\baselineskip}%
\IEEEcompsocitemizethanks{%
\IEEEcompsocthanksitem Z. Chen, Y. Liu, R. Zhou, K. Chen, K. Yu,
J. Liu, and K. Li are with the School of Artificial Intelligence,
Beijing University of Posts and Telecommunications, Beijing, China.
E-mail: \{zhipengchen1998, \mbox{liuyumeng}, \mbox{ruixizhou}, chenkl, yuke,
liujun, like1990\}@bupt.edu.cn.
\IEEEcompsocthanksitem G. Gao is with the China Electronics
Standardization Institute, China. E-mail: gaoge@cesi.cn.
\IEEEcompsocthanksitem Y.-Z. Song and K. Li are with SketchX,
CVSSP, University of Surrey, Guildford, United Kingdom.
E-mail: y.song@surrey.ac.uk.
\IEEEcompsocthanksitem[] This work was supported by the BUPT
Excellent Ph.D. Students Foundation under Grant CX20260017.
(Corresponding author: Ke Li.)
}%
}
\markboth{Chen et al.: RightCall}{Chen et al.: RightCall}
\makeatletter
\g@addto@macro\ps@IEEEtitlepagestyle{%
  \def\leftmark{This work has been submitted to the IEEE for possible publication.}}
\makeatother
\ifcompsoc
\IEEEtitleabstractindextext{%
\begin{abstract}
\vuterabstract
\end{abstract}
}
\fi
\maketitle
\ifcompsoc
\IEEEdisplaynontitleabstractindextext
\IEEEpeerreviewmaketitle
\fi

\begin{bibunit}[IEEEtran]
\makeatletter
\@startbibunitorrelax
{\let\@auxout\@bibunitaux\bstctlcite{compactrefs}}
\makeatother
\ifcompsoc\else
\begin{abstract}
\vuterabstract
\end{abstract}

\fi

\section{Introduction}
\label{sec:intro}

\IEEEPARstart{V}{ision} is turning agentic. For a decade, progress meant a better model for each task; increasingly, a multimodal large language model (MLLM) is instead asked to \emph{act} on an image -- to plan, call a detector, a text spotter or a depth estimator, inspect what comes back, and only then answer. The line runs from visual programming and model-zoo controllers~\textcolor{.}{\cite{gupta2023visualprogramming,suris2023vipergpt,shen2023hugginggpt}} to general agent frameworks such as OctoTools~\cite{lu2026octotools} and ToolScope~\cite{deng2026toolscope}, and it has reached products: a think--act--observe loop now ships in a commercial model under the name ``agentic vision''~\cite{google2026agenticvision}. The appeal is that capability becomes a matter of composition. Computer vision has spent decades building specialists -- for aerial imagery, underwater scenes, curved text, transparent surfaces -- and an agent that can call them all should inherit them all. The working assumption is simple: \emph{the more specialists an agent can call, the more capable it becomes}.

\begin{figure*}[t]
\centering
\includegraphics[width=\textwidth]{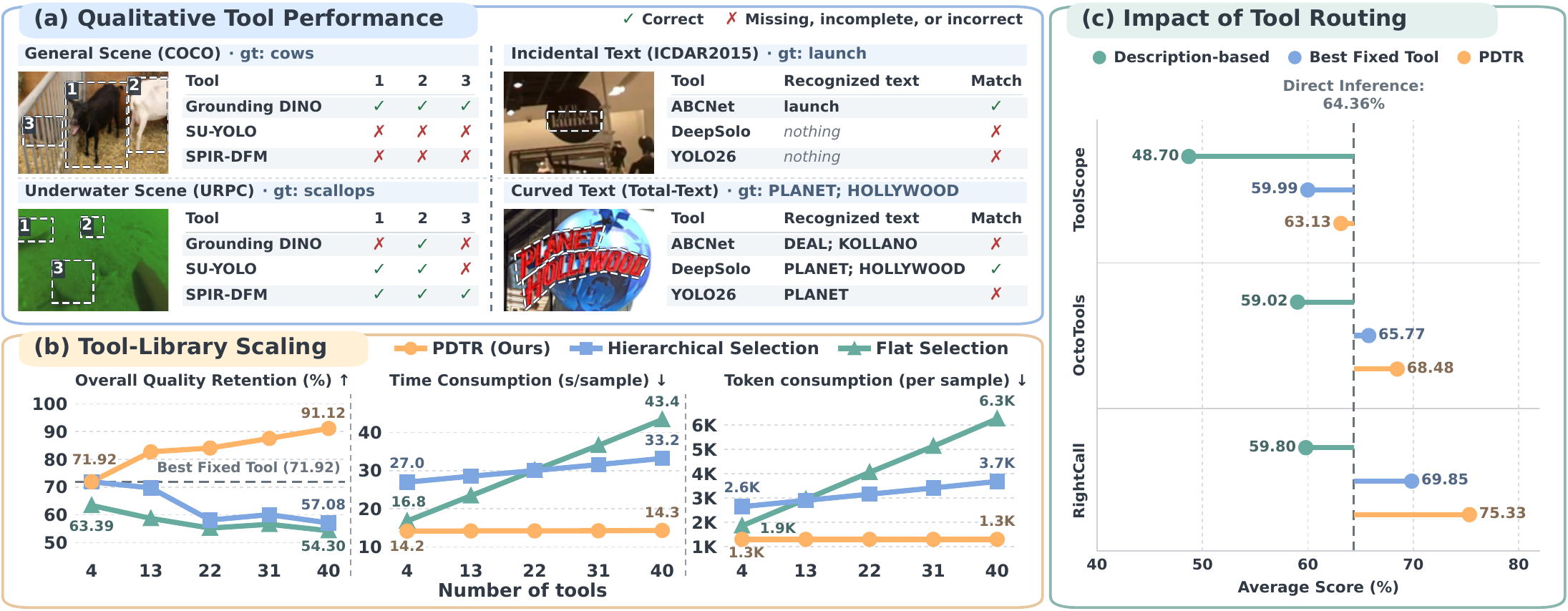}
\caption{\textcolor{.}{How tool selection affects performance. \textbf{(a)}~None of the tools shown is fully correct on both examples of its task (detection on COCO~\cite{lin2014coco} and URPC~\cite{liu2021underwaterbenchmark}, text spotting on ICDAR2015~\cite{karatzas2015icdar} and Total-Text~\cite{chng2017total}). \textbf{(b)}~As the library grows from 4 to 40 tools, Quality Retention (QR) rises from \textcolor{.}{71.92\%} to \textcolor{.}{91.12\%} for \pdtr and falls to \textcolor{.}{54.30\%} for Flat Selection and \textcolor{.}{57.08\%} for Hierarchical Selection. We average QR over four Toolsets, always using the best of all ten tools per image in each Toolset as the reference. The dashed line marks Best Fixed Tool \textcolor{.}{with the Toolset selected by the MLLM}. \textbf{(c)}~Mean scores on OCRBench~v2, CV-Bench and VRT-Bench. All three agents score below the backbone alone (dashed) with description-based routing. \textcolor{.}{With \pdtr, each gains 9.5 to 15.5 points and two of the three finish above the backbone.}}}
\label{fig:intro-motivation}%
\end{figure*}

This paper starts from the observation that the assumption can fail. We gave two recent frameworks, OctoTools and ToolScope, the same 9B backbone and the same library of 59 tools, 40 of them perception models, and compared each with the backbone answering alone. Averaged over OCRBench~v2~\cite{fu2025ocrbenchv2}, CV-Bench~\cite{tong2024cambrian1} and VRT-Bench~\cite{yuan2025vrt}, the backbone scores \textcolor{.}{64.36\%}, OctoTools \textcolor{.}{59.02\%} and ToolScope \textcolor{.}{48.70\%} (Fig.~\ref{fig:intro-motivation}(c)). \textcolor{.}{Both frameworks score below the backbone on average}; neither turns access to forty specialists into \textcolor{.}{a dependable gain.} Somewhere between the agent and its tools, the specialists' advantage is lost.

Our analysis points to one decision in particular: the choice among tools that do the same job. Existing agents make it largely by \emph{reading}. HuggingGPT shortlists models by download count and lets the LLM choose among their descriptions~\cite{shen2023hugginggpt}; OctoTools has its planner read developer-written tool cards and prunes the toolbox once per benchmark~\cite{lu2026octotools}; ToolScope fixes a toolkit before execution begins~\cite{deng2026toolscope}. But a description states what a tool is \emph{for}, not whether it will \emph{work} on the image at hand \textcolor{.}{under the given task conditions}. Fig.~\ref{fig:intro-motivation}(a) shows what this hides. Three tools that are all ``object detectors'' behave as opposites: Grounding DINO~\cite{liu2024groundingdino} finds every outlined object in an everyday scene and misses two of three underwater, where SPIR-DFM~\cite{chen2025spirdfm}, which found nothing in the first image, finds all three. Two text spotters, ABCNet~\textcolor{.}{\cite{liu2022abcnetv2}} and DeepSolo~\cite{ye2023deepsolo}, trade places between an incidental shop sign and a curved logo. Tools that share a function are not interchangeable, and a description is a poor guide to which will succeed. \chg{The description of MASFNet~\textcolor{.}{\cite{liu2025masfnet}} explicitly mentions \textcolor{.}{different weather and lighting conditions}. Yet on driving scenes in varied weather and lighting (DWD)~\textcolor{.}{\cite{wu2022dwd}}, MASFNet retains only 40.71\% of the attainable quality, compared with 83.42\% for the open-vocabulary detector OWLv2~\textcolor{.}{\cite{minderer2023owlv2}} (Table~\ref{tab:description_gap}).} This leads to the question the paper sets out to answer:

\begin{quote}
\textbf{\textit{When several tools claim to do the same job, how should an agent know which one will actually work on the image in front of it?}}
\end{quote}

The price of choosing by description is high. We measure it as \emph{Quality Retention} (QR): the quality obtained by the tools a selector picks, as a fraction of what the best tool for each image would have obtained. Across four perception functions with ten candidate tools each, 
\textcolor{.}{Description-based Selection, in which the backbone MLLM selects tools based on their descriptions,} 
retains \textcolor{.}{39--69\% of the attainable quality in our stress test. Only in detection does it beat the best fixed tool} (Fig.~\ref{fig:toolset_performance}). \textcolor{.}{It gains on aerial and underwater images, where the best detectors' descriptions fit the scene.} \textcolor{.}{For description-based selection,} offering more tools does not help (Fig.~\ref{fig:intro-motivation}(b)): as the library grows from 4 to 40 tools, QR \emph{falls} from \textcolor{.}{63.39\% to 54.30\%} when all descriptions are shown in one prompt (Flat Selection) \textcolor{.}{and from \textcolor{.}{71.92\%} to \textcolor{.}{57.08\%} when} the function is chosen first and a tool within it second (Hierarchical Selection), while the tokens spent per selection under Flat Selection \textcolor{.}{more than} triple. More tools should mean more capability. With selection from descriptions, a choice of ten tools retains less than the single best one.

Our answer is to stop reading and start measuring. Whether a tool works on an input is an empirical fact, observable by running it; an agent should therefore route on a record of what its tools have actually \chg{achieved -- their track record --} conditioned on what the current image looks like. \chg{\sysname builds} an agent around this principle, in three steps.

\textbf{\textit{Separate ``what'' from ``which''.}} Deciding that a \textcolor{.}{subtask} needs detection is a language problem; deciding which of ten detectors should do it is a perception problem. \sysname groups tools that share a function into \emph{Toolsets} and shows the LLM one entry per Toolset. The LLM picks the function and never sees -- or pays for -- the list of implementations, so a new tool joins its Toolset without lengthening any prompt.

\textbf{\textit{Choose by track record, not by r\'esum\'e.}} Inside a Toolset, \emph{Performance-Driven Tool Routing} (\pdtr) keeps a learned report card for every tool: how well it has done along a set of task dimensions -- kinds of scene, challenge and object -- that are discovered from data rather than fixed by hand. \textcolor{.}{The cards capture how tools perform under recurring visual conditions.} For each call, the image and \textcolor{.}{task} determine which dimensions matter, \textcolor{.}{a sample-conditioned correction} refines the cards, and the tool with the highest predicted utility is called. The cards are fitted to executed outcomes, so that the measured-best tool ranks first and a wrong pick is charged the quality it forfeits.

\textbf{\textit{Recall what was done, not what was asked.}} Multi-step tasks also need a plan, and \textcolor{.}{past execution experience provides a natural guide}. But tasks that are worded alike can call for different procedures, and tasks worded differently for the same one. \emph{Context-Adaptive Experience Retrieval} (\caer) therefore learns a map from a task's context to \textcolor{.}{the procedure executed for it}, and ranks stored experience by expected procedural as well as contextual similarity -- \textcolor{.}{past feasible plans as references for the planner, and past feasible action sequences as references for the worker}.

The effect is large, and its source can be traced. \pdtr retains 91--99\% of the attainable quality on detection, OCR, segmentation and depth estimation, and its QR \emph{rises} from \textcolor{.}{72\%} to about \textcolor{.}{91\%} as the library grows from 4 to 40 tools, \textcolor{.}{with nearly unchanged tool-selection overhead} (Fig.~\ref{fig:intro-motivation}(b)). End to end, \sysname averages \textcolor{.}{75.3\%} on the three benchmarks: 11.0 points above its backbone, \textcolor{.}{16.3} above OctoTools and \textcolor{.}{26.6} above ToolScope, for about one-eighth of the tokens OctoTools consumes. On VISTAQA~\cite{azadani2026vistaqa}, which scores an answer together with its pixel-level evidence, \sysname on its 9B backbone surpasses GPT-5.4 Thinking paired with SAM~3 (50.5 vs.\ 45.5 GROVE). A controlled swap attributes the gain (Fig.~\ref{fig:intro-motivation}(c)). With everything else in \sysname held fixed, choosing within Toolsets by description yields \textcolor{.}{59.8\%}; always calling each Toolset's best tool yields \textcolor{.}{69.9\%}; \pdtr yields \textcolor{.}{75.3\%}. \emph{The routing rule alone moves the same agent from \textcolor{.}{4.6} points below its backbone to 11 points above it.} \textcolor{.}{In OctoTools, replacing description-based choice with \pdtr turns a 5.3-point loss against the backbone into a 4.1-point gain\textcolor{.}{, and in ToolScope it recovers 14.4 of the 15.7 points lost.}}

In summary, this paper makes four contributions.
\begin{itemize}
    \item \textbf{A finding.} Access to more tools does not by itself make an agent better. \textcolor{.}{Given the full tool library, two} existing frameworks score below their own backbone on average; an LLM selecting among ten tools per function from descriptions retains less quality than the single best tool \textcolor{.}{in three of four functions}; and inside our own agent, the rule that chooses among tools of the same function decides whether tools help at all.

    \item \textbf{\textcolor{.}{Function-Oriented Tool Organization} and \pdtr.} A tool organization that leaves the choice of function to the LLM and the choice of \textcolor{.}{specific tool} to a learned, image-conditioned router, trained on executed outcomes with a \textcolor{.}{joint ranking-and-regret objective}. In our scaling study its selection quality rises with the size of the library, \textcolor{.}{while tool-selection overhead remains nearly unchanged}.

    \item \textbf{\caer.} An experience retrieval scheme that ranks past trajectories by the procedure they are expected to share with the task, through a closed-form map that is refitted as experience accumulates, and that serves both planning and action selection.

    \item \textbf{\sysname and its evidence.} A complete agent, evaluated on five benchmarks and three backbones, with a controlled attribution of where its improvement comes from and an account of what it costs.
\end{itemize}

\section{Related Work}
\label{sec:related_work}

\subsection{How Visual Agents Choose Their Tools}
Tool-augmented visual agents differ in many respects, but they can be ordered by one question: what does the agent know about a tool at the moment it decides to call it? Table~\ref{tab:positioning} summarizes the answers. Visual programming systems~\cite{gupta2023visualprogramming,suris2023vipergpt} bind each function to one model in a fixed module library, so no choice arises. HuggingGPT~\cite{shen2023hugginggpt} opens the choice to a model zoo, shortlisting candidates by download count and letting the LLM select from their descriptions. OctoTools~\cite{lu2026octotools} standardizes descriptions into tool cards that a planner reads, and adds an optimization step that keeps one subset of tools per benchmark according to validation accuracy. ToolScope~\cite{deng2026toolscope} has a global navigator choose a toolkit once, before execution. In \chg{each of these frameworks} the evidence about a tool is fixed before the query arrives -- a description, a download count, a benchmark-level selection -- and the unit of adaptation is the benchmark or the task, not the image. \textcolor{.}{\sysname trains one scorer per Toolset on measured execution quality across datasets. At each call, the scorer ranks the candidates using the current image and task, without a dataset identifier.}

\subsection{Selecting Among Tools and Models}
Choosing one of several interchangeable solvers for a given input is the classical algorithm selection problem~\cite{rice1976algorithm}, and learned routers now decide which language model should answer a query~\cite{ong2025routellm}. For agent tools, the question has mostly been posed as retrieval or selection over descriptions: ToolRet~\cite{shi2025toolret} shows that retrieval models struggle to find the right tool in a large corpus, AutoTool~\cite{zou2026autotool} trains agents to select tools dynamically from a large pool, DYNAMO~\cite{sun2026dynamo} evolves tools and skills without training, and AdaTooler-V~\cite{wang2026adatoolerv} learns whether a visual tool should be called at all. Description-based choice has also been shown to be fragile: editing a tool's description alone can change how often an LLM calls it more than tenfold~\cite{faghih2025tool}. Our study adds the visual counterpart of this fragility -- the right tool depends on the image, which no description contains -- and a remedy that does not rely on descriptions. That vision models have input-dependent strengths is itself well established by work on robustness and distribution shift~\cite{hendrycks2019corruptions,koh2021wilds}; \chg{agents have rarely acted} on it, image by image.

\begin{table}[!t]
\centering
\caption{\textcolor{.}{What information each framework uses to select tools and when it makes that choice.}}
\label{tab:positioning}
\footnotesize
\setlength{\tabcolsep}{3pt}
\renewcommand{\arraystretch}{1.08}
\setlength{\aboverulesep}{0.2ex}
\setlength{\belowrulesep}{0.2ex}
\begin{tabularx}{\columnwidth}{@{}>{\raggedright\arraybackslash}p{0.235\columnwidth}>{\raggedright\arraybackslash}X>{\raggedright\arraybackslash}p{0.285\columnwidth}@{}}
\toprule
\textbf{Framework} & \textbf{A tool is known by} & \textbf{The choice is made} \\
\midrule
VisProg~\cite{gupta2023visualprogramming}, ViperGPT~\cite{suris2023vipergpt}
& its function; one model per function
& in a fixed module library \\
HuggingGPT~\cite{shen2023hugginggpt}
& its description and download count
& per \textcolor{.}{subtask}, by the LLM \\
OctoTools~\cite{lu2026octotools}
& its tool card; one subset of tools kept per benchmark
& per step, by the LLM \\
ToolScope~\cite{deng2026toolscope}
& its toolkit description
& toolkit once per query, tool per step within it \\
PerfGuard~\cite{chen2026perfguard}
& benchmark scores along preset dimensions
& per \textcolor{.}{subtask}, from its text \\
\chg{ToolSelect~\cite{saha2026toolselect}}
& \chg{a labeled reference set of its predictions (chest X-ray)}
& \chg{per query, by a learned selector} \\
\midrule
\rowcolor{gray!15}
\textbf{\sysname (Ours)}
& execution quality measured on similar inputs
& per call, from the image \textcolor{.}{and subtask} \\
\bottomrule
\end{tabularx}
\end{table}

\chg{Two works come closest to ours. PerfGuard~\cite{chen2026perfguard}} argues, for image generation and editing, that tools should be selected by performance rather than by description. PerfGuard represents each tool by scores along predefined benchmark dimensions, initialized from published results and updated from the rankings of an LLM judge, and has the LLM weigh those dimensions from the text of each \textcolor{.}{subtask}. \pdtr differs in the three places that matter for perception. Its task dimensions are discovered from data instead of being inherited from existing benchmarks. Its tool profiles are learned by executing every candidate on training inputs and scoring the outputs against annotations, under an objective that charges a wrong choice the quality it loses. And its decision is made for every call from the image \textcolor{.}{and subtask}, by a frozen embedder and a small scorer rather than by the LLM, so it adds no prompt tokens however many tools a Toolset holds.

\chg{ToolSelect~\cite{saha2026toolselect} makes the choice with a learned selector: in a chest X-ray agent, it picks one of several competing specialist models for each query from a small labeled reference set of each model's predictions, and is compared with language-model routers adapted to the task. We share its premise that the choice should rest on observed behavior. Our question is what description-based choice costs a general-purpose visual agent, and what replacing it is worth: we study four general perception functions across imaging conditions, set routing by track record against selection from descriptions inside one agent, and measure the effect on end-to-end answers.}

\subsection{Experience and Procedural Memory}
Agents improve when they can reuse what they have done before. Reflexion~\cite{shinn2023reflexion} stores verbal lessons drawn from failed attempts, Synapse~\cite{zheng2024synapse} and ExpeL~\cite{zhao2024expel} retrieve past trajectories and insights as exemplars for new tasks, Agent Workflow Memory~\cite{wang2025awm} induces reusable workflows, and Memp~\cite{fang2026memp} and ReMe~\cite{cao2026reme} study how procedural memory should be built, retrieved and refined. Where experience is retrieved across tasks, the key is typically the similarity between the stored task and the current one. For visual tasks this is a weak signal in both directions: the same question asked of two images may need different tools, and two differently worded questions may need the same ones. \caer keeps the stored trajectories but changes the ranking. It learns, \textcolor{.}{from execution-filtered trajectories}, a map from a task's context -- its text, its image and its visual attributes -- to \textcolor{.}{the corresponding executed procedure}, and blends context similarity with agreement in that procedure space.

\section{Method}
\label{sec:method}

\begin{figure*}[t]
    \centering
    \includegraphics[width=\textwidth]{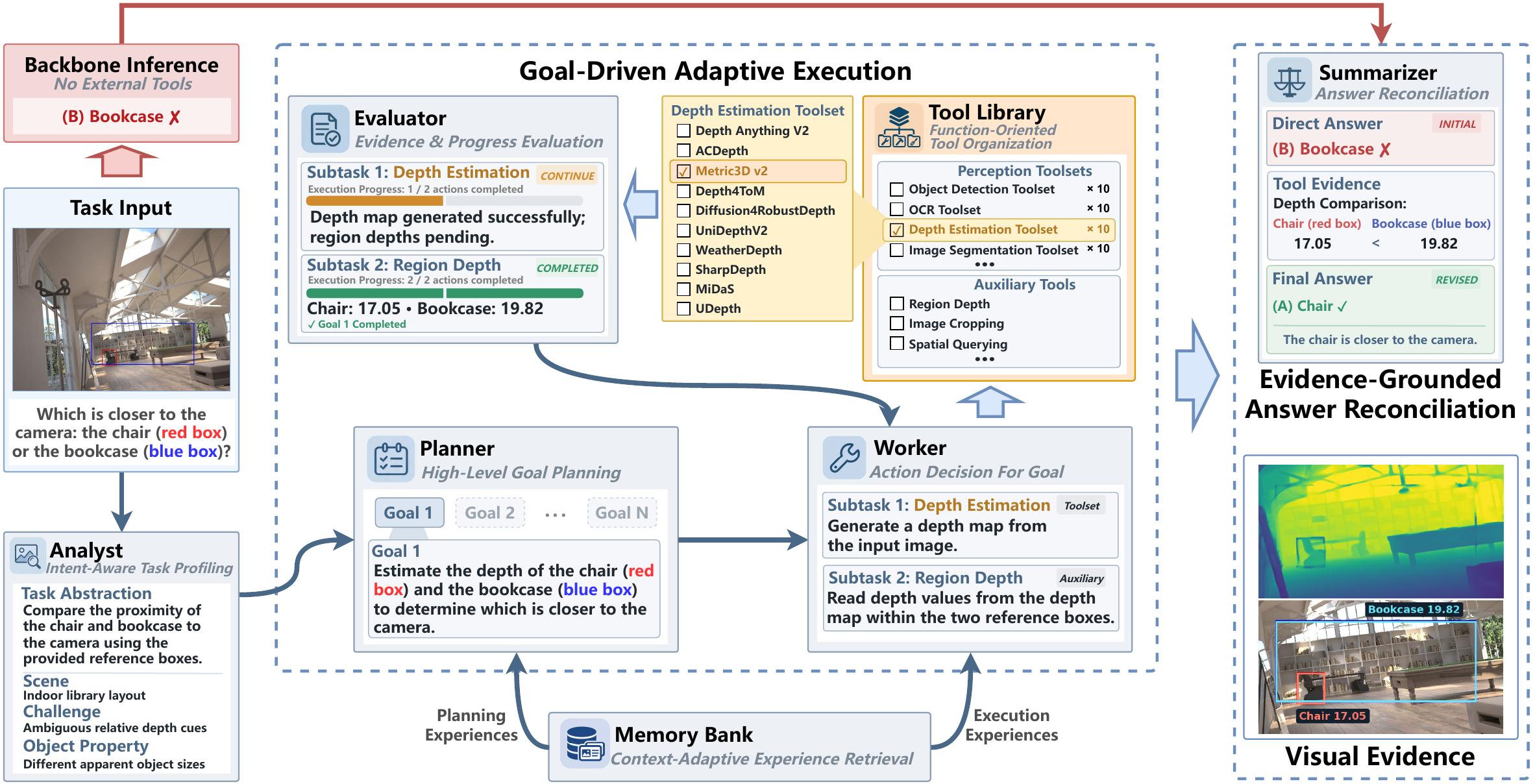}
    \caption{\textcolor{.}{\sysname on a recorded CV-Bench question (wording condensed). \caer retrieves past plans and actions. The \Worker requests depth estimation, and \pdtr selects Metric3D~v2. Region Depth reads the depth of each marked object. The \Summarizer uses these measurements to correct the backbone's answer from bookcase to chair.}}
    \label{fig:framework}
\end{figure*}

\sysname has five prompted roles and three mechanisms that determine which resources those roles are shown. We first follow one task through the system (Sec.~\ref{subsec:vuter_architecture}) and then describe the mechanisms: Toolsets (Sec.~\ref{subsec:function_oriented_tool_organization}), \pdtr (Sec.~\ref{subsec:task_conditioned_tool_performance}) and \caer (Sec.~\ref{subsec:context_adaptive_experience_retrieval}).

\subsection{One Task, End to End}
\label{subsec:vuter_architecture}

Fig.~\ref{fig:framework} follows a CV-Bench question through \sysname: \emph{which is closer to the camera, the chair in the red box or the bookcase in the blue box?} Asked directly, the backbone answers ``bookcase'', which is wrong. In \sysname, an \Analyst first restates the task and \textcolor{.}{describes the image in terms of three aspects: the scene, perceptual challenge, and object properties -- an indoor library layout, ambiguous relative-depth cues, and different apparent sizes of the two objects.} A \Planner sets \textcolor{.}{a high-level goal: to estimate the depths of the chair and the bookcase to determine which is closer to the camera, without specifying any tools in advance.} A \Worker \textcolor{.}{then turns this goal into concrete subtasks, first identifying depth estimation as the required function and invoking the depth Toolset;} \emph{which} of its ten estimators runs is decided by \pdtr \textcolor{.}{based on the current image and subtask. In this case, \pdtr selects Metric3D~v2, which the \Worker invokes to generate a depth map.} An \Evaluator \textcolor{.}{observes that the depth map has been generated but that no depth values have yet been read, and therefore determines that execution should continue. The \Worker then calls an auxiliary tool, Region Depth, to read the depth values within the two reference boxes:} 17.05 for the chair and 19.82 for the bookcase. \textcolor{.}{The \Evaluator confirms that the required evidence has been obtained and marks the goal as completed.} A \Summarizer weighs this evidence against the backbone's own answer and returns ``chair'', which is correct. We now state the roles precisely, for an input image and instruction $(\mathcal{I}_{\mathrm{ori}},\mathcal{T}_{\mathrm{ori}})$.

\subsubsection{\textcolor{.}{Intent-Aware Task Profiling}}
\label{subsubsec:intent_aware_task_profiling}

An instruction rarely states everything that matters for choosing resources: its goal may be implicit, and it says nothing about the visual conditions under which tools will have to work. The \Analyst $\pi_{\mathrm{Analyst}}$ therefore extracts a task abstraction $\mathcal{T}_{\mathrm{abs}}$ and three task attributes $\boldsymbol{b}=[b_s,b_c,b_p]$:

\begin{equation}
\{\mathcal{T}_{\mathrm{abs}},\boldsymbol{b}\}
=\pi_{\mathrm{Analyst}}(\mathcal{I}_{\mathrm{ori}},\mathcal{T}_{\mathrm{ori}}).
\label{eq:intent_aware_profiling}
\end{equation}

The abstraction $\mathcal{T}_{\mathrm{abs}}$ states the objective, the target entities and the constraints explicitly, and is kept as a fixed reference throughout execution so that the task does not drift over many steps. The attributes describe the image from the tools' point of view: $b_s$ is the \emph{Scene}, $b_c$ the perceptual \emph{Challenge}, and $b_p$ the \emph{Object Property} -- appearance, scale and the like. The same three attributes later define the task dimensions of \pdtr and one view of the retrieval key of \caer.

\subsubsection{Goal-Driven Adaptive Execution}
\label{subsubsec:goal_driven_adaptive_execution}

Agents usually either commit to a full plan in advance~\cite{shen2023hugginggpt}, which can be inflexible when a tool returns something unexpected, or interleave reasoning and acting step by step~\cite{yao2023react}, which can explore redundantly without an explicit target. \sysname plans \emph{goals} and improvises \emph{actions}. The \Planner $\pi_{\mathrm{Planner}}$ decomposes the task into goals $\boldsymbol{g}=\{g_1,\ldots,g_I\}$, each with an explicit completion criterion, and prescribes no tool sequence. For each goal $g_i$, the \Worker $\pi_{\mathrm{Worker}}$ repeatedly formulates a \textcolor{.}{subtask} and chooses a tool entry for it, and the \Evaluator $\pi_{\mathrm{Evaluator}}$ inspects the result, records any new valid evidence and reports a status:

\begin{equation}
\begin{aligned}
\boldsymbol{g}
&= \pi_{\mathrm{Planner}}(\mathcal{I}_{\mathrm{ori}},\mathcal{T}_{\mathrm{ori}},
\mathcal{T}_{\mathrm{abs}},\mathcal{E}_{P},B_{\mathrm{cap}}),\\
\boldsymbol{a}_j^i
&= \pi_{\mathrm{Worker}}(\mathcal{I}_{\mathrm{ori}},g_i,
\mathcal{E}_{W},B_{\mathrm{int}},\mathcal{H}_{j-1}^i,
\boldsymbol{o}_{j-1}^i),\\
(s_j^i,\Delta\boldsymbol{o}_j^i)
&= \pi_{\mathrm{Evaluator}}(g_i,\boldsymbol{o}_{j-1}^i,r_j^i),\\
\boldsymbol{o}_j^i
&= \operatorname{Update}(\boldsymbol{o}_{j-1}^i,
\Delta\boldsymbol{o}_j^i).
\end{aligned}
\label{eq:goal_driven_execution}
\end{equation}

Here $\mathcal{E}_{P}$ and $\mathcal{E}_{W}$ are the planning and execution experiences retrieved by \caer (Sec.~\ref{subsec:context_adaptive_experience_retrieval}), and $B_{\mathrm{cap}}$ and $B_{\mathrm{int}}$ are the capability overview and the interface descriptions of the tool library (Sec.~\ref{subsec:function_oriented_tool_organization}). An action $\boldsymbol{a}_j^i=(\mathcal{T}_j^i,u_j^i)$ pairs an executable \textcolor{.}{subtask} with a tool entry, and dispatching it produces the result $r_j^i$. $\mathcal{H}_{j-1}^i$ is a short window of recent steps and $\boldsymbol{o}_{j-1}^i$ the valid evidence accumulated so far. The \Evaluator returns the newly acquired evidence $\Delta\boldsymbol{o}_j^i$ and a status $s_j^i\in\{\texttt{continue},\texttt{fail},\texttt{completed}\}$: more work is needed, the last action failed, or the completion criterion of the goal is met.

The loop is closed at two levels. On \texttt{continue} or \texttt{fail}, the \Worker revises its \textcolor{.}{subtask}, its choice of tool or its strategy, keeping the evidence already gathered. If a goal remains unresolved, the execution record, the evidence and the unmet requirement return to the \Planner, which revises the plan under the unchanged constraint $\mathcal{T}_{\mathrm{abs}}$. Experience enters at the same two levels: the \Planner retrieves task-level experience $\mathcal{E}_{P}$ to guide the decomposition into goals, and the \Worker retrieves goal-level experience $\mathcal{E}_{W}$ to guide its actions.

\subsubsection{Evidence-Grounded Answer Reconciliation}
\label{subsubsec:evidence_grounded_answer_reconciliation}

Tools can be wrong, and so can the backbone; an agent that always trusts one of them inherits its errors. The \Summarizer $\pi_{\mathrm{Summarizer}}$ therefore receives both the backbone's direct answer and the evidence gathered by the tools, and confirms, supplements or revises the former in the light of the latter:

\begin{equation}
\begin{aligned}
A_{\mathrm{dir}} &= \operatorname{MLLM}(\mathcal{I}_{\mathrm{ori}},\mathcal{T}_{\mathrm{ori}}),\\
(A,V) &= \pi_{\mathrm{Summarizer}}(\mathcal{I}_{\mathrm{ori}},\mathcal{T}_{\mathrm{ori}},A_{\mathrm{dir}},\mathcal{O}).
\end{aligned}
\label{eq:answer_reconciliation}
\end{equation}

Here $A_{\mathrm{dir}}$ is the direct answer of the backbone, $\mathcal{O}=\{\boldsymbol{o}^{1},\ldots,\boldsymbol{o}^{I}\}$ the valid observations accumulated over all goals, and $A$ and $V$ the final answer and its supporting visual evidence. When no reliable evidence has been obtained, the direct answer is kept. The fallback limits the damage of a failed tool call, and the evidence $V$ makes a revised answer traceable.

\begin{figure*}[!t]
    \centering
    \captionsetup[subfloat]{font=footnotesize,justification=centering}
    \newcommand{\figthreeheight}{0.304\linewidth}
    \subfloat[\textcolor{.}{Performance-Driven Tool Routing (PDTR)}]{%
        \includegraphics[pagebox=cropbox, height=\figthreeheight]{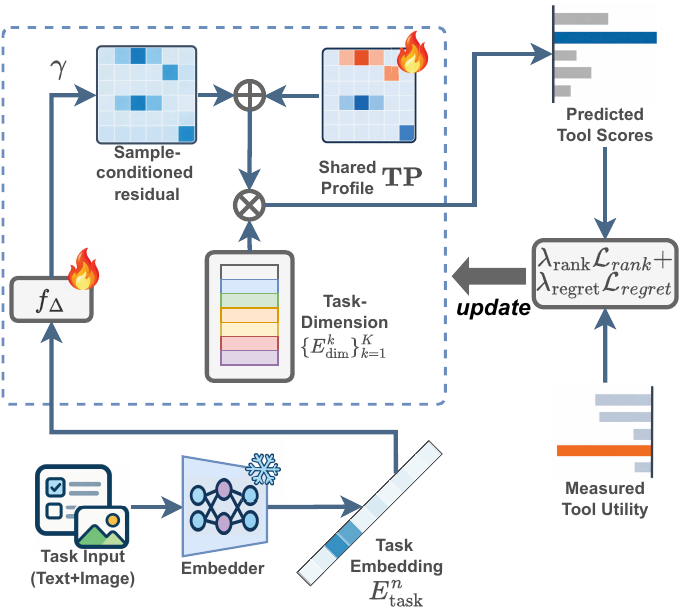}%
    }\hfill
    \tikz[baseline=0pt]{%
        \draw[gray!75, line width=1.1pt, dash pattern=on 4pt off 3pt]
            (0,0) -- (0,\figthreeheight);
    }\hfill
    \subfloat[\textcolor{.}{Context-Adaptive Experience Retrieval (CAER)}]{%
        \includegraphics[pagebox=cropbox, height=\figthreeheight]{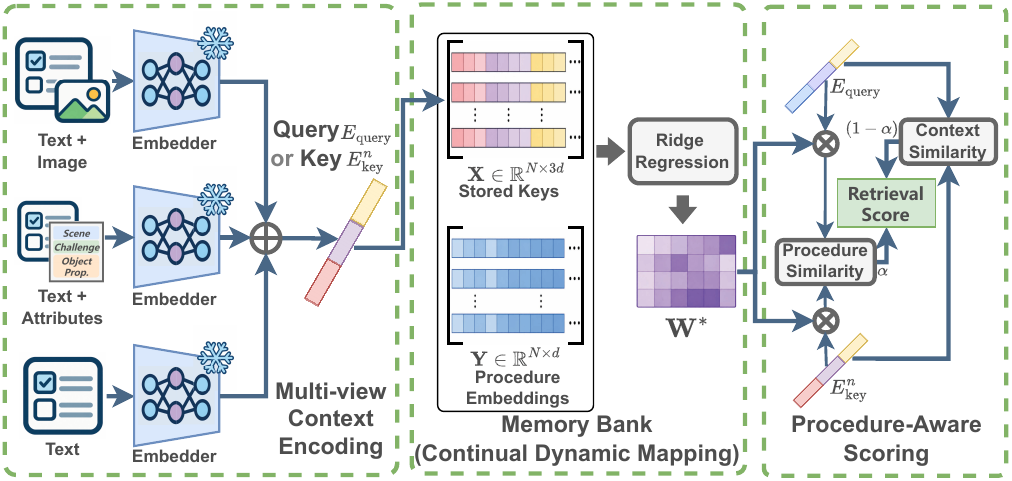}%
    }
    \caption{\textcolor{.}{\textbf{(a)}~\pdtr weights task dimensions using the image and \textcolor{.}{task}. A residual network adjusts the shared tool profile for each sample. We train both on measured tool quality using ranking and regret losses. \textbf{(b)}~\caer updates a context-to-procedure map by ridge regression as memory grows and ranks experiences by context and procedure similarity.}}
    \label{fig:framework_detail}
\end{figure*}

\subsection{Toolsets: Separating What from Which}
\label{subsec:function_oriented_tool_organization}

A tool library is diverse in two ways. Tools differ in \emph{function}, \textcolor{.}{such as detection and OCR}, while tools that share a function \textcolor{.}{can differ in their performance under different task conditions}. Description-based agents fold both into a single list, and so ask the LLM to make two decisions from one prompt: which function a \textcolor{.}{subtask} needs, a matter of language that it handles well; and \textcolor{.}{which specific implementation is more suitable for the current task}. \textcolor{.}{The latter depends on the actual task conditions. In addition to the task instruction, the accompanying image provides visual information about the scene, perceptual challenges and object properties. These conditions are not captured by static tool descriptions, making it difficult to determine the most suitable implementation from descriptions alone.} The list, and with it the prompt, also grows with every tool that is added. \emph{\textcolor{.}{Function-Oriented Tool Organization}} assigns these two decisions to separate mechanisms. Tools with the same function are grouped into a \emph{Toolset} that appears to the agent as a single entry; the LLM chooses among entries, and a router inside the Toolset \textcolor{.}{selects the specific implementation based on the current subtask and its input image}.

\subsubsection{Tree-Structured Organization}
\label{subsubsec:tree_structured_tool_organization}

The library is a shallow tree whose top level holds the Toolsets and the individual (auxiliary) tools. \textcolor{.}{We register tools with a description $d_u$, an interface and examples in the OctoTools~\cite{lu2026octotools} format. We assign perception tools to Toolsets manually or by prompting a model with the full card.} Assignment depends only on what a tool does, never on how well it does it, so a Toolset deliberately contains implementations with different strengths. For the $k$-th Toolset $\mathcal{S}_k$, \textcolor{.}{we use its interface and member descriptions to summarize its function and illustrate its range,} and a library manager $\pi_{\mathrm{Library}}$ condenses the top level into a capability overview:

\begin{equation}
\begin{aligned}
d_{\mathcal{S}_k}
&= \operatorname{Abstract}
\left(\{d_u \mid u \in \mathcal{S}_k\}\right),\\
B_{\mathrm{cap}}
&= \pi_{\mathrm{Library}}(B_{\mathrm{int}}).
\end{aligned}
\label{eq:toolset_organization}
\end{equation}

$B_{\mathrm{int}}$ collects the top-level descriptions and invocation interfaces of all Toolsets and individual tools and is shown to the \Worker; it does not expand the members of any Toolset. $B_{\mathrm{cap}}$ is a short overview shown to the \Planner. The \Planner thus plans against what the library can do, and the \Worker selects a function for the \textcolor{.}{subtask} at hand. A new tool that implements an existing function joins its Toolset and adds no top-level entry: the library can grow without the prompts growing.

\subsubsection{Unified Dispatch}
\label{subsubsec:unified_tool_dispatch}

The \Worker calls Toolsets and individual tools through one interface. Its action $\boldsymbol{a}_j^i=(\mathcal{T}_j^i,u_j^i)$ names a top-level entry $u_j^i$; an individual tool is invoked directly, and a Toolset resolves the call to one of its members from the subtask and the image that the subtask actually operates on:

\begin{equation}
\hat{u}_j^i =
\begin{cases}
u_j^i, & u_j^i \in \mathcal{U}_{\mathrm{ind}},\\
\operatorname{Route}_{\omega}(\mathcal{S}_k,\mathcal{I}_j^i,\mathcal{T}_j^i),
& u_j^i = \mathcal{S}_k.
\end{cases}
\label{eq:unified_tool_dispatch}
\end{equation}

Here $\mathcal{U}_{\mathrm{ind}}$ is the set of individual tools, $\mathcal{I}_j^i$ the actual input image of the subtask, which need not be $\mathcal{I}_{\mathrm{ori}}$, and $\operatorname{Route}_{\omega}$ the routing rule $\omega$ of the Toolset. Three interchangeable rules are implemented behind the same interface: 
\textcolor{.}{Description-based Routing (Desc.), which selects a candidate within a Toolset based on its description; Best Fixed Tool, which invokes a preselected fixed tool for each Toolset;} 
and \pdtr, described next. \textcolor{.}{Because all three rules share the same interface, they can be compared by changing only the routing rule while keeping everything else fixed. This is the controlled comparison in Sec.~\ref{sec:agent_system_ablation}.}

\subsection{PDTR: Choosing by Track Record}
\label{subsec:task_conditioned_tool_performance}

Picture a laboratory that keeps a report card for each of its ten detectors. The columns are not datasets but recurring kinds of situation -- murky water, small objects seen from above, streets at night -- and each entry records how the detector has fared, relative to the others, when that situation arose. \textcolor{.}{Faced with a new task, an experienced engineer would use the task instruction and its accompanying image to judge which situations it resembles, read down the corresponding columns, adjust the scores to account for the specific conditions of the task, and call the tool that comes out on top.} \emph{Performance-Driven Tool Routing} (\pdtr) is this procedure, made differentiable and fitted to data (Fig.~\ref{fig:framework_detail}(a)). The situations are \emph{task dimensions} discovered from data (Sec.~\ref{subsubsec:task_dimension_prior}); they play the role of such situations without being individually named. The report card is a learnable \emph{tool profile}, and \textcolor{.}{the adjustment for the specific conditions of the current task a \emph{sample-conditioned residual}} (Sec.~\ref{subsubsec:tool_performance_boundary}). \textcolor{.}{The tool profile and sample-conditioned residual are fitted using the measured quality obtained by executing every candidate tool on each training sample, allowing the scorer to learn their relative performance under different task conditions} (Sec.~\ref{subsubsec:performance_supervised_ranking}). One such scorer is trained for each Toolset.

\subsubsection{Task Dimensions}
\label{subsubsec:task_dimension_prior}

Rather than fix a list of categories such as ``aerial'' or ``underwater'' by hand, we derive the dimensions from the visual conditions that occur in the data. Given the training set $\mathcal{D}=\{(x_n,y_n)\}_{n=1}^{N}$ of a Toolset, where $x_n=(\mathcal{I}_n,\mathcal{T}_n)$ \textcolor{.}{denotes a task sample consisting of an input image and task text} and $y_n$ its annotation, the \Analyst of Sec.~\ref{subsubsec:intent_aware_task_profiling} describes each sample by its Scene, Challenge and Object Property. After semantically equivalent descriptions are merged, the attributes are encoded with a frozen multimodal \Embedder, clustered with K-means~\cite{mcqueen1967some} and orthogonalized:

\begin{equation}
\label{eq:task_dimension_prior}
\begin{aligned}
E_{\mathrm{attr}}^n
&= \operatorname{Embedder}(\boldsymbol{b}_n),\\
\{E_{\mathrm{dim}}^k\}_{k=1}^{K}
&= \operatorname{Orth}\left(
\operatorname{KMeans}\left(
\{E_{\mathrm{attr}}^n\}_{n=1}^{N},K
\right)\right).
\end{aligned}
\end{equation}

Here $\boldsymbol{b}_n=[b_{s,n},b_{c,n},b_{p,n}]$ are the three attribute descriptions of sample $n$ and $E_{\mathrm{attr}}^n$ their embedding. The $K$ centroids are representative combinations of scene, challenge and object property, and orthogonalization removes their linear redundancy. The resulting $\{E_{\mathrm{dim}}^k\}_{k=1}^{K}$ are the columns of the report card.

\subsubsection{Tool Profiles, Read Against the Image}
\label{subsubsec:tool_performance_boundary}

The report card has two parts: a profile that is shared by all images, and a correction for the image at hand.

\textbf{\textit{Shared profile.}}
For a sample, the \Embedder encodes the image and the task text jointly, and the cosine similarities of this embedding to the $K$ dimensions say which situations the sample resembles. A learnable profile $\mathbf{TP}\in\mathbb{R}^{M\times K}$ holds, for each of the $M$ tools of the Toolset, its standing along each dimension:

\begin{equation}
\label{eq:tool_profile_ranking}
\begin{aligned}
E_{\mathrm{task}}^n
&=\operatorname{Embedder}(\mathcal{I}_n,\mathcal{T}_n),\\
\boldsymbol{r}_n
&=\left[
\cos(E_{\mathrm{task}}^n,E_{\mathrm{dim}}^k)
\right]_{k=1}^{K},\\
\boldsymbol{w}_n
&=\operatorname{Softmax}(\boldsymbol{r}_n/\tau),\\
\boldsymbol{s}_n^{(0)}
&=\operatorname{SoftRank}(\mathbf{TP})\boldsymbol{w}_n.
\end{aligned}
\end{equation}

Here $\boldsymbol{r}_n\in\mathbb{R}^{K}$ is the task-dimension fingerprint of the sample and $\boldsymbol{w}_n$ the dimension weights, sharpened by the temperature $\tau$. The entry $\mathrm{TP}_{t,k}$ is the standing of tool $u_t$ along dimension $k$. $\operatorname{SoftRank}(\cdot)$ is a normalized sigmoid-based smooth approximation of ranking~\cite{qin2010general}, applied to the tools within each dimension: what matters for routing is the order of the tools, not the scale of their scores. Weighting the ranked profile by $\boldsymbol{w}_n$ gives the initial scores $\boldsymbol{s}_n^{(0)}$.

\textbf{\textit{Sample-conditioned residual.}}
A shared profile captures how the tools compare in each situation on average. Two images that resemble the same situations can still favor different tools; a detector that copes with haze, for instance, may fail when the hazy scene is also crowded. A lightweight network therefore adjusts the profile for the sample, from its fingerprint and a PCA-reduced~\cite{abdi2010principal} copy of its embedding:

\begin{equation}
\label{eq:sample_conditioned_adaptation}
\begin{aligned}
\boldsymbol{c}_n
&=\operatorname{PCA}(E_{\mathrm{task}}^n),\\
\mathbf{A}_n
&=\mathbf{TP}
+\gamma_{\Delta}f_{\Delta}\left(
[\boldsymbol{r}_n;\boldsymbol{c}_n]
\right),\\
\boldsymbol{s}_n
&=\operatorname{SoftRank}(\mathbf{A}_n)
\boldsymbol{w}_n.
\end{aligned}
\end{equation}

Here $\boldsymbol{c}_n\in\mathbb{R}^{d_c}$ is obtained with a projection that is fitted on the training embeddings of the Toolset and then frozen, $f_{\Delta}$ outputs an $M\times K$ residual, and $\gamma_{\Delta}$ sets its strength. $\mathbf{A}_n\in\mathbb{R}^{M\times K}$ is the profile as it applies to this sample and $\boldsymbol{s}_n\in\mathbb{R}^{M}$ are the final scores; we write the whole map from embedding to scores as $\operatorname{Scorer}(\cdot)$. The shared profile gives the router something stable to generalize from, and the residual lets it depart from the average when an image warrants it. Sec.~\ref{sec:tool_selection_effectiveness} shows that neither suffices alone.

\subsubsection{\textcolor{.}{Performance-Supervised Optimization}}
\label{subsubsec:performance_supervised_ranking}

\textcolor{.}{The scorer is supervised by the measured execution performance of the tools. For every training sample $x_n$, we obtain the execution outputs of the $M$ candidate tools in the Toolset offline and score them against the annotation $y_n$} with a task-specific quality measure \textcolor{.}{defined in the \hyperref[app:toolset-evaluators]{supplementary material} (Appendix~\ref{app:toolset-evaluators})}. Two losses turn these measurements into a routing objective. \textcolor{.}{For each sample, the ranking term $\mathcal{L}_{\mathrm{rank}}$ averages the smooth $L_1$ loss between the predicted score difference $s_{n,i}-s_{n,j}$ and the measured quality difference $v_{n,i}-v_{n,j}$ over all $M^2$ ordered tool pairs $(i,j)$.} In the spirit of decision-focused learning~\cite{mandi2022decision}, we \textcolor{.}{introduce the expected \emph{regret} of the predicted choice, defined as the gap between the best achievable quality and the expected quality under the predicted selection distribution}.

\begin{equation}
\label{eq:performance_supervised_objective}
\begin{aligned}
v_{n,t}
&=\mathcal{Q}(u_t(x_n),y_n),\\
\textcolor{.}{\mathcal{L}_{\mathrm{regret}}}
&\textcolor{.}{{}=\mathbb{E}_n\!\left[
\max_t v_{n,t}
-\sum_{t=1}^{M}p_{n,t}v_{n,t}
\right],}\\
\mathcal{L}
&=\textcolor{.}{\lambda_{\mathrm{rank}}}\mathcal{L}_{\mathrm{rank}}
+\textcolor{.}{\lambda_{\mathrm{regret}}}\mathcal{L}_{\mathrm{regret}}.
\end{aligned}
\end{equation}

Here $\mathcal{Q}(\cdot)$ is the quality measure, $v_{n,t}$ the measured quality of tool $u_t$ on $x_n$, \textcolor{.}{$p_{n,t}=\operatorname{Softmax}(\boldsymbol{s}_n/\tau_r)_t$ the predicted selection probability at temperature $\tau_r$,} and \textcolor{.}{$\lambda_{\mathrm{rank}}$ and $\lambda_{\mathrm{regret}}$ the weights of the ranking and regret terms, respectively.} The ranking term teaches the scorer which tool wins; the regret term teaches it how much a wrong choice costs.

\subsubsection{Routing at Inference}
\label{subsubsec:task_adaptive_tool_routing}

At inference, each perceptual Toolset holds its trained scorer behind the dispatch interface of Sec.~\ref{subsubsec:unified_tool_dispatch}. When the \Worker invokes Toolset $\mathcal{S}_{\ell}$ with subtask $\mathcal{T}_j^i$ and input image $\mathcal{I}_j^i$, the pair is embedded and scored, and the call is resolved to the best candidate that satisfies its constraints:

\begin{equation}
\label{eq:task_adaptive_routing}
\begin{aligned}
E_{\mathrm{task}}^{i,j}
&=\operatorname{Embedder}(\mathcal{I}_j^i,\mathcal{T}_j^i),\\
\boldsymbol{s}_j^i
&=\operatorname{Scorer}_{\ell}(E_{\mathrm{task}}^{i,j}),\\
\hat{u}_j^i
&=\arg\max_{u_t\in\mathcal{U}_j^{i,\mathrm{valid}}}s_{j,t}^i.
\end{aligned}
\end{equation}

Here $\operatorname{Scorer}_{\ell}$ is the scorer of Toolset $\mathcal{S}_{\ell}$ and $\mathcal{U}_j^{i,\mathrm{valid}}$ the set of members whose invocation constraints the call satisfies. \textcolor{.}{The scorer recomputes the ranking for each call. Images with similar scenes, perceptual challenges and object properties may favor the same tool.} The selected tool $\hat{u}_j^i$ is executed and its output returned to the \Worker--\Evaluator loop. \textcolor{.}{Regardless of the Toolset size, routing requires only one forward pass each through the frozen embedder and a lightweight scorer, without adding any prompt tokens. PDTR provides not only the top-ranked tool but also a task-conditioned ranking of candidate tools, offering a reference for selecting an alternative if the top-ranked tool fails rather than resorting to blind trial and error.}

\subsection{CAER: Recalling What Was Done}
\label{subsec:context_adaptive_experience_retrieval}

\pdtr decides which tool runs once a function has been chosen. It does not decide which functions to chain, in what order and on what inputs; for that, \textcolor{.}{a useful reference is the execution procedure of a similar past task}~\cite{zheng2024synapse,zhao2024expel,fang2026memp}. The difficulty lies in the word ``similar''. ``How many people are in the queue?'' and ``Is the queue longer than ten people?'' are worded differently and need the same procedure: detect, then count. ``What does the sign say?'' may need a single OCR call on a clean poster, and detection, cropping and rectification before OCR on a distant street sign. Similarity of the question is the wrong yardstick; what should match is the \emph{procedure}. The procedure for a new task is of course not yet known, so \emph{Context-Adaptive Experience Retrieval} (\caer) learns to anticipate it: a map from the context of a task to the embedding of \textcolor{.}{its executed procedure, fitted on trajectories admitted according to execution-based criteria}. Retrieval then favors stored experiences whose anticipated procedure agrees with that of the query (Fig.~\ref{fig:framework_detail}(b)). Building on visual-semantic enrichment~\cite{karthik2024vision} and learned retrieval~\cite{wang2024learning}, \caer has four parts.

\subsubsection{\textcolor{.}{Multi-view Context Encoding}}
\label{subsubsec:caer_representation}

Whether a past experience applies depends on what was asked, what the image showed, and what made the task hard. Each is given its own view. For a past sample $x_n=(\mathcal{I}_n,\mathcal{T}_n)$ with attributes $\boldsymbol{b}_n=[b_{s,n},b_{c,n},b_{p,n}]$ from the \Analyst, the frozen \Embedder encodes the task text alone, the image together with the task text, and the task text augmented with the attributes, giving $E_{\mathrm{text}}^n$, $E_{\mathrm{task}}^n$ and $E_{\mathrm{ctx}}^n$. Their concatenation is the retrieval key, and the \textcolor{.}{admitted} trajectory $\xi_n$ is the value:

\begin{equation}
\label{eq:caer_memory}
\begin{aligned}
E_{\mathrm{key}}^n
&=\frac{1}{\sqrt{3}}
\left[
E_{\mathrm{text}}^n;
E_{\mathrm{task}}^n;
E_{\mathrm{ctx}}^n
\right],\\
\mathcal{M}
&=\left\{
E_{\mathrm{key}}^n\mapsto\xi_n
\right\}_{n=1}^{N}.
\end{aligned}
\end{equation}

Each view is $L_2$-normalized, and the factor $1/\sqrt{3}$ keeps the key $E_{\mathrm{key}}^n\in\mathbb{R}^{3d}$ at unit norm. A trajectory $\xi_n$ lists the tool invocations in execution order, with the purpose and the input prerequisites of each step. \textcolor{.}{Experience admission into the memory $\mathcal{M}$ is governed by execution-based criteria: for action sequences, the connected chain of valid steps is retained after failed attempts are removed; for plans, execution must end without error and produce a non-empty output.}

\subsubsection{\textcolor{.}{Continual Dynamic Mapping}}

\label{subsubsec:caer_dynamic_updating}

\textcolor{.}{As new experiences accumulate, the memory continually provides context--procedure pairs as supervision for learning and updating the mapping between task contexts and execution procedures.} Each trajectory $\xi_n$ is encoded by the same \Embedder into a procedure embedding $E_{\mathrm{proc}}^n\in\mathbb{R}^{d}$ that represents its tool names and step purposes in execution order. A linear map from keys to procedure embeddings is then fitted by ridge regression~\cite{hoerl1970ridge}, in the manner of analytic continual learning~\cite{xu2024rail,zhuang2022acil}:

\begin{equation}
\label{eq:caer_mapping}
\begin{aligned}
\mathbf{W}^{*}
&=\arg\min_{\mathbf{W}}
\left(
\|\mathbf{X}\mathbf{W}-\mathbf{Y}\|_{\mathrm{F}}^{2}
+\lambda_{\mathrm{ridge}}
\|\mathbf{W}\|_{\mathrm{F}}^{2}
\right)\\
&=\mathbf{X}^{\top}
\left(
\mathbf{X}\mathbf{X}^{\top}
+\lambda_{\mathrm{ridge}}\mathbf{I}_{N}
\right)^{-1}\mathbf{Y}.
\end{aligned}
\end{equation}

Here $\mathbf{X}\in\mathbb{R}^{N\times3d}$ stacks the keys of the $N$ stored experiences, $\mathbf{Y}\in\mathbb{R}^{N\times d}$ their centered procedure embeddings, and $\lambda_{\mathrm{ridge}}$ controls the regularization. \textcolor{.}{The closed-form solution enables continual adaptation of the mapping as the experience memory grows. Whenever new experiences satisfying the admission criteria are incorporated, $\mathbf{W}^{*}\in\mathbb{R}^{3d\times d}$ is dynamically recomputed from the stored features. Since the \Embedder is frozen, previously stored experiences do not need to be re-encoded, and no additional network training is required.}

\subsubsection{Procedure-Aware Scoring}
\label{subsubsec:caer_calibration}

A query is encoded into a key as in Eq.~\eqref{eq:caer_memory}, and each stored experience is scored by a blend of two similarities:

\begin{equation}
\label{eq:caer_score}
\begin{aligned}
s(E_{\mathrm{query}}, E_{\mathrm{key}}^n)
=&\,(1-\alpha)\cos(E_{\mathrm{query}}, E_{\mathrm{key}}^n)\\
&+\alpha\cos\left(
{\mathbf{W}^{*}}^{\top} E_{\mathrm{query}},
{\mathbf{W}^{*}}^{\top} E_{\mathrm{key}}^n
\right).
\end{aligned}
\end{equation}

The first term compares contexts directly. The second compares the query and the experience after both have been mapped to procedure space, that is, by whether they are expected to need the same steps; $\alpha$ sets the balance between the two.

\subsubsection{Two Memories for Two Decisions}
\label{subsubsec:caer_hierarchical_retrieval}

Planning and acting need experience at different granularity, so \sysname keeps a task-level memory $\mathcal{M}_{\mathrm{P}}$ and a goal-level memory $\mathcal{M}_{\mathrm{W}}$, each with its own map. The \Planner queries with the task abstraction $\mathcal{T}_{\mathrm{abs}}$ and receives past plans; the \Worker queries with the current goal $g_i$ and receives past action sequences:

\begin{equation}
\label{eq:caer_hierarchical}
\begin{aligned}
E_{\mathrm{query}}^\rho &= \phi(\mathcal{T}_\rho,\mathcal{I}_{\mathrm{ori}},\boldsymbol{b}),\\
\mathcal{E}_\rho &= \operatorname{top}_{k_\rho}\left\{\xi_n:s_\rho(E_{\mathrm{query}}^\rho,E_{\mathrm{key}}^n)\right\}_{n=1}^{N_\rho}.
\end{aligned}
\end{equation}

Here $\rho\in\{\mathrm{P},\mathrm{W}\}$ indexes the role, $\phi(\cdot)$ is the three-view encoding of Eq.~\eqref{eq:caer_memory}, the query text $\mathcal{T}_\rho$ is $\mathcal{T}_{\mathrm{abs}}$ or $g_i$, $N_\rho$ is the size of the corresponding memory, $s_\rho(\cdot)$ is the score of Eq.~\eqref{eq:caer_score} with the map $\mathbf{W}_\rho^{*}$ of that memory, and $\operatorname{top}_{k_\rho}$ returns the $k_\rho$ highest-ranked trajectories as the reference set $\mathcal{E}_\rho$. \pdtr and \caer are thus complementary: \caer suggests which functions to use and in what order, and \pdtr decides which tool performs each of them.

\section{Experiments}
\label{sec:experiments}

The experiments ask four questions: do tools help once they are routed by measured utility (Sec.~\ref{sec:overall_performance}); where does the gain come from (Sec.~\ref{sec:agent_system_ablation}); do the two learned components do in isolation what the system-level results suggest (Secs.~\ref{sec:tool_selection_effectiveness} and~\ref{sec:experience_retrieval_effectiveness}); and what does the system cost (Sec.~\ref{sec:time_token_comparison})?

\subsection{Setup}
\label{sec:setup}

\finding{Tool library and models.} The library holds 40 perception tools in four Toolsets -- object detection, OCR, image segmentation and depth estimation, ten tools each -- and 19 auxiliary tools for cropping, region queries, text handling, counting and calculation. Unless stated otherwise the backbone is Qwen3.5-9B~\cite{qwen2026qwen35}, and the frozen \Embedder is Qwen3-VL-Embedding-8B~\textcolor{.}{\cite{li2026qwen3vlembedding}}. Tool inventories, baseline configurations and hyperparameters are listed in the \textcolor{.}{\hyperref[app:experimental_setup]{supplementary material} (Appendices~\ref{app:tool-library}, \ref{app:baseline-methods} and~\ref{app:implementation}, respectively)}.

\finding{End-to-end evaluation.} We report on OCRBench~v2~\cite{fu2025ocrbenchv2}, CV-Bench~\cite{tong2024cambrian1} and VRT-Bench~\cite{yuan2025vrt}. We also evaluate on MME-RealWorld (Lite)~\cite{zhang2025mmerealworld} and VISTAQA~\cite{azadani2026vistaqa}, which scores answers jointly with pixel-level evidence. \textcolor{.}{\mbox{\textbf{1)}~\emph{Sampling.}}} For OCRBench~v2, we select Recognition, Referring, Spotting and Extraction \textcolor{.}{for their relevance to specialist vision tools.} For CV-Bench, we select Counting, Spatial Relation, Depth and Relative Distance. \textcolor{.}{To limit the cost of running all baselines and ablations, we sample 100 instances from each category using \texttt{random.Random(0)}, giving 400 instances per benchmark. For VRT-Bench, we use all 304 samples.} \textcolor{.}{\mbox{\textbf{2)}~\emph{Image~overlap.}} We check all five benchmarks for images used to train the scorers or to evaluate the tools in each Toolset. We replace each overlapping sample with a non-overlapping one from the same benchmark, keeping the sample size fixed. The supplementary material (Appendix~\ref{app:data-splits}) details the overlap check.} All systems, baselines and ablations use the same sampled instances in the same order. \textcolor{.}{\mbox{\textbf{3)}~\emph{VRT-Bench~scoring.}} The original metric, Answer mIoU, does not directly penalize extra masks. A system that returns all the correct masks along with several incorrect ones can still receive full credit.} To assess both mask overlap and instance selection, we score the final answer masks using $\mathrm{PQ}^{*}$ as defined in Eq.~\eqref{eq:app-vrt-pq} \textcolor{.}{of the supplementary material (Appendix~\ref{app:evaluation-protocols})}. \textcolor{.}{$\mathrm{PQ}^{*}$ counts only one-to-one matches with IoU above $0.5$ as true positives. Extra masks and missed instances both lower the score.} \textcolor{.}{\mbox{\textbf{4)}~\emph{Training and memory.}} We perform no benchmark-specific training and collect no experience before evaluation. The experience memory starts empty. We update it online without access to ground-truth answers, adding only trajectories that meet the execution-based admission criteria in Sec.~\ref{subsubsec:caer_representation}.}

\finding{Baselines.} We compare with directly prompted MLLMs and with two tool-augmented frameworks, OctoTools~\cite{lu2026octotools} and ToolScope~\cite{deng2026toolscope}. Both frameworks run on the same Qwen3.5-9B backbone and are given the same 59 tools through framework-specific adapters, so that the comparison concerns the frameworks rather than their resources. \textcolor{.}{We further evaluate the Best Fixed Tool and \pdtr variants of both frameworks, as well as OctoTools with Toolset Optimization. Since the official implementation of OctoTools' benchmark-level Toolset Optimization is not publicly available, we faithfully reimplement it following the procedure described in the paper. For OCRBench~v2 and CV-Bench, we randomly sample an additional 100 instances from the remaining samples of each benchmark after selecting the evaluation subsets. For VRT-Bench, we randomly sample 100 images from VRT-80k~\cite{yuan2025vrt} using the same sampling protocol. These samples are used exclusively for Toolset Optimization and are disjoint from the evaluation samples.}

\finding{Component evaluation.} \pdtr is evaluated on four datasets for each Toolset, sixteen in total. Each scorer is trained on 750 samples per dataset and tested on up to 500 disjoint samples per dataset. A tool's output on an image is scored by a per-image AP$_{50}$ proxy for detection, a text-aware F1 for OCR (a match requires box IoU and text similarity of at least 0.5), matched-object IoU for segmentation, and $\delta_1$ accuracy for depth. To compare selection rules across functions we use \emph{Quality Retention}. With $q_{n,t}$ the quality of tool $u_t$ on image $n$ and $\hat{t}_n$ the tool that a rule selects,
\begin{equation}
\label{eq:quality_retention}
\operatorname{QR}=100\times\frac{\sum_{n}q_{n,\hat{t}_n}}{\sum_{n}\max_{t}q_{n,t}},
\end{equation}
where the maximum runs over all ten tools of the Toolset and the sums over the test images, pooled across datasets unless a dataset is named. A QR of 100\% means that every image was routed to its best tool. \textcolor{.}{To more directly assess the effectiveness of \caer while minimizing the influence of stochastic agent execution and interactions with other components, we evaluate its retrieval performance independently on ToolVQA~\cite{yin2025toolvqa}}, with 21,105 historical records as memory and 2,550 held-out queries; its map is fitted on the historical records only. \emph{Proxy Hit@3} is the fraction of queries for which the three retrieved experiences include one whose tool chain is the closest in memory to the reference chain of the query. It measures agreement with reference procedures, not execution success.

\begin{table*}[!tbp]
\begingroup
\centering
\caption{\textcolor{.}{End-to-end scores (\%, $\uparrow$) on OCRBench~v2 and CV-Bench (400 questions each, 100 per category) and all 304 VRT-Bench questions. Overall uses the four-capability mean for OCRBench~v2, the mean of the four category accuracies for CV-Bench and pooled $\mathrm{PQ}^{*}$ for VRT-Bench. Refer., Dist.\ and Comp.\ denote referring, relative distance and comparison. Avg.\ is the mean of the three Overall scores. The agents share a tool library. Best Fixed Tool uses one tool per Toolset, chosen by pooled QR on data disjoint from these benchmarks. \textcolor{.}{On VRT-Bench, MLLMs without native mask output use SAM~3~\cite{carion2026sam3} under VISTAQA's mask generation protocol~\cite{azadani2026vistaqa}.} Bold and underlining mark the best and second-best scores.}}
\label{tab:cross_domain_comparison}
\vspace{-3pt}

\setlength{\tabcolsep}{2.5pt}
\renewcommand{\arraystretch}{1.05}
\setlength{\aboverulesep}{0.2ex}
\setlength{\belowrulesep}{0.2ex}

\resizebox{\textwidth}{!}{%
\begin{tabular}{@{}ll*{16}{c}@{}}
\toprule

\multirow{2}{*}{\textbf{Method}}
& \multirow{2}{*}{\textbf{Backbone}}
& \multicolumn{5}{c}{\textbf{OCRBench v2}~\cite{fu2025ocrbenchv2}}
& \multicolumn{5}{c}{\textbf{CV-Bench}~\cite{tong2024cambrian1}}
& \multicolumn{5}{c}{\textbf{VRT-Bench}~\cite{yuan2025vrt}}
& \multirow{2}{*}{\shortstack{\textbf{Overall}\\\textbf{(Avg.)} $\uparrow$}} \\

\cmidrule(lr){3-7}
\cmidrule(lr){8-12}
\cmidrule(lr){13-17}

& &
Recog.$\uparrow$ & Refer.$\uparrow$ & Spot.$\uparrow$ & Extract.$\uparrow$ & Overall$\uparrow$ &
Count$\uparrow$ & Rel.$\uparrow$ & Depth$\uparrow$ & Dist.$\uparrow$ & Overall$\uparrow$ &
Comp.$\uparrow$ & Func.$\uparrow$ & Loc.$\uparrow$ & Details$\uparrow$ & Overall$\uparrow$
& \\

\midrule

Qwen2-VL~\cite{wang2024qwen2vl}
& Qwen2-VL-7B
& \underline{80.96} & 44.06 & 5.17 & 87.43 & 54.41
& \textcolor{.}{69.00} & \textcolor{.}{83.00} & 90.00 & 69.00 & \textcolor{.}{77.75}
& 27.52 & 33.74 & 29.92 & 30.52 & 30.88
& \textcolor{.}{54.35} \\

InternVL3~\cite{zhu2025internvl3}
& InternVL3-9B
& 64.66 & 25.12 & 1.12 & 82.26 & 43.29
& \textcolor{.}{79.00} & \textcolor{.}{87.00} & 90.00 & 79.00 & \textcolor{.}{83.75}
& 37.94 & 35.37 & 37.39 & 35.92 & 35.71
& \textcolor{.}{54.25} \\

LLaVA-OV~\cite{li2024llavaonevision}
& Qwen2-7B
& 51.93 & 18.71 & 0.00 & 65.37 & 34.00
& \textcolor{.}{74.00} & \textcolor{.}{77.00} & 88.00 & 69.00 & \textcolor{.}{77.00}
& 23.06 & 33.76 & 31.48 & 20.51 & 28.36
& \textcolor{.}{46.45} \\

SliME~\cite{zhang2024slime}
& Llama3-8B
& 34.67 & 18.00 & 0.00 & 30.24 & 20.73
& 64.00 & \textcolor{.}{82.00} & 82.00 & 69.00 & \textcolor{.}{74.25}
& 23.97 & 33.61 & 32.68 & 25.93 & 30.50
& \textcolor{.}{41.83} \\

Qwen3.5~\cite{qwen2026qwen35}
& Qwen3.5-9B
& 72.42 & \underline{57.87} & \textcolor{.}{58.11} & 90.62 & \textcolor{.}{\underline{69.76}}
& \textcolor{.}{73.00} & 92.00 & 95.00 & 73.00 & \textcolor{.}{83.25}
& 41.41 & 38.49 & 41.62 & 38.21 & 40.07
& \textcolor{.}{64.36} \\

\midrule

ToolScope~\cite{deng2026toolscope}
& Qwen3.5-9B
& 64.59 & 36.98 & \textcolor{.}{16.30} & 83.16 & \textcolor{.}{50.26}
& \textcolor{.}{67.00} & \textcolor{.}{\underline{95.00}} & \underline{96.00} & 82.00 & \textcolor{.}{85.00}
& 10.82 & 10.58 & 10.55 & 8.28 & 10.84
& \textcolor{.}{48.70} \\

\textcolor{.}{+ Best Fixed Tool}
& Qwen3.5-9B
& \textcolor{.}{70.22} & \textcolor{.}{40.11} & \textcolor{.}{41.78} & \textcolor{.}{88.93} & \textcolor{.}{60.26}
& \textcolor{.}{67.00} & \textcolor{.}{93.00} & \textcolor{.}{\textbf{97.00}} & \textcolor{.}{\textbf{86.00}} & \textcolor{.}{85.75}
& \textcolor{.}{29.69} & \textcolor{.}{28.38} & \textcolor{.}{41.11} & \textcolor{.}{32.20} & \textcolor{.}{33.95}
& \textcolor{.}{59.99} \\

\textcolor{.}{+ \pdtr}
& Qwen3.5-9B
& \textcolor{.}{72.99} & \textcolor{.}{39.56} & \textcolor{.}{46.40} & \textcolor{.}{90.42} & \textcolor{.}{62.34}
& \textcolor{.}{72.00} & \textcolor{.}{94.00} & \textcolor{.}{\textbf{97.00}} & \textcolor{.}{\textbf{86.00}} & \textcolor{.}{\underline{87.25}}
& \textcolor{.}{34.32} & \textcolor{.}{35.01} & \textcolor{.}{45.68} & \textcolor{.}{40.88} & \textcolor{.}{39.81}
& \textcolor{.}{63.13} \\

\midrule

OctoTools~\cite{lu2026octotools}
& Qwen3.5-9B
& 71.89 & 37.91 & 15.47 & 89.35 & 53.66
& \textcolor{.}{64.00} & 88.00 & 76.00 & 68.00 & \textcolor{.}{74.00}
& 48.57 & 48.56 & 52.62 & 43.13 & 49.41
& \textcolor{.}{59.02} \\

\textcolor{.}{+ Toolset Optimization}
& Qwen3.5-9B
& \textcolor{.}{72.68} & \textcolor{.}{40.03} & \textcolor{.}{45.00} & \textcolor{.}{91.50} & \textcolor{.}{62.30}
& \textcolor{.}{72.00} & \textcolor{.}{92.00} & \textcolor{.}{80.00} & \textcolor{.}{73.00} & \textcolor{.}{79.25}
& \textcolor{.}{51.47} & \textcolor{.}{50.17} & \textcolor{.}{53.63} & \textcolor{.}{49.05} & \textcolor{.}{52.39}
& \textcolor{.}{64.65} \\

\textcolor{.}{+ Best Fixed Tool}
& Qwen3.5-9B
& \textcolor{.}{73.87} & \textcolor{.}{40.58} & \textcolor{.}{56.61} & \textcolor{.}{92.03} & \textcolor{.}{65.77}
& \textcolor{.}{71.00} & \textcolor{.}{92.00} & \textcolor{.}{82.00} & \textcolor{.}{73.00} & \textcolor{.}{79.50}
& \textcolor{.}{50.29} & \textcolor{.}{49.49} & \textcolor{.}{53.22} & \textcolor{.}{48.64} & \textcolor{.}{52.04}
& \textcolor{.}{65.77} \\

\textcolor{.}{+ \pdtr}
& Qwen3.5-9B
& \textcolor{.}{73.37} & \textcolor{.}{41.44} & \textcolor{.}{\underline{61.79}} & \textcolor{.}{\underline{92.93}} & \textcolor{.}{67.38}
& \textcolor{.}{79.00} & \textcolor{.}{94.00} & \textcolor{.}{85.00} & \textcolor{.}{77.00} & \textcolor{.}{83.75}
& \textcolor{.}{\underline{53.31}} & \textcolor{.}{\underline{51.29}} & \textcolor{.}{\underline{54.23}} & \textcolor{.}{\underline{52.73}} & \textcolor{.}{\underline{54.32}}
& \textcolor{.}{\underline{68.48}} \\

\midrule

\rowcolor{gray!15}
\textbf{\sysname (Ours)}
& Qwen2-VL-7B
& \textbf{83.01} & 50.87 & 47.26 & 92.15 & 68.32
& \textcolor{.}{78.00} & \textcolor{.}{89.00} & 94.00 & 78.00 & \textcolor{.}{84.75}
& 48.23 & 38.99 & 45.57 & 50.10 & 44.35
& \textcolor{.}{65.81} \\

\rowcolor{gray!15}
\textbf{\sysname (Ours)}
& InternVL3-9B
& 69.35 & 54.01 & 43.70 & 89.47 & 64.13
& \underline{80.00} & \textcolor{.}{91.00} & 92.00 & \underline{83.00} & \textcolor{.}{86.50}
& 40.48 & 42.19 & 39.45 & 44.64 & 39.75
& \textcolor{.}{63.46} \\

\rowcolor{gray!15}
\textbf{\sysname (Ours)}
& Qwen3.5-9B
& 75.52 & \textbf{65.80} & \textcolor{.}{\textbf{73.48}} & \textbf{93.41} & \textcolor{.}{\textbf{77.05}}
& \textcolor{.}{\textbf{86.00}} & \textbf{96.00} & \textbf{97.00} & \textbf{86.00} & \textcolor{.}{\textbf{91.25}}
& \textbf{54.20} & \textbf{64.71} & \textbf{55.82} & \textbf{55.73} & \textbf{57.70}
& \textcolor{.}{\textbf{75.33}} \\

\bottomrule
\end{tabular}%
}
\par
\endgroup
\par\vspace{19pt}
\begingroup
\centering
\caption{\textcolor{.}{Perception and reasoning accuracy on MME-RealWorld (Lite)~\cite{zhang2025mmerealworld} (\%, $\uparrow$). AVG pools questions within Perception or Reasoning. Overall pools all questions. RS, DT, MO and AD denote remote sensing, diagrams and tables, monitoring and autonomous driving. Bold and underlining mark the best and second-best scores.}}
\label{tab:mme_realworld_comparison}
\vspace{-3pt}

\setlength{\tabcolsep}{4pt}
\renewcommand{\arraystretch}{1.05}
\setlength{\aboverulesep}{0.2ex}
\setlength{\belowrulesep}{0.2ex}

\begin{widecomparison}{74}{14}{ll*{12}{c}}
\toprule

\multirow{2}{*}{\textbf{Method}}
& \multirow{2}{*}{\textbf{Backbone}}
& \multicolumn{6}{c}{\textbf{Perception}}
& \multicolumn{5}{c}{\textbf{Reasoning}}
& \multirow{2}{*}{\textbf{Overall}$\uparrow$} \\

\cmidrule(lr){3-8}
\cmidrule(lr){9-13}

& &
OCR$\uparrow$ & RS$\uparrow$ & DT$\uparrow$
& MO$\uparrow$ & AD$\uparrow$ & AVG$\uparrow$
& OCR$\uparrow$ & DT$\uparrow$ & MO$\uparrow$
& AD$\uparrow$ & AVG$\uparrow$
& \\

\midrule

Qwen2-VL~\cite{wang2024qwen2vl}
& Qwen2-VL-7B
& 86.0 & 40.0 & 74.0 & 28.0 & 36.0 & 48.3
& 73.0 & 46.0 & \underline{47.0} & 36.0 & 44.5
& 46.8 \\

InternVL3~\cite{zhu2025internvl3}
& InternVL3-9B
& 73.0 & 42.0 & 69.0 & \underline{45.0}
& \underline{53.0} & 55.1
& 68.0 & 56.0 & 42.0 & 28.0 & 39.9
& 49.1 \\

LLaVA-OV~\cite{li2024llavaonevision}
& Qwen2-7B
& 82.0 & 51.0 & 64.0 & 34.0 & 45.0 & 52.3
& 71.0 & 43.0 & 45.0 & 35.0 & 42.9
& 48.6 \\

SliME~\cite{zhang2024slime}
& Llama3-8B
& 58.0 & 36.0 & 51.0 & 29.0 & 33.0 & 39.2
& 51.0 & 27.0 & 41.0 & 34.0 & 36.7
& 38.2 \\

Qwen3.5~\cite{qwen2026qwen35}
& Qwen3.5-9B
& 88.0 & \underline{61.0} & 88.0 & 43.0
& 44.0 & \underline{59.1}
& 76.0 & 61.0 & 44.0 & 38.0 & 47.3
& \underline{54.5} \\

\midrule

ToolScope~\cite{deng2026toolscope}
& Qwen3.5-9B
& 80.0 & 50.0 & \textbf{94.0} & 34.0 & 35.0 & 51.3
& 75.0 & 88.0 & 16.0 & \underline{40.0} & 46.3
& 49.3 \\

OctoTools~\cite{lu2026octotools}
& Qwen3.5-9B
& \underline{90.0} & 45.0 & \underline{93.0}
& 41.0 & 46.0 & 57.9
& \underline{81.0} & \underline{93.0}
& 37.0 & 32.0 & \underline{47.7}
& 53.9 \\

\midrule

\rowcolor{gray!15}
\textbf{\sysname (Ours)}
& Qwen3.5-9B
& \textbf{94.0} & \textbf{68.0} & \textbf{94.0}
& \textbf{46.0} & \textbf{55.0} & \textbf{65.9}
& \textbf{84.0} & \textbf{94.0} & \textbf{52.0}
& \textbf{47.0} & \textbf{59.2}
& \textbf{63.3} \\

\bottomrule
\end{widecomparison}
\par
\endgroup
\par\vspace{19pt}
\begingroup
\centering
\caption{\textcolor{.}{VISTAQA~\cite{azadani2026vistaqa} results (\%, $\uparrow$). GROVE jointly scores answer correctness ($\mathcal{T}$) and evidence mask quality ($\mathcal{M}$). Ident., Attr.\ and Comp.\ denote identification, attribute understanding and comparison. \textcolor{.}{MLLMs without native mask output use SAM~3~\cite{carion2026sam3} under VISTAQA's mask generation protocol.} Bold and underlining mark the best and second-best scores.}}
\label{tab:vistaqa_comparison}
\vspace{-3pt}

\setlength{\tabcolsep}{4pt}
\renewcommand{\arraystretch}{1.05}
\setlength{\aboverulesep}{0.2ex}
\setlength{\belowrulesep}{0.2ex}

\begin{widecomparison}{80}{11}{ll*{9}{c}}
\toprule

\textbf{Method}
& \textbf{Backbone}
& Ident.$\uparrow$
& Attr.$\uparrow$
& OCR$\uparrow$
& Spatial$\uparrow$
& Count$\uparrow$
& Comp.$\uparrow$
& $\mathcal{T}\uparrow$
& $\mathcal{M}\uparrow$
& GROVE$\uparrow$ \\

\midrule

UniPixel-7B~\cite{liu2025unipixel}
& Qwen2.5-VL-7B
& 22.24 & 28.29 & 22.19 & 19.90 & 15.36 & 26.34 & 21.26 & 20.43 & 22.39 \\

Sa2VA-8B~\cite{yuan2026sa2va}
& InternVL2.5-8B
& 26.79 & 30.44 & 25.36 & 22.87 & 20.46 & 28.36 & 29.04 & 21.01 & 25.74 \\

VRT-RL~\cite{yuan2025vrt}
& Qwen3-VL-4B
& 34.92 & 28.74 & 27.43 & 24.44 & 29.94 & 28.01 & 36.30 & 24.25 & 29.02 \\

TreeVGR-7B~\cite{wang2026treevgr}
& Qwen2.5-VL-7B
& 18.28 & 18.55 & 16.42 & 17.90 & 20.25 & 22.65 & 16.08 & 19.66 & 19.03 \\

\midrule

Qwen3-VL-4B-I~\cite{bai2025qwen3vl}
& Qwen3-VL-4B-I
& 50.36 & \underline{47.46} & 40.96 & 36.32 & 45.52 & 38.43 & 53.15 & 39.91 & 43.30 \\

Qwen3-VL-32B-I~\cite{bai2025qwen3vl}
& Qwen3-VL-32B-I
& 48.41 & 46.37 & 42.14 & 35.91 & 45.72 & 37.41 & 57.65 & 36.02 & 42.72 \\

Gemini 3 \textcolor{.}{Flash}~\cite{google2025gemini3}
& Gemini 3 \textcolor{.}{Flash}
& 43.10 & 40.11 & 42.55 & 33.53 & 42.81 & 35.84 & \textbf{62.32} & 34.99 & 39.63 \\

GPT-5.4~\cite{openai2026gpt54}
& GPT-5.4
& 48.22 & 40.43 & 41.33 & 35.62 & 47.06 & 35.86 & 53.50 & 39.26 & 41.50 \\

GPT-5.4-T~\cite{openai2026gpt54thinking}
& GPT-5.4-T
& \underline{53.62} & 44.73 & \underline{44.16} & \underline{38.86} & \underline{52.21} & \underline{38.93} & \underline{61.02} & \underline{41.98} & \underline{45.53} \\

Qwen3.5-9B~\cite{qwen2026qwen35}
& Qwen3.5-9B
& 43.01 & 38.86 & 30.83 & 31.18 & 39.95 & 32.07 & 49.78 & 33.66 & 36.16 \\

\midrule

ToolScope~\cite{deng2026toolscope}
& Qwen3.5-9B
& 29.18 & 40.20 & 36.95 & 27.91 & 32.75 & 32.23 & 54.62 & 24.10 & 33.03 \\

OctoTools~\cite{lu2026octotools}
& Qwen3.5-9B
& 42.62 & 42.43 & 40.14 & 38.33 & 37.06 & 36.02 & 55.66 & 30.66 & 39.48 \\

\midrule

\rowcolor{gray!15}
\textbf{\sysname (Ours)}
& Qwen3.5-9B
& \textbf{54.35} & \textbf{56.22} & \textbf{51.64} & \textbf{42.71} & \textbf{52.46} & \textbf{45.61} & 57.82 & \textbf{47.33} & \textbf{50.49} \\

\bottomrule
\end{widecomparison}
\par
\endgroup
\end{table*}

\subsection{Do Tools Help? End-to-End Results}
\label{sec:overall_performance}

\finding{Routed by measured utility, tools help on every benchmark; \textcolor{.}{with the full library, each of the two existing frameworks helps on one and hurts on two.}}
Table~\ref{tab:cross_domain_comparison} compares all systems. On the Qwen3.5-9B backbone, \sysname reaches \textcolor{.}{77.05}\%, \textcolor{.}{91.25\%} and 57.70\% on OCRBench~v2, CV-Bench and VRT-Bench, which is \textcolor{.}{7.29}, \textcolor{.}{8.00} and 17.63 points above the backbone alone. Its average of \textcolor{.}{75.33\%} exceeds the backbone by \textcolor{.}{10.97} points, OctoTools by \textcolor{.}{16.31} and ToolScope by \textcolor{.}{26.63}. The two existing frameworks tell a different story with the same tools. ToolScope gains \textcolor{.}{1.75} points on CV-Bench but loses \textcolor{.}{19.50} on OCRBench~v2 and 29.23 on VRT-Bench; OctoTools gains 9.34 on VRT-Bench but loses \textcolor{.}{16.10} on OCRBench~v2 and \textcolor{.}{9.25} on CV-Bench. \chg{(Many of ToolScope's outputs on VRT-Bench score zero: its localization and segmentation steps are not connected across sub-tasks, or the mask misses the target.)} On average, both end below the backbone they are built on \textcolor{.}{in their original unoptimized full-library configurations. With its Toolset Optimization, OctoTools improves to 64.65\%, slightly above the backbone (\textcolor{.}{64.36}\%) but still below \sysname (\textcolor{.}{75.33}\%).} Access to tools is evidently not the same as benefit from tools. \textcolor{.}{Moreover, neither OctoTools nor ToolScope falls back to the backbone's direct answer when reliable tool evidence is unavailable, which may partly explain their performance degradation.} \textcolor{.}{\textcolor{.}{The supplementary material (Appendix~\ref{app:score_intervals}--\ref{app:paired_differences})} reports conditional 95\% intervals for the scores in Tables~\ref{tab:cross_domain_comparison} and~\ref{tab:agent_ablation} and for paired differences in their three-benchmark averages.}

\finding{Where the gains are largest.}
Within each benchmark, the largest improvement over the backbone is in text spotting on OCRBench~v2 (+15.37), in counting and relative distance on CV-Bench (+13.00 each), and in function reasoning on VRT-Bench (+26.22). The smallest is in depth ordering on CV-Bench (+2.00), where the backbone already scores 95.00\%.

\finding{The benefit is not tied to one backbone.}
With Qwen2-VL-7B and InternVL3-9B as backbones, \sysname raises the average from \textcolor{.}{54.35\% to 65.81\%} and from \textcolor{.}{54.25\% to 63.46\%}, with gains of 13.91 and 20.84 points on OCRBench~v2. Notably, \sysname on the older Qwen2-VL-7B (\textcolor{.}{65.81\%}) outperforms both existing frameworks running on the stronger Qwen3.5-9B \textcolor{.}{with the full library (59.02\% and \textcolor{.}{48.70}\%)}: here, the framework matters more than the backbone.

\finding{Real-world imagery.}\label{sec:realworld_adaptation}
MME-RealWorld (Lite) spans OCR in the wild, remote sensing, diagrams and tables, monitoring and autonomous driving (Table~\ref{tab:mme_realworld_comparison}). \sysname obtains 63.3\% overall -- 8.8 points above the backbone, 9.4 above OctoTools and 14.0 above ToolScope -- and is best or tied for best in every perception and reasoning category. The two existing frameworks are strong on diagrams and tables and fall well below the backbone on remote sensing (45.0\% and 50.0\% against 61.0\%), where \sysname reaches 68.0\%. Its gains carry through to reasoning, with an average of 59.2\% against 47.3\% for the backbone and 47.7\% for OctoTools.

\finding{Answers with evidence.}\label{sec:evidence_grounded_answering}
\textcolor{.}{Table~\ref{tab:vistaqa_comparison} reports VISTAQA scores for the text answer ($\mathcal{T}$), the pixel-level evidence mask ($\mathcal{M}$) and their combination (GROVE).} \sysname achieves the best GROVE, 50.49\%, ahead of GPT-5.4 Thinking with SAM~3 (45.53\%), OctoTools (39.48\%) and ToolScope (33.03\%); on this benchmark OctoTools improves on the backbone with SAM~3 (36.16\%) and ToolScope does not. Gemini~3 \textcolor{.}{Flash} and GPT-5.4 Thinking give better text answers than \sysname (62.32\% and 61.02\% against 57.82\%), as one would expect from proprietary frontier models. \sysname leads because its evidence is better: its mask quality of 47.33\% is 5.35 points above the best alternative. A stronger reasoner paired with a segmenter in a single pass does not localize its answers as well as a smaller one that iterates on its perception calls and checks what they return. Against the same backbone with SAM~3, \sysname improves $\mathcal{T}$ from 49.78\% to 57.82\%, $\mathcal{M}$ from 33.66\% to 47.33\% and GROVE from 36.16\% to 50.49\%.

\subsection{Where Do the Gains Come From?}
\label{sec:agent_system_ablation}

\sysname differs from its backbone in three ways: it runs an agent loop over a library organized into Toolsets, it routes tool calls with \pdtr, and it retrieves experience with \caer. Table~\ref{tab:agent_ablation} separates them. Because the three routing rules of Sec.~\ref{subsubsec:unified_tool_dispatch} share one interface, the rule can be exchanged while roles, prompts, tools and memory stay the same.

\finding{The routing rule decides whether tools help at all.}
\textcolor{.}{With description-based routing inside each Toolset, \sysname averages \textcolor{.}{59.80}\% -- \textcolor{.}{4.56} points \emph{below} its backbone. It falls below the backbone on CV-Bench and OCRBench~v2, although it performs better on VRT-Bench.} This is the same agent, with the same loop, the same experience retrieval and the same forty perception tools; only the rule that picks among the tools of a Toolset has changed. \textcolor{.}{Replacing that rule with the fixed best tool of each Toolset brings the average to \textcolor{.}{69.85}\% (\textcolor{.}{+10.05}), and \pdtr further raises it to \textcolor{.}{75.33}\% (\textcolor{.}{+5.48}; \textcolor{.}{7.00}, 3.03 and 6.43 points on CV-Bench, OCRBench~v2 and VRT-Bench).} \textcolor{.}{The choice of routing rule thus spans \textcolor{.}{15.53} percentage points, the largest difference among the routing configurations in the table.} \textcolor{.}{The cross-framework results in Table~\ref{tab:cross_domain_comparison} further confirm this finding.} For OctoTools, \textcolor{.}{Best Fixed Tool} and \pdtr raise the average from 59.02\% to \textcolor{.}{65.77}\% and \textcolor{.}{68.48}\%, respectively; for ToolScope, they raise it from \textcolor{.}{48.70}\% to \textcolor{.}{59.99}\% and \textcolor{.}{63.13}\%. \textcolor{.}{Notably, OctoTools with \pdtr surpasses its backbone by \textcolor{.}{4.12} points, while ToolScope with \pdtr comes within \textcolor{.}{1.23} points of it.}

\begin{figure*}[!t]
    \centering
    \includegraphics[width=\textwidth]{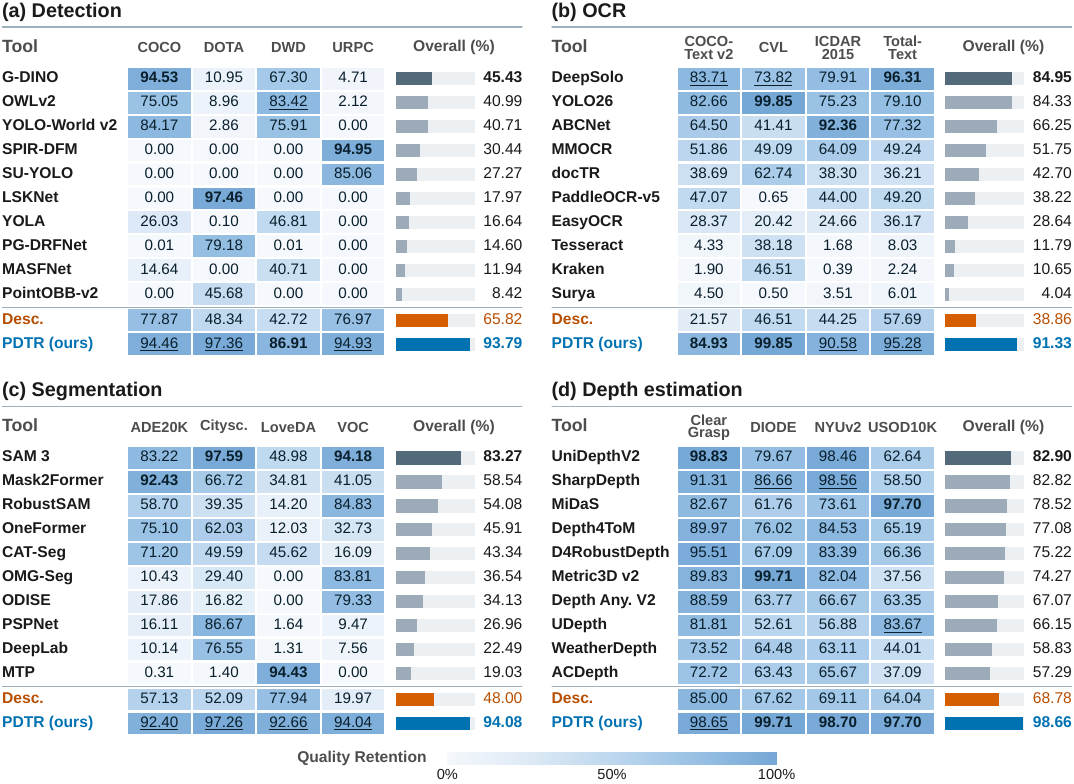}
    \par\nointerlineskip
    \setlength{\abovecaptionskip}{5pt}
    \caption{\textcolor{.}{Quality Retention (QR, \%) by dataset and Toolset. Each panel lists ten fixed tools in descending order of pooled QR, followed by Description-based Selection (Desc.) and \pdtr. Darker cells indicate higher QR. Bars show pooled QR across all four datasets. Both use a 0--100\% scale.}}
    \label{fig:toolset_performance}
    \vspace{-9pt}
\end{figure*}

\finding{An agent loop helps, given a sound choice of tool.}
\textcolor{.}{Shown the four fixed best tools and allowed one call per task, without \sysname's execution loop and answer reconciliation, the backbone reaches \textcolor{.}{60.22}\%, less than its standalone score of \textcolor{.}{64.36}\%.} The same tools inside the \sysname loop yield \textcolor{.}{\textcolor{.}{69.85}\%}, gains of \textcolor{.}{\textcolor{.}{6.50}}, \textcolor{.}{13.34} and 9.04 points on the three benchmarks. Strong tools are therefore not sufficient either: their outputs have to be requested for the right \textcolor{.}{subtask}, checked, and reconciled with what the backbone already knows.

\finding{Experience matters most on VRT-Bench.}
\textcolor{.}{Removing \caer costs \textcolor{.}{5.50} points on CV-Bench, 4.79 on OCRBench~v2 and 14.91 on VRT-Bench, with the largest decrease occurring on VRT-Bench. Overall, the average score drops by \textcolor{.}{8.40} points, from \textcolor{.}{75.33}\% to \textcolor{.}{66.93}\%. Even without \caer, \sysname (\textcolor{.}{66.93}\%) remains above the backbone (\textcolor{.}{64.36}\%) and the original OctoTools and ToolScope baselines (59.02\% and \textcolor{.}{48.70}\%), showing that its advantage over these baselines does not hinge on experience accumulated during evaluation.}

\begin{table}[!t]
\centering
\caption{\textcolor{.}{\sysname ablations with Qwen3.5-9B (\%,~$\uparrow$). Avg.\ is the mean across three benchmarks. Desc.\ routes by description. Best Fixed Tool uses Grounding~DINO, DeepSolo, SAM~3 and UniDepthV2 (Table~\ref{tab:cross_domain_comparison}). $^\dagger$\,SAM~3 supplies the VRT-Bench masks.}}
\label{tab:agent_ablation}
\vspace{-4pt}

\fontsize{8pt}{9pt}\selectfont
\setlength{\tabcolsep}{1pt}
\renewcommand{\arraystretch}{1.75}
\setlength{\aboverulesep}{0.2ex}
\setlength{\belowrulesep}{0.2ex}

\begin{NiceTabular*}{\linewidth}{@{\extracolsep{\fill}}lcccc@{}}
\toprule
\textbf{Configuration}
& \textbf{CV-Bench}
& \textbf{OCRBench~v2}
& \textbf{VRT-Bench}
& \textbf{Avg.} \\
\midrule

Backbone$^\dagger$
& \textcolor{.}{83.25}
& \textcolor{.}{69.76}
& 40.07
& \textcolor{.}{64.36} \\

Backbone + \textcolor{.}{Best Fixed Tool}
& \textcolor{.}{77.75}
& \textcolor{.}{60.68}
& 42.23
& \textcolor{.}{60.22} \\

\midrule

\sysname (Desc.)
& \textcolor{.}{74.50}
& \textcolor{.}{57.28}
& \textcolor{.}{47.62}
& \textcolor{.}{59.80} \\

\sysname + \textcolor{.}{Best Fixed Tool}
& \textcolor{.}{84.25}
& \textcolor{.}{\underline{74.02}}
& \underline{51.27}
& \textcolor{.}{\underline{69.85}} \\

\sysname w/o \caer
& \textcolor{.}{\underline{85.75}}
& \textcolor{.}{72.26}
& 42.79
& \textcolor{.}{66.93} \\

\midrule

\rowcolor{gray!15}
\textbf{\sysname (\textcolor{.}{Ours,} Full)}
& \textcolor{.}{\textbf{91.25}}
& \textcolor{.}{\textbf{77.05}}
& \textbf{57.70}
& \textcolor{.}{\textbf{75.33}} \\

\bottomrule
\end{NiceTabular*}
\end{table}

\subsection{PDTR in Isolation}
\label{sec:tool_selection_effectiveness}

\looseness=-1 We now examine the routing decision by itself: one perception call, ten candidate tools, and the question of how much of the attainable quality a selection rule retains. \textcolor{.}{We compare four rules on the same test images.} \textcolor{.}{Best Fixed Tool} selects one fixed tool per Toolset by maximizing QR pooled over its four Toolset-level evaluation datasets.
\textcolor{.}{\textcolor{.}{For QR comparisons,} Dataset-wise Best retrospectively selects the highest-QR fixed tool separately for each dataset based on its test results.}
Both serve as retrospective references in this tool-selection evaluation, rather than test-time selection policies.
\textcolor{.}{Best Fixed Tool also defines the preselected tools used in Tables~\ref{tab:cross_domain_comparison} and~\ref{tab:agent_ablation}, where they are evaluated on end-to-end benchmarks disjoint from the Toolset-level evaluation data.} \textcolor{.}{\textcolor{.}{Description-based Selection (Desc.)} gives the backbone MLLM the image, the task and the \textcolor{.}{ten tool cards.} \textcolor{.}{In Fig.~\ref{fig:toolset_performance} and Tables~\textcolor{.}{\ref{tab:description_gap}, \ref{tab:pdtr_ablation} and~\ref{tab:e4_generalization}}, the required Toolset is given}\textcolor{.}{, and the MLLM selects one of its ten tools. An invalid selection or response scores zero.} \pdtr ranks the same candidate tools within the corresponding Toolset using the image and task.} \textcolor{.}{In Fig.~\ref{fig:intro-motivation}(b), the Toolset is not given.} The values for every tool and dataset are tabulated in the \textcolor{.}{\hyperref[app:toolset-results]{supplementary material} (Appendix~\ref{app:results-detection}--\ref{app:results-depth})}.

\finding{No tool is best everywhere; \textcolor{.}{\pdtr outperforms the best fixed tool across all four Toolsets.}}
Fig.~\ref{fig:toolset_performance} shows all sixteen datasets. In every Toolset the best tool changes with the dataset: four different detectors and four different depth estimators win their four datasets, and three text spotters and three segmenters share theirs. Pooled over its datasets, the best single tool therefore retains only 45.43\% (detection), 84.95\% (OCR), \textcolor{.}{83.27\%} (segmentation) and 82.90\% (depth) of the attainable quality. \pdtr retains 93.79\%, 91.33\%, \textcolor{.}{94.08\%} and 98.66\%, which is 48.36, 6.38, 10.81 and 15.76 points more. \textcolor{.}{Dataset-wise Best} retains 93.21\%, 91.28\%, \textcolor{.}{94.56\%} and 98.64\%, respectively.
\textcolor{.}{Without dataset identifiers or test annotations at inference, \pdtr achieves higher pooled QR than this retrospective reference in detection, OCR and depth estimation. In segmentation, it trails by just 0.48 points.
On at least 13 of the 16 datasets, \pdtr selects different tools for different images (Appendix~\ref{app:dataset_told}).
\textbf{The room for improvement over a fixed tool varies across datasets.} On CVL, YOLO26 alone retains 99.85\% of the oracle quality, leaving at most 0.15 percentage points to gain. On DWD, \pdtr improves QR from 83.42\% with OWLv2 to 86.91\%. It also exceeds the best fixed tool by 1.22 points on COCO-Text~v2 and 0.14 on NYU Depth V2. Elsewhere it matches the best fixed tool or trails it by at most 1.78 points.}
\textcolor{.}{Description-based Selection retains 65.82\% in detection, 38.86\% in OCR, 48.00\% in segmentation and 68.78\% in depth estimation.}
\textcolor{.}{Only in detection does it beat the best fixed tool, Grounding~DINO (45.43\%). The gain comes from DOTA and URPC, where Grounding~DINO is weakest. In each case the best detector mentions the relevant setting, but so does a weaker one. Selection by description falls short of the best on both.}
\textcolor{.}{Across the sixteen datasets, the gap to the best fixed tool on each ranges from 13.83 points on ClearGrasp to 74.21 on PASCAL VOC.} Part of the spread in detection is a matter of label space rather than imagery. \textcolor{.}{Several closed-set specialists score zero or nearly zero on datasets outside their target domain.} For the agent the consequence is the same -- a tool offered for the function that does not work on the input.

\begin{table*}[!t]
\centering
\makeatletter
\renewcommand{\fnum@table}{\chg{\tablename\nobreakspace\thetable}}
\makeatother
\caption{\textcolor{.}{Tool descriptions \textcolor{.}{from the supplementary material (Appendix~\ref{app:detection-tools}--\ref{app:depth-tools})} and Quality Retention (QR, \%, $\uparrow$). Fixed is the highest-QR tool on each dataset. Match indicates whether its description explicitly mentions the condition. Bold marks the best of Fixed, Desc.\ and \pdtr.}}
\label{tab:description_gap}
\vspace{-4pt}
\ifmarked
  \color{.}
  \arrayrulecolor{black}
\fi
\fontsize{7.75pt}{9.6pt}\selectfont
\setlength{\tabcolsep}{2.2pt}
\setlength{\aboverulesep}{0.35ex}
\setlength{\belowrulesep}{0.35ex}
\renewcommand{\arraystretch}{1.3}
\newcommand{\toolqr}[2]{#1~{\fontsize{7pt}{8pt}\selectfont(#2)}}
\begin{tabular*}{\textwidth}{@{\extracolsep{\fill}}llllcrrr@{\hspace{2pt}}}
\toprule
\multirow{2}{*}{\textbf{Dataset}} &
\multirow{2}{*}{\textbf{Condition}} &
\multirow{2}{*}{\textbf{Tools mentioning the condition} (QR)} &
\multicolumn{2}{c}{\textbf{Best fixed tool}} &
\multicolumn{3}{c@{}}{\textbf{QR} (\%, $\uparrow$)} \\
\cmidrule(lr){4-5}\cmidrule(l){6-8}
& & & \textbf{Name} & \textbf{Match} & \textbf{Fixed} & \textbf{Desc.} & \textbf{\pdtr} \\
\midrule
DWD & \textcolor{.}{Weather or lighting conditions} & \toolqr{MASFNet}{40.71}, \toolqr{YOLA}{46.81}
    & OWLv2 & No & 83.42 & \textcolor{.}{42.72} & \textbf{86.91} \\
ClearGrasp & Transparent objects & None
    & UniDepthV2 & No & \textbf{98.83} & \textcolor{.}{85.00} & 98.65 \\
\midrule
LoveDA & \textcolor{.}{High vantage points} & \toolqr{MTP}{94.43}
    & MTP & Yes & \textbf{94.43} & \textcolor{.}{77.94} & 92.66 \\
DOTA & \textcolor{.}{Aerial or elevated views} & \textcolor{.}{\toolqr{LSKNet}{97.46}, \toolqr{PointOBB-v2}{45.68}}
    & LSKNet & Yes & \textbf{97.46} & \textcolor{.}{48.34} & 97.36 \\
URPC & \textcolor{.}{Marine surveys or inspections} & \toolqr{SPIR-DFM}{94.95}, \toolqr{SU-YOLO}{85.06}
    & SPIR-DFM & Yes & \textbf{94.95} & \textcolor{.}{76.97} & 94.93 \\
Total-Text & Curved scene text & \toolqr{DeepSolo}{96.31}
    & DeepSolo & Yes & \textbf{96.31} & \textcolor{.}{57.69} & 95.28 \\
\bottomrule
\end{tabular*}
\ifmarked\arrayrulecolor{black}\fi
\end{table*}

\finding{\chg{A tool's stated specialization does not guarantee the best performance.}}
\textcolor{.}{A description may point to the right domain without telling the agent which tool works best within it.} \chg{Table~\ref{tab:description_gap} compares the conditions named in the tool descriptions with measured QR. On DOTA, \textcolor{.}{two detectors mention aerial or elevated views}, yet their QR ranges from 45.68\% for PointOBB-v2 to 97.46\% for LSKNet. On DWD, \textcolor{.}{OWLv2 mentions neither weather nor lighting, yet outperforms both detectors that do.} On ClearGrasp, none of the ten depth estimators mentions transparent objects in its description. \textcolor{.}{Among these six datasets, the largest gaps between} \textcolor{.}{Description-based Selection} 
and the best fixed tool occur on DOTA and \textcolor{.}{DWD.} 
\textcolor{.}{Desc.} retains \textcolor{.}{48.34\% and 42.72\%} of the attainable quality, 
respectively, compared with 97.46\% for LSKNet and \textcolor{.}{83.42\% for OWLv2.}} In all six cases \pdtr is at most 1.8 points short of the best tool, without consulting any description.

\finding{With more tools, \pdtr improves and selection from descriptions does not.}
Fig.~\ref{fig:intro-motivation}(b) grows the library from 4 to 40 tools and reports QR averaged over the four Toolsets, always measured against the best of all ten tools for each image. \textcolor{.}{To mirror how an agent selects tools, we let the MLLM choose a Toolset from the task and image. \pdtr, Hierarchical Selection and Best Fixed Tool share this choice.} Flat Selection chooses directly from the full library. A tool from the wrong Toolset scores zero.
\textcolor{.}{Best Fixed Tool thus retains 71.92\% (the dashed line), down from 74.14\% when the correct Toolset is given.} At 4 tools, \pdtr and Hierarchical Selection \textcolor{.}{both match this baseline, while Flat Selection retains only} \textcolor{.}{63.39\%}. \textcolor{.}{Even with one tool per function, descriptions can mislead the MLLM.}
\textcolor{.}{With 40 tools, \pdtr retains \textcolor{.}{91.12\%} when the MLLM chooses the Toolset and 94.47\% when the correct one is given (Table~\ref{tab:pdtr_ablation}).}
\textcolor{.}{Hierarchical Selection retains \textcolor{.}{69.70\%} at 13 tools, drops to \textcolor{.}{58.14\%} at 22} and stays near that level (\textcolor{.}{57.08\%} at 40 tools). \textcolor{.}{Flat Selection} \textcolor{.}{falls to} \textcolor{.}{54.30\%} \textcolor{.}{despite a slight rise at 31 tools}.
With 40 tools, selection from descriptions thus retains \textcolor{.}{15 to 18} points less than \textcolor{.}{Best Fixed Tool}.
\textcolor{.}{\textcolor{.}{At the same Toolset accuracy, \pdtr and Hierarchical Selection tie with one fixed tool per Toolset, yet \pdtr leads by \textcolor{.}{34.04} percentage points with ten. The gap thus arises within the Toolset, where Hierarchical Selection asks the MLLM to compare a growing list of tool descriptions.} Combining functional grouping with \pdtr, however, keeps the tool-selection overhead nearly unchanged.}
\textcolor{.}{Flat Selection} grows from \textcolor{.}{1.86K} to \textcolor{.}{6.25K} tokens and from \textcolor{.}{16.81\,s} to \textcolor{.}{43.40\,s} per decision, and \textcolor{.}{Hierarchical Selection} reaches \textcolor{.}{3.68K} tokens and \textcolor{.}{33.22\,s}, whereas \pdtr stays at about \textcolor{.}{1.30K} tokens and \textcolor{.}{14.2\,s} throughout, because the \textcolor{.}{backbone MLLM} is never shown the members of a Toolset.

\begin{table*}[!t]
\centering
\begin{minipage}[t]{\columnwidth}
\vspace{0pt}
\centering
\caption{\textcolor{.}{\pdtr ablations and alternative routers (QR, \%,~$\uparrow$). \textcolor{.}{Given the required Toolset,} all methods use the same test images and ten candidate tools. QR uses the best tool on each image as its reference. Avg.\ gives equal weight to all four Toolsets.}}
\label{tab:pdtr_ablation}
\end{minipage}
\hfill
\begin{minipage}[t]{\columnwidth}
\vspace{0pt}
\centering
\caption{\textcolor{.}{Adapting \pdtr to FSCD (dataset-level AP$_{50}$, $\uparrow$). We first add FSCD training samples, then expand the detection Toolset with LLMDet~\cite{fu2025llmdet} as the eleventh detector. Both Gain columns report changes relative to the 10-tool scorer trained without FSCD.}}
\label{tab:toolset_adaptability}
\end{minipage}
\par\nointerlineskip
\begin{minipage}[t]{\columnwidth}
\vspace{0pt}
\centering
\fontsize{8pt}{9pt}\selectfont
\setlength{\tabcolsep}{1.5pt}
\begin{tabularx}{\linewidth}{@{}>{\raggedright\arraybackslash}Xccccc@{}}
\toprule
\textbf{Variant} & \textbf{Detection} & \textbf{OCR} & \textbf{Segmentation} & \textbf{Depth} & \textcolor{.}{\textbf{Avg.}} \\
\midrule
w/o Regret Loss & 87.60 & 85.88 & 86.63 & 92.37 & \textcolor{.}{88.12} \\
w/o Rank Loss & 88.22 & 88.82 & 90.30 & 98.51 & \textcolor{.}{91.46} \\
w/o Sample Residual & 89.89 & 89.26 & \textcolor{.}{81.03} & 84.12 & \textcolor{.}{\textcolor{.}{86.08}} \\
w/o \textcolor{.}{Shared Profile} & 63.58 & 86.04 & 85.17 & 83.85 & \textcolor{.}{79.66} \\
\midrule
\textcolor{.}{kNN ($k=5$)} & \textcolor{.}{91.68} & \textcolor{.}{85.23} & \textcolor{.}{91.82} & \textcolor{.}{74.27} & \textcolor{.}{85.75} \\
\textcolor{.}{MLP} & \textcolor{.}{91.05} & \textcolor{.}{84.33} & \textcolor{.}{93.60} & \textcolor{.}{82.90} & \textcolor{.}{87.97} \\
\textcolor{.}{RouteLLM-MF} & \textcolor{.}{93.40} & \textcolor{.}{84.95} & \textcolor{.}{92.24} & \textcolor{.}{82.93} & \textcolor{.}{88.38} \\
\midrule
\rowcolor{gray!15}
\textbf{\pdtr (Ours, full)} & \textbf{93.79} & \textbf{91.33} & \textbf{\textcolor{.}{94.08}} & \textbf{98.66} & \textcolor{.}{\textbf{94.47}} \\
\bottomrule
\end{tabularx}
\end{minipage}
\hfill
\begin{minipage}[t]{\columnwidth}
\vspace{0pt}
\centering

\color{.}
\fontsize{7.6pt}{9pt}\selectfont
\setlength{\tabcolsep}{2.25pt}
\newcommand{\datasethead}[2]{\textbf{#1}\,{\fontsize{6pt}{7pt}\selectfont\cite{#2}}}
\newcommand{\adaptmethod}[2]{\shortstack{\textbf{#1 tools}\\\textit{#2 FSCD}}}
\begin{tabularx}{\linewidth}{@{}l*{5}{>{\centering\arraybackslash}X}@{}}
\toprule
\multirow{2}{*}[2.2pt]{\textbf{Dataset}}
& \multicolumn{1}{c}{\adaptmethod{10}{w/o}}
& \multicolumn{2}{c}{\adaptmethod{10}{w/}}
& \multicolumn{2}{c@{}}{\adaptmethod{11}{w/}} \\
\cmidrule(lr){2-2}\cmidrule(lr){3-4}\cmidrule(l){5-6}
& AP$_{50}$ & AP$_{50}$ & Gain & AP$_{50}$ & Gain \\
\midrule
\datasethead{COCO}{lin2014coco} & 0.6095 & 0.6074 & $-0.0021$ & 0.6115 & $+0.0020$ \\
\addlinespace[3.05pt]
\datasethead{DOTA}{xia2018dota} & 0.5862 & 0.5862 & $+0.0000$ & 0.5863 & $+0.0001$ \\
\addlinespace[3.05pt]
\datasethead{DWD}{wu2022dwd} & 0.2799 & 0.2794 & $-0.0005$ & \textbf{0.3101} & $+0.0302$ \\
\addlinespace[3.05pt]
\datasethead{URPC}{liu2021underwaterbenchmark} & 0.6685 & 0.6685 & $+0.0000$ & 0.6685 & $+0.0000$ \\
\midrule
\rowcolor{gray!15}
\rule[-2.8pt]{0pt}{10.2pt}\datasethead{FSCD}{nguyen2022few} & 0.0456 & 0.2566 & $+0.2110$ & \textbf{0.3837} & $+0.3381$ \\
\bottomrule
\end{tabularx}
\end{minipage}
\end{table*}

\begin{table*}[!t]
\centering
\color{.}\arrayrulecolor{black}
\captionsetup{position=top}
\captionsetup[subtable]{position=top,justification=centering,
  font=footnotesize,labelfont=bf,textfont=bf}
\caption{\textcolor{.}{Cross-dataset Quality Retention (\%, $\uparrow$). \textbf{(a)}~Description-based Selection (Desc.) and frozen \pdtr use the given Toolset. Best Fixed is chosen retrospectively per dataset. \textbf{(b)}~\textcolor{.}{As in (a), Desc.\ and \pdtr choose among the ten tools in the given Toolset.} LODO \pdtr and Fixed (Train) use three datasets per fold. Full \pdtr uses all four. QR@1 scores the selected tool. QR@3 and QR@5 assume perfect selection within each shortlist. Bold and underlining mark first and second place, restricted to Top-1 Routing in (b).}}
\label{tab:e4_generalization}
\vspace{-4pt}

\fontsize{7.5pt}{9.6pt}\selectfont
\setlength{\tabcolsep}{2pt}
\setlength{\aboverulesep}{0.3ex}
\setlength{\belowrulesep}{0.3ex}
\renewcommand{\arraystretch}{1.08}

\subfloat[External datasets with frozen scorers\label{tab:e4_external}]{%
  \begin{tabular*}{0.42\linewidth}{@{\extracolsep{\fill}}llrcr@{}}
  \toprule
  & & \multicolumn{3}{c}{\textbf{QR@1}} \\
  \cmidrule(lr){3-5}
  \textbf{Toolset} & \textbf{Dataset} 
  & \textbf{Desc.} & \textbf{Best Fixed} & \textbf{\pdtr} \\
  \midrule
  Detection    & DIOR             & \textcolor{.}{35.12} & \textbf{80.61} & \underline{72.00} \\
  OCR          & IMGUR5K          & \textcolor{.}{26.47} & \textbf{88.97} & \underline{84.95} \\
  Segmentation & Mapillary Vistas & \textcolor{.}{49.45} & \textbf{\textcolor{.}{99.62}} & \underline{\textcolor{.}{99.28}} \\
  Depth        & ETH3D            & \textcolor{.}{89.37} & \textbf{99.33} & \underline{98.63} \\
  \bottomrule
  \end{tabular*}%
}%
\hfill
\subfloat[Leave-one-dataset-out, pooled over four folds\label{tab:e4_lodo}]{%
  \setlength{\tabcolsep}{1.45pt}%
  \begin{tabular*}{0.56\linewidth}{@{\extracolsep{\fill}}l*{6}{c}@{}}
  \toprule
  & \multicolumn{3}{c}{\textbf{Top-1 Routing}}
  & \multicolumn{2}{c}{\textbf{Oracle Shortlist}}
  & \multicolumn{1}{c}{\textbf{Reference}} \\
  \cmidrule(lr){2-4}
  \cmidrule(lr){5-6}
  \cmidrule(lr){7-7}
  \textbf{Toolset} & \textbf{Desc.} & \textbf{Fixed (Train)}
  & \textbf{LODO @1} & \textbf{LODO @3} & \textbf{LODO @5}
  & \textbf{Full \pdtr} \\
  \midrule
  Detection    & \textbf{\textcolor{.}{65.82}} & 15.63 & \underline{38.16} & 51.48 & 55.72 & 93.79 \\
  OCR          & \textcolor{.}{38.86} & \underline{79.64} & \textbf{82.88} & 97.84 & 99.68 & 91.33 \\
  Segmentation & \textcolor{.}{48.00} & \textbf{\textcolor{.}{83.27}} & \underline{\textcolor{.}{58.10}} & \textcolor{.}{85.04} & \textcolor{.}{91.04} & \textcolor{.}{94.08} \\
  Depth        & \textcolor{.}{68.78} & \underline{73.70} & \textbf{76.46} & 89.82 & 94.07 & 98.66 \\
  \bottomrule
  \end{tabular*}%
}%
\par
\arrayrulecolor{black}
\vspace{-14pt}
\end{table*}

{\clubpenalty=10000 \finding{What makes \pdtr work.}\label{sec:pdtr_ablation}
Table~\ref{tab:pdtr_ablation} removes one component at a time. Without the shared tool profile, detection QR drops from 93.79\% to 63.58\% and depth QR from 98.66\% to 83.85\%: the per-image correction cannot replace it. \textcolor{.}{Even with input-dependent dimension weights (Eq.~\ref{eq:tool_profile_ranking}), removing the sample-conditioned residual lowers QR across all four Toolsets, from 94.47\% to 86.08\% on average.} The two losses are complementary as well. Removing the regret term lowers QR in all four Toolsets, by up to \textcolor{.}{7.45} points; removing the ranking term lowers it by 5.57 points on detection and \textcolor{.}{3.78} on segmentation, but by only 0.15 on depth. The full model is the best in every Toolset.\par}

\finding{\textcolor{.}{PDTR and alternative routing baselines.}}
\textcolor{.}{\textcolor{.}{Table~\ref{tab:pdtr_ablation} also compares \pdtr with three alternative routing strategies evaluated in a post hoc stress test.} The kNN ($k=5$), MLP and RouteLLM-MF\textcolor{.}{~\cite{ong2025routellm}} baselines achieve average QR scores of \textcolor{.}{85.75\%}, \textcolor{.}{87.97\%} and \textcolor{.}{88.38\%}, respectively, compared with \textcolor{.}{94.47\%} for \pdtr. \textcolor{.}{The reported average for \pdtr exceeds that of RouteLLM-MF by} \textcolor{.}{6.09} percentage points, with consistent margins of \textcolor{.}{0.39}, \textcolor{.}{6.38}, \textcolor{.}{1.84} and \textcolor{.}{15.73} points across detection, OCR, segmentation and depth estimation, respectively. The larger margins over kNN and MLP are particularly evident in depth estimation, where \pdtr leads by 24.39 and \textcolor{.}{15.76} points, respectively. \textcolor{.}{Each baseline falls back on a single tool in at least one Toolset. For every image across the four OCR datasets, MLP selects YOLO26 and RouteLLM-MF selects DeepSolo. Likewise, kNN selects Metric3D~v2 and MLP selects UniDepthV2 for every image across the four depth datasets.}}

{\finding{\textcolor{.}{Adding a new tool and training data from a new scenario expands coverage while \textcolor{.}{largely preserving} prior performance.}}\label{sec:toolset_adaptability}
\looseness=1 \textcolor{.}{\textcolor{.}{We introduce FSCD~\cite{nguyen2022few} as a new scenario for few-shot object counting and detection.}
Table~\ref{tab:toolset_adaptability} compares three versions of the detection scorer on the same test images from all five datasets.
\textcolor{.}{We first run the original ten detectors on 750 FSCD training images and refit the scorer on the results from all five datasets.}
With the Toolset fixed, AP$_{50}$ on FSCD rises from 0.0456 to 0.2566 (+0.2110), while the largest absolute change across the four original datasets is 0.0021 on COCO.
We then add LLMDet~\cite{fu2025llmdet}, the strongest individual detector on FSCD (0.3760), and refit the scorer over all eleven candidates using the same training samples.
\textcolor{.}{On FSCD, AP$_{50}$ rises by a further 0.1271 to 0.3837, just above LLMDet alone.}
\textcolor{.}{Together the two changes raise AP$_{50}$ on FSCD by 0.3381.}
Adding LLMDet has little effect on COCO, DOTA and URPC, with absolute changes in AP$_{50}$ below 0.01 on all three datasets.
On DWD, where LLMDet also ranks first among the individual detectors (0.3081), \pdtr improves from~0.2794~to~0.3101.}
\par}

{\clubpenalty=10000 \finding{\textcolor{.}{Frozen \pdtr generalizes to new datasets under familiar visual conditions.}}
\textcolor{.}{\textcolor{.}{We evaluate \pdtr on datasets excluded from scorer training.}
\textcolor{.}{Table~\ref{tab:e4_generalization}(a) reports results on} four external datasets \textcolor{.}{whose conditions resemble those seen in training (DIOR~\cite{li2020object} for aerial imagery, IMGUR5K~\cite{krishnan2023textstylebrush} for handwriting, Mapillary Vistas~\cite{neuhold2017mapillary} for street scenes and ETH3D~\cite{schops2017multi} for indoor and outdoor scenes).}}
\textcolor{.}{Without retraining, \pdtr outperforms description-based selection on all four datasets. It achieves 99.28\% QR on Mapillary Vistas and 98.63\% on ETH3D, within one point of the best fixed tool on each. On DIOR and IMGUR5K, \pdtr reaches 72.00\% and 84.95\%, exceeding description-based selection by 36.88 and 58.48 points, respectively.
\textbf{Tool performance can shift even within a familiar visual domain.}
LSKNet leads on DOTA but trails PG-DRFNet by 6.47 points on DIOR, while YOLO26 leads on CVL but trails DeepSolo by 17.25 points on IMGUR5K (Fig.~\ref{fig:toolset_performance} and Appendix~\ref{app:e4-external}).}

\finding{\textcolor{.}{Per-input tool selection can improve transfer to unseen datasets.}}
\textcolor{.}{%
\textcolor{.}{In each leave-one-dataset-out (LODO) fold of Table~\ref{tab:e4_generalization}(b), \pdtr and Fixed (Train) use the same three source datasets. Fixed (Train) carries one tool over to the held-out dataset, while \pdtr ranks candidates for each input. \pdtr outperforms Fixed (Train) in \textbf{three of the four Toolsets}, with pooled QR@1 gains of 22.53, 3.24 and 2.76 percentage points in detection, OCR and depth estimation, respectively. \pdtr also outperforms description-based selection in every Toolset except detection (38.16\% vs.\ 65.82\%).}
\textcolor{.}{The gap is largest on DOTA and URPC, where \pdtr retains 10.64\% and 4.71\%, respectively. Holding out either dataset removes the only training evidence of the corresponding specialist's strengths. The descriptions, however, happen to name the very conditions under which these specialists excel -- elevated views for LSKNet and marine surveys for SPIR-DFM. Such a close match between stated and measured strengths cannot be taken for granted.}
Furthermore, across OCR, segmentation and depth estimation, QR@3 reaches \textcolor{.}{85.04}--97.84\%, and QR@5 further increases to \textcolor{.}{91.04}--99.68\%, demonstrating that \pdtr can retain high-quality candidates even when the top-ranked tool is suboptimal.
\textcolor{.}{The scorers thus carry over to new data from familiar conditions.} See the supplementary material for \textcolor{.}{per-tool results on the external datasets (Appendix~\ref{app:e4-external}, Table~\ref{tab:e4_external_details}) and results by LODO fold (Appendix~\ref{app:lodo}, Table~\ref{tab:e4_lodo_details})}.}\par}

\subsection{CAER in Isolation}
\label{sec:experience_retrieval_effectiveness}

\begin{figure*}
    \centering
    \newsavebox{\costfigurebox}
    \sbox{\costfigurebox}{\includegraphics[width=\columnwidth]{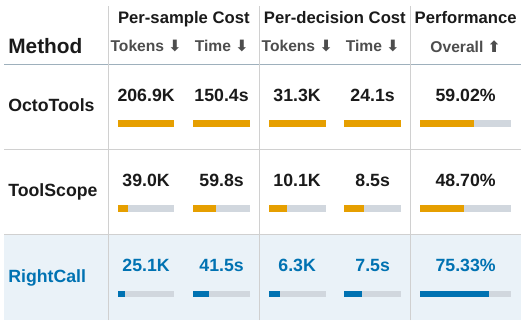}}
    \begin{minipage}[t]{\columnwidth}
        \vspace{0pt}
        \centering
        \includegraphics[width=\linewidth,
            height=\ht\costfigurebox]{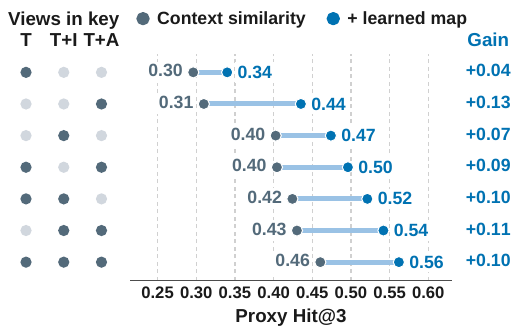}
        \caption{\textcolor{.}{Experience retrieval on ToolVQA~\cite{yin2025toolvqa}. Each key uses task text (T), text with the image (T+I), text with attributes (T+A), or a combination. Proxy Hit@3 measures agreement with reference procedures. Gain measures the improvement from adding the learned map (blue) to context similarity (gray). We compute it before rounding.}}
        \label{fig:experience_retrieval}
    \end{minipage}\hfill
    \begin{minipage}[t]{\columnwidth}
        \vspace{0pt}
        \centering
        \usebox{\costfigurebox}
        \caption{\textcolor{.}{Token and time costs per sample and per decision with a shared backbone and tool library. Decision times exclude tool execution, model loading and warm-up. Cost bars scale to each column's maximum. Overall shows the mean score across OCRBench~v2, CV-Bench and \mbox{VRT-Bench} on a 0--100\% scale.}}
        \label{fig:efficiency_comparison}
    \end{minipage}
\end{figure*}

\caer makes two changes to similarity-based experience retrieval: a richer key, and a ranking calibrated by procedure. Fig.~\ref{fig:experience_retrieval} separates them on ToolVQA, for all seven combinations of the three views, with and without the learned map; exact values and hit counts are listed in the \textcolor{.}{\hyperref[tab:caer-exact]{supplementary material} (Appendix~\ref{app:caer-exact})}.

\finding{Seeing the image and its attributes helps.}
With the task text alone, a common choice of key, Proxy Hit@3 is \textcolor{.}{0.30}. Adding the image--text view raises it to \textcolor{.}{0.42}, and all three views give \textcolor{.}{0.46}: tasks that are worded alike but posed on different images are confused less often.

\finding{Ranking by procedure helps every key.}
The learned map improves each of the seven configurations, by \textcolor{.}{approximately 4--13 percentage points}, and raises the full key from \textcolor{.}{0.46 to 0.56}. \textcolor{.}{The complete \caer thus nearly doubles the Proxy Hit@3 of text-only retrieval (0.30).} Context tells the retriever what a task looks like; the map tells it what the task will require. Since Proxy Hit@3 measures agreement with reference procedures rather than task success, the end-to-end evidence for \caer is the ablation of Table~\ref{tab:agent_ablation}, where removing it lowers the average score by \textcolor{.}{8.40} points.

\subsection{What Does It Cost?}
\label{sec:time_token_comparison}

Fig.~\ref{fig:efficiency_comparison} places the three agents by accuracy and cost on the three benchmarks of Table~\ref{tab:cross_domain_comparison}. \sysname uses 25.1K tokens and 41.5\,s per sample: 87.9\% fewer tokens and 72.4\% less time than OctoTools, and 35.6\% and 30.6\% less than ToolScope. \chg{Tokens are those of the LLM; the \Embedder adds to the times but not to the token counts.} Counting only the decision that precedes each tool call, and excluding tool execution, model loading and warm-up, \sysname spends 6.26K tokens and 7.49\,s per call (the \Worker's reasoning and argument generation plus the embedding and scoring of \pdtr), against 31.28K tokens and 24.07\,s for OctoTools (tool analysis, action selection and command generation) and 10.14K tokens and 8.53\,s for ToolScope (navigator and executor decisions). OctoTools repeats its analysis at every step, and its context can accumulate; ToolScope shortens its decisions by committing to a toolkit up front, at the price of not adapting it later. \sysname shows the LLM one entry per function and leaves the choice of implementation to a scorer, so each decision is short without being fixed in advance.

\subsection{Scope and Limitations}
\label{sec:limitations}

\textcolor{.}{\mbox{\textbf{1)}~\emph{Offline cost.}}} Each Toolset needs annotated samples (3,000 here) on which every candidate is executed, and a quality measure for its function. \textcolor{.}{Adding a new function therefore takes more than a description.} A new tool for an existing function needs no new annotation or metric, only to be run on those samples before the scorer is refitted. \textcolor{.}{\textcolor{.}{Across all stages, we recorded 9.5 to 21.9 hours of preparation time per Toolset}, nearly all of it spent building the task dimensions and running the tools. Fitting a scorer took under half a minute\textcolor{.}{, as shown in Table~\ref{tab:pdtr_training_cost} of the supplementary material (Appendix~\ref{app:implementation})}.} \textcolor{.}{\textcolor{.}{\mbox{\textbf{2)}~\emph{Unseen conditions.}}} Cross-dataset generalization depends on how well the available performance data cover the target visual conditions. \textcolor{.}{On related datasets, \pdtr can still rank strong tools near the top. It may miss a specialist if the training data never show where it excels.} QR@3 and QR@5 measure the quality attainable within a candidate shortlist rather than guaranteed execution performance. How to exploit such rankings through execution feedback and further update tool performance profiles under unseen conditions remains an open question.} \textcolor{.}{\textcolor{.}{\mbox{\textbf{3)}~\emph{Sample order.}}} The isolated \caer evaluation measures agreement with reference procedures. During online execution, sample order affects which experiences are available. Resampling fixed predictions leaves the memory history unchanged, so the variation across orders remains unknown. \textcolor{.}{\mbox{\textbf{4)}~\emph{Sampling uncertainty.}}} \textcolor{.}{With the observed predictions held fixed, the} 95\% intervals for the average gains over Qwen3.5-9B, OctoTools and ToolScope are $[8.40,13.48]$, $[13.81,19.40]$ and $[24.25,29.22]$ percentage points, respectively\textcolor{.}{, as reported in Table~\ref{tab:interval_pairs} of the supplementary material (Appendix~\ref{app:paired_differences})}.} \textcolor{.}{\mbox{\textbf{5)}~\emph{Accuracy and latency.}}} \sysname narrows but does not close the gap in text-answer accuracy to proprietary frontier models (Table~\ref{tab:vistaqa_comparison}), and at 41.5\,s per sample it suits tasks in which a grounded answer is worth the wait.

\section{Conclusion}
\label{sec:conclusion}

Agentic vision rests on a promise: give a model more specialists, and it will see better. We have shown that the promise is not kept automatically. \textcolor{.}{Given the full tool library, two} existing frameworks fall on average below the backbone they are built on, and \textcolor{.}{in our stress test} an LLM choosing among ten tools per function from their descriptions retains less quality than the single best tool \textcolor{.}{in three of four functions}. The promise is kept when tools are chosen \chg{by track record:} by what they have measurably achieved on inputs like the present one. With Toolsets to separate function from implementation, \pdtr to route each call from the image \textcolor{.}{and task}, and \caer to recall procedures rather than wording, \sysname gains 11 points over its backbone \textcolor{.}{at one-eighth of the tokens of OctoTools and two-thirds of those of ToolScope. The same agent with description-based routing loses 4.6 points. OctoTools with \pdtr in place of description-based choice moves from 5.3 points below the backbone to 4.1 above it.} The broader lesson is that a tool library is not a list to be read but a population to be measured. As agents come to draw on hundreds of vision models, we expect measured utility, kept current as tools are added and inputs drift, to become as basic to an agent as the descriptions it replaces. \textcolor{.}{Extending reliable routing to highly specialized conditions absent from training, and learning tool utility online from the agent's own verified outcomes, remain important directions for future work.}

\begingroup\color{.}
\section*{Acknowledgments}
This work was supported by the BUPT Excellent Ph.D. Students Foundation under Grant No. CX20260017.

Figs.~\ref{fig:framework} and~\ref{fig:framework_detail} were designed and created by the authors, with GPT-6 (OpenAI)~\cite{openai2026gpt6astra} used solely to generate the illustrative icons within these figures. GPT-6 was also used to refine the language of the manuscript and improve its clarity and readability.
\textcolor{.}{The AI models used in our experiments and their respective roles are detailed in Sec.~\ref{sec:setup} and the supplementary material (Appendices~\ref{app:experimental_setup}--\ref{app:tools}).}\par
\endgroup

\begingroup\chgmarkrefs{main}
\renewcommand{\baselinestretch}{0.97}
\putbib[references]
\endgroup
\clearpage
\end{bibunit}

\begin{bibunit}[IEEEtran]
\setupappendixreferences
\appendices
\input{supplementary.tex}

\clearpage
\begingroup\chgmarkrefs{app}
\putbib[appendix_references]
\endgroup
\end{bibunit}

\end{document}

%% file: reference_format.tex
\RCreference{gupta2023visualprogramming}{venue}{plain}
\RCreference{suris2023vipergpt}{venue}{plain}
\RCreference{shen2023hugginggpt}{venue}{plain}
\RCreference{lu2026octotools}{venue}{venue}
\RCreference{deng2026toolscope}{venue}{venue}
\RCreference{google2026agenticvision}{day}{plain}
\RCreference{fu2025ocrbenchv2}{venue}{venue}
\RCreference{tong2024cambrian1}{venue}{venue}
\RCreference{yuan2025vrt}{pub}{pub}
\RCreference{lin2014coco}{venue}{venue}
\RCreference{liu2021underwaterbenchmark}{venue}{venue}
\RCreference{karatzas2015icdar}{venue}{venue}
\RCreference{chng2017total}{venue}{venue}
\RCreference{liu2024groundingdino}{venue}{venue}
\RCreference{ye2023deepsolo}{venue}{venue}
\RCreference{azadani2026vistaqa}{venue}{venue}
\RCreference{rice1976algorithm}{book}{plain}
\RCreference{ong2025routellm}{pages}{plain}
\RCreference{shi2025toolret}{venue}{plain}
\RCreference{zou2026autotool}{venue}{plain}
\RCreference{sun2026dynamo}{venue}{plain}
\RCreference{wang2026adatoolerv}{venue}{plain}
\RCreference{faghih2025tool}{venue}{plain}
\RCreference{hendrycks2019corruptions}{venue}{plain}
\RCreference{koh2021wilds}{venue}{plain}
\RCreference{chen2026perfguard}{pages}{plain}
\RCreference{saha2026toolselect}{pub}{plain}
\RCreference{shinn2023reflexion}{venue}{plain}
\RCreference{zheng2024synapse}{pages}{plain}
\RCreference{zhao2024expel}{venue}{plain}
\RCreference{wang2025awm}{venue}{plain}
\RCreference{fang2026memp}{venue}{plain}
\RCreference{cao2026reme}{venue}{plain}
\RCreference{yao2023react}{venue}{plain}
\RCreference{mcqueen1967some}{venue}{plain}
\RCreference{qin2010general}{month}{plain}
\RCreference{mandi2022decision}{venue}{plain}
\RCreference{karthik2024vision}{pages}{plain}
\RCreference{wang2024learning}{venue}{plain}
\RCreference{xu2024rail}{venue}{plain}
\RCreference{zhuang2022acil}{venue}{plain}
\RCreference{qwen2026qwen35}{web}{web}
\RCreference{zhang2025mmerealworld}{pages}{pages}
\RCreference{yin2025toolvqa}{venue}{venue}
\RCreference{carion2026sam3}{pages}{pages}
\RCreference{wang2024qwen2vl}{pub}{pub}
\RCreference{zhu2025internvl3}{pub}{pub}
\RCreference{liu2025unipixel}{venue}{venue}
\RCreference{wang2026treevgr}{pages}{pages}
\RCreference{bai2025qwen3vl}{pub}{pub}
\RCreference{google2025gemini3}{revised}{revised}
\RCreference{openai2026gpt54}{web}{web}
\RCreference{openai2026gpt54thinking}{web}{web}
\RCreference{fu2025llmdet}{venue}{venue}
\RCreference{xia2018dota}{venue}{venue}
\RCreference{wu2022dwd}{venue}{venue}
\RCreference{nguyen2022few}{venue}{venue}
\RCreference{neuhold2017mapillary}{venue}{venue}
\RCreference{schops2017multi}{venue}{venue}
\RCreference{openai2026gpt6astra}{web}{plain}
\RCreference{minderer2023owlv2}{full}{venue}
\RCreference{li2026qwen3vlembedding}{full}{pub}
\RCreference{liu2025masfnet}{addednote}{addednote}
\RCreference{liu2022abcnetv2}{full}{plain}
\RCreference{cheng2024yoloworld}{plain}{venue}
\RCreference{ren2025pointobbv2}{plain}{pages}
\RCreference{li2023lsknet}{plain}{venue}
\RCreference{hong2024yola}{plain}{venue}
\RCreference{jaidedai_easyocr}{plain}{web}
\RCreference{datalab_surya}{plain}{web}
\RCreference{smith2007tesseract}{plain}{venue}
\RCreference{kiessling_kraken}{plain}{web}
\RCreference{mindee_doctr}{plain}{web}
\RCreference{kuang2021mmocr}{plain}{venue}
\RCreference{tool_yolo26}{plain}{pub}
\RCreference{chen2018deeplabv3plus}{plain}{venue}
\RCreference{li2024omgseg}{plain}{venue}
\RCreference{jain2023oneformer}{plain}{venue}
\RCreference{xu2023odise}{plain}{venue}
\RCreference{zhao2017pspnet}{plain}{venue}
\RCreference{chen2024robustsam}{plain}{venue}
\RCreference{cheng2022mask2former}{plain}{venue}
\RCreference{cho2024catseg}{plain}{venue}
\RCreference{yang2024depthanythingv2}{plain}{venue}
\RCreference{jiang2025acdepth}{plain}{venue}
\RCreference{costanzino2023depth4tom}{plain}{venue}
\RCreference{tosi2024diffusiondepth}{plain}{venue}
\RCreference{wang2023weatherdepth}{plain}{venue}
\RCreference{pham2025sharpdepth}{plain}{venue}
\RCreference{yu2023udepth}{plain}{venue}
\RCreference{ranftl2021dpt}{plain}{venue}
\RCreference{veit2016cocotext}{plain}{pub}
\RCreference{kleber2013cvl}{plain}{venue}
\RCreference{zhou2017ade20k}{plain}{venue}
\RCreference{cordts2016cityscapes}{plain}{venue}
\RCreference{wang2021loveda}{plain}{venue}
\RCreference{everingham2010voc}{plain}{month}
\RCreference{sajjan2020cleargrasp}{plain}{venue}
\RCreference{vasiljevic2019diode}{plain}{pub}
\RCreference{silberman2012nyu}{plain}{venue}
\RCreference{kirillov2019panoptic}{plain}{venue}
\RCreference{everingham2015retrospective}{plain}{month}
\RCreference{eigen2014depth}{plain}{venue}
\RCreference{tool_yolo26_ocr}{plain}{web}
\RCreference{chague2024mccatmus}{plain}{full}
\RCreference{cui2025paddleocr3}{plain}{full}
\RCreference{amininaieni2026countgdpp}{plain}{full}
\RCreference{levenshtein1966binary}{plain}{addedmonth}
\def\RC@revised{revised}
\def\RC@fmt@day#1Jan. #2,#3\@nil{#1Jan. \textcolor{.}{#2,}#3}
\def\RC@fmt@addednote#1, 20#2, #3\@nil{#1, 20#2, \textcolor{.}{#3}}
\def\RC@fmt@addedmonth#1pp. #2, #3 #4\@nil{#1pp. #2, \textcolor{.}{#3} #4}

%% file: supplementary.tex
\newcommand{\toolsetdivider}{%
  \noalign{\vskip 1.5pt
    \hbox to \textwidth{\xleaders\hbox{\rule{2pt}{0.3pt}\kern 2pt}\hfill}%
    \vskip 1.5pt}}

\twocolumn[{%
\section{Experimental Settings and Reproducibility}
\label{app:experimental_setup}

\begingroup
\centering
\expandafter\def\csname @captype\endcsname{table}
\vspace{4pt}
\caption{Tool library used by \sysname.
The four perceptual Toolsets contain 40 candidate tools, with 10 non-MLLM tools in each Toolset.
The 19 auxiliary tools are implemented within our system.}
\label{tab:tools}

\normalsize
\setlength{\tabcolsep}{5pt}
\renewcommand{\arraystretch}{1.00}
\setlength{\aboverulesep}{0.2ex}
\setlength{\belowrulesep}{0.2ex}

\begin{tabularx}{\textwidth}{
    @{}
    >{\raggedright\arraybackslash}p{0.135\textwidth}
    c
    >{\raggedright\arraybackslash}X
    @{}
}
\toprule
\textbf{Toolset}
& \textbf{No.}
& \textbf{Candidate implementations} \\
\midrule

\rowcolor{gray!10}
\multicolumn{3}{@{}l}{
    \textbf{Perceptual Toolsets}
} \\

Object detection
& 10
& OWLv2~\cite{minderer2023owlv2},
  Grounding DINO~\cite{liu2024groundingdino},
  YOLO-World v2~\cite{cheng2024yoloworld};
  PointOBB-v2~\cite{ren2025pointobbv2},
  LSKNet~\cite{li2023lsknet},
  PG-DRFNet~\cite{wang2025pgdrfnet};
  SU-YOLO~\cite{li2025suyolo},
  MASFNet~\cite{liu2025masfnet},
  SPIR-DFM~\cite{chen2025spirdfm},
  YOLA~\cite{hong2024yola}
  \\

\toolsetdivider

OCR
& 10
& EasyOCR~\cite{jaidedai_easyocr},
  Surya~\cite{datalab_surya},
  PaddleOCR-v5~\cite{cui2026ppocrv5},
  Tesseract~\cite{smith2007tesseract},
  Kraken~\cite{kiessling_kraken};
  docTR (DBNet + CRNN)~\cite{mindee_doctr},
  MMOCR (DBNet + SAR)~\cite{kuang2021mmocr},
  ABCNet~\cite{liu2022abcnetv2},
  DeepSolo~\cite{ye2023deepsolo},
  YOLO26~\cite{tool_yolo26}
  \\

\toolsetdivider

Image segmentation
& 10
& SAM~3~\cite{carion2026sam3},
  DeepLab~\cite{chen2018deeplabv3plus},
  OMG-Seg~\cite{li2024omgseg},
  OneFormer~\cite{jain2023oneformer};
  ODISE~\cite{xu2023odise},
  MTP~\cite{wang2024mtp};
  \textcolor{.}{PSPNet~\cite{zhao2017pspnet}},
  RobustSAM~\cite{chen2024robustsam},
  Mask2Former~\cite{cheng2022mask2former},
  CAT-Seg~\cite{cho2024catseg}
  \\

\toolsetdivider

Depth estimation
& 10
& Depth Anything V2~\cite{yang2024depthanythingv2},
  ACDepth~\cite{jiang2025acdepth},
  Depth4ToM~\cite{costanzino2023depth4tom};
  Diffusion4RobustDepth~\cite{tosi2024diffusiondepth},
  Metric3D v2~\cite{hu2024metric3dv2},
  WeatherDepth~\cite{wang2023weatherdepth};
  UniDepthV2~\cite{piccinelli2025unidepthv2},
  SharpDepth~\cite{pham2025sharpdepth},
  UDepth~\cite{yu2023udepth},
  MiDaS~\cite{ranftl2022midas,ranftl2021dpt}
  \\

\midrule

\rowcolor{gray!10}
\multicolumn{3}{@{}l}{
    \textbf{Auxiliary Tools}
} \\

Auxiliary operations
& 19
& \emph{Image and region operations:}
  image cropping, visual-region cropping, box-region
  processing, region querying, mask cutout, mask querying,
  image resizing, and box mapping.
  \newline
  \emph{Text and document operations:}
  text detection, text localization, text rectification,
  text-box mapping, OCR extraction, and chart-to-table conversion.
  \newline
  \emph{Analysis and computation:}
  region-depth estimation, spatial querying,
  image captioning, Python calculation, and instance counting.
  \\

\bottomrule
\end{tabularx}
\par\endgroup
\vspace{0.5\baselineskip}
}]

\subsection{Tool Library}\label{app:tool-library}

As summarized in Table~\ref{tab:tools}, the tool library contains 40 perceptual candidate interfaces organized into four functional Toolsets: object detection, OCR, image segmentation, and depth estimation, with 10 non-MLLM candidates in each Toolset. It also includes 19 auxiliary tools covering image and region operations, text processing, spatial analysis, numerical computation, and structured information extraction.

Following the Function-Oriented Tool Organization described in the main paper, functionally equivalent tools share unified invocation interfaces while retaining tool-specific constraints. The \Worker selects the required functionality, whereas \pdtr selects a compatible candidate based on predicted execution performance.

\textcolor{.}{For the scaling study in Fig.~\ref{fig:intro-motivation}(b), Section~\ref{app:scaling-results} lists the tools added at each step and reports the corresponding results.}

\subsection{Evaluation Datasets and Splits}\label{app:data-splits}

We adopt three complementary evaluation settings covering full-system performance, performance-driven tool selection, and context-adaptive experience retrieval.

\emph{(i) Full-system evaluation.} We evaluate CV-Bench~\cite{tong2024cambrian1}, OCRBench v2~\cite{fu2025ocrbenchv2}, and VRT-Bench~\cite{yuan2025vrt}, covering visual perception, text understanding, spatial reasoning, and object-level grounding. \textcolor{.}{We sample 100 questions from each of four categories in both CV-Bench and OCRBench~v2 and use all 304 VRT-Bench questions, for a total of 1,104 questions.} No benchmark-specific training or experience collection is performed before evaluation. \sysname starts with an empty experience memory and \textcolor{.}{accumulates trajectories satisfying the execution-based admission criteria during evaluation, without access to ground-truth answers}.

We additionally evaluate MME-RealWorld (Lite)~\cite{zhang2025mmerealworld} for real-world visual understanding and VISTAQA~\cite{azadani2026vistaqa} for joint text-answer correctness and pixel-level evidence grounding, following the same online experience accumulation protocol.

\textcolor{.}{\textbf{Image overlap check.} To prevent data leakage, we check image overlap between the five end-to-end evaluation benchmarks (CV-Bench, OCRBench~v2, VRT-Bench, MME-RealWorld (Lite), and VISTAQA) and the datasets used for Toolset performance profiling and scorer training. The initial check identifies 18 overlapping images between CV-Bench and ADE20K and one overlapping sample between OCRBench~v2 and Total-Text. We retain the original Toolset datasets and replace the overlapping benchmark samples with non-overlapping samples from the corresponding benchmarks, preserving the evaluation sample sizes. All affected experiments are rerun on the updated evaluation sets. The final overlap check confirms that no evaluation images overlap with the Toolset data. All results reported in this paper are obtained using the non-overlapping evaluation sets.}

\emph{(ii) Tool-selection evaluation.} To assess \pdtr across diverse visual conditions, we select four datasets for each perceptual task:
\begin{itemize}
\item \emph{Object detection:} COCO~\cite{lin2014coco}, DOTA~\cite{xia2018dota}, DWD~\cite{wu2022dwd}, and URPC~\cite{liu2021underwaterbenchmark}.
\item \emph{OCR:} Total-Text~\cite{chng2017total}, ICDAR2015~\cite{karatzas2015icdar}, COCO-Text v2~\cite{veit2016cocotext}, and CVL~\cite{kleber2013cvl}.
\item \emph{Image segmentation:} ADE20K~\cite{zhou2017ade20k}, Cityscapes~\cite{cordts2016cityscapes}, LoveDA~\cite{wang2021loveda}, and PASCAL VOC~\cite{everingham2010voc}.
\item \emph{Depth estimation:} ClearGrasp~\cite{sajjan2020cleargrasp}, DIODE~\cite{vasiljevic2019diode}, NYU Depth V2~\cite{silberman2012nyu}, and the depth-map subset of USOD10K~\cite{hong2025usod10k}.
\end{itemize}

For each Toolset, the PDTR Scorer is trained on 750 samples per dataset, yielding 3,000 training samples in total. \textcolor{.}{Evaluation uses up to 500 held-out annotated samples per dataset, yielding at most 2,000 evaluation samples per Toolset. These evaluation samples are disjoint from the training samples and are used exclusively for performance evaluation.} \textcolor{.}{For cross-dataset generalization, we additionally evaluate the frozen scorers on DIOR~\cite{li2020object}, IMGUR5K~\cite{krishnan2023textstylebrush}, Mapillary Vistas~\cite{neuhold2017mapillary}, and ETH3D~\cite{schops2017multi} for object detection, OCR, image segmentation, and depth estimation, respectively. For incremental scenario and tool expansion, we introduce FSCD~\cite{nguyen2022few} as a few-shot object counting and detection scenario, incorporating 750 additional training samples to refit the detection scorer.}

\emph{(iii) Experience-retrieval evaluation.} We independently evaluate \caer on ToolVQA~\cite{yin2025toolvqa}, using 21,105 historical training records and 2,550 held-out evaluation queries. All retrieval methods share identical memories and queries. Procedure-supervised mappings are trained exclusively on historical task--tool-chain pairs, while the reference chains of held-out queries are used only for evaluation. This setting is independent of online memory accumulation during full-system evaluation.

\subsection{Compared Methods}

We compare \sysname against directly prompted MLLMs and existing tool-augmented agents.

\emph{(i) Directly prompted MLLMs.} The baselines include Qwen2-VL~\cite{wang2024qwen2vl}, InternVL3~\cite{zhu2025internvl3}, LLaVA-OneVision~\cite{li2024llavaonevision}, SliME~\cite{zhang2024slime}, and Qwen3.5~\cite{qwen2026qwen35}. These methods perform direct visual understanding and reasoning without agentic tool execution. \textcolor{.}{On VRT-Bench, these MLLMs use SAM~3~\cite{carion2026sam3} following VISTAQA's mask generation protocol~\cite{azadani2026vistaqa}.}

\emph{(ii) Tool-augmented agents.} We compare with ToolScope~\cite{deng2026toolscope} and OctoTools~\cite{lu2026octotools}, representing alternative tool organization and agent execution frameworks. For the main comparisons, all frameworks use the same Qwen3.5-9B reasoning backbone and candidate tool library. Framework-specific tool adapters are employed to ensure comparable execution resources.

For pixel-level grounding, we additionally include selected MLLMs equipped with SAM~3, UniPixel~\cite{liu2025unipixel}, Sa2VA~\cite{yuan2026sa2va}, VRT-RL~\cite{yuan2025vrt}, and TreeVGR~\cite{wang2026treevgr}. We further evaluate different backbones to examine framework adaptability.

\subsection{Evaluation Metrics and Protocols}\label{app:evaluation-protocols}

\emph{(i) Quality Retention (QR).} We use QR as the primary metric for comparing tool-selection quality across perceptual tasks on a common, dimensionless scale. Let $\mathcal{U}_{\ell}$ be the complete ten-tool candidate pool for task $\ell$, $N_{\ell}$ the number of evaluated images, and $\hat{t}_n$ the tool selected for image $n$. If $q_{n,t}^{\ell}\in[0,1]$ denotes the observed per-image evaluation quality of tool $u_t$, then
\begin{equation}
\label{eq:app-quality-retention}
\begin{aligned}
q_n^{\ell,*}&=\max_{u_t\in\mathcal{U}_{\ell}}q_{n,t}^{\ell},\\
\operatorname{QR}_{\ell}
&=100\times\frac{\sum_{n=1}^{N_{\ell}}q_{n,\hat{t}_n}^{\ell}}
{\sum_{n=1}^{N_{\ell}}q_n^{\ell,*}}.
\end{aligned}
\end{equation}
QR is reported as a percentage, with larger values indicating that the selected tools retain more of the per-image oracle quality available in the complete Toolset. A QR of $100\%$ matches the oracle's total quality. The per-image quality is the AP$_{50}$ proxy for detection, text-aware F1 for OCR, matched-object IoU for segmentation, and $\delta_1$ accuracy for depth estimation. \textcolor{.}{The per-image AP50 proxy is used as the primary detection quality measure for scorer supervision and QR evaluation, and is distinct from dataset-level AP50, which aggregates detections across the dataset.}

Within each task, Overall QR pools all evaluated images across datasets in both sums of Eq.~\eqref{eq:app-quality-retention}; it is not an arithmetic mean of dataset QR values or per-image quality ratios. All compared methods share the same evaluated images and ten-tool oracle denominator. \textcolor{.}{In Fig.~\ref{fig:intro-motivation}(b), the selector must infer the required Toolset. Choosing a tool outside the correct Toolset gives $q_{n,\hat{t}_n}^{\ell}=0$. We report the mean across the four tasks,}
\begin{equation}
\label{eq:app-overall-quality-retention}
\operatorname{Overall\ QR}=\frac{1}{4}\sum_{\ell=1}^{4}\operatorname{QR}_{\ell}.
\end{equation}
At every expansion stage, each task's denominator remains fixed to the per-image optimum within its complete ten-tool pool, even when selection is restricted to a smaller candidate subset.

\emph{(ii) Overall system performance.} \textcolor{.}{We report category-level and overall results.} For VISTAQA, we report text-answer accuracy $\mathcal{T}$, mask quality $\mathcal{M}$, and the joint GROVE score.

\begingroup
\color{.}
VRT-Bench's original Answer mIoU~\cite{yuan2025vrt} averages mask IoU over reference instances, assigning zero to each unmatched reference. Extra predictions incur no direct penalty. If the matched IoUs stay the same, submitting every candidate mask scores just as well as selecting only the correct instances. To evaluate both instance selection and mask overlap, we adapt Panoptic Quality~\cite{kirillov2019panoptic} to the final answer masks and denote the result by $\mathrm{PQ}^{*}$.

Following VRT-Bench, we first match predicted masks $p$ to reference masks $g$ one-to-one within each question to maximize total IoU. We then count only pairs with $\operatorname{IoU}(p,g)>0.5$ as true positives ($\mathrm{TP}$). Each prediction outside these pairs counts as a false positive ($\mathrm{FP}$), and each reference outside them counts as a false negative ($\mathrm{FN}$). For each category and for the full benchmark, we pool these sets across questions before computing
\begin{equation}
\label{eq:app-vrt-pq}
\mathrm{PQ}^{*} =
\frac{\sum_{(p,g)\in\mathrm{TP}}\operatorname{IoU}(p,g)}
{|\mathrm{TP}|+\tfrac{1}{2}|\mathrm{FP}|+\tfrac{1}{2}|\mathrm{FN}|}.
\end{equation}
We report $\mathrm{PQ}^{*}$ as a percentage. Each question contributes once to the overall score, even if it belongs to several categories. \textcolor{.}{Unlike the tool-level segmentation quality defined in Eq.~(23), $\mathrm{PQ}^{*}$ evaluates the final visual evidence after candidate inspection and instance selection, thereby penalizing both missed targets and irrelevant masks retained in the final answer.}

To illustrate the penalty for overprediction, consider a single question with one target. Returning two copies of the exact target mask still gives an Answer mIoU of $1$. Under $\mathrm{PQ}^{*}$, one copy counts as a true positive and the other as a false positive, giving $1/(1+0.5)=2/3$.
\par
\endgroup

\emph{(iii) Native tool-selection metrics.} We also report dataset-level AP$_{50}$ for object detection, text-aware F1 for OCR, per-image matched-object IoU for image segmentation, and $\delta_1$ accuracy for depth estimation. Detection follows the unified AP$_{50}$ protocol used in this study, while OCR requires both bounding-box IoU and text similarity to be at least $0.5$. Cross-dataset native scores are weighted by the number of evaluated images. Dataset-wise Best is defined as the retrospectively selected best fixed tool for each dataset and serves as a dataset-level reference rather than a sample-wise oracle upper bound.

\emph{(iv) Experience-retrieval performance.} Proxy Hit@3 measures the alignment between retrieved historical execution chains and reference procedures. Historical chains are ranked by cosine similarity to each query's reference chain. A hit occurs when the top-three retrieved experiences include a candidate attaining the maximum reference similarity, with a tie tolerance of $10^{-6}$. This metric evaluates proxy procedure alignment and does not directly measure execution success or final-answer accuracy.

\subsection{Implementation Details}\label{app:implementation}

We use Qwen3.5-9B as the primary reasoning backbone and frozen Qwen3-VL-Embedding-8B~\cite{li2026qwen3vlembedding} for multimodal encoding. Each perceptual Toolset is equipped with an independently trained \pdtr Scorer. We set the number of task dimensions to $K=32$ and the temperature to $\tau=0.5$. \textcolor{.}{The PCA-reduced embedding dimension is set to $d_c=96$. Each PDTR Scorer is trained using AdamW with a fixed learning rate of $3\times10^{-4}$, a weight decay of $10^{-3}$, and a global gradient norm clipping threshold of $2.0$. Training consists of 1,000 parameter updates with a batch size of 512. At each update, 128 samples are drawn without replacement from each of the four datasets within the Toolset, and the resulting samples are combined and shuffled. During the first 200 updates, only the shared tool profile is optimized. During the remaining 800 updates, the shared tool profile and sample-conditioned residual are jointly optimized, retaining the optimizer state and the initial residual weights at the stage transition. The weights of the ranking loss and regret loss are set to $0.45$ and $0.30$, respectively.}
\textcolor{.}{For Eq.~\eqref{eq:performance_supervised_objective}, we set the selection temperature to $\tau_r=0.12$ and the smooth $L_1$ transition parameter to $\beta=0.1$. We set the ranking term to zero for samples with $\max_t v_{n,t}-\min_t v_{n,t}\leq 10^{-6}$.}

The \Planner generates at most five goals with up to three plan revisions. The \Worker performs up to ten tool actions per goal, including unsuccessful attempts, and retains only the two most recent execution steps. \caer retrieves up to three experiences for the \Planner and two for the \Worker. The retrieval similarity fusion weight is set to $\alpha=0.75$, and the ridge regularization coefficient is $\lambda_{\mathrm{ridge}}=0.1$.

All experiments use NVIDIA RTX 3090 GPUs. Tool models are loaded on demand and unloaded when necessary to accommodate GPU memory constraints.

\begin{table}[t]
\centering
\caption{\textcolor{.}{Offline \pdtr costs. Dim.\ covers task-dimension construction, \textcolor{.}{Cache sums execution and caching times across tools, and Total sums all stage times assuming serial execution.} In the Detection+FSCD row, Cache and Total show the added cost of LLMDet\textcolor{.}{~\cite{fu2025llmdet}} and FSCD, and Scorer reports retraining time.}}
\label{tab:pdtr_training_cost}
\color{.}
\setlength{\tabcolsep}{3pt}
\resizebox{\columnwidth}{!}{
\begin{tabular}{lcccccc}
\toprule
Toolset & Samples & Tools & Dim. & Cache & Scorer & Total \\
        &         &       & (h)  & (h)   & (s)    & (h)   \\
\midrule
Detection      & 3,000 & 10 & 8.3 & 1.2  & 23 & 9.5  \\
OCR            & 3,000 & 10 & 8.2 & 4.4  & 22 & 12.6 \\
Segmentation   & 3,000 & 10 & 8.7 & 13.2 & 25 & 21.9 \\
Depth          & 3,000 & 10 & 8.2 & 2.5  & 22 & 10.7 \\
\midrule
Detection+FSCD & +750  & +1 & --  & +1.3 & 25 & +1.3 \\
\bottomrule
\end{tabular}
}
\end{table}

\textcolor{.}{\textbf{Offline preparation and training costs.}
\textcolor{.}{Table~\ref{tab:pdtr_training_cost} reports the time we measured for each stage on the full training set.} Task-dimension generation and construction take 8.2--8.7 hours per Toolset, while tool execution and result caching \textcolor{.}{total 1.2, 4.4, 13.2, and 2.5 hours} for detection, OCR, segmentation, and depth estimation, respectively. In contrast, Scorer training takes only 22--25 seconds. The cached execution results can be reused for subsequent Scorer training without repeated tool execution. For the detection Toolset expansion, incorporating LLMDet and 750 additional FSCD samples \textcolor{.}{adds 1.3 hours} for tool execution and result caching. These results show that the main cost of PDTR lies in offline data preparation rather than Scorer optimization.}

\subsection{Toolset-Specific Execution-Quality Evaluators}
\label{app:toolset-evaluators}

For each annotated training sample $x_n$, we evaluate the output $\widehat{y}_{n,t}=u_t(x_n)$ of every candidate against the reference $y_n$. A fixed, task-specific evaluator assigns the primary execution-quality label
\begin{equation}
\label{eq:app-execution-quality}
v_{n,t}=\mathcal{Q}_{\ell}(\widehat{y}_{n,t},y_n)\in[0,1],
\end{equation}
where $\ell$ denotes the Toolset and larger values indicate better execution quality. These observed labels provide the supervision for the ranking and expected-regret objectives in Eq.~\eqref{eq:performance_supervised_objective}. Within each Toolset, all candidates use the same reference annotations, matching rules, and thresholds. Below, $J(A,B)=|A\cap B|/|A\cup B|$ denotes intersection over union (IoU) for boxes or binary masks.

\begingroup
\color{.}
\noindent \textbf{\emph{Object detection.}}
We use a per-image AP$_{50}$ proxy. For each ground-truth class $c$ in image $n$, we sort predictions by decreasing confidence, breaking ties by box coordinates. A prediction counts as a true positive if the reference box of class $c$ with the highest IoU is unmatched and the IoU is at least $0.50$.

Let $G_c$ and $L_c$ denote the numbers of reference boxes and predictions for class $c$, and let $T_j$ count true positives among the first $j$ predictions. We compute precision $P_j$ and recall $R_j$ at each rank and average interpolated AP~\cite{everingham2015retrospective} over the ground-truth classes $\mathcal{C}_n$ to obtain
\begin{equation}
\label{eq:app-detection-quality}
\begin{aligned}
P_j&=\frac{T_j}{j},\qquad R_j=\frac{T_j}{G_c},\qquad R_0=0,\\
\mathrm{AP}_{50}^{c}(n,t)
&=\sum_{j=1}^{L_c}(R_j-R_{j-1})\max_{j\leq k\leq L_c}P_k,\\
v_{n,t}^{\mathrm{det}}
&=\frac{1}{|\mathcal{C}_n|}\sum_{c\in\mathcal{C}_n}\mathrm{AP}_{50}^{c}(n,t).
\end{aligned}
\end{equation}
A class with no predictions contributes zero. An image with no reference boxes scores zero.
\par\endgroup

\noindent \textbf{\emph{OCR.}}
Each reference or predicted text instance consists of a bounding box and a transcription. A pair must satisfy both localization and recognition requirements. For transcriptions $a$ and $b$, we define
\begin{equation}
\label{eq:app-ocr-text-similarity}
\begin{aligned}
S_{\mathrm{char}}(a,b)
&=1-\frac{d_{\mathrm{Lev}}(C(a),C(b))}
{\max\{|C(a)|,|C(b)|\}},\\
S(a,b)&=\max\{S_{\mathrm{char}}(a,b),F_{\mathrm{tok}}(a,b)\},
\end{aligned}
\end{equation}
where $d_{\mathrm{Lev}}$ is the Levenshtein edit distance~\cite{levenshtein1966binary}, $C(\cdot)$ lowercases text and removes whitespace and punctuation, and $F_{\mathrm{tok}}$ is the F1 score of the normalized word multisets, counting repeated words. Word normalization lowercases text, replaces punctuation with spaces, and splits on whitespace. For each component, two empty normalized inputs give similarity one, and exactly one empty input gives zero.

Pairs satisfying $J\geq\theta_{\mathrm{box}}$ and $S\geq\theta_{\mathrm{text}}$ are sorted by decreasing IoU and greedily selected without reusing either instance. We set $\theta_{\mathrm{box}}=\theta_{\mathrm{text}}=0.5$. Writing $T=|\mathcal{M}_{n,t}^{\mathrm{ocr}}|$ for the number of accepted pairs, and $N_g$ and $N_p$ for the reference and prediction counts, the quality is
\begin{equation}
\label{eq:app-ocr-quality}
\begin{aligned}
P&=\frac{T}{\max(N_p,1)},\qquad
R=\frac{T}{\max(N_g,1)},\\
v_{n,t}^{\mathrm{ocr}}&=\frac{2PR}{P+R+\epsilon_F},
\qquad \epsilon_F=10^{-9}.
\end{aligned}
\end{equation}
The same numerical stabilizer is used for token F1. If both instance sets are empty, the score is defined as one; if only one is empty, it is zero. Thus, this text-aware F1 penalizes missed and spurious text instances while allowing partial transcription agreement under the stated similarity rule. Box IoU denominators in both detection and OCR use a stabilizer of $10^{-6}$.

\noindent \textbf{\emph{Image segmentation.}}
We evaluate class-labeled object masks using a thresholded object-mIoU score. Masks are binarized at pixel value $127$, and predictions with a different spatial resolution are resized to the reference resolution using nearest-neighbor interpolation. In the canonical prediction order, each predicted mask is greedily assigned to the highest-IoU unmatched reference mask with the same normalized class label. A match is accepted only if its IoU is at least $\theta_{\mathrm{seg}}=0.5$. For the resulting one-to-one matching $\mathcal{M}_{n,t}^{\mathrm{seg}}$,
\begin{equation}
\label{eq:app-segmentation-quality}
v_{n,t}^{\mathrm{seg}}
=\frac{1}{|\mathcal{G}_n|}
\sum_{(i,j)\in\mathcal{M}_{n,t}^{\mathrm{seg}}}
J(G_i,\widehat{G}_j),
\end{equation}
where $\mathcal{G}_n$ contains the valid reference masks. Unmatched reference masks contribute zero, including masks whose best overlap falls below the matching threshold. Unmatched predictions receive no additional direct penalty in this primary score.
\textcolor{.}{This is because segmentation tools provide candidate masks rather than final task answers. The score therefore emphasizes the coverage and localization quality of reference instances. During agentic execution, the Worker can inspect candidate masks through auxiliary tools such as mask querying and select task-relevant instances for subsequent reasoning and evidence generation.} This object-level average differs from class-averaged semantic-segmentation mIoU; it measures the quality of the object masks returned through our common tool interface. If no valid reference mask or no accepted match is available, the score is zero.

\noindent \textbf{\emph{Depth estimation.}}
We use per-image threshold accuracy $\delta_1$~\cite{eigen2014depth} after a common depth-orientation and affine-alignment procedure, allowing relative-depth and metric-depth candidates to be compared. The predicted map is first resized bilinearly to the reference resolution. Finite pixel pairs are retained when their reference depth $d_p$ satisfies $\epsilon_V<d_p\leq c$, with
\begin{equation}
\label{eq:app-depth-validity}
\begin{aligned}
c&=\min\{Q_{0.995}(\boldsymbol d_{+}),
100\operatorname{median}(\boldsymbol d_{+})\},\\
\epsilon_V&=\max\{10^{-9},10^{-4}c\},
\end{aligned}
\end{equation}
where $\boldsymbol d_{+}$ contains the positive reference values at finite pixel pairs. This removes invalid near-zero values and extreme sentinel depths. Let $\mathcal{V}_{n,t}$ denote the resulting valid pixels. To accommodate disparity-like outputs, the evaluator tests $h(\widehat d)=1/\max(\widehat d,10^{-6})$ when the rank correlation with the reference is below $-0.1$, and accepts this inversion only if the correlation improves by more than $0.05$; otherwise, $h$ is the identity. This orientation test uses at most $50{,}000$ deterministically sampled valid pixels, with the number of valid pixels as its sampling seed.

We then fit the affine parameters on the valid pixels and compute the aligned quality:
\begin{equation}
\label{eq:app-depth-quality}
\begin{aligned}
(a^*,b^*)&=\arg\min_{a,b}\sum_{p\in\mathcal{V}_{n,t}}
\bigl(a\,h(\widehat d_p)+b-d_p\bigr)^2,\\
\widetilde d_p&=\max\{a^*h(\widehat d_p)+b^*,10^{-6}\},\\
v_{n,t}^{\mathrm{depth}}
&=\frac{1}{|\mathcal{V}_{n,t}|}
\sum_{p\in\mathcal{V}_{n,t}}
\mathbf{1}\!\left[
\max\!\left(\frac{\widetilde d_p}{d_p'},
\frac{d_p'}{\widetilde d_p}\right)<1.25
\right],
\end{aligned}
\end{equation}
where $d_p'=\max(d_p,10^{-6})$. A nonpositive affine scale triggers median-scale alignment, with $b^*=0$ and $a^*=\operatorname{median}(|\boldsymbol d|)/\operatorname{median}(|h(\widehat{\boldsymbol d})|)$ on valid pixels; the fallback scale is one if its denominator is below $10^{-9}$ or the ratio is invalid. The valid mask is refreshed after inversion and alignment. Fewer than $32$ valid pixels or a degenerate prediction with standard deviation below $10^{-6}$ yields zero quality. The final $\delta_1$ is computed over all valid pixels, without subsampling. This score evaluates accuracy after reference-based alignment rather than unaligned absolute-depth calibration.

\section{Detailed Baselines and Multimodal \Embedder}\label{app:baseline-details}

\subsection{Baseline Methods}\label{app:baseline-methods}

The following baselines use their cited methods and the evaluation interfaces described in Sec.~\ref{sec:setup}. Unless stated otherwise, direct models answer without agentic tool execution; the agent-framework comparison holds the Qwen3.5-9B backbone and candidate tool library fixed.

\noindent\emph{Direct visual answering.}
\par\smallskip\noindent \textbf{Qwen2-VL}~\cite{wang2024qwen2vl} is a vision--language model designed for visual understanding across image resolutions. We use its directly prompted answer as a model-only baseline and also test \sysname with its 7B variant as the reasoning backbone.
\par\smallskip\noindent \textbf{InternVL3}~\cite{zhu2025internvl3} is a multimodal model family trained for broad visual and language tasks. Its direct answer supplies a second open-model baseline, while the 9B variant is also used for backbone transfer.
\par\smallskip\noindent \textbf{LLaVA-OV (LLaVA-OneVision)}~\cite{li2024llavaonevision} unifies image and video understanding within a vision--language model. It is evaluated here through direct image-question answering, without access to the \sysname tool library.
\par\smallskip\noindent \textbf{SliME}~\cite{zhang2024slime} targets high-resolution multimodal understanding. Its directly prompted results provide a comparison for questions requiring fine visual detail.
\par\smallskip\noindent \textbf{Qwen3.5}~\cite{qwen2026qwen35} provides the 9B reasoning backbone used in the principal framework comparison. Direct Qwen3.5 inference isolates the backbone's own visual answering from the gains attributable to \sysname's tool and experience mechanisms.

\noindent\emph{Tool-augmented agents.}
\par\smallskip\noindent \textbf{OctoTools}~\cite{lu2026octotools} organizes extensible tools for complex multi-step reasoning. We compare its agent execution under the common backbone and candidate library, using framework-specific tool adapters.

\begin{table*}[t]
\centering
\caption{\textcolor{.}{OctoTools with Toolset Optimization. For each benchmark, we selected a tool subset using 100 samples disjoint from the evaluation set and kept it fixed throughout testing.}}
\label{tab:octotools_optimized_toolsets}
\color{.}
\setlength{\tabcolsep}{5pt}
\renewcommand{\arraystretch}{1.2}
\begin{tabular}{
    l
    l
    p{0.74\textwidth}
}
\toprule
\textbf{Benchmark} & \textbf{Tool type} & \textbf{Retained tools} \\
\midrule
\multirow{2}{*}{CV-Bench}
& Auxiliary
& Region-depth estimation, Spatial querying, Instance counting,
Image captioning, Python calculation, Box-region processing,
Image cropping, Mask querying \\
& Perception
& Metric3D v2, Grounding DINO, SharpDepth,
YOLO-World v2, OWLv2, SAM 3, UniDepthV2 \\
\midrule
\multirow{2}{*}{OCRBench v2}
& Auxiliary
& OCR extraction, Python calculation, Chart-to-table conversion,
Text localization, Image captioning, Text rectification,
Text detection, Image cropping \\
& Perception
& YOLO26, DeepSolo, ABCNet, MMOCR,
PaddleOCR-v5, docTR, EasyOCR, SAM 3 \\
\midrule
\multirow{2}{*}{VRT-Bench}
& Auxiliary
& Mask querying, Image captioning, Mask cutout,
Spatial querying, Text rectification, OCR extraction \\
& Perception
& SAM 3, MMOCR, Grounding DINO, PaddleOCR-v5 \\
\bottomrule
\end{tabular}
\end{table*}

\par\smallskip\noindent
\textcolor{.}{\textbf{OctoTools with Toolset Optimization}~\cite{lu2026octotools}.
To examine the effectiveness of benchmark-level tool library optimization, we reimplement the Toolset Optimization strategy of OctoTools. Starting from the complete library of 59 tools, we use 100 additional samples per benchmark, disjoint from the final evaluation samples, to identify and retain tools that contribute to successful task execution. The resulting benchmark-specific subsets are presented in Table~\ref{tab:octotools_optimized_toolsets}, with 15, 16, and 10 tools retained for CV-Bench, OCRBench~v2, and VRT-Bench, respectively. Both auxiliary and perceptual tools are considered during optimization. Once constructed, each optimized tool subset remains fixed throughout evaluation on the corresponding benchmark, rather than being dynamically adapted to individual samples.}

\par\smallskip\noindent \textbf{ToolScope}~\cite{deng2026toolscope} plans and executes vision-guided tool calls over longer horizons. The same backbone and tool resources are provided so that the comparison focuses on coordination and selection behavior.

\noindent\emph{Pixel-level evidence baselines.}
\par\smallskip\noindent \textbf{MLLM + SAM 3}~\cite{carion2026sam3} combines a direct model answer with a promptable mask generator. This setting tests whether adding segmentation access to a model is sufficient for grounded answering without \sysname's execution loop.
\par\smallskip\noindent \textbf{UniPixel}~\cite{liu2025unipixel} connects object referring with pixel-level segmentation in a unified model. Its output supplies a specialized grounded-reasoning comparison on tasks requiring evidence masks.
\par\smallskip\noindent \textbf{Sa2VA}~\cite{yuan2026sa2va} combines a multimodal language model with SAM2 for dense grounded understanding. It provides an alternative architecture for linking visual answers to image regions.
\par\smallskip\noindent \textbf{VRT-RL}~\cite{yuan2025vrt} is the reinforcement-learning baseline accompanying the Visual Reasoning Tracer benchmark. We use its reported reasoning-trace setting to compare final answers and intermediate visual grounding.
\par\smallskip\noindent \textbf{TreeVGR}~\cite{wang2026treevgr} structures visual grounded reasoning around traceable evidence. It is included as a task-specific comparison for evidence-aware answer generation.
\par\smallskip\noindent \textbf{Qwen3-VL-4B-I + SAM 3}~\cite{bai2025qwen3vl,carion2026sam3} pairs an instruction-tuned 4B multimodal model with promptable mask generation. It tests pixel-level grounding with a relatively small direct-answer backbone.
\par\smallskip\noindent \textbf{Qwen3-VL-32B-I + SAM 3}~\cite{bai2025qwen3vl,carion2026sam3} uses the larger instruction-tuned Qwen3-VL variant with the same mask generator. It probes whether increased backbone capacity improves answer and evidence quality under this direct pairing.
\par\smallskip\noindent \textbf{Gemini 3 \textcolor{.}{Flash}}~\cite{google2025gemini3} is evaluated as an external multimodal reasoning baseline. In mask-based comparisons, its answer is paired with SAM 3 under the stated evaluation protocol.
\par\smallskip\noindent \textbf{GPT-5.4}~\cite{openai2026gpt54} is an external multimodal model used for direct visual answering. Its SAM 3 pairing provides a corresponding pixel-level grounding baseline.
\par\smallskip\noindent \textbf{GPT-5.4 Thinking}~\cite{openai2026gpt54thinking} is the reasoning-enabled external model variant denoted GPT-5.4-T in the result tables. We report its direct-answer and SAM 3-assisted results separately where both are available.

\noindent\textcolor{.}{\emph{Alternative routing baselines.}}

{\color{.}
We further implement three alternative routing baselines using the same 4096-dimensional embeddings from the frozen Qwen3-VL-Embedding-8B, training samples, test images, and cached execution-quality labels as PDTR.

\emph{\textbf{kNN}.}
We use $k=5$ nearest neighbors based on cosine similarity.
Both query and training embeddings are independently L2-normalized,
and cosine similarities are computed in float64 precision.
For each candidate tool, its cached execution quality is averaged
equally across the five neighbors, and the tool with the highest
mean quality is selected.
Similarity ties are resolved by the fixed training-sample order,
and ties between tool means are resolved by the fixed tool-column order.

\emph{\textbf{MLP}.}
The network architecture is
$4096\rightarrow9\rightarrow64\rightarrow32\rightarrow21\rightarrow10$,
with ReLU activations in all four hidden layers,
resulting in 40,506 trainable parameters\textcolor{.}{, close to the 37,290 in each \pdtr scorer during joint training}.
It takes the same embeddings as input and is trained as a
ten-class classifier using cross-entropy with soft targets
that distribute probability uniformly among all tools
tied for the highest cached execution quality.
We use Adam with a learning rate of $10^{-3}$,
a batch size of 64, 100 epochs, and weight decay of $10^{-5}$.

\emph{\textbf{RouteLLM-MF}.}
The input embedding is first projected into a $d$-dimensional
space using a bias-free linear layer.
The projected representation is then element-wise multiplied
by each tool's learnable L2-normalized embedding, and a shared
bias-free linear layer produces the tool scores:
\begin{equation*}
\begin{aligned}
\mathbf{z}_n &= W_{\mathrm{proj}}\mathbf{e}_n,\\
s_{n,t} &= \mathbf{w}^{\top}
(\mathbf{z}_n\odot\bar{\mathbf{v}}_t).
\end{aligned}
\end{equation*}
where $\mathbf{e}_n$ is the input embedding,
$\bar{\mathbf{v}}_t$ is the normalized embedding of tool $t$,
and $W_{\mathrm{proj}}$ and $\mathbf{w}$ are bias-free
linear mappings.
For each training image, we enumerate all 45 pairs among
the ten candidate tools and determine the winner and loser
from their cached execution qualities.
Pairs with exactly tied qualities are discarded.
The remaining pairs are equally weighted in the pairwise
ranking objective:
\begin{equation*}
\mathcal{L}_{\mathrm{pair}}
=
\frac{1}{|\mathcal{P}|}
\sum_{(n,i,j)\in\mathcal{P}}
\operatorname{softplus}
(s_{n,j}-s_{n,i}),
\end{equation*}
where $i$ and $j$ denote the winner and loser, respectively.
We set $d=64$ and train the model using Adam with a learning
rate of $10^{-3}$, a batch size of 1,024 pairs, 100 epochs,
and weight decay of $10^{-5}$.
}

\subsection{Multimodal \Embedder}

Qwen3-VL-Embedding-8B~\cite{li2026qwen3vlembedding} maps text and image--text inputs into a common representation space for multimodal retrieval. \sysname uses its frozen features to encode task attributes, current image--question pairs, historical experiences, and execution procedures. The embedder supplies features to the tool-selection and experience-retrieval modules; it is not a standalone answer generator or a trainable component of the scorer experiments.

\section{Perception and Auxiliary Tools}
\label{app:tools}

\begingroup
\ifmarked
  \colorlet{ToolInk}{.}%
  \color{.}%
\else
  \colorlet{ToolInk}{.}%
\fi
\colorlet{ToolText}{.}
\setlength{\parindent}{0pt}
\setlength{\parskip}{0pt}
\raggedbottom
\ExplSyntaxOn
\cs_new_protected:Npn \rc_field:n #1
  {
    \group_begin:
    \tl_set:Nn \l_tmpa_tl {#1}
    \tl_replace_all:Nnn \l_tmpa_tl {,} {,\allowbreak}
    \tl_replace_all:Nnn \l_tmpa_tl {><} {>\allowbreak <}
    \tl_replace_all:Nnn \l_tmpa_tl {=} {=\allowbreak}
    \tl_replace_all:Nnn \l_tmpa_tl {:} {:\allowbreak}
    \tl_use:N \l_tmpa_tl
    \group_end:
  }
\cs_new_eq:NN \ToolBreak \rc_field:n
\ExplSyntaxOff
\newcommand{\ToolField}[1]{{\fontfamily{zi4}\fontsize{8.6}{10.2}\selectfont\ToolBreak{#1}}}
\newtcolorbox{ToolsetPrompt}[1]{
  enhanced,unbreakable,boxrule=0pt,arc=1mm,boxsep=0pt,
  borderline west={1.4pt}{0pt}{ToolInk!70},
  left=6pt,right=5pt,top=4pt,bottom=4pt,
  before skip=4pt,after skip=2pt,
  colback=ToolInk!4,colframe=ToolInk!4,coltext=ToolText,
  fontupper=\sffamily\fontsize{9}{10.8}\selectfont,
  before upper={\raggedright\textbf{Toolset prompt}\hfill\ToolField{#1}\par}}
\newcommand{\ToolLine}[2]{\par\textbf{#1}\enspace #2}
\newenvironment{ToolEntry}[1]{%
  \par\addvspace{9.5pt}%
  \noindent\begin{minipage}[t]{\linewidth}%
  \raggedright\sffamily\fontsize{8.8}{10.55}\selectfont
  \setlength{\parskip}{0pt}%
  {\color{ToolInk!35}\hrule height .5pt}\vspace{6pt}%
  {\fontsize{10.1}{11.8}\selectfont\bfseries #1}\par
}{\end{minipage}\par}
\newcommand{\ToolRow}[2]{%
  \par\begingroup\setlength{\leftskip}{54pt}%
  \noindent\makebox[0pt][r]{\makebox[54pt][l]{#1}}#2\par\endgroup}
\newcommand{\ToolDescription}[1]{\par\vspace{3pt}%
  \ToolRow{\textbf{Description}}{\ToolBreak{#1}}}
\newcommand{\ToolInput}[1]{\par\vspace{3pt}%
  \ToolRow{\textbf{Input}}{#1}}
\newcommand{\ToolValue}[3]{%
  \textbf{\ToolField{#1}} \textit{(#2)}\enspace\ToolBreak{#3}}
\newcommand{\NextValue}{\par\vspace{1.4pt}\noindent}
\newcommand{\ToolExample}[2][Example]{\par\vspace{1.7pt}%
  \ToolRow{\hspace*{5pt}\textit{#1}}{\ToolField{#2}}}
\newcommand{\ToolOutput}[2]{\par\vspace{3pt}%
  \ToolRow{\textbf{Output}}{\ToolBreak{#1}}\ToolExample{#2}}

\newcommand{\ToolExamples}{\par\vspace{2pt}\textit{Input examples}\par}
\newcommand{\ToolAlternatives}{\par\vspace{2pt}\textit{Alternative filters for the same input}\par}
\newcommand{\ExampleBreak}{\par\noindent}

\subsection{Object Detection Tools}
\label{app:detection-tools}
\nopagebreak[4]
\begin{ToolsetPrompt}{detection}
\textcolor{.}{Locate objects with bounding boxes in images, including natural scenes, distant cityscapes, aerial and underwater views, and road traffic in low light or adverse weather.}
\ToolLine{Worker input}{\ToolField{image, texts}. Separate target names with commas and preserve known qualifiers.}
\ToolLine{Output}{Return XML records with labels, instance counts, pixel boxes and areas. Keep native detector labels.}
\end{ToolsetPrompt}

\begin{ToolEntry}{OWLv2~\cite{minderer2023owlv2}}
  \ToolDescription{\textcolor{.}{Use OWLv2 to find people, vehicles, animals and everyday objects in photographs from a list of category names.}}
  \ToolInput{%
    \ToolValue{image}{string}{Source image path.}%
    \NextValue \ToolValue{texts}{string}{Target object nouns, \textcolor{.}{separated by periods.}}}
  \ToolExample{image = "./\textcolor{.}{photo\_01}.jpg"%
    \ExampleBreak texts = "\textcolor{.}{\{object\_a\}}. \textcolor{.}{\{object\_b\}}."}
  \ToolOutput{XML labels, counts, pixel boxes and areas.}{<label>\textcolor{.}{\{object\_a\}}</label><num>1</num>%
    \ExampleBreak <box>[407,339,425,366]</box><area>486</area>}
\end{ToolEntry}

\begin{ToolEntry}{Grounding DINO~\cite{liu2024groundingdino}}
  \ToolDescription{\textcolor{.}{Locate objects with Grounding DINO by matching phrases about their color, shape or other visible markings.}}
  \ToolInput{%
    \ToolValue{image}{string}{Source image path.}%
    \NextValue \ToolValue{texts}{string}{Exact lowercase target phrases from the step, including distinguishing attributes such as color; separate categories with periods and end with a period. For separate instance boxes, use a singular category such as person; use a plural phrase only when a group is the target. Never reduce a phrase to its head noun.}}
  \ToolExample{image = "./\textcolor{.}{detail\_01}.jpg"%
    \ExampleBreak texts = "\textcolor{.}{\{object\_a\}}. \textcolor{.}{\{object\_b\}}."}
  \ToolOutput{XML labels, counts, pixel boxes and areas.}{<label>\textcolor{.}{\{object\_a\}}</label><num>1</num>%
    \ExampleBreak <box>[407,339,425,366]</box><area>486</area>}
\end{ToolEntry}

\begin{ToolEntry}{YOLO-World v2~\cite{cheng2024yoloworld}}
  \ToolDescription{\textcolor{.}{Use YOLO-World v2 to detect objects using an open vocabulary of category names for everyday items, vehicles or marine animals.}}
  \ToolInput{%
    \ToolValue{image}{string}{Source image path.}%
    \NextValue \ToolValue{texts}{string}{Comma-separated target labels.}}
  \ToolExample{image = "./\textcolor{.}{survey\_01}.jpg"%
    \ExampleBreak texts = "\textcolor{.}{\{object\_a\}},\textcolor{.}{\{object\_b\}}"}
  \ToolOutput{XML labels, counts, pixel boxes and areas.}{<label>\textcolor{.}{\{object\_a\}}</label><num>1</num>%
    \ExampleBreak <box>[407,339,425,366]</box><area>486</area>}
\end{ToolEntry}

\begin{ToolEntry}{PointOBB-v2~\cite{ren2025pointobbv2}}
  \ToolDescription{\textcolor{.}{Detect oriented objects with PointOBB-v2 in aerial images of roads, ports and sports grounds, including vehicles and ships.}}
  \ToolInput{%
    \ToolValue{image}{string}{Source image path.}%
    \NextValue \ToolValue{native\_classes}{array, optional}{Exact label filter for direct calls.}}
  \ToolExample{image = "./test.jpg"%
    \ExampleBreak native\_classes = ["\textcolor{.}{\{object\_a\}}"]}
  \ToolOutput{XML labels, counts, pixel boxes and areas.}{<label>\textcolor{.}{\{object\_a\}}</label><num>1</num>%
    \ExampleBreak <box>[407,339,425,366]</box><area>486</area>}
\end{ToolEntry}

\begin{ToolEntry}{LSKNet~\cite{li2023lsknet}}
  \ToolDescription{\textcolor{.}{Use LSKNet to detect supported objects in elevated views by combining visual context at different scales.}}
  \ToolInput{%
    \ToolValue{image}{string}{Source image path.}%
    \NextValue \ToolValue{native\_classes}{array, optional}{Optional exact native classes to retain; omit for all supported classes.}}
  \ToolExample{image = "./test.jpg"%
    \ExampleBreak native\_classes = ["\textcolor{.}{\{object\_a\}}"]}
  \ToolOutput{XML labels, counts, pixel boxes and areas.}{<label>\textcolor{.}{\{object\_a\}}</label><num>1</num>%
    \ExampleBreak <box>[407,339,425,366]</box><area>486</area>}
\end{ToolEntry}

\begin{ToolEntry}{PG-DRFNet~\cite{wang2025pgdrfnet}}
  \ToolDescription{\textcolor{.}{Use PG-DRFNet to detect small objects in distant views of built-up areas by adjusting the receptive field across the image.}}
  \ToolInput{%
    \ToolValue{image}{string}{Source image path.}%
    \NextValue \ToolValue{native\_classes}{array, optional}{Optional exact native classes to retain; omit for all supported classes.}}
  \ToolExample{image = "./test.jpg"%
    \ExampleBreak native\_classes = ["\textcolor{.}{\{object\_a\}}"]}
  \ToolOutput{XML labels, counts, pixel boxes and areas.}{<label>\textcolor{.}{\{object\_a\}}</label><num>1</num>%
    \ExampleBreak <box>[407,339,425,366]</box><area>486</area>}
\end{ToolEntry}

\begin{ToolEntry}{SU-YOLO~\cite{li2025suyolo}}
  \ToolDescription{\textcolor{.}{Use SU-YOLO to locate supported targets during marine inspections with a spiking detector for resource-constrained devices.}}
  \ToolInput{%
    \ToolValue{image}{string}{Source image path.}%
    \NextValue \ToolValue{native\_classes}{array, optional}{Exact label filter for direct calls.}}
  \ToolExample{image = "./\textcolor{.}{inspection\_01}.jpg"%
    \ExampleBreak native\_classes = ["\textcolor{.}{\{object\_a\}}","\textcolor{.}{\{object\_b\}}"]}
  \ToolOutput{XML labels, counts, pixel boxes and areas.}{<label>\textcolor{.}{\{object\_a\}}</label><num>1</num>%
    \ExampleBreak <box>[407,339,425,366]</box><area>486</area>}
\end{ToolEntry}

\begin{ToolEntry}{MASFNet~\cite{liu2025masfnet}}
  \ToolDescription{\textcolor{.}{Use MASFNet to locate cars, buses and people in road traffic images using weights for different weather and lighting conditions.}}
  \ToolInput{%
    \ToolValue{image}{string}{Source image path.}%
    \NextValue \ToolValue{native\_classes}{array, optional}{Exact label filter for direct calls.}%
    \NextValue \ToolValue{scenario}{string, optional, default fog}{Weight variant: fog, dark, rain or snow.}}
  \ToolExample{image = "./\textcolor{.}{street\_01}.jpg"%
    \ExampleBreak native\_classes = ["\textcolor{.}{\{object\_a\}}","\textcolor{.}{\{object\_b\}}"]%
    \ExampleBreak scenario = "fog"}
  \ToolOutput{XML labels, counts, pixel boxes and areas.}{<label>\textcolor{.}{\{object\_a\}}</label><num>1</num>%
    \ExampleBreak <box>[407,339,425,366]</box><area>486</area>}
\end{ToolEntry}

\begin{ToolEntry}{SPIR-DFM~\cite{chen2025spirdfm}}
  \ToolDescription{\textcolor{.}{Use SPIR-DFM to detect objects in a fixed vocabulary across marine survey sites with changing visual conditions.}}
  \ToolInput{%
    \ToolValue{image}{string}{Source image path.}%
    \NextValue \ToolValue{native\_classes}{array, optional}{Exact label filter for direct calls.}}
  \ToolExample{image = "./\textcolor{.}{survey\_01}.jpg"%
    \ExampleBreak native\_classes = ["\textcolor{.}{\{object\_a\}}","\textcolor{.}{\{object\_b\}}"]}
  \ToolOutput{XML labels, counts, pixel boxes and areas.}{<label>\textcolor{.}{\{object\_a\}}</label><num>1</num>%
    \ExampleBreak <box>[407,339,425,366]</box><area>486</area>}
\end{ToolEntry}

\begin{ToolEntry}{YOLA~\cite{hong2024yola}}
  \ToolDescription{\textcolor{.}{Detect supported objects with YOLA in dim street photographs where uneven lighting obscures details.}}
  \ToolInput{%
    \ToolValue{image}{string}{Source image path.}%
    \NextValue \ToolValue{native\_classes}{array, optional}{Exact label filter for direct calls.}}
  \ToolExample{image = "./\textcolor{.}{street\_01}.jpg"%
    \ExampleBreak native\_classes = ["\textcolor{.}{\{object\_a\}}","\textcolor{.}{\{object\_b\}}"]}
  \ToolOutput{XML labels, counts, pixel boxes and areas.}{<label>\textcolor{.}{\{object\_a\}}</label><num>1</num>%
    \ExampleBreak <box>[407,339,425,366]</box><area>486</area>}
\end{ToolEntry}

\begin{ToolEntry}{LLMDet\textcolor{.}{~\cite{fu2025llmdet}}~(Table~\ref{tab:toolset_adaptability})}
  \ToolDescription{Detect objects in an RGB image from the supplied category phrases.}
  \ToolInput{%
    \ToolValue{id}{string}{Request identifier, shown by file name.}%
    \NextValue \ToolValue{image}{string}{RGB image path.}%
    \NextValue \ToolValue{categories}{array}{Target phrases paired with their output labels. The detector joins lowercase phrases with periods.}}
  \ToolExample{id = "val\_1075\_45.jpg"%
    \ExampleBreak image = "val\_1075\_45.jpg"%
    \ExampleBreak categories = [\{"phrase":"banana","label":"banana"\}]}
  \ToolOutput{Up to 300 detections per image, sorted by score. Each JSON record gives the category, pixel box and score.}{\{"category":"banana","box":[175.8,202.24,339.11,268.89],"score":0.4068\}}
\end{ToolEntry}

\subsection{OCR Tools}
\label{app:ocr-tools}
\nopagebreak[4]
\begin{ToolsetPrompt}{ocr}
\textcolor{.}{Locate and read text in images, including rotated or curved scene text, dense or multi-column layouts, and multilingual documents with printed, handwritten or typewritten text.}
\ToolLine{Worker input}{\ToolField{image}. Supply an upright image, a list of images or a batch of rectified text regions.}
\ToolLine{Output}{Return an indexed OCR file with text and pixel boxes. Keep quadrilaterals and scores when available. An empty string marks a detected region with no transcription.}
\end{ToolsetPrompt}

\begin{ToolEntry}{EasyOCR~\cite{jaidedai_easyocr}}
  \ToolDescription{Recognize Chinese and English scene text with EasyOCR.}
  \ToolInput{%
    \ToolValue{image}{string/array}{Upright image path(s) or a corrected image-batch artifact file; batch paths are expanded automatically. Correct tilted/distorted target regions before recognition. OCR discovers text regions and returns their measured boxes.}}
  \ToolExample{image = ["./first.jpg","./second.jpg"]}
  \ToolOutput{OCR file with indexed text and pixel boxes.}{<text>RESERVE</text><box>[10,50,120,70]</box>}
\end{ToolEntry}

\begin{ToolEntry}{Surya~\cite{datalab_surya}}
  \ToolDescription{Recognize text in dense or multi-column documents.}
  \ToolInput{%
    \ToolValue{image}{string/array}{Upright image path(s) or a corrected image-batch artifact file; batch paths are expanded automatically. Correct tilted/distorted target regions before recognition. OCR discovers text regions and returns their measured boxes.}}
  \ToolExample{image = ["./first.jpg","./second.jpg"]}
  \ToolOutput{OCR file with indexed text and pixel boxes.}{<text>RESERVE</text><box>[10,50,120,70]</box>}
\end{ToolEntry}

\begin{ToolEntry}{PaddleOCR-v5~\cite{cui2026ppocrv5}}
  \ToolDescription{Recognize Chinese and English text with PP-OCRv5.}
  \ToolInput{%
    \ToolValue{image}{string/array}{Upright image path(s) or a corrected image-batch artifact file; batch paths are expanded automatically. Correct tilted/distorted target regions before recognition. OCR discovers text regions and returns their measured boxes.}}
  \ToolExample{image = ["./first.jpg","./second.jpg"]}
  \ToolOutput{OCR file with indexed text and pixel boxes.}{<text>RESERVE</text><box>[10,50,120,70]</box>}
\end{ToolEntry}

\begin{ToolEntry}{Tesseract~\cite{smith2007tesseract}}
  \ToolDescription{Recognize clean printed English text with Tesseract.}
  \ToolInput{%
    \ToolValue{image}{string/array}{Upright image path(s) or a corrected image-batch artifact file; batch paths are expanded automatically. Correct tilted/distorted target regions before recognition. OCR discovers text regions and returns their measured boxes.}}
  \ToolExample{image = ["./first.jpg","./second.jpg"]}
  \ToolOutput{OCR file with indexed text and pixel boxes.}{<text>RESERVE</text><box>[10,50,120,70]</box>}
\end{ToolEntry}

\begin{ToolEntry}{Kraken~\cite{kiessling_kraken}}
  \ToolDescription{\textcolor{.}{Recognize text in multilingual handwritten, printed, and typewritten documents using Kraken with McCATMuS~\textcolor{.}{\cite{chague2024mccatmus}}.}}
  \ToolInput{%
    \ToolValue{image}{string/array}{Upright image path(s) or a corrected image-batch artifact file; batch paths are expanded automatically. Correct tilted/distorted target regions before recognition. OCR discovers text regions and returns their measured boxes.}}
  \ToolExample{image = ["./first.jpg","./second.jpg"]}
  \ToolOutput{OCR file with indexed text and pixel boxes.}{<text>RESERVE</text><box>[10,50,120,70]</box>}
\end{ToolEntry}

\begin{ToolEntry}{docTR (DBNet + CRNN)~\cite{mindee_doctr}}
  \ToolDescription{Recognize document text with docTR.}
  \ToolInput{%
    \ToolValue{image}{string/array}{Upright image path(s) or a corrected image-batch artifact file; batch paths are expanded automatically. Correct tilted/distorted target regions before recognition. OCR discovers text regions and returns their measured boxes.}}
  \ToolExample{image = ["./first.jpg","./second.jpg"]}
  \ToolOutput{OCR file with indexed text and pixel boxes.}{<text>RESERVE</text><box>[10,50,120,70]</box>}
\end{ToolEntry}

\begin{ToolEntry}{MMOCR (DBNet + SAR)~\cite{kuang2021mmocr}}
  \ToolDescription{Detect and recognize scene text with MMOCR.}
  \ToolInput{%
    \ToolValue{image}{string/array}{Upright image path(s) or a corrected image-batch artifact file; batch paths are expanded automatically. Correct tilted/distorted target regions before recognition. OCR discovers text regions and returns their measured boxes.}}
  \ToolExample{image = ["./first.jpg","./second.jpg"]}
  \ToolOutput{OCR file with indexed text and pixel boxes.}{<text>RESERVE</text><box>[10,50,120,70]</box>}
\end{ToolEntry}

\begin{ToolEntry}{ABCNet~\textcolor{.}{\cite{liu2022abcnetv2}}}
  \ToolDescription{Detect and recognize oriented scene text with ABCNet v2.}
  \ToolInput{%
    \ToolValue{image}{string/array}{Upright image path(s) or a corrected image-batch artifact file; batch paths are expanded automatically. Correct tilted/distorted target regions before recognition. OCR discovers text regions and returns their measured boxes.}}
  \ToolExample{image = ["./first.jpg","./second.jpg"]}
  \ToolOutput{OCR file with indexed text and pixel boxes.}{<text>RESERVE</text><box>[10,50,120,70]</box>}
\end{ToolEntry}

\begin{ToolEntry}{DeepSolo~\cite{ye2023deepsolo}}
  \ToolDescription{Detect and recognize curved and irregular scene text with DeepSolo.}
  \ToolInput{%
    \ToolValue{image}{string/array}{Upright image path(s) or a corrected image-batch artifact file; batch paths are expanded automatically. Correct tilted/distorted target regions before recognition. OCR discovers text regions and returns their measured boxes.}}
  \ToolExample{image = ["./first.jpg","./second.jpg"]}
  \ToolOutput{OCR file with indexed text and pixel boxes.}{<text>RESERVE</text><box>[10,50,120,70]</box>}
\end{ToolEntry}

\begin{ToolEntry}{YOLO26~\cite{tool_yolo26,tool_yolo26_ocr}}
  \ToolDescription{Detect oriented word regions with YOLO26-Text and recognize them with PP-OCRv6.}
  \ToolInput{%
    \ToolValue{image}{string/array}{Upright image path(s) or a corrected image-batch artifact file; batch paths are expanded automatically. Correct tilted/distorted target regions before recognition. OCR discovers text regions and returns their measured boxes.}}
  \ToolExample{image = ["./first.jpg","./second.jpg"]}
  \ToolOutput{OCR file with indexed text and pixel boxes.}{<text>RESERVE</text><box>[10,50,120,70]</box>}
\end{ToolEntry}

\subsection{Segmentation Tools}
\label{app:segmentation-tools}
\nopagebreak[4]
\begin{ToolsetPrompt}{segmentation}
\textcolor{.}{Generate pixel masks for objects or regions in images, including indoor and outdoor scenes, urban streets, overhead landscape views, and blurred, noisy or poorly lit photographs.}
\ToolLine{Worker input}{Supply \ToolField{image} and one \ToolField{mode}. Use \ToolField{text} with \ToolField{texts}, \ToolField{box} with a positive exemplar box, or \ToolField{text\_box} with both. Pair batched phrases and boxes in order.}
\ToolLine{Output}{Return a mask file with global instance indices, source boxes and prompt modes. Use the indices to select instances.}
\end{ToolsetPrompt}

\begin{ToolEntry}{SAM 3~\cite{carion2026sam3}}
  \ToolDescription{\textcolor{.}{Use SAM 3 to propose masks for matching instances using a text phrase, a boxed example, or both.}}
  \ToolInput{%
    \ToolValue{image}{string}{Source image; defaults to the original.}%
    \NextValue \ToolValue{mode}{string}{text: find instances of a visual concept; box: find instances resembling a boxed example across the image; text\_box: combine a concept and a boxed example.}%
    \NextValue \ToolValue{texts}{string/array, conditional}{One short visual object or part concept per phrase; use separate array items for different concepts. Returns candidates, without reading text or resolving relations. Required for text/text\_box.}%
    \NextValue \ToolValue{box}{array, conditional}{Required for box/text\_box. Use a candidate reference or pixel XYXY array. For image-based proposals use \{"box":[x1,y1,x2,y2],"space":"normalized\_1000"\} with coordinates 0--1000 on the supplied image. The host converts to pixels; proposals are not measurements. Batch boxes may be nested.}}
  \ToolExample{image = "./test.jpg"%
    \ExampleBreak mode = "text\_box"%
    \ExampleBreak texts = ["\textcolor{.}{\{object\_a\}}"]%
    \ExampleBreak box = [20,30,180,160]}
  \ToolOutput{Mask file with instance indices, labels and pixel boxes.}{<artifact>outputs/objects.seg.json</artifact>}
\end{ToolEntry}

\begin{ToolEntry}{DeepLab~\cite{chen2018deeplabv3plus}}
  \ToolDescription{\textcolor{.}{Use DeepLab to assign each pixel in an urban scene a label from a predefined category set.}}
  \ToolInput{%
    \ToolValue{image}{string}{Source image path; defaults to the original image.}}
  \ToolExample{image = "./test.jpg"}
  \ToolOutput{Mask file with instance indices, labels and pixel boxes.}{<artifact>outputs/objects.seg.json</artifact>}
\end{ToolEntry}

\begin{ToolEntry}{OMG-Seg~\cite{li2024omgseg}}
  \ToolDescription{\textcolor{.}{Use OMG-Seg to segment individual objects and background surfaces in rooms and streets using built-in categories.}}
  \ToolInput{%
    \ToolValue{image}{string}{Source image path; defaults to the original image.}}
  \ToolExample{image = "./\textcolor{.}{interior\_01}.jpg"}
  \ToolOutput{Mask file with instance indices, labels and pixel boxes.}{<artifact>outputs/objects.seg.json</artifact>}
\end{ToolEntry}

\begin{ToolEntry}{OneFormer~\cite{jain2023oneformer}}
  \ToolDescription{\textcolor{.}{Use OneFormer to label pixels in everyday photographs using predefined categories for objects and their surroundings.}}
  \ToolInput{%
    \ToolValue{image}{string}{Source image path; defaults to the original image.}}
  \ToolExample{image = "./test.jpg"}
  \ToolOutput{Mask file with instance indices, labels and pixel boxes.}{<artifact>outputs/objects.seg.json</artifact>}
\end{ToolEntry}

\begin{ToolEntry}{ODISE~\cite{xu2023odise}}
  \ToolDescription{\textcolor{.}{Use ODISE to mask objects from a fixed vocabulary in everyday photographs of indoor or outdoor scenes.}}
  \ToolInput{%
    \ToolValue{image}{string}{Source image path; defaults to the original image.}}
  \ToolExample{image = "./\textcolor{.}{scene\_01}.jpg"}
  \ToolOutput{Mask file with instance indices, labels and pixel boxes.}{<artifact>outputs/objects.seg.json</artifact>}
\end{ToolEntry}

\begin{ToolEntry}{MTP~\cite{wang2024mtp}}
  \ToolDescription{\textcolor{.}{Use MTP to label features in landscape photographs taken from high vantage points using predefined categories.}}
  \ToolInput{%
    \ToolValue{image}{string}{Source image path; defaults to the original image.}}
  \ToolExample{image = "./test.jpg"}
  \ToolOutput{Mask file with instance indices, labels and pixel boxes.}{<artifact>outputs/objects.seg.json</artifact>}
\end{ToolEntry}

\begin{ToolEntry}{\textcolor{.}{PSPNet~\cite{zhao2017pspnet}}}
  \ToolDescription{\textcolor{.}{Use PSPNet to label objects and surfaces in outdoor scenes using a fixed set of categories.}}
  \ToolInput{%
    \ToolValue{image}{string}{Source image path; defaults to the original image.}}
  \ToolExample{image = "./test.jpg"}
  \ToolOutput{Mask file with instance indices, labels and pixel boxes.}{<artifact>outputs/objects.seg.json</artifact>}
\end{ToolEntry}

\begin{ToolEntry}{RobustSAM~\cite{chen2024robustsam}}
  \ToolDescription{\textcolor{.}{Generate masks with RobustSAM from short text prompts in photographs affected by blur, noise or poor lighting.}}
  \ToolInput{%
    \ToolValue{image}{string}{Source image path; defaults to the original image.}%
    \NextValue \ToolValue{texts}{string/array}{One short object or part concept per phrase. Use an array for different concepts.}}
  \ToolExample{image = "./test.jpg"%
    \ExampleBreak texts = ["\textcolor{.}{\{object\_a\}}"]}
  \ToolOutput{Mask file with instance indices, labels and pixel boxes.}{<artifact>outputs/objects.seg.json</artifact>}
\end{ToolEntry}

\begin{ToolEntry}{Mask2Former~\cite{cheng2022mask2former}}
  \ToolDescription{\textcolor{.}{Use Mask2Former to assign semantic labels to image regions using predefined categories for objects and surfaces.}}
  \ToolInput{%
    \ToolValue{image}{string}{Source image path; defaults to the original image.}}
  \ToolExample{image = "./test.jpg"}
  \ToolOutput{Mask file with instance indices, labels and pixel boxes.}{<artifact>outputs/objects.seg.json</artifact>}
\end{ToolEntry}

\begin{ToolEntry}{CAT-Seg~\cite{cho2024catseg}}
  \ToolDescription{\textcolor{.}{Use CAT-Seg to segment photographs using the requested category names, such as animals, vehicles or landscape features, or the default label set.}}
  \ToolInput{%
    \ToolValue{image}{string}{Source image path; defaults to the original image.}%
    \NextValue \ToolValue{texts}{string/array, optional}{Optional target category or category array; omit to use the installed default category vocabulary.}}
  \ToolExample{image = "./test.jpg"%
    \ExampleBreak texts = ["\textcolor{.}{\{object\_a\}}","\textcolor{.}{\{object\_b\}}"]}
  \ToolOutput{Mask file with instance indices, labels and pixel boxes.}{<artifact>outputs/objects.seg.json</artifact>}
\end{ToolEntry}

\subsection{Monocular Depth Estimation Tools}
\label{app:depth-tools}
\nopagebreak[4]
\begin{ToolsetPrompt}{depthestimation}
\textcolor{.}{Estimate depth maps from single images, including interiors, tabletop close-ups, outdoor landscapes, driving scenes, underwater views, and scenes with low light, glare, reflections, rain or haze.}
\ToolLine{Worker input}{Supply one RGB \ToolField{image}.}
\ToolLine{Output}{Return the depth array path (\ToolField{.npy}), units and depth convention. For nearer surfaces, values increase ($\uparrow$) or decrease ($\downarrow$) as indicated below.}
\end{ToolsetPrompt}

\begin{ToolEntry}{Depth Anything V2~\cite{yang2024depthanythingv2}}
  \ToolDescription{\textcolor{.}{Use Depth Anything V2 to estimate relative depth in photographs of furnished rooms and in underwater views of marine life.}}
  \ToolInput{%
    \ToolValue{image}{string}{Source image path.}}
  \ToolExample{image = "data/image/\textcolor{.}{interior\_01}.png"}
  \ToolOutput{Relative inverse depth as a 2D array~$\uparrow$.}{<depth\_path>depth.npy</depth\_path>%
    \ExampleBreak <near\_direction>higher</near\_direction>}
\end{ToolEntry}

\begin{ToolEntry}{ACDepth~\cite{jiang2025acdepth}}
  \ToolDescription{\textcolor{.}{Use ACDepth to estimate depth across outdoor scenes with changing illumination, including deep shadows and low light.}}
  \ToolInput{%
    \ToolValue{image}{string}{Source image path.}}
  \ToolExample{image = "data/image/\textcolor{.}{outdoor\_01}.png"}
  \ToolOutput{Depth map as a 2D array~$\downarrow$.}{<depth\_path>depth.npy</depth\_path>%
    \ExampleBreak <near\_direction>lower</near\_direction>}
\end{ToolEntry}

\begin{ToolEntry}{Depth4ToM~\cite{costanzino2023depth4tom}}
  \ToolDescription{\textcolor{.}{Estimate depth around surfaces that reflect the surrounding scene with Depth4ToM.}}
  \ToolInput{%
    \ToolValue{image}{string}{Source image path.}}
  \ToolExample{image = "data/image/\textcolor{.}{reflection\_01}.png"}
  \ToolOutput{Depth map as a 2D array~$\uparrow$.}{<depth\_path>depth.npy</depth\_path>%
    \ExampleBreak <near\_direction>higher</near\_direction>}
\end{ToolEntry}

\begin{ToolEntry}{Diffusion4RobustDepth~\cite{tosi2024diffusiondepth}}
  \ToolDescription{\textcolor{.}{Use Diffusion4RobustDepth to estimate depth in challenging driving scenes with rain, uneven lighting or glare.}}
  \ToolInput{%
    \ToolValue{image}{string}{Source image path.}}
  \ToolExample{image = "data/image/\textcolor{.}{route\_01}.png"}
  \ToolOutput{Depth map as a 2D array~$\uparrow$.}{<depth\_path>depth.npy</depth\_path>%
    \ExampleBreak <near\_direction>higher</near\_direction>}
\end{ToolEntry}

\begin{ToolEntry}{Metric3D v2~\cite{hu2024metric3dv2}}
  \ToolDescription{\textcolor{.}{Recover canonical depth for geometric reconstruction with Metric3D v2.}}
  \ToolInput{%
    \ToolValue{image}{string}{Source image path.}}
  \ToolExample{image = "data/image/\textcolor{.}{frame\_01}.png"}
  \ToolOutput{Canonical depth as a 2D array~$\downarrow$.}{<depth\_path>depth.npy</depth\_path>%
    \ExampleBreak <near\_direction>lower</near\_direction>}
\end{ToolEntry}

\begin{ToolEntry}{WeatherDepth~\cite{wang2023weatherdepth}}
  \ToolDescription{\textcolor{.}{Use WeatherDepth to estimate depth in hazy outdoor photographs where light scattering reduces contrast and limits visibility.}}
  \ToolInput{%
    \ToolValue{image}{string}{Source image path.}}
  \ToolExample{image = "data/image/\textcolor{.}{haze\_01}.png"}
  \ToolOutput{Depth map as a 2D array~$\downarrow$.}{<depth\_path>depth.npy</depth\_path>%
    \ExampleBreak <near\_direction>lower</near\_direction>}
\end{ToolEntry}

\begin{ToolEntry}{UniDepthV2~\cite{piccinelli2025unidepthv2}}
  \ToolDescription{\textcolor{.}{Estimate metric depth from one view with UniDepthV2.}}
  \ToolInput{%
    \ToolValue{image}{string}{Source image path.}}
  \ToolExample{image = "data/image/\textcolor{.}{frame\_01}.png"}
  \ToolOutput{Depth in meters as a 2D array~$\downarrow$.}{<depth\_path>depth.npy</depth\_path>%
    \ExampleBreak <near\_direction>lower</near\_direction>}
\end{ToolEntry}

\begin{ToolEntry}{SharpDepth~\cite{pham2025sharpdepth}}
  \ToolDescription{\textcolor{.}{Use SharpDepth to estimate metric depth with detailed boundaries for scene reconstruction.}}
  \ToolInput{%
    \ToolValue{image}{string}{Source image path.}}
  \ToolExample{image = "data/image/\textcolor{.}{geometry\_01}.png"}
  \ToolOutput{Depth in meters as a 2D array~$\downarrow$.}{<depth\_path>depth.npy</depth\_path>%
    \ExampleBreak <near\_direction>lower</near\_direction>}
\end{ToolEntry}

\begin{ToolEntry}{UDepth~\cite{yu2023udepth}}
  \ToolDescription{\textcolor{.}{Use UDepth to estimate scene depth from a single onboard camera for marine robot navigation.}}
  \ToolInput{%
    \ToolValue{image}{string}{Source image path.}}
  \ToolExample{image = "data/image/\textcolor{.}{navigation\_01}.png"}
  \ToolOutput{Depth map as a 2D array~$\downarrow$.}{<depth\_path>depth.npy</depth\_path>%
    \ExampleBreak <near\_direction>lower</near\_direction>}
\end{ToolEntry}

\begin{ToolEntry}{MiDaS~\cite{ranftl2022midas,ranftl2021dpt}}
  \ToolDescription{\textcolor{.}{Compare relative distances in close-up tabletop photographs and wide outdoor landscapes with MiDaS.}}
  \ToolInput{%
    \ToolValue{image}{string}{Source image path.}}
  \ToolExample{image = "data/image/\textcolor{.}{tabletop\_01}.png"}
  \ToolOutput{Relative inverse depth as a 2D array~$\uparrow$.}{<depth\_path>depth.npy</depth\_path>%
    \ExampleBreak <near\_direction>higher</near\_direction>}
\end{ToolEntry}

\subsection{Auxiliary Tools}
\label{app:auxiliary-tools}
\nopagebreak[4]

\linespread{0.92}\selectfont
\begin{ToolEntry}{Image cropping\hfill\ToolField{crop\_image}}
  \ToolDescription{Crop one or more pixel boxes from an image.}
  \ToolInput{%
    \ToolValue{image}{string}{Source image path.}%
    \NextValue \ToolValue{box}{array}{One pixel box or a list of boxes.}}
  \ToolExample{image = "examples/street.jpg"%
    \ExampleBreak box = [[20,30,180,160],[210,40,350,170]]}
  \ToolOutput{Pixel box and crop path, one record per box.}{<box>[20,30,180,160]</box><path>crop.png</path>}
\end{ToolEntry}

\begin{ToolEntry}{Visual-region cropping\hfill\ToolField{visual\_region\_crop}}
  \ToolDescription{Find an approximately located target and return a wider view for precise detection or segmentation; useful when current candidates are wrong or incomplete.}
  \ToolInput{%
    \ToolValue{image}{string}{Source image path.}%
    \NextValue \ToolValue{target}{string}{One visible object or part to locate, including which instance when several exist.}}
  \ToolExample{image = "examples/street.jpg"%
    \ExampleBreak target = "front fork of the bicycle closest to the viewer"}
  \ToolOutput{Approximate target box in the returned crop frame, saved RGB crop path/size, and separately identified source-image box and crop boundary.}{<box>[20,30,180,160]</box><frame>crop.png</frame>}
\end{ToolEntry}

\begin{ToolEntry}{Box-region processing\hfill\ToolField{box\_region}}
  \ToolDescription{Determine image-frame positions from existing object pixel boxes and the source image; requires boxes, not verbal locations.}
  \ToolInput{%
    \ToolValue{image}{string}{Source image path.}%
    \NextValue \ToolValue{box}{array}{One pixel box or a list of boxes.}}
  \ToolExample{image = "examples/street.jpg"%
    \ExampleBreak box = [[20,30,180,160],[210,40,350,170]]}
  \ToolOutput{Center location and box extent in the image's 3x3 grid; covered cells describe the rectangle, not the object's shape.}{<region>The box center is in the upper-left cell of the image's 3x3 grid. The box overlaps the left column and the upper row.</region>}
\end{ToolEntry}

\begin{ToolEntry}{Image resizing\hfill\ToolField{resize\_image}}
  \ToolDescription{Resize an image by scale or target dimensions.}
  \ToolInput{%
    \ToolValue{image}{string}{Source image path.}%
    \NextValue \ToolValue{width}{integer, optional}{Target width in pixels; preserve aspect ratio if height is omitted.}%
    \NextValue \ToolValue{height}{integer, optional}{Target height in pixels; preserve aspect ratio if width is omitted.}%
    \NextValue \ToolValue{scale}{number, optional}{Positive scale factor, exclusive with width and height.}}
  \ToolExamples
  \ToolExample[Size]{image = "examples/street.jpg"%
    \ExampleBreak width = 640%
    \ExampleBreak height = 480}
  \ToolExample[Scale]{image = "examples/street.jpg"%
    \ExampleBreak scale = 2.0}
  \ToolOutput{Resized image path and size [width, height] in pixels.}{<path>resized.png</path><size>[640,480]</size>}
\end{ToolEntry}

\begin{ToolEntry}{Region querying\hfill\ToolField{region\_query}}
  \ToolDescription{Check identity in up to four observed candidate boxes using source pixels. Return observations and matching unchanged boxes; may reject every candidate.}
  \ToolInput{%
    \ToolValue{image}{string}{Source image path.}%
    \NextValue \ToolValue{box}{array}{One to four exact observed pixel boxes from the supplied image; never invented coordinates.}%
    \NextValue \ToolValue{query}{string}{Visible target identities or parent-object context to distinguish; accepts multiple targets.}%
    \NextValue \ToolValue{history}{array, optional}{Host-supplied completed steps used only to attach exact box provenance.}}
  \ToolExample{image = "examples/street.jpg"%
    \ExampleBreak box = [[20,30,180,160],[210,40,350,170]]%
    \ExampleBreak query = "Which boxes contain a bicycle?"%
    \ExampleBreak history = []}
  \ToolOutput{Per-candidate index/visible/matched/uncertain, exact source-pixel box and measured source provenance. matches contains only matched, certain candidates; no match leaves target localization unresolved.}{<matches><item><box>[20,30,180,160]</box></item></matches>}
\end{ToolEntry}

\begin{ToolEntry}{Mask querying\hfill\ToolField{mask\_query}}
  \ToolDescription{Inspect actual .seg.json candidate pixels and source context. Describe the targets and relations in step; observations support the Worker's selection.}
  \ToolInput{%
    \ToolValue{artifact}{string/array}{Host-supplied step bindings containing exactly one .seg.json file, or an explicit artifact path for direct calls.}%
    \NextValue \ToolValue{query}{string}{Requested visible targets, parts, relations or coverage to inspect; multiple selections are allowed.}%
    \NextValue \ToolValue{label}{string/array, optional}{One exact stored category or an array of categories to inspect together; omit to search all categories.}%
    \NextValue \ToolValue{indices}{array, optional}{Optional explicit subset of original global mask indexes from the supplied artifact. If label is also explicitly bound, the intersection is used.}%
    \NextValue \ToolValue{offset}{integer, optional}{Start position in the selected candidate list; default 0, continue with next.}%
    \NextValue \ToolValue{limit}{integer, optional}{Maximum inspected candidates per call; default 12.}}
  \ToolExample{artifact = "outputs/street.seg.json"%
    \ExampleBreak query = "Find the cyclist wearing a red helmet."%
    \ExampleBreak label = "person"%
    \ExampleBreak indices = [1,2]%
    \ExampleBreak offset = 0%
    \ExampleBreak limit = 12}
  \ToolOutput{Query-scoped observations with exact artifact/index and source-pixel boxes for every inspected candidate; matches are confident suggestions. Uncertain candidates remain available for Worker selection. inspected/total/next/more track coverage.}{<matches><item><index>1</index></item></matches>}
\end{ToolEntry}

\begin{ToolEntry}{Mask cutout\hfill\ToolField{mask\_cutout}}
  \ToolDescription{Render an existing mask as an RGBA preview. The output is an image, not a new mask.}
  \ToolInput{%
    \ToolValue{image}{string}{Source RGB image path, separate from the mask file.}%
    \NextValue \ToolValue{mask\_path}{string, <mask>}{Segmentation .seg.json artifact or an aligned grayscale binary/indexed mask file, never an RGB/RGBA preview; index selects the original instance.}%
    \NextValue \ToolValue{index}{integer/array}{Actual object index or index list from the mask result; never an area rank or box.}}
  \ToolExample{image = "examples/street.jpg"%
    \ExampleBreak mask\_path = "outputs/person\_masks.npy"%
    \ExampleBreak index = 1}
  \ToolOutput{type=rgba\_preview: path is a completed visual image, not an indexed mask. source identifies the original mask file; index refers only to that source. Use image\_caption to inspect this image or mask\_query on the original .seg.json; do not pass the preview as mask\_path.}{<type>rgba\_preview</type><path>cutout.png</path>}
\end{ToolEntry}

\begin{ToolEntry}{Box mapping\hfill\ToolField{map\_boxes}}
  \ToolDescription{Map unchanged observed boxes from their measured image frame to a related source image; do not precompute offsets.}
  \ToolInput{%
    \ToolValue{image}{string}{Image path defining the input box coordinates.}%
    \NextValue \ToolValue{box}{array}{One pixel box or a list of boxes in image coordinates.}%
    \NextValue \ToolValue{target}{string, optional}{Requested target image path; omit for the earliest recorded source.}}
  \ToolExample{image = "outputs/resized.png"%
    \ExampleBreak box = [[20,30,180,160],[210,40,350,170]]%
    \ExampleBreak target = "examples/original.jpg"}
  \ToolOutput{image is the output coordinate frame and unit is pixel. Boxes retain input order and are clipped to that frame; perspective transforms additionally return quadrilaterals. Output geometry does not inherit upstream OCR record indexes.}{<unit>pixel</unit><box>[10,15,90,80]</box>}
\end{ToolEntry}

\begin{ToolEntry}{Spatial querying\hfill\ToolField{spatial\_query}}
  \ToolDescription{Report two-dimensional spatial relations between observed target and reference boxes.}
  \ToolInput{%
    \ToolValue{box}{array}{Target pixel box or boxes; without reference, exactly two boxes for a single comparison.}%
    \NextValue \ToolValue{reference}{array, optional}{Reference pixel box or boxes in the same image coordinates.}%
    \NextValue \ToolValue{mode}{string, optional}{summary (default): group relation; each: one relation per target against all references.}}
  \ToolExample{box = [[20,30,180,160],[210,40,350,170]]%
    \ExampleBreak reference = [[500,20,700,200]]%
    \ExampleBreak mode = "summary"}
  \ToolOutput{Relations locate subject/target boxes relative to reference/object boxes in the same image; alignment allows 5\% of the smaller box dimension, and box overlap does not establish occlusion or physical contact.}{<relation>Every subject box is entirely to the left of the reference box. ...</relation>}
\end{ToolEntry}

\begin{ToolEntry}{Text detection\hfill\ToolField{text\_detect}}
  \ToolDescription{Detect text regions without transcription; return indexed quadrilaterals for text\_rectify, including unreadable regions.}
  \ToolInput{%
    \ToolValue{image}{string}{Source image path.}}
  \ToolExample{image = "examples/street.jpg"}
  \ToolOutput{OCR artifact with empty text fields, persistent indexes, measured source-pixel quad/box/angle and detscore. No transcription is performed.}{<ocr\_artifact><path>regions.json</path></ocr\_artifact>}
\end{ToolEntry}

\begin{ToolEntry}{Text rectification\hfill\ToolField{text\_rectify}}
  \ToolDescription{Rectify text using exactly one mode: artifact+optional indices, image+observed quad, or image+angle. Returns readable views, not transcription.}
  \ToolInput{%
    \ToolValue{image}{string, optional}{Source image path.}%
    \NextValue \ToolValue{artifact}{string, optional}{Exact text\_detect/OCR artifact path containing source-image quadrilaterals.}%
    \NextValue \ToolValue{indices}{array, optional}{Original artifact record indexes; omit to rectify every located region.}%
    \NextValue \ToolValue{quad}{array, optional}{Four consecutive observed source-image corners; preserve their recorded order.}%
    \NextValue \ToolValue{angle}{number, optional}{Whole-image counterclockwise rotation in degrees; 180 flips upside-down text.}}
  \ToolExamples
  \ToolExample[Records]{artifact = "outputs/ocr-<hash>.json"%
    \ExampleBreak indices = [1,2]}
  \ToolExample[Corners]{image = "examples/street.jpg"%
    \ExampleBreak quad = [[20,35],[180,30],[182,80],[22,85]]}
  \ToolExample[Rotation]{image = "examples/street.jpg"%
    \ExampleBreak angle = 90}
  \ToolOutput{Corrected path and size, or one image-batch artifact file; bind that file once as image to process all corrected images in order. Original source mappings are saved for map\_text\_boxes.}{<path>rectified.png</path><size>[160,50]</size>}
\end{ToolEntry}

\begin{ToolEntry}{Text-box mapping\hfill\ToolField{map\_text\_boxes}}
  \ToolDescription{Map unchanged observed boxes from their recorded OCR frame to a related source image. frames.image defines coordinates; do not precompute offsets.}
  \ToolInput{%
    \ToolValue{image}{string}{The single image file defining the supplied box coordinates.}%
    \NextValue \ToolValue{box}{array}{Exact observed source-frame pixel boxes, copied unchanged into data role=box.}%
    \NextValue \ToolValue{target}{string, optional}{Optional exact related target image path in data role=target; omit for the recorded source.}}
  \ToolExample{image = "examples/street.jpg"%
    \ExampleBreak box = [[20,30,180,160],[210,40,350,170]]%
    \ExampleBreak target = "examples/original.jpg"}
  \ToolOutput{image is the output coordinate frame and unit is pixel. objects contains mapped boxes and perspective quads when available, in input order; these are new geometry observations, not upstream OCR record indexes.}{<objects><item><box>[20,30,180,160]</box></item></objects>}
\end{ToolEntry}

\begingroup
\linespread{1}\selectfont
\begin{ToolEntry}{OCR extraction\hfill\ToolField{ocr\_extract}}
  \ToolDescription{Look up text/fields in an OCR artifact. all=true reads every record; indices or box select known records/regions. Otherwise describe the lookup in step.}
  \ToolInput{%
    \ToolValue{query}{string}{Natural-language lookup of one or multiple items, including their related values and positions. Or use indices: 1,2,3 for original indexes, or all to read every record.}%
    \NextValue \ToolValue{data}{array}{Step input bindings containing one OCR source: its artifact path, complete selection object, or original OCR result XML. Preserve record\_indices when reading a prior selection.}%
    \NextValue \ToolValue{box}{array, optional}{Optional INPUT region already explicitly supplied by the Worker, in OCR-frame pixel XYXY. Omit when looking up the box/location of a word: query returns that OUTPUT box. Never invent a region or use image dimensions as its coordinates.}%
    \NextValue \ToolValue{image\_index}{integer, conditional}{1-based original frame index (1 for the first image); required for box queries with multiple images. Omit for a single-image artifact. Never use 0.}%
    \NextValue \ToolValue{indices}{array, optional}{Optional original OCR record indexes explicitly supplied by the Worker. Omit for a semantic word/location lookup; the lookup finds its own indexes. Preserve requested order.}%
    \NextValue \ToolValue{all}{boolean, optional}{Bind data role=all to true only to select every record of the supplied artifact or selection locally, such as a complete transcription. Omit when finding all occurrences of particular words. Cannot combine true with box or indices.}%
    \NextValue \ToolValue{limit}{integer, optional}{Optional maximum records; default 1000. Pages are bounded by compact history size; follow next only when more=true. Text is never truncated.}%
    \NextValue \ToolValue{offset}{integer, optional}{Zero-based position in this query's ordered matches, default 0. Continue with the previous next value and identical query/input.}}
  \ToolExample{query = "Find calories, protein and sodium, including their labels and values."%
    \ExampleBreak data = [\{"kind":"file","role":"artifact","value":"outputs/ocr-<hash>.json"\}]%
    \ExampleBreak limit = 10, offset = 0}
  \ToolAlternatives
  \ToolExample[By region]{box = [20,30,180,160]%
    \ExampleBreak image\_index = 1}
  \ToolExample[By index]{indices = [1,2]}
  \ToolExample[All records]{all = true}
  \ToolOutput{Complete selected artifact reference and original frames/sizes, plus a bounded text/box/index preview. count is all matches; returned/next/more describe only the preview. The artifact selection preserves every matched record for answers and calculations.}{<records><item><text>Protein</text></item></records>}
\end{ToolEntry}
\endgroup

\begin{ToolEntry}{Python calculation\hfill\ToolField{python\_calculate}}
  \ToolDescription{Calculate, compare, filter or sort supplied records/artifacts. Arithmetic requires compatible units; conversion requires supplied calibration. Describe the operation, not Python code.}
  \ToolInput{%
    \ToolValue{query}{string}{Calculation request, including units and comparison rules.}%
    \NextValue \ToolValue{data}{array/object/string, optional}{Actual values or records, including all candidates and their original identifiers; not source code. OCR artifact paths or ocr\_artifact objects are loaded by the host into records/frames at the same data location; generated code must use data and cannot open files. Optional record\_start/record\_stop request a zero-based half-open segment. A calculation reference or its file path instead restores the exact original computed result structure, not necessarily a records/frames object.}%
    \NextValue \ToolValue{note}{string, optional}{Optional interpretation rules supplied with the step.}}
  \ToolExample{query = "Add the distances and report the total in meters."%
    \ExampleBreak data = [\{"kind":"data","role":"distances\_m","value":[12,18]\}]%
    \ExampleBreak note = "Keep the original units."}
  \ToolOutput{stdout and value contain the actual computed output. Large unchanged OCR record lists use ordered source references; calculation is a lossless file reference that python\_calculate can reload as the complete original result. Other result fields remain visible.}{<value>30</value>}
\end{ToolEntry}

\begin{ToolEntry}{Text localization\hfill\ToolField{text\_localize}}
  \ToolDescription{Measure requested words or substrings within existing OCR records; does not discover missed text.}
  \ToolInput{%
    \ToolValue{artifact}{string}{Exact saved OCR artifact path containing source images and observed text boxes.}%
    \NextValue \ToolValue{indices}{array}{Original artifact record indexes to inspect, from OCR or ocr\_extract.}%
    \NextValue \ToolValue{texts}{array}{Exact English words, phrases or substrings to localize, in one batch.}}
  \ToolExample{artifact = "outputs/ocr-<hash>.json"%
    \ExampleBreak indices = [1,2]%
    \ExampleBreak texts = ["STOP","HERE"]}
  \ToolOutput{OCR artifact of matched text and measured source-pixel boxes, source record indexes, and an unmatched list. No guessed coordinates for unrecognized text.}{<unmatched><item>HERE</item></unmatched>}
\end{ToolEntry}

\begin{ToolEntry}{Chart-to-table conversion~\textcolor{.}{\cite{cui2025paddleocr3}}\hfill\ToolField{pp\_chart2table}}
  \ToolDescription{Extract category labels, series names and corresponding values from a chart into table text for downstream comparison and calculation.}
  \ToolInput{%
    \ToolValue{image}{string}{Chart image path.}}
  \ToolExample{image = "examples/\textcolor{.}{chart}.jpg"}
  \ToolOutput{OCR artifact containing indexed table lines linking categories, series and values. Pixel coordinates are unavailable for chart-generated text; read it with ocr\_extract or python\_calculate.}{<ocr\_artifact><path>chart.json</path></ocr\_artifact>}
\end{ToolEntry}

\begin{ToolEntry}{Instance counting~\textcolor{.}{\cite{amininaieni2026countgdpp}}\hfill\ToolField{instance\_count}}
  \ToolDescription{Count instances of a specified target in crowded images. Use detection or segmentation for precise localization.}
  \ToolInput{%
    \ToolValue{image}{string}{Source image path.}%
    \NextValue \ToolValue{texts}{string}{One target category or distinguishing phrase to count.}%
    \NextValue \ToolValue{negative\_texts}{string/array, optional}{Comma-separated phrases or a list of labels to exclude.}%
    \NextValue \ToolValue{confidence\_thresh}{number, optional}{Confidence threshold from 0 to 1, default 0.23.}}
  \ToolExample{image = "examples/fruit.jpg"%
    \ExampleBreak texts = "strawberries"%
    \ExampleBreak negative\_texts = "spoons"%
    \ExampleBreak confidence\_thresh = 0.23}
  \ToolOutput{Estimated count for the requested label and one approximate box per instance in source-image pixels.}{<label>strawberries</label>%
    \ExampleBreak <box>[20,30,80,90]</box><area>3600</area>%
    \ExampleBreak <box>[95,35,145,85]</box><area>2500</area>%
    \ExampleBreak <num>2</num>}
\end{ToolEntry}

\begin{ToolEntry}{Region-depth estimation\hfill\ToolField{region\_depth}}
  \ToolDescription{Compare relative camera depth inside supplied pixel boxes or aligned masks using an existing depth array.}
  \ToolInput{%
    \ToolValue{depth\_path}{string, <depth>}{Aligned depth array path (.npy).}%
    \NextValue \ToolValue{box}{array, optional}{One pixel box or a list of boxes for entities not measured by mask. Supply boxes or a mask with indices.}%
    \NextValue \ToolValue{mask\_path}{string, optional, <mask>}{Aligned indexed .npy or binary mask path; use with index.}%
    \NextValue \ToolValue{index}{integer/array, optional}{Object index or index list in mask; binary masks use 1.}}
  \ToolExamples
  \ToolExample[Boxes]{depth\_path = "outputs/street\_depth.npy"%
    \ExampleBreak box = [[20,30,180,160],[210,40,350,170]]}
  \ToolExample[Masks]{depth\_path = "outputs/street\_depth.npy"%
    \ExampleBreak mask\_path = "outputs/person\_masks.npy"%
    \ExampleBreak index = [1,2]}
  \ToolOutput{One depth value per supplied box or mask index; values follow the estimator's near/far convention and support relative camera-depth comparison, not object-to-object distance.}{<item><index>1</index><depth>2.5</depth></item>}
\end{ToolEntry}

\begin{ToolEntry}{Image captioning\hfill\ToolField{image\_caption}}
  \ToolDescription{Describe scenes, colors, actions, states or interactions; object localization requires detection, and image-frame positions require box\_region with observed boxes.}
  \ToolInput{%
    \ToolValue{image}{string}{Source image path.}%
    \NextValue \ToolValue{focus}{string, optional}{Visible scene details or semantic attributes to describe.}}
  \ToolExample{image = "examples/street.jpg"%
    \ExampleBreak focus = "Focus on the objects and attributes requested in the current step."}
  \ToolOutput{Qualitative scene and attribute description; not detected boxes or measured positions.}{<caption>A bicycle beside a car.</caption>}
\end{ToolEntry}

\par
\endgroup
\onecolumn
\begingroup
\color{.}\arrayrulecolor{black}
\ifmarked\let\sysname\sysnameplain\fi
\section{Uncertainty in End-to-End Performance}
\label{app:uncertainty}

\color{.}
\subsection{Conditional 95\% Intervals for Benchmark Scores}
\label{app:score_intervals}
\color{.}
\noindent
\textcolor{.}{We report 95\% intervals for each benchmark score and the three-benchmark average. Table~\ref{tab:interval_main} covers the methods in Table~\ref{tab:cross_domain_comparison}, and Table~\ref{tab:interval_ablation} covers the ablations in Table~\ref{tab:agent_ablation}. The intervals measure how scores vary when we resample questions while keeping the observed predictions fixed.}
Each score is followed by the interval width in parentheses, with the limits on the next line. Scores and limits are percentages. Widths and offsets from the average are in percentage points (pp).
Boldface marks the highest score in each metric column.

\newenvironment{intervaltable}{%
  \par\addvspace{8pt}\noindent\begin{minipage}{\linewidth}
  \color{.}\centering
  \expandafter\def\csname @captype\endcsname{table}%
  \setlength{\tabcolsep}{1.5pt}
  \setlength{\aboverulesep}{0.35ex}
  \setlength{\belowrulesep}{0.35ex}
  \fontsize{8.5pt}{10pt}\selectfont
}{\end{minipage}\par\addvspace{5pt}}
\newcommand{\scorelimits}[4]{%
  \begin{tabular}[c]{@{}c@{}}
    #1\, (#4)\\[-0.5pt]
    \fontsize{8pt}{9pt}\selectfont[#2, #3]%
  \end{tabular}}
\newcommand{\scorehead}[1]{%
  \toprule
  \makebox[0.21\linewidth][l]{\textbf{#1}} & \textbf{Backbone} & \textbf{Avg.} & \textbf{CV-Bench}
  & \textbf{OCRBench~v2} & \textbf{VRT-Bench} & \textbf{Avg. offsets (pp)}\\
  \midrule}

\begin{intervaltable}
\caption{End-to-end results and conditional 95\% intervals for Table~\ref{tab:cross_domain_comparison}. Indented rows use the preceding framework. The target evaluation includes 400 CV-Bench questions, 400 OCRBench~v2 questions and 304 VRT-Bench questions.}
\label{tab:interval_main}
\begin{NiceTabular*}{\linewidth}{@{\extracolsep{\fill}}llccccc@{}}
\CodeBefore
  \rowcolor{gray!15}{14-16}
\Body
\scorehead{Method}
Qwen2-VL & Qwen2-VL-7B & \scorelimits{\textcolor{.}{54.35}}{\textcolor{.}{52.29}}{\textcolor{.}{56.44}}{\textcolor{.}{4.15}} & \scorelimits{\textcolor{.}{77.75}}{\textcolor{.}{73.76}}{\textcolor{.}{81.75}}{\textcolor{.}{7.99}} & \scorelimits{54.41}{51.77}{57.11}{5.34} & \scorelimits{30.88}{27.06}{34.89}{7.83} & $\textcolor{.}{-2.06} \,/\, \textcolor{.}{+2.09}$ \\[1.35pt]
InternVL3 & InternVL3-9B & \scorelimits{\textcolor{.}{54.25}}{\textcolor{.}{52.00}}{\textcolor{.}{56.54}}{\textcolor{.}{4.54}} & \scorelimits{\textcolor{.}{83.75}}{\textcolor{.}{80.13}}{\textcolor{.}{87.23}}{\textcolor{.}{7.10}} & \scorelimits{43.29}{40.63}{45.92}{5.29} & \scorelimits{35.71}{30.75}{41.02}{10.27} & $\textcolor{.}{-2.25} \,/\, \textcolor{.}{+2.29}$ \\[1.35pt]
LLaVA-OV & Qwen2-7B & \scorelimits{\textcolor{.}{46.45}}{\textcolor{.}{44.19}}{\textcolor{.}{48.90}}{\textcolor{.}{4.71}} & \scorelimits{\textcolor{.}{77.00}}{\textcolor{.}{72.91}}{\textcolor{.}{81.12}}{\textcolor{.}{8.21}} & \scorelimits{34.00}{31.01}{37.06}{6.05} & \scorelimits{28.36}{23.74}{33.68}{9.94} & $\textcolor{.}{-2.26} \,/\, \textcolor{.}{+2.45}$ \\[1.35pt]
SliME & Llama3-8B & \scorelimits{\textcolor{.}{41.83}}{\textcolor{.}{39.56}}{\textcolor{.}{44.13}}{\textcolor{.}{4.57}} & \scorelimits{\textcolor{.}{74.25}}{\textcolor{.}{69.95}}{\textcolor{.}{78.37}}{\textcolor{.}{8.42}} & \scorelimits{20.73}{17.85}{23.68}{5.83} & \scorelimits{30.50}{25.92}{35.27}{9.35} & $\textcolor{.}{-2.27} \,/\, \textcolor{.}{+2.30}$ \\[1.35pt]
Qwen3.5 & Qwen3.5-9B & \scorelimits{\textcolor{.}{64.36}}{\textcolor{.}{61.81}}{\textcolor{.}{66.98}}{\textcolor{.}{5.17}} & \scorelimits{83.25}{\textcolor{.}{79.70}}{\textcolor{.}{86.67}}{\textcolor{.}{6.97}} & \scorelimits{\textcolor{.}{69.76}}{66.83}{72.77}{5.94} & \scorelimits{40.07}{34.14}{46.25}{12.11} & $\textcolor{.}{-2.54} \,/\, \textcolor{.}{+2.62}$ \\[1.35pt]
\midrule
ToolScope & Qwen3.5-9B & \scorelimits{\textcolor{.}{48.70}}{\textcolor{.}{46.71}}{\textcolor{.}{50.81}}{\textcolor{.}{4.10}} & \scorelimits{85.00}{\textcolor{.}{81.63}}{\textcolor{.}{88.23}}{\textcolor{.}{6.61}} & \scorelimits{\textcolor{.}{50.26}}{46.37}{53.79}{7.42} & \scorelimits{10.84}{7.59}{14.90}{7.32} & $\textcolor{.}{-1.99} \,/\, \textcolor{.}{+2.11}$ \\[1.35pt]
\quad + \textcolor{.}{Best Fixed Tool} & Qwen3.5-9B & \scorelimits{\textcolor{.}{59.99}}{\textcolor{.}{57.67}}{\textcolor{.}{62.32}}{\textcolor{.}{4.65}} & \scorelimits{\textcolor{.}{85.75}}{\textcolor{.}{82.47}}{\textcolor{.}{88.87}}{\textcolor{.}{6.40}} & \scorelimits{\textcolor{.}{60.26}}{56.97}{63.67}{6.70} & \scorelimits{33.95}{28.84}{39.28}{10.45} & $\textcolor{.}{-2.32} \,/\, \textcolor{.}{+2.33}$ \\[1.35pt]
\quad + \pdtr & Qwen3.5-9B & \scorelimits{\textcolor{.}{63.13}}{\textcolor{.}{60.87}}{\textcolor{.}{65.38}}{\textcolor{.}{4.51}} & \scorelimits{87.25}{\textcolor{.}{84.12}}{\textcolor{.}{90.26}}{\textcolor{.}{6.14}} & \scorelimits{\textcolor{.}{62.34}}{59.22}{65.78}{6.56} & \scorelimits{39.81}{35.00}{44.69}{9.69} & $\textcolor{.}{-2.27} \,/\, \textcolor{.}{+2.24}$ \\[1.35pt]
\midrule
OctoTools & Qwen3.5-9B & \scorelimits{59.02}{\textcolor{.}{56.54}}{\textcolor{.}{61.54}}{\textcolor{.}{5.00}} & \scorelimits{74.00}{\textcolor{.}{69.74}}{\textcolor{.}{78.23}}{\textcolor{.}{8.50}} & \scorelimits{53.66}{50.34}{56.92}{6.58} & \scorelimits{49.41}{44.17}{54.64}{10.47} & $\textcolor{.}{-2.48} \,/\, \textcolor{.}{+2.52}$ \\[1.35pt]
\quad + Toolset Optimization & Qwen3.5-9B & \scorelimits{64.65}{\textcolor{.}{62.12}}{\textcolor{.}{67.12}}{\textcolor{.}{5.00}} & \scorelimits{79.25}{\textcolor{.}{75.32}}{\textcolor{.}{83.04}}{\textcolor{.}{7.72}} & \scorelimits{62.30}{58.84}{65.77}{6.93} & \scorelimits{52.39}{47.09}{57.70}{10.61} & $\textcolor{.}{-2.53} \,/\, \textcolor{.}{+2.47}$ \\[1.35pt]
\quad + \textcolor{.}{Best Fixed Tool} & Qwen3.5-9B & \scorelimits{\textcolor{.}{65.77}}{63.34}{68.26}{4.93} & \scorelimits{79.50}{75.55}{83.48}{7.93} & \scorelimits{\textcolor{.}{65.77}}{62.55}{69.16}{6.61} & \scorelimits{52.04}{46.74}{57.33}{10.59} & $\textcolor{.}{-2.43} \,/\, \textcolor{.}{+2.49}$ \\[1.35pt]
\quad + \pdtr & Qwen3.5-9B & \scorelimits{\textcolor{.}{68.48}}{\textcolor{.}{66.05}}{\textcolor{.}{70.92}}{\textcolor{.}{4.86}} & \scorelimits{83.75}{\textcolor{.}{80.17}}{\textcolor{.}{87.16}}{\textcolor{.}{6.99}} & \scorelimits{\textcolor{.}{67.38}}{63.98}{70.77}{6.79} & \scorelimits{54.32}{48.97}{59.68}{10.71} & $\textcolor{.}{-2.43} \,/\, \textcolor{.}{+2.43}$ \\[1.35pt]
\midrule
\sysname (Ours) & Qwen2-VL-7B & \scorelimits{65.81}{\textcolor{.}{63.50}}{\textcolor{.}{68.04}}{\textcolor{.}{4.54}} & \scorelimits{84.75}{\textcolor{.}{81.27}}{\textcolor{.}{88.13}}{\textcolor{.}{6.86}} & \scorelimits{68.32}{65.00}{71.55}{6.54} & \scorelimits{44.35}{39.79}{49.29}{9.50} & $-2.30 \,/\, \textcolor{.}{+2.23}$ \\[1.35pt]
\sysname (Ours) & InternVL3-9B & \scorelimits{63.46}{61.40}{65.59}{4.19} & \scorelimits{86.50}{83.10}{89.71}{6.61} & \scorelimits{64.13}{60.57}{67.51}{6.94} & \scorelimits{39.75}{35.72}{44.10}{8.37} & $-2.06 \,/\, +2.13$ \\[1.35pt]
\sysname (Ours) & Qwen3.5-9B & \scorelimits{\textbf{\textcolor{.}{75.33}}}{\textcolor{.}{73.28}}{\textcolor{.}{77.30}}{\textcolor{.}{4.02}} & \scorelimits{\textbf{91.25}}{\textcolor{.}{88.47}}{\textcolor{.}{93.85}}{\textcolor{.}{5.38}} & \scorelimits{\textbf{\textcolor{.}{77.05}}}{74.24}{79.92}{5.68} & \scorelimits{\textbf{57.70}}{53.16}{62.22}{9.06} & $\textcolor{.}{-2.05} \,/\, \textcolor{.}{+1.97}$ \\[1.35pt]
\bottomrule
\end{NiceTabular*}
\end{intervaltable}

\begin{intervaltable}
\caption{\textcolor{.}{Conditional 95\% intervals for Table~\ref{tab:agent_ablation}. The backbone uses SAM~3 for \mbox{VRT-Bench} masks. Desc.\ selects tools by description.}}
\label{tab:interval_ablation}
\begin{NiceTabular*}{\linewidth}{@{\extracolsep{\fill}}llccccc@{}}
\CodeBefore
  \rowcolor{gray!15}{7}
\Body
\scorehead{Configuration}
Backbone + SAM~3 & Qwen3.5-9B & \scorelimits{\textcolor{.}{64.36}}{\textcolor{.}{61.81}}{\textcolor{.}{66.98}}{\textcolor{.}{5.17}} & \scorelimits{83.25}{\textcolor{.}{79.70}}{\textcolor{.}{86.67}}{\textcolor{.}{6.97}} & \scorelimits{\textcolor{.}{69.76}}{66.83}{72.77}{5.94} & \scorelimits{40.07}{34.14}{46.25}{12.11} & $\textcolor{.}{-2.54} \,/\, \textcolor{.}{+2.62}$ \\[1.35pt]
Backbone + \textcolor{.}{Best Fixed Tool} & Qwen3.5-9B & \scorelimits{\textcolor{.}{60.22}}{57.50}{63.19}{5.69} & \scorelimits{\textcolor{.}{77.75}}{73.61}{81.64}{8.03} & \scorelimits{\textcolor{.}{60.68}}{57.34}{64.05}{6.71} & \scorelimits{42.23}{35.76}{49.13}{13.37} & $\textcolor{.}{-2.72} \,/\, \textcolor{.}{+2.97}$ \\[1.35pt]
\midrule
\sysname w/o \caer & Qwen3.5-9B & \scorelimits{\textcolor{.}{66.93}}{64.56}{69.29}{4.73} & \scorelimits{\textcolor{.}{85.75}}{82.30}{88.93}{6.63} & \scorelimits{\textcolor{.}{72.26}}{69.22}{75.44}{6.22} & \scorelimits{42.79}{37.40}{48.17}{10.77} & $\textcolor{.}{-2.37} \,/\, \textcolor{.}{+2.36}$ \\[1.35pt]
\sysname (Desc.) & Qwen3.5-9B & \scorelimits{\textcolor{.}{59.80}}{57.35}{62.31}{4.96} & \scorelimits{\textcolor{.}{74.50}}{70.14}{78.88}{8.74} & \scorelimits{\textcolor{.}{57.28}}{54.00}{60.68}{6.68} & \scorelimits{47.62}{42.47}{52.74}{10.27} & $\textcolor{.}{-2.45} \,/\, \textcolor{.}{+2.51}$ \\[1.35pt]
\sysname + \textcolor{.}{Best Fixed Tool} & Qwen3.5-9B & \scorelimits{\textcolor{.}{69.85}}{67.54}{72.12}{4.58} & \scorelimits{\textcolor{.}{84.25}}{80.56}{87.63}{7.07} & \scorelimits{\textcolor{.}{74.02}}{71.01}{77.12}{6.11} & \scorelimits{51.27}{46.33}{56.21}{9.88} & $\textcolor{.}{-2.31} \,/\, \textcolor{.}{+2.27}$ \\[1.35pt]
\midrule
\sysname (\textcolor{.}{Ours,} Full) & Qwen3.5-9B & \scorelimits{\textbf{\textcolor{.}{75.33}}}{\textcolor{.}{73.28}}{\textcolor{.}{77.30}}{\textcolor{.}{4.02}} & \scorelimits{\textbf{91.25}}{\textcolor{.}{88.47}}{\textcolor{.}{93.85}}{\textcolor{.}{5.38}} & \scorelimits{\textbf{\textcolor{.}{77.05}}}{74.24}{79.92}{5.68} & \scorelimits{\textbf{57.70}}{53.16}{62.22}{9.06} & $\textcolor{.}{-2.05} \,/\, \textcolor{.}{+1.97}$ \\[1.35pt]
\bottomrule
\end{NiceTabular*}
\end{intervaltable}

\finding{Aggregation.}
Avg.\ gives each benchmark one third of the weight.
OCRBench~v2 gives the four capability scores equal weight.
CV-Bench Overall is the arithmetic mean of the accuracies for Counting, Spatial Relation, Depth and Relative Distance.
VRT-Bench pools matched IoUs and the counts of matched, extra and missed masks before computing $\mathrm{PQ}^{*}$ (Eq.~\eqref{eq:app-vrt-pq}).
Limits, offsets and widths are reported to two decimal places.

\clearpage
\subsection{Paired Differences in Average Score}
\label{app:paired_differences}
\noindent
Table~\ref{tab:interval_pairs} compares average scores in percentage points.
A positive difference favors method~$A$. For example, the estimated gain of \sysname over Qwen3.5-9B is $\textcolor{.}{10.97}$~pp, with a conditional 95\% interval of $[8.40,13.48]$~pp.
The corresponding gains over OctoTools and ToolScope with the full library are $\textcolor{.}{16.31}$ and $\textcolor{.}{26.63}$~pp.

\begin{intervaltable}
\caption{\textcolor{.}{Paired differences in Avg.\ ($A-B$, percentage points) and conditional 95\% intervals from 10,000 paired bootstrap samples. Positive values favor $A$. The default backbone is Qwen3.5-9B.}}
\label{tab:interval_pairs}
\fontsize{9pt}{11pt}\selectfont
\renewcommand{\arraystretch}{1.47}
\begin{tabular*}{\linewidth}{@{\extracolsep{\fill}}llrcr@{}}
\toprule
\textbf{Method $A$} & \textbf{Method $B$} & \textbf{$A-B$} & \textbf{95\% interval} & \textbf{Width}\\
\midrule
\sysname & Qwen3.5-9B & $\textcolor{.}{+10.97}$ & $[\textcolor{.}{+8.40}, \textcolor{.}{+13.48}]$ & \textcolor{.}{5.08} \\
\sysname & OctoTools & $\textcolor{.}{+16.31}$ & $[\textcolor{.}{+13.81}, \textcolor{.}{+19.40}]$ & \textcolor{.}{5.59} \\
\sysname & ToolScope & $\textcolor{.}{+26.63}$ & $[\textcolor{.}{+24.25}, \textcolor{.}{+29.22}]$ & \textcolor{.}{4.97} \\
\sysname & OctoTools + \pdtr & $\textcolor{.}{+6.85}$ & $[\textcolor{.}{+4.01}, \textcolor{.}{+9.65}]$ & \textcolor{.}{5.64} \\
OctoTools & Qwen3.5-9B & $\textcolor{.}{-5.34}$ & $[\textcolor{.}{-8.17}, \textcolor{.}{-2.41}]$ & \textcolor{.}{5.76} \\
ToolScope & Qwen3.5-9B & $\textcolor{.}{-15.66}$ & $[\textcolor{.}{-18.46}, \textcolor{.}{-12.91}]$ & \textcolor{.}{5.56} \\
\sysname (Qwen2-VL) & Qwen2-VL-7B & $+11.46$ & $[\textcolor{.}{+8.97}, \textcolor{.}{+13.98}]$ & \textcolor{.}{5.01} \\
\sysname (InternVL3) & InternVL3-9B & $+9.21$ & $[+6.54, +11.88]$ & 5.35 \\
\midrule
ToolScope + \pdtr & ToolScope & $\textcolor{.}{+14.43}$ & $[\textcolor{.}{+11.75}, \textcolor{.}{+17.11}]$ & \textcolor{.}{5.36} \\
ToolScope + \pdtr & ToolScope + \textcolor{.}{Best Fixed Tool} & $\textcolor{.}{+3.14}$ & $[\textcolor{.}{+0.57}, \textcolor{.}{+5.68}]$ & \textcolor{.}{5.11} \\
OctoTools + \pdtr & OctoTools & $\textcolor{.}{+9.46}$ & $[\textcolor{.}{+6.55}, \textcolor{.}{+12.32}]$ & \textcolor{.}{5.77} \\
OctoTools + \pdtr & OctoTools + \textcolor{.}{Best Fixed Tool} & $+2.71$ & $[\textcolor{.}{-0.20}, \textcolor{.}{+5.65}]$ & \textcolor{.}{5.85} \\
OctoTools + \pdtr & OctoTools + Toolset Optimization & $\textcolor{.}{+3.83}$ & $[\textcolor{.}{+0.96}, \textcolor{.}{+6.71}]$ & \textcolor{.}{5.75} \\
\sysname & OctoTools + Toolset Optimization & $\textcolor{.}{+10.68}$ & $[\textcolor{.}{+8.22}, \textcolor{.}{+13.18}]$ & \textcolor{.}{4.97} \\
\sysname & OctoTools + \textcolor{.}{Best Fixed Tool} & $+9.56$ & $[\textcolor{.}{+7.00}, \textcolor{.}{+12.22}]$ & \textcolor{.}{5.21} \\
\sysname & ToolScope + \pdtr & $\textcolor{.}{+12.20}$ & $[\textcolor{.}{+9.70}, \textcolor{.}{+14.74}]$ & 5.04 \\
\sysname & ToolScope + \textcolor{.}{Best Fixed Tool} & $\textcolor{.}{+15.34}$ & $[\textcolor{.}{+12.77}, \textcolor{.}{+17.86}]$ & \textcolor{.}{5.10} \\
\midrule
\sysname (Full) & \sysname (Desc.) & $\textcolor{.}{+15.53}$ & $[\textcolor{.}{+12.91}, \textcolor{.}{+18.27}]$ & \textcolor{.}{5.36} \\
\sysname (Full) & \sysname w/o \caer & $\textcolor{.}{+8.40}$ & $[\textcolor{.}{+5.88}, \textcolor{.}{+10.95}]$ & \textcolor{.}{5.06} \\
\sysname (Full) & \sysname + \textcolor{.}{Best Fixed Tool} & $\textcolor{.}{+5.48}$ & $[\textcolor{.}{+3.04}, \textcolor{.}{+7.87}]$ & \textcolor{.}{4.83} \\
\sysname + \textcolor{.}{Best Fixed Tool} & Backbone + \textcolor{.}{Best Fixed Tool} & $\textcolor{.}{+9.63}$ & $[+6.83, +12.31]$ & 5.48 \\
\sysname (Full) & Backbone + \textcolor{.}{Best Fixed Tool} & $\textcolor{.}{+15.11}$ & $[\textcolor{.}{+12.22}, \textcolor{.}{+18.06}]$ & \textcolor{.}{5.84} \\
\sysname w/o \caer & Backbone & $\textcolor{.}{+2.57}$ & $[\textcolor{.}{+0.12}, \textcolor{.}{+5.24}]$ & \textcolor{.}{5.12} \\
\sysname (Desc.) & Backbone & $\textcolor{.}{-4.56}$ & $[\textcolor{.}{-7.29}, \textcolor{.}{-1.83}]$ & \textcolor{.}{5.46} \\
\bottomrule
\end{tabular*}
\par\smallskip
\end{intervaltable}

\finding{Paired bootstrap.}
For each benchmark, the paired bootstrap draws question IDs with replacement and uses the same draw for both methods. Each replicate yields a new score for each benchmark and a new three-benchmark average.
For replicate $b$, the paired difference is
$\Delta_b=\mathrm{Avg}_b(A)-\mathrm{Avg}_b(B)$.
The percentile method takes the 2.5th and 97.5th percentiles of 10,000 differences.
Pairing preserves the tendency of two methods to succeed or fail on the same questions. Subtracting the limits of their separate intervals would discard this information.

\par\arrayrulecolor{black}
\endgroup
\twocolumn[{%
\section{Detailed Toolset-Level Evaluation of \pdtr}
\label{app:toolset-results}

\textcolor{.}{The required Toolset is given in Sections~\ref{app:results-detection}--\ref{app:lodo}. For each Toolset we evaluate ten fixed tools,} \textcolor{.}{Description-based Selection (Desc.)}, and PDTR on identical evaluation images\textcolor{.}{, using a fixed random seed of 42}. We report Quality Retention (QR, \%) following Eq.~\eqref{eq:app-quality-retention} and native dataset-level metrics on a 0--1 scale. Overall QR uses the complete ten-tool per-image oracle; Weighted aggregates native dataset scores by the evaluated image counts. \textcolor{.}{Dataset-wise Best selects the highest-scoring fixed tool separately for each dataset using the metric reported in each table.} Boldface marks the best results before rounding. Gray rows denote \pdtr.

\textcolor{.}{For Description-based Selection, Qwen3.5-9B chooses one of the ten tools using the image, task and \textcolor{.}{tool cards (names, descriptions, input and output formats and examples).} \pdtr ranks the same candidates using the image and task. Invalid selections or responses score zero. Section~\ref{app:scaling-results} separately evaluates selection across Toolsets.}

\subsection{Object Detection Toolset}
\label{app:results-detection}
\begingroup
\centering
\expandafter\def\csname @captype\endcsname{table}
\normalsize
\setlength{\tabcolsep}{3.5pt}
\renewcommand{\arraystretch}{1.08}
\ifdefined\sysnameplain
\fontsize{9pt}{10.4pt}\selectfont
\renewcommand{\arraystretch}{1.03}
\fi
\setlength{\aboverulesep}{0.2ex}
\setlength{\belowrulesep}{0.2ex}

\vspace{4pt}
\caption{\textcolor{.}{Object detection Quality Retention (\%, $\uparrow$). Overall uses the best of ten tools per image as its reference across all four datasets. \textcolor{.}{Dataset-wise Best} retrospectively selects each dataset's best fixed tool.}}
\label{tab:toolset-detection-qr}
\begin{tabularx}{\textwidth}{@{}>{\raggedright\arraybackslash}p{0.29\textwidth}*{5}{>{\centering\arraybackslash}X}@{}}
\toprule
Method & COCO & DOTA & DWD & URPC & Overall \\
\midrule
Grounding DINO~\cite{liu2024groundingdino} & \textbf{94.53} & 10.95 & 67.30 & 4.71 & 45.43 \\
OWLv2~\cite{minderer2023owlv2} & 75.05 & 8.96 & \underline{83.42} & 2.12 & 40.99 \\
YOLO-World v2~\cite{cheng2024yoloworld} & 84.17 & 2.86 & 75.91 & 0.00 & 40.71 \\
SPIR-DFM~\cite{chen2025spirdfm} & 0.00 & 0.00 & 0.00 & \textbf{94.95} & 30.44 \\
SU-YOLO~\cite{li2025suyolo} & 0.00 & 0.00 & 0.00 & 85.06 & 27.27 \\
LSKNet~\cite{li2023lsknet} & 0.00 & \textbf{97.46} & 0.00 & 0.00 & 17.97 \\
PG-DRFNet~\cite{wang2025pgdrfnet} & 0.01 & 79.18 & 0.01 & 0.00 & 14.60 \\
YOLA~\cite{hong2024yola} & 26.03 & 0.10 & 46.81 & 0.00 & 16.64 \\
PointOBB-v2~\cite{ren2025pointobbv2} & 0.00 & 45.68 & 0.00 & 0.00 & 8.42 \\
MASFNet~\cite{liu2025masfnet} & 14.64 & 0.00 & 40.71 & 0.00 & 11.94 \\
\midrule
\textcolor{.}{Description-based Selection} & \textcolor{.}{77.87} & \textcolor{.}{48.34} & \textcolor{.}{42.72} & \textcolor{.}{76.97} & \textcolor{.}{65.82} \\
\textcolor{.}{Dataset-wise Best} & \textbf{94.53} & \textbf{97.46} & \underline{83.42} & \textbf{94.95} & \underline{93.21} \\
\midrule
\rowcolor{gray!15}
\pdtr \textcolor{.}{(Ours)} & \underline{94.46} & \underline{97.36} & \textbf{86.91} & \underline{94.93} & \textbf{93.79} \\
\bottomrule
\end{tabularx}
\par
\vspace{12pt}
\caption{Object Detection Toolset: dataset-level AP$_{50}$ ($\uparrow$). Weighted uses the evaluated image counts.}
\label{tab:toolset-detection}
\begin{tabularx}{\textwidth}{@{}>{\raggedright\arraybackslash}p{0.29\textwidth}*{5}{>{\centering\arraybackslash}X}@{}}
\toprule
Method & COCO & DOTA & DWD & URPC & Weighted \\
\midrule
Grounding DINO~\cite{liu2024groundingdino} & \textbf{0.6101} & 0.0484 & \underline{0.2598} & 0.0178 & 0.2516 \\
OWLv2~\cite{minderer2023owlv2} & 0.5285 & 0.0398 & 0.2260 & 0.0188 & 0.2188 \\
YOLO-World v2~\cite{cheng2024yoloworld} & 0.4799 & 0.0123 & 0.2230 & 0.0000 & 0.1946 \\
SPIR-DFM~\cite{chen2025spirdfm} & 0.0000 & 0.0000 & 0.0000 & \textbf{0.6685} & 0.1830 \\
SU-YOLO~\cite{li2025suyolo} & 0.0000 & 0.0000 & 0.0000 & \underline{0.5923} & 0.1621 \\
LSKNet~\cite{li2023lsknet} & 0.0000 & \textbf{0.5863} & 0.0000 & 0.0000 & 0.1049 \\
PG-DRFNet~\cite{wang2025pgdrfnet} & 0.0001 & 0.4534 & 0.0000 & 0.0000 & 0.0812 \\
YOLA~\cite{hong2024yola} & 0.0609 & 0.0003 & 0.1221 & 0.0000 & 0.0501 \\
PointOBB-v2~\cite{ren2025pointobbv2} & 0.0000 & 0.2348 & 0.0000 & 0.0000 & 0.0420 \\
MASFNet~\cite{liu2025masfnet} & 0.0199 & 0.0000 & 0.0954 & 0.0000 & 0.0316 \\
\midrule
\textcolor{.}{Description-based Selection} & \textcolor{.}{0.5096} & \textcolor{.}{0.2812} & \textcolor{.}{0.1137} & \textcolor{.}{0.5307} & \textcolor{.}{0.3661} \\
\textcolor{.}{Dataset-wise Best} & \textcolor{.}{\textbf{0.6101}} & \textcolor{.}{\textbf{0.5863}} & \textcolor{.}{\underline{0.2598}} & \textcolor{.}{\textbf{0.6685}} & \textcolor{.}{\underline{0.5260}} \\
\midrule
\rowcolor{gray!15}
\pdtr \textcolor{.}{(Ours)} & \underline{0.6095} & \underline{0.5862} & \textbf{0.2799} & \textbf{0.6685} & \textbf{0.5312} \\
\bottomrule
\end{tabularx}
\par
\endgroup
\vspace{0.5\baselineskip}
}]

\emph{(i) Quality retention.} Table~\ref{tab:toolset-detection-qr} reports results on COCO (500 images), DOTA (327), DWD (500), and URPC (500). \pdtr achieves \textbf{93.79\%} Overall QR, improving over the strongest fixed detector, Grounding DINO (45.43\%), by \textbf{48.36 percentage points}. Its dataset QR ranges from 86.91\% to 97.36\%. \textcolor{.}{Description-based Selection reaches 65.82\%. Its gains over Grounding~DINO on DOTA and URPC, where the specialists live up to their descriptions, outweigh its losses on COCO and DWD. It still trails the best fixed detector on each dataset.}

\newpage
\emph{(ii) Native detection performance.} Table~\ref{tab:toolset-detection} shows complementary detector strengths: Grounding DINO leads on COCO, LSKNet on DOTA, and SPIR-DFM on URPC. \pdtr achieves the highest DWD AP$_{50}$ of \textbf{0.2799} and closely approaches these leading fixed results on the other datasets. Its weighted AP$_{50}$ reaches \textbf{0.5312}, compared with 0.2516 for the strongest fixed detector \textcolor{.}{and 0.5260 for Dataset-wise Best. On DWD, Grounding DINO leads the fixed detectors in dataset-level AP$_{50}$ (0.2598), while OWLv2 leads in QR (83.42\%), which uses a per-image AP$_{50}$ proxy.}

\clearpage

\twocolumn[{%
\subsection{OCR Toolset}
\label{app:results-ocr}
\begingroup
\centering
\expandafter\def\csname @captype\endcsname{table}
\normalsize
\setlength{\tabcolsep}{3.5pt}
\renewcommand{\arraystretch}{1.08}
\setlength{\aboverulesep}{0.2ex}
\setlength{\belowrulesep}{0.2ex}

\vspace{4pt}
\caption{\textcolor{.}{OCR Quality Retention (\%, $\uparrow$). Overall uses the best of ten tools per image as its reference across all four datasets. \textcolor{.}{Dataset-wise Best} retrospectively selects each dataset's best fixed tool.}}
\label{tab:toolset-ocr-qr}
\begin{tabularx}{\textwidth}{@{}>{\raggedright\arraybackslash}p{0.29\textwidth}*{5}{>{\centering\arraybackslash}X}@{}}
\toprule
Method & COCO-Text v2 & CVL & ICDAR2015 & Total-Text & Overall \\
\midrule
DeepSolo~\cite{ye2023deepsolo} & \underline{83.71} & \underline{73.82} & 79.91 & \textbf{96.31} & 84.95 \\
YOLO26~\cite{tool_yolo26} & 82.66 & \textbf{99.85} & 75.23 & 79.10 & 84.33 \\
ABCNet~\cite{liu2022abcnetv2} & 64.50 & 41.41 & \textbf{92.36} & 77.32 & 66.25 \\
MMOCR~\cite{kuang2021mmocr} & 51.86 & 49.09 & 64.09 & 49.24 & 51.75 \\
docTR~\cite{mindee_doctr} & 38.69 & 62.74 & 38.30 & 36.21 & 42.70 \\
PaddleOCR-v5~\cite{cui2026ppocrv5} & 47.07 & 0.65 & 44.00 & 49.20 & 38.22 \\
EasyOCR~\cite{jaidedai_easyocr} & 28.37 & 20.42 & 24.66 & 36.17 & 28.64 \\
Tesseract~\cite{smith2007tesseract} & 4.33 & 38.18 & 1.68 & 8.03 & 11.79 \\
Kraken~\cite{kiessling_kraken} & \textcolor{.}{1.90} & \textcolor{.}{46.51} & \textcolor{.}{0.39} & \textcolor{.}{2.24} & \textcolor{.}{10.65} \\
Surya~\cite{datalab_surya} & 4.50 & 0.50 & 3.51 & 6.01 & 4.04 \\
\midrule
\textcolor{.}{Description-based Selection} & \textcolor{.}{21.57} & \textcolor{.}{46.51} & \textcolor{.}{44.25} & \textcolor{.}{57.69} & \textcolor{.}{38.86} \\
\textcolor{.}{Dataset-wise Best} & \underline{83.71} & \textbf{99.85} & \textbf{92.36} & \textbf{96.31} & \underline{91.28} \\
\midrule
\rowcolor{gray!15}
\pdtr \textcolor{.}{(Ours)} & \textbf{84.93} & \textbf{99.85} & \underline{90.58} & \underline{95.28} & \textbf{91.33} \\
\bottomrule
\end{tabularx}
\par
\vspace{12pt}
\caption{\textcolor{.}{Text-aware OCR F1 ($\uparrow$). Box IoU and text similarity must both reach 0.5. Weighted uses the number of images per dataset.}}
\label{tab:toolset-ocr}
\begin{tabularx}{\textwidth}{@{}>{\raggedright\arraybackslash}p{0.29\textwidth}*{5}{>{\centering\arraybackslash}X}@{}}
\toprule
Method & COCO-Text v2 & CVL & ICDAR2015 & Total-Text & Weighted \\
\midrule
DeepSolo~\cite{ye2023deepsolo} & \underline{0.6324} & \underline{0.4048} & 0.6989 & \textbf{0.8057} & 0.6207 \\
YOLO26~\cite{tool_yolo26} & 0.6245 & \textbf{0.5475} & 0.6580 & 0.6618 & 0.6162 \\
ABCNet~\cite{liu2022abcnetv2} & 0.4873 & 0.2271 & \textbf{0.8079} & 0.6469 & 0.4840 \\
MMOCR~\cite{kuang2021mmocr} & 0.3918 & 0.2692 & 0.5605 & 0.4120 & 0.3781 \\
docTR~\cite{mindee_doctr} & 0.2923 & 0.3441 & 0.3350 & 0.3030 & 0.3120 \\
PaddleOCR-v5~\cite{cui2026ppocrv5} & 0.3556 & 0.0035 & 0.3849 & 0.4116 & 0.2793 \\
EasyOCR~\cite{jaidedai_easyocr} & 0.2143 & 0.1120 & 0.2157 & 0.3026 & 0.2093 \\
Tesseract~\cite{smith2007tesseract} & 0.0327 & 0.2093 & 0.0147 & 0.0672 & 0.0862 \\
Kraken~\cite{kiessling_kraken} & \textcolor{.}{0.0144} & \textcolor{.}{0.2551} & \textcolor{.}{0.0034} & \textcolor{.}{0.0187} & \textcolor{.}{0.0778} \\
Surya~\cite{datalab_surya} & 0.0340 & 0.0027 & 0.0307 & 0.0502 & 0.0295 \\
\midrule
\textcolor{.}{Description-based Selection} & \textcolor{.}{0.1630} & \textcolor{.}{0.2551} & \textcolor{.}{0.3870} & \textcolor{.}{0.4826} & \textcolor{.}{0.2839} \\
\textcolor{.}{Dataset-wise Best} & \textcolor{.}{\underline{0.6324}} & \textcolor{.}{\textbf{0.5475}} & \textcolor{.}{\textbf{0.8079}} & \textcolor{.}{\textbf{0.8057}} & \textcolor{.}{\underline{0.6669}} \\
\midrule
\rowcolor{gray!15}
\pdtr \textcolor{.}{(Ours)} & \textbf{0.6416} & \textbf{0.5475} & \underline{0.7923} & \underline{0.7971} & \textbf{0.6673} \\
\bottomrule
\end{tabularx}
\par
\endgroup
\vspace{0.5\baselineskip}
}]

\emph{(i) Quality retention.} Table~\ref{tab:toolset-ocr-qr} evaluates COCO-Text v2 (500 images), CVL (320), ICDAR2015 (98), and Total-Text (300). \pdtr achieves \textbf{91.33\%} Overall QR, exceeding DeepSolo (84.95\%) by \textbf{6.38 percentage points}. It reaches 99.85\% on CVL and maintains 90.58\% and 95.28\% on ICDAR2015 and Total-Text, respectively. \textcolor{.}{Description-based Selection} reaches \textcolor{.}{38.86\%} Overall QR.

\newpage
\emph{(ii) Native OCR performance.} Table~\ref{tab:toolset-ocr} shows that the leading fixed pipeline varies with the text domain: YOLO26 leads on CVL (0.5475), ABCNet on ICDAR2015 (0.8079), and DeepSolo on Total-Text (0.8057). \pdtr achieves the best COCO-Text v2 F1 of \textbf{0.6416}, matches YOLO26 on CVL at the reported precision, and remains close to the leading results on the other two datasets. Its weighted F1 reaches \textbf{0.6673}, compared with 0.6207 for DeepSolo \textcolor{.}{and 0.6669 for Dataset-wise Best.}

\clearpage

\twocolumn[{%
\subsection{Image Segmentation Toolset}
\label{app:results-segmentation}
\begingroup
\centering
\expandafter\def\csname @captype\endcsname{table}
\normalsize
\setlength{\tabcolsep}{3.5pt}
\renewcommand{\arraystretch}{1.08}
\setlength{\aboverulesep}{0.2ex}
\setlength{\belowrulesep}{0.2ex}

\vspace{4pt}
\caption{\textcolor{.}{Image segmentation Quality Retention (\%, $\uparrow$). Overall uses the best of ten tools per image as its reference across all four datasets. \textcolor{.}{Dataset-wise Best} retrospectively selects each dataset's best fixed tool.}}
\label{tab:toolset-segmentation-qr}
\begin{tabularx}{\textwidth}{@{}>{\raggedright\arraybackslash}p{0.29\textwidth}*{5}{>{\centering\arraybackslash}X}@{}}
\toprule
Method & ADE20K & Cityscapes & LoveDA & PASCAL VOC & Overall \\
\midrule
SAM 3~\cite{carion2026sam3} & \textcolor{.}{83.22} & \textbf{97.59} & 48.98 & \textbf{\textcolor{.}{94.18}} & \textcolor{.}{83.27} \\
Mask2Former~\cite{cheng2022mask2former} & \textbf{\textcolor{.}{92.43}} & 66.72 & 34.81 & \textcolor{.}{41.05} & \textcolor{.}{58.54} \\
RobustSAM~\cite{chen2024robustsam} & \textcolor{.}{58.70} & 39.35 & \textcolor{.}{14.20} & \textcolor{.}{84.83} & \textcolor{.}{54.08} \\
OneFormer~\cite{jain2023oneformer} & \textcolor{.}{75.10} & 62.03 & 12.03 & \textcolor{.}{32.73} & \textcolor{.}{45.91} \\
CAT-Seg~\cite{cho2024catseg} & \textcolor{.}{71.20} & \textcolor{.}{49.59} & \textcolor{.}{45.62} & \textcolor{.}{16.09} & \textcolor{.}{43.34} \\
OMG-Seg~\cite{li2024omgseg} & \textcolor{.}{10.43} & 29.40 & 0.00 & \textcolor{.}{83.81} & \textcolor{.}{36.54} \\
ODISE~\cite{xu2023odise} & \textcolor{.}{17.86} & 16.82 & 0.00 & \textcolor{.}{79.33} & \textcolor{.}{34.13} \\
\textcolor{.}{PSPNet~\cite{zhao2017pspnet}} & \textcolor{.}{16.11} & 86.67 & 1.64 & 9.47 & \textcolor{.}{26.96} \\
DeepLab~\cite{chen2018deeplabv3plus} & \textcolor{.}{10.14} & 76.55 & 1.31 & \textcolor{.}{7.56} & \textcolor{.}{22.49} \\
MTP~\cite{wang2024mtp} & 0.31 & 1.40 & \textbf{94.43} & 0.00 & \textcolor{.}{19.03} \\
\midrule
\textcolor{.}{Description-based Selection} & \textcolor{.}{57.13} & \textcolor{.}{52.09} & \textcolor{.}{77.94} & \textcolor{.}{19.97} & \textcolor{.}{48.00} \\
\textcolor{.}{Dataset-wise Best} & \textbf{\textcolor{.}{92.43}} & \textbf{97.59} & \textbf{94.43} & \textbf{\textcolor{.}{94.18}} & \textbf{\textcolor{.}{94.56}} \\
\midrule
\rowcolor{gray!15}
\pdtr \textcolor{.}{(Ours)} & \textcolor{.}{\underline{92.40}} & \underline{97.26} & \underline{92.66} & \textcolor{.}{\underline{94.04}} & \textcolor{.}{\underline{94.08}} \\
\bottomrule
\end{tabularx}
\par
\vspace{12pt}
\caption{\textcolor{.}{Matched-object IoU for segmentation ($\uparrow$). Unmatched reference masks score zero. Unmatched predictions incur no direct penalty. Weighted uses the number of images per dataset.}}
\label{tab:toolset-segmentation}
\begin{tabularx}{\textwidth}{@{}>{\raggedright\arraybackslash}p{0.29\textwidth}*{5}{>{\centering\arraybackslash}X}@{}}
\toprule
Method & ADE20K & Cityscapes & LoveDA & PASCAL VOC & Weighted \\
\midrule
SAM 3~\cite{carion2026sam3} & 0.5254 & \textbf{0.5501} & 0.2422 & \textbf{0.7689} & 0.5217 \\
Mask2Former~\cite{cheng2022mask2former} & \textbf{0.5836} & 0.3761 & 0.1722 & 0.3351 & 0.3667 \\
RobustSAM~\cite{chen2024robustsam} & 0.3706 & 0.2218 & 0.0702 & 0.6926 & 0.3388 \\
OneFormer~\cite{jain2023oneformer} & 0.4742 & 0.3496 & 0.0595 & 0.2672 & 0.2876 \\
CAT-Seg~\cite{cho2024catseg} & \textcolor{.}{0.4495} & \textcolor{.}{0.2795} & \textcolor{.}{0.2257} & \textcolor{.}{0.1314} & \textcolor{.}{0.2715} \\
OMG-Seg~\cite{li2024omgseg} & 0.0658 & 0.1657 & 0.0000 & 0.6842 & 0.2289 \\
ODISE~\cite{xu2023odise} & 0.1128 & 0.0948 & 0.0000 & 0.6476 & 0.2138 \\
\textcolor{.}{PSPNet~\cite{zhao2017pspnet}} & 0.1017 & 0.4885 & 0.0081 & 0.0773 & 0.1689 \\
DeepLab~\cite{chen2018deeplabv3plus} & 0.0640 & 0.4314 & 0.0065 & 0.0617 & 0.1409 \\
MTP~\cite{wang2024mtp} & 0.0019 & 0.0079 & \textbf{0.4670} & 0.0000 & 0.1192 \\
\midrule
\textcolor{.}{Description-based Selection} & \textcolor{.}{0.3607} & \textcolor{.}{0.2936} & \textcolor{.}{0.3855} & \textcolor{.}{0.1630} & \textcolor{.}{0.3007} \\
\textcolor{.}{Dataset-wise Best} & \textcolor{.}{\textbf{0.5836}} & \textcolor{.}{\textbf{0.5501}} & \textcolor{.}{\textbf{0.4670}} & \textcolor{.}{\textbf{0.7689}} & \textcolor{.}{\textbf{0.5924}} \\
\midrule
\rowcolor{gray!15}
\pdtr \textcolor{.}{(Ours)} & \underline{0.5834} & \underline{0.5482} & \underline{0.4583} & \underline{0.7678} & \underline{0.5894} \\
\bottomrule
\end{tabularx}
\par
\endgroup
\vspace{0.5\baselineskip}
}]

\emph{(i) Quality retention.} Table~\ref{tab:toolset-segmentation-qr} evaluates 500 images each from ADE20K, Cityscapes, LoveDA, and PASCAL VOC. \pdtr achieves \textbf{\textcolor{.}{94.08\%}} Overall QR, improving over SAM~3 (\textcolor{.}{83.27\%}) by \textbf{10.81 percentage points}; \textcolor{.}{Description-based Selection} reaches \textcolor{.}{48.00\%}. \textcolor{.}{\pdtr retains over 92\% of the oracle quality} on every dataset.

\newpage
\emph{(ii) Native segmentation performance.} Table~\ref{tab:toolset-segmentation} reveals complementary fixed-tool strengths: Mask2Former leads on ADE20K, SAM~3 on Cityscapes and PASCAL VOC, and MTP on LoveDA. \pdtr closely approaches the leading result on each dataset \textcolor{.}{and achieves a weighted matched-object IoU of 0.5894, above SAM~3 (0.5217) and 0.0030 below Dataset-wise Best (0.5924). The largest gap to the best fixed tool occurs on LoveDA, where \pdtr scores 0.4583 and MTP scores 0.4670.}

\clearpage

\twocolumn[{%
\subsection{Depth Estimation Toolset}
\label{app:results-depth}
\begingroup
\centering
\expandafter\def\csname @captype\endcsname{table}
\normalsize
\setlength{\tabcolsep}{3.5pt}
\renewcommand{\arraystretch}{1.08}
\setlength{\aboverulesep}{0.2ex}
\setlength{\belowrulesep}{0.2ex}

\vspace{4pt}
\caption{\textcolor{.}{Depth estimation Quality Retention (\%, $\uparrow$). Overall uses the best of ten tools per image as its reference across all four datasets. \textcolor{.}{Dataset-wise Best} retrospectively selects each dataset's best fixed tool.}}
\label{tab:toolset-depth-qr}
\begin{tabularx}{\textwidth}{@{}>{\raggedright\arraybackslash}p{0.29\textwidth}*{5}{>{\centering\arraybackslash}X}@{}}
\toprule
Method & ClearGrasp & DIODE & NYU Depth V2 & USOD10K & Overall \\
\midrule
UniDepthV2~\cite{piccinelli2025unidepthv2} & \textbf{98.83} & 79.67 & 98.46 & 62.64 & 82.90 \\
SharpDepth~\cite{pham2025sharpdepth} & 91.31 & \underline{86.66} & \underline{98.56} & 58.50 & 82.82 \\
MiDaS~\cite{ranftl2022midas,ranftl2021dpt} & 82.67 & 61.76 & 73.61 & \textbf{97.70} & 78.52 \\
Depth4ToM~\cite{costanzino2023depth4tom} & 89.97 & 76.02 & 84.53 & 65.19 & 77.08 \\
Diffusion4RobustDepth~\cite{tosi2024diffusiondepth} & 95.51 & 67.09 & 83.39 & 66.36 & 75.22 \\
Metric3D v2~\cite{hu2024metric3dv2} & 89.83 & \textbf{99.71} & 82.04 & 37.56 & 74.27 \\
Depth Anything V2~\cite{yang2024depthanythingv2} & 88.59 & 63.77 & 66.67 & 63.35 & 67.07 \\
UDepth~\cite{yu2023udepth} & 81.81 & 52.61 & 56.88 & \underline{83.67} & 66.15 \\
WeatherDepth~\cite{wang2023weatherdepth} & 73.52 & 64.48 & 63.11 & 44.01 & 58.83 \\
ACDepth~\cite{jiang2025acdepth} & 72.72 & 63.43 & 65.67 & 37.09 & 57.29 \\
\midrule
\textcolor{.}{Description-based Selection} & \textcolor{.}{85.00} & \textcolor{.}{67.62} & \textcolor{.}{69.11} & \textcolor{.}{64.04} & \textcolor{.}{68.78} \\
\textcolor{.}{Dataset-wise Best} & \textbf{98.83} & \textbf{99.71} & \underline{98.56} & \textbf{97.70} & \underline{98.64} \\
\midrule
\rowcolor{gray!15}
\pdtr \textcolor{.}{(Ours)} & \underline{98.65} & \textbf{99.71} & \textbf{98.70} & \textbf{97.70} & \textbf{98.66} \\
\bottomrule
\end{tabularx}
\par
\vspace{12pt}
\caption{\textcolor{.}{Depth estimation accuracy $\delta_1$ after per-image alignment to the reference depth ($\uparrow$). Weighted uses the number of images per dataset.}}
\label{tab:toolset-depth}
\begin{tabularx}{\textwidth}{@{}>{\raggedright\arraybackslash}p{0.29\textwidth}*{5}{>{\centering\arraybackslash}X}@{}}
\toprule
Method & ClearGrasp & DIODE & NYU Depth V2 & USOD10K & Weighted \\
\midrule
UniDepthV2~\cite{piccinelli2025unidepthv2} & \textbf{0.9830} & 0.6680 & 0.9494 & 0.5262 & 0.7398 \\
SharpDepth~\cite{pham2025sharpdepth} & 0.9082 & \underline{0.7266} & \underline{0.9504} & 0.4914 & 0.7390 \\
MiDaS~\cite{ranftl2022midas,ranftl2021dpt} & 0.8223 & 0.5178 & 0.7098 & \textbf{0.8206} & 0.7007 \\
Depth4ToM~\cite{costanzino2023depth4tom} & 0.8949 & 0.6374 & 0.8151 & 0.5475 & 0.6878 \\
Diffusion4RobustDepth~\cite{tosi2024diffusiondepth} & 0.9500 & 0.5625 & 0.8041 & 0.5574 & 0.6713 \\
Metric3D v2~\cite{hu2024metric3dv2} & 0.8935 & \textbf{0.8360} & 0.7911 & 0.3155 & 0.6628 \\
Depth Anything V2~\cite{yang2024depthanythingv2} & 0.8811 & 0.5347 & 0.6428 & 0.5321 & 0.5985 \\
UDepth~\cite{yu2023udepth} & 0.8137 & 0.4410 & 0.5484 & \underline{0.7028} & 0.5903 \\
WeatherDepth~\cite{wang2023weatherdepth} & 0.7313 & 0.5406 & 0.6086 & 0.3697 & 0.5250 \\
ACDepth~\cite{jiang2025acdepth} & 0.7233 & 0.5318 & 0.6332 & 0.3116 & 0.5113 \\
\midrule
\textcolor{.}{Description-based Selection} & \textcolor{.}{0.8455} & \textcolor{.}{0.5669} & \textcolor{.}{0.6664} & \textcolor{.}{0.5379} & \textcolor{.}{0.6137} \\
\textcolor{.}{Dataset-wise Best} & \textcolor{.}{\textbf{0.9830}} & \textcolor{.}{\textbf{0.8360}} & \textcolor{.}{\underline{0.9504}} & \textcolor{.}{\textbf{0.8206}} & \textcolor{.}{\underline{0.8802}} \\
\midrule
\rowcolor{gray!15}
\pdtr \textcolor{.}{(Ours)} & \underline{0.9812} & \textbf{0.8360} & \textbf{0.9517} & \textbf{0.8206} & \textbf{0.8804} \\
\bottomrule
\end{tabularx}
\par
\endgroup
\vspace{0.5\baselineskip}
}]

\emph{(i) Quality retention.} Table~\ref{tab:toolset-depth-qr} evaluates ClearGrasp (140 images), DIODE (446), NYU Depth V2 (500), and USOD10K (500). \pdtr achieves \textbf{98.66\%} Overall QR, exceeding UniDepthV2 (82.90\%) by \textbf{15.76 percentage points}; \textcolor{.}{Description-based Selection} reaches \textcolor{.}{68.78\%}. \textcolor{.}{For \pdtr, QR ranges} from 97.70\% to 99.71\%, indicating near-oracle quality across all four depth scenarios.

\newpage
\emph{(ii) Native depth performance.} Table~\ref{tab:toolset-depth} shows that UniDepthV2, Metric3D v2, SharpDepth, and MiDaS provide the strongest fixed results on ClearGrasp, DIODE, NYU Depth V2, and USOD10K, respectively. \pdtr achieves a weighted $\delta_1$ of \textbf{0.8804}, compared with 0.7398 for UniDepthV2 \textcolor{.}{and 0.8802 for Dataset-wise Best.} It matches the leading DIODE and USOD10K results at the reported precision and reaches the highest NYU Depth V2 accuracy of \textbf{0.9517}.

\onecolumn
\begingroup
\color{.}
\subsection[Tool Selection Within Datasets]{\textcolor{.}{Tool Selection Within Datasets}}
\label{app:dataset_told}

\textcolor{.}{Table~\ref{tab:e4_dataset_told} summarizes pooled QR across the four Toolsets. We further examine whether \pdtr selects different tools for images from the same dataset.}

\ifdefined\sysnameplain
\par\addvspace{0.5\baselineskip}
\begingroup
\centering
\arrayrulecolor{black}
\expandafter\def\csname @captype\endcsname{table}
\caption{\textcolor{.}{Pooled Quality Retention by Toolset (\%, $\uparrow$). Best Fixed Tool and \textcolor{.}{Dataset-wise Best} retrospectively select one tool per Toolset and per dataset, respectively. Bold marks the highest score in each row.}}
\label{tab:e4_dataset_told}
\vspace{-4pt}
\fontsize{9pt}{10.8pt}\selectfont
\renewcommand{\arraystretch}{1.08}
\setlength{\aboverulesep}{0.2ex}
\setlength{\belowrulesep}{0.2ex}
\begin{tabularx}{\linewidth}{@{}lc*{3}{>{\centering\arraybackslash}X}@{}}
\toprule
\textbf{Toolset}
& \textbf{\textcolor{.}{Description-based Selection}}
& \textbf{Best Fixed Tool}
& \textbf{\textcolor{.}{Dataset-wise Best}}
& \textbf{\pdtr \textcolor{.}{(Ours)}} \\
\midrule
Detection        & \textcolor{.}{65.82} & 45.43 & 93.21 & \textbf{93.79} \\
OCR              & \textcolor{.}{38.86} & 84.95 & 91.28 & \textbf{91.33} \\
Segmentation     & \textcolor{.}{48.00} & \textcolor{.}{83.27} & \textbf{\textcolor{.}{94.56}} & \textcolor{.}{94.08} \\
Depth Estimation & \textcolor{.}{68.78} & 82.90 & 98.64 & \textbf{98.66} \\
\bottomrule
\end{tabularx}
\par\arrayrulecolor{black}
\endgroup
\addvspace{0.5\baselineskip}
\fi

\noindent \pdtr consistently outperforms Description-based Selection and Best Fixed Tool across all four Toolsets. \textcolor{.}{Only in detection does Description-based Selection beat Best Fixed Tool (65.82\% vs.\ 45.43\%), largely owing to Grounding~DINO's poor performance on aerial and underwater images. The descriptions of the two winners give a clue to where they work best -- LSKNet refers to elevated views and SPIR-DFM to marine surveys.}

\textcolor{.}{\textbf{Similar pooled QR values can mask differences in tool choice.} Given the same per-image tool scores in Eq.~\eqref{eq:app-quality-retention}, selecting a single tool throughout a dataset would reproduce that tool's QR. At the reported precision, \pdtr's QR differs from all ten fixed-tool scores on 13 of the 16 datasets, including four in detection, three in OCR, four in segmentation and two in depth estimation (Tables~\ref{tab:toolset-detection-qr}, \ref{tab:toolset-ocr-qr}, \ref{tab:toolset-segmentation-qr} and~\ref{tab:toolset-depth-qr}). This indicates that \pdtr varies its tool choices within these datasets. On DWD, COCO-Text~v2 and NYU Depth V2, \pdtr also achieves higher QR than any single tool.}

\endgroup

\begingroup
\color{.}
\subsection{External Datasets with Frozen Scorers}
\label{app:e4-external}
\noindent
For each Toolset we apply the original scorer to an external dataset without refitting it. \textcolor{.}{Given the image and task text, Description-based Selection chooses among the same ten tools in the specified Toolset.} We identify the best fixed tool retrospectively on each external dataset \textcolor{.}{by QR (Table~\ref{tab:e4_generalization}(a))}. For detection on DIOR, \pdtr trails PG-DRFNet by 8.61 percentage points. For OCR on IMGUR5K, the gap to DeepSolo is 4.02 points. The gaps are smaller for segmentation on Mapillary Vistas (0.34 points behind SAM~3) and depth estimation on ETH3D (0.70 points behind UniDepthV2).
\par\addvspace{0.5\baselineskip}
\begingroup
\centering
\expandafter\def\csname @captype\endcsname{table}
\caption{\textcolor{.}{Per-tool results for Table~\ref{tab:e4_generalization}(a). On DIOR, QR uses a per-image AP$_{50}$ proxy, while the last column reports dataset-level AP$_{50}$. Panels (b)--(d) average text-aware F1, matched-object IoU and aligned $\delta_1$ over images, respectively.}}
\label{tab:e4_external_details}
\vspace{-6pt}
\color{.}
\arrayrulecolor{black}
\normalsize
\setlength{\tabcolsep}{2pt}
\setlength{\aboverulesep}{0.20ex}
\setlength{\belowrulesep}{0.20ex}
\renewcommand{\arraystretch}{0.87}
\newcommand{\externalpanel}[4]{%
  \begin{minipage}[t]{\dimexpr(\linewidth-\columnsep)/2\relax}
  \noindent\strut\textbf{#1}\hfill\emph{#2}\par\vspace{1pt}
  \begin{tabularx}{\linewidth}{X >{\centering\arraybackslash}p{0.22\linewidth} >{\centering\arraybackslash}p{0.29\linewidth}}
  \toprule
  \textbf{Method} & \textbf{QR (\%)} $\uparrow$ & \textbf{#3} $\uparrow$ \\
  \midrule
  #4
  \bottomrule
  \end{tabularx}
  \end{minipage}%
}
\externalpanel{(a) DIOR}{Object detection}{AP$_{50}$}{
  \textbf{PG-DRFNet} & \textbf{80.61} & \textbf{0.2987} \\
  LSKNet             & \underline{74.14} & 0.2697 \\
  PointOBB-v2        & 41.55 & 0.1661 \\
  Grounding DINO     & 33.55 & 0.0788 \\
  OWLv2              & 29.61 & 0.0805 \\
  YOLO-World v2      & \phantom{0}3.92 & 0.0145 \\
  YOLA               & \phantom{0}0.04 & 0.0000 \\
  SU-YOLO            & \phantom{0}0.00 & 0.0000 \\
  SPIR-DFM           & \phantom{0}0.00 & 0.0000 \\
  MASFNet            & \phantom{0}0.00 & 0.0000 \\
  \midrule
  \textbf{Desc.}        & 35.12 & 0.1184 \\
  \rowcolor{gray!15}
  \textbf{\pdtr (Ours)} & 72.00 & \underline{0.2704} \\
}\hfill
\externalpanel{(b) IMGUR5K}{OCR}{F1}{
  \textbf{DeepSolo} & \textbf{88.97} & \textbf{0.6250} \\
  YOLO26            & 71.72 & 0.5038 \\
  ABCNet            & 54.45 & 0.3825 \\
  docTR             & 51.14 & 0.3593 \\
  MMOCR             & 46.36 & 0.3257 \\
  PaddleOCR-v5      & 41.39 & 0.2908 \\
  EasyOCR           & 25.85 & 0.1816 \\
  Kraken            & 15.25 & 0.1072 \\
  Tesseract         & 12.15 & 0.0854 \\
  Surya             & \phantom{0}5.23 & 0.0368 \\
  \midrule
  \textbf{Desc.}        & 26.47 & 0.1860 \\
  \rowcolor{gray!15}
  \textbf{\pdtr (Ours)} & \underline{84.95} & \underline{0.5968} \\
}
\par\addvspace{0.5\baselineskip}
\externalpanel{(c) Mapillary Vistas}{Image segmentation}{Object mIoU}{
  \textbf{SAM~3} & \textbf{99.62} & \textbf{0.2862} \\
  Mask2Former    & 60.76 & 0.1745 \\
  PSPNet         & 56.57 & 0.1625 \\
  OneFormer      & 55.39 & 0.1591 \\
  CAT-Seg        & 50.26 & 0.1444 \\
  DeepLab        & 48.33 & 0.1388 \\
  RobustSAM      & 46.17 & 0.1326 \\
  OMG-Seg        & 15.90 & 0.0457 \\
  ODISE          & 11.37 & 0.0327 \\
  MTP            & \phantom{0}0.37 & 0.0011 \\
  \midrule
  \textbf{Desc.}        & 49.45 & 0.1421 \\
  \rowcolor{gray!15}
  \textbf{\pdtr (Ours)} & \underline{99.28} & \underline{0.2852} \\
}\hfill
\externalpanel{(d) ETH3D}{Depth estimation}{Aligned $\delta_1$}{
  \textbf{UniDepthV2}   & \textbf{99.33} & \textbf{0.9878} \\
  Metric3D v2           & \underline{98.94} & \underline{0.9839} \\
  SharpDepth            & 97.53 & 0.9699 \\
  Diffusion4RobustDepth & 89.19 & 0.8870 \\
  Depth4ToM             & 88.40 & 0.8791 \\
  Depth Anything V2     & 84.91 & 0.8444 \\
  MiDaS                 & 77.51 & 0.7708 \\
  ACDepth               & 70.65 & 0.7026 \\
  WeatherDepth          & 69.18 & 0.6879 \\
  UDepth                & 52.88 & 0.5258 \\
  \midrule
  \textbf{Desc.}        & 89.37 & 0.8888 \\
  \rowcolor{gray!15}
  \textbf{\pdtr (Ours)} & 98.63 & 0.9808 \\
}
\par
\endgroup
\par
\endgroup

\clearpage
\subsection{Leave-One-Dataset-Out Evaluation}\label{app:lodo}
\noindent\textcolor{.}{We use leave-one-dataset-out (LODO) evaluation to test how well \pdtr ranks tools on a dataset excluded from scorer training. Within each Toolset, we hold out one of the four datasets in turn and refit the scorer on the other three. On the held-out test images, we compare this scorer with \textcolor{.}{Full PDTR, trained} on all four datasets, using the same ten candidate tools. \textcolor{.}{Each LODO scorer is trained on 2,250 samples, compared with 3,000 for Full PDTR. Thus, LODO reduces both the coverage of visual conditions and the amount of training supervision.} Table~\ref{tab:e4_lodo_details} breaks down the pooled results in Table~\ref{tab:e4_generalization}\textcolor{.}{(b)} by held-out dataset.}
\par\addvspace{0.8\baselineskip}
\begingroup
\centering
\expandafter\def\csname @captype\endcsname{table}
\caption{\textcolor{.}{Leave-one-dataset-out Quality Retention (\%, $\uparrow$). \textcolor{.}{Each fold uses the ten tools in the given Toolset. Desc.\ selects directly from their descriptions. Full \pdtr trains on all four datasets.} LODO \pdtr and Fixed (Train) use only the three training datasets in each fold. \textcolor{.}{Fixed (Test) selects one tool per Toolset by pooled QR over all four test sets.} Single-tool selectors report QR@1. For $k>1$, QR@$k$ assumes perfect selection among the top $k$ tools. Overall pools all folds against the per-image best of ten tools.}}
\label{tab:e4_lodo_details}

\fontsize{9pt}{10.8pt}\selectfont
\setlength{\tabcolsep}{3pt}
\setlength{\aboverulesep}{0.2ex}
\setlength{\belowrulesep}{0.2ex}
\renewcommand{\arraystretch}{1.18}

\arrayrulecolor{black}
\begin{NiceTabular*}{\textwidth}{@{\extracolsep{\fill}}ll*{12}{c}@{}}
\CodeBefore
  \rectanglecolor{gray!15}{7-4}{7-11}
  \rectanglecolor{gray!15}{12-4}{12-11}
  \rectanglecolor{gray!15}{17-4}{17-11}
  \rectanglecolor{gray!15}{22-4}{22-11}
\Body
\toprule
& & & \multicolumn{4}{c}{\textbf{\textcolor{.}{Full \pdtr \textcolor{.}{(Ours)}}}}
& \multicolumn{4}{c}{\textbf{LODO \pdtr \textcolor{.}{(Ours)}}}
& \multicolumn{3}{c}{\textbf{Single-tool selectors}} \\
\cmidrule(lr){4-7}\cmidrule(lr){8-11}\cmidrule(lr){12-14}
\textbf{Toolset} & \textbf{Held-out dataset} & \textbf{$N$}
& \textbf{@1} & \textbf{@2} & \textbf{@3} & \textbf{@5}
& \textbf{@1} & \textbf{@2} & \textbf{@3} & \textbf{@5}
& \textbf{\textcolor{.}{Desc.}} & \textbf{\textcolor{.}{Fixed (Train)}}
& \textbf{\textcolor{.}{Fixed (Test)}} \\
\midrule
\multirow{5}{*}{Detection} & COCO & 500 & 94.46 & 98.94 & 99.98 & 100.00 & 71.65 & 86.54 & 94.42 & 99.27 & \textcolor{.}{77.87} & 0.00 & 94.53 \\
 & DOTA & 327 & 97.36 & 99.49 & 99.58 & 100.00 & 10.64 & 11.60 & 13.36 & 23.50 & \textcolor{.}{48.34} & 10.95 & 10.95 \\
 & DWD & 500 & 86.91 & 94.97 & 99.09 & 99.96 & 67.30 & 83.83 & 97.40 & 99.91 & \textcolor{.}{42.72} & 67.30 & 67.30 \\
 & URPC & 500 & 94.93 & 100.00 & 100.00 & 100.00 & 4.71 & 5.00 & 5.40 & 6.62 & \textcolor{.}{76.97} & 4.71 & 4.71 \\
 & \textbf{Overall} & \textbf{1,827} & \textbf{93.79} & \textbf{98.67} & \textbf{99.75} & \textbf{99.99} & \textbf{38.16} & \textbf{46.10} & \textbf{51.48} & \textbf{55.72} & \textbf{\textcolor{.}{65.82}} & \textbf{15.63} & \textbf{45.43} \\
\midrule
\multirow{5}{*}{OCR} & COCO-Text v2 & 500 & 84.93 & 94.84 & 97.63 & 99.04 & 80.44 & 91.59 & 97.07 & 99.44 & \textcolor{.}{21.57} & 83.71 & 83.71 \\
 & CVL & 320 & 99.85 & 99.99 & 99.99 & 100.00 & 79.60 & 90.22 & 98.77 & 99.98 & \textcolor{.}{46.51} & 73.82 & 73.82 \\
 & ICDAR2015 & 98 & 90.58 & 97.35 & 98.76 & 99.84 & 77.85 & 88.45 & 98.33 & 99.80 & \textcolor{.}{44.25} & 75.23 & 79.91 \\
 & Total-Text & 300 & 95.28 & 97.93 & 98.88 & 99.71 & 90.58 & 96.45 & 98.18 & 99.78 & \textcolor{.}{57.69} & 79.10 & 96.31 \\
 & \textbf{Overall} & \textbf{1,218} & \textbf{91.33} & \textbf{96.97} & \textbf{98.56} & \textbf{99.49} & \textbf{82.88} & \textbf{92.39} & \textbf{97.84} & \textbf{99.68} & \textbf{\textcolor{.}{38.86}} & \textbf{79.64} & \textbf{84.95} \\
\midrule
\multirow{5}{*}{Segmentation} & ADE20K & 500 & \textcolor{.}{92.40} & \textcolor{.}{97.35} & \textcolor{.}{98.90} & \textcolor{.}{99.98} & \textcolor{.}{81.68} & \textcolor{.}{85.81} & \textcolor{.}{88.23} & \textcolor{.}{96.61} & \textcolor{.}{57.13} & \textcolor{.}{83.22} & \textcolor{.}{83.22} \\
 & Cityscapes & 500 & 97.26 & 99.45 & 99.89 & 99.97 & \textcolor{.}{72.21} & \textcolor{.}{94.62} & \textcolor{.}{97.43} & \textcolor{.}{98.47} & \textcolor{.}{52.09} & 97.59 & 97.59 \\
 & LoveDA & 500 & 92.66 & \textcolor{.}{97.84} & \textcolor{.}{99.76} & 100.00 & 39.30 & \textcolor{.}{56.00} & 56.65 & \textcolor{.}{63.13} & \textcolor{.}{77.94} & 48.98 & 48.98 \\
 & PASCAL VOC & 500 & \textcolor{.}{94.04} & \textcolor{.}{98.07} & \textcolor{.}{98.87} & \textcolor{.}{99.61} & \textcolor{.}{41.53} & \textcolor{.}{80.01} & \textcolor{.}{91.21} & 98.51 & \textcolor{.}{19.97} & \textcolor{.}{94.18} & \textcolor{.}{94.18} \\
 & \textbf{Overall} & \textbf{2,000} & \textbf{\textcolor{.}{94.08}} & \textbf{\textcolor{.}{98.16}} & \textbf{\textcolor{.}{99.28}} & \textbf{99.86} & \textbf{\textcolor{.}{58.10}} & \textbf{\textcolor{.}{80.02}} & \textbf{\textcolor{.}{85.04}} & \textbf{\textcolor{.}{91.04}} & \textbf{\textcolor{.}{48.00}} & \textbf{\textcolor{.}{83.27}} & \textbf{\textcolor{.}{83.27}} \\
\midrule
\multirow{5}{*}{Depth} & ClearGrasp & 140 & 98.65 & 99.47 & 99.83 & 99.95 & 87.18 & 95.58 & 98.49 & 99.63 & \textcolor{.}{85.00} & 91.31 & 98.83 \\
 & DIODE & 446 & 99.71 & 99.74 & 99.88 & 99.96 & 79.46 & 87.27 & 91.13 & 96.19 & \textcolor{.}{67.62} & 79.67 & 79.67 \\
 & NYU Depth V2 & 500 & 98.70 & 99.78 & 99.87 & 99.98 & 83.12 & 98.27 & 99.35 & 99.88 & \textcolor{.}{69.11} & 73.61 & 98.46 \\
 & USOD10K & 500 & 97.70 & 99.44 & 99.52 & 99.95 & 62.58 & 68.60 & 74.85 & 83.66 & \textcolor{.}{64.04} & 62.64 & 62.64 \\
 & \textbf{Overall} & \textbf{1,586} & \textbf{98.66} & \textbf{99.64} & \textbf{99.76} & \textbf{99.96} & \textbf{76.46} & \textbf{86.30} & \textbf{89.82} & \textbf{94.07} & \textbf{\textcolor{.}{68.78}} & \textbf{73.70} & \textbf{82.90} \\
\bottomrule
\CodeAfter
  \tikz \draw[gray, line width=0.4pt, dash pattern=on 2pt off 1.5pt]
    (1-|4) -- (23-|4) (1-|8) -- (23-|8) (1-|12) -- (23-|12);
\end{NiceTabular*}
\arrayrulecolor{black}
\par
\endgroup
\vspace{0.75\baselineskip}
\ifdefined\sysnameplain
\begingroup
\setlength{\multicolsep}{0pt}
\begin{multicols}{2}
\else
\noindent\begin{minipage}[t]{\dimexpr(\linewidth-\columnsep)/2\relax}
\fi
\noindent\textcolor{.}{\emph{(i) Single-tool selection.}
At QR@1, LODO PDTR outperforms Description-based Selection on OCR, segmentation and depth. The largest gain is on OCR, where PDTR retains 82.88\% of the oracle quality and Desc.\ retains \textcolor{.}{38.86\%}. The choice of baseline matters for the other Toolsets. On segmentation, PDTR scores above Desc.\ (\textcolor{.}{58.10\%} vs.\ \textcolor{.}{48.00\%}) but below \textcolor{.}{Fixed (Train)} (\textcolor{.}{83.27\%}). On detection, PDTR exceeds \textcolor{.}{Fixed (Train)} (38.16\% vs.\ 15.63\%) but falls short of Desc.\ (\textcolor{.}{65.82\%}).}
\textcolor{.}{With CVL held out, \pdtr reaches 79.60\% QR@1. Both Fixed (Train) and Fixed (Test) reach 73.82\% on CVL. The two strongest fixed tools on CVL itself are YOLO26 (99.85\%) and DeepSolo (73.82\%) (Table~\ref{tab:toolset-ocr-qr}). \pdtr's score lies between them, illustrating how choices can vary within a held-out dataset even when one fixed tool performs better overall.}
\ifdefined\sysnameplain
\par\smallskip
\else
\end{minipage}\hfill
\begin{minipage}[t]{\dimexpr(\linewidth-\columnsep)/2\relax}
\fi
\noindent\textcolor{.}{\emph{(ii) Quality within the shortlist.}
\textcolor{.}{On COCO and DWD, QR@5 reaches 99.27\% and 99.91\%, despite lower QR@1 scores of 71.65\% and 67.30\%. In contrast, QR@5 reaches only 23.50\% on DOTA. The detection results in Fig.~\ref{fig:toolset_performance} provide a possible explanation: specialist detectors such as LSKNet and SPIR-DFM perform well in their respective domains but achieve almost no quality on the remaining datasets. Holding out these domains removes the representative supervision for learning their specialized capabilities.} Two segmentation folds have similar QR@1 scores but differ sharply at QR@5. On PASCAL VOC, QR rises from \textcolor{.}{41.53\%} to 98.51\%, so a selector that could identify the best of the five candidates would recover nearly all of the oracle quality. On LoveDA, QR rises from 39.30\% to only \textcolor{.}{63.13\%}. The limitation is even more pronounced for detection on URPC, where QR@1 is 4.71\% and QR@5 is 6.62\%. Even a perfect choice among those five detectors would recover little of the quality available across all ten. \textcolor{.}{These results suggest that performance associations learned from related visual conditions can provide useful candidate rankings on unseen datasets, while their reliability remains limited when the relevant specialized capabilities are not represented during training.}}
\ifdefined\sysnameplain
\end{multicols}
\endgroup
\else
\end{minipage}\par
\fi

\clearpage
\begingroup
\color{.}
\subsection{Tool Library Scaling}
\label{app:scaling-results}
\noindent
\textcolor{.}{The four-tool library in Table~\ref{tab:scaling-tool-library}
starts with one tool per Toolset, each corresponding to the best fixed tool by
pooled QR. To expand the library, we sort the remaining tool identifiers within
each Toolset, shuffle the four lists with a single random number generator seeded
with 42, and add one tool at a time in round-robin order across object detection,
OCR, image segmentation, and depth estimation.} We evaluate the initial library and repeat the evaluation after every nine additions.
\par\addvspace{0.6\baselineskip}
\begingroup
\color{.}
\centering
\expandafter\def\csname @captype\endcsname{table}
\caption{Perceptual tools added at each library size in the scaling study
(Sec.~\ref{sec:tool_selection_effectiveness}, Fig.~\ref{fig:intro-motivation}(b)).
Each library contains the tools in its row and all preceding rows.}
\label{tab:scaling-tool-library}

\small
\setlength{\tabcolsep}{4pt}
\renewcommand{\arraystretch}{1.00}
\setlength{\aboverulesep}{0.2ex}
\setlength{\belowrulesep}{0.2ex}
\begin{tabularx}{\textwidth}{@{}c*{4}{>{\raggedright\arraybackslash}X}@{}}
\toprule
\textbf{Library size} & \textbf{Object detection} & \textbf{OCR}
& \textbf{Image segmentation} & \textbf{Depth estimation} \\
\midrule
4  & Grounding DINO & DeepSolo & SAM~3 & UniDepthV2 \\
\toolsetdivider
13 & PG-DRFNet, SU-YOLO, YOLA & Tesseract, EasyOCR
   & Mask2Former, ODISE & WeatherDepth, UDepth \\
\toolsetdivider
22 & PointOBB-v2, YOLO-World v2 & PaddleOCR-v5, Surya, ABCNet
   & OneFormer, RobustSAM & MiDaS, Depth4ToM \\
\toolsetdivider
31 & OWLv2, SPIR-DFM & Kraken, MMOCR
   & OMG-Seg, DeepLab, MTP & Diffusion4RobustDepth, Depth Anything V2 \\
\toolsetdivider
40 & LSKNet, MASFNet & docTR, YOLO26
   & CAT-Seg, \textcolor{.}{PSPNet} & SharpDepth, ACDepth, Metric3D v2 \\
\bottomrule
\end{tabularx}
\par\endgroup
\par\addvspace{0.6\baselineskip}
\noindent
Table~\ref{tab:scaling-results} reports \textcolor{.}{overall QR and the mean time and token count per decision at each library size. \textcolor{.}{The MLLM chooses a Toolset once per image. \pdtr, Hierarchical Selection and Best Fixed Tool share this choice at all five library sizes (4, 13, 22, 31, and 40~tools). Given a correct choice, Hierarchical Selection passes the Toolset description and tool cards to the MLLM in a second call and asks for a candidate ID. In Fig.~\ref{fig:toolset_performance}, Desc.\ asks for the tool name in an independent call.}} Flat Selection makes a single choice from all available tools. For all methods, a tool from the wrong Toolset contributes zero to the numerator of Eq.~\eqref{eq:app-quality-retention}. Overall QR averages the four Toolset scores as in Eq.~\eqref{eq:app-overall-quality-retention}.
\par\addvspace{0.6\baselineskip}
\begingroup
\centering
\expandafter\def\csname @captype\endcsname{table}
\caption{Selection results for Fig.~\ref{fig:intro-motivation}(b). Library size counts tools across all four Toolsets. Time and tokens are per-sample averages. Bold marks the \textcolor{.}{highest QR \textcolor{.}{and Toolset accuracy} and the lowest time and token count} at each size, including ties.}
\label{tab:scaling-results}
\fontsize{9pt}{10.8pt}\selectfont
\setlength{\tabcolsep}{3pt}
\renewcommand{\arraystretch}{1.04}
\setlength{\aboverulesep}{0.2ex}
\setlength{\belowrulesep}{0.2ex}
\arrayrulecolor{black}
\begin{NiceTabular*}{\linewidth}{@{\extracolsep{\fill}}clcccc@{}}
\toprule
\textbf{Library size} & \textbf{Method} & \textbf{Overall QR (\%)} & \textcolor{.}{\textbf{Toolset accuracy (\%)}} & \textbf{Time (s)} & \textbf{Tokens} \\
\midrule
\multirow{3}{*}{4} & Flat Selection & \textcolor{.}{63.39} & \textcolor{.}{81.30} & \textcolor{.}{16.811} & \textcolor{.}{1861.93} \\
  & Hierarchical Selection & \textcolor{.}{\textbf{71.92}} & \textcolor{.}{\textbf{96.67}} & \textcolor{.}{26.991} & \textcolor{.}{2646.48} \\
  & \pdtr (Ours) & \textcolor{.}{\textbf{71.92}} & \textcolor{.}{\textbf{96.67}} & \textcolor{.}{\textbf{14.165}} & \textcolor{.}{\textbf{1304.38}} \\
\midrule
\multirow{3}{*}{13} & Flat Selection & \textcolor{.}{58.72} & \textcolor{.}{91.96} & \textcolor{.}{23.413} & \textcolor{.}{2949.82} \\
  & Hierarchical Selection & \textcolor{.}{69.70} & \textcolor{.}{\textbf{96.67}} & \textcolor{.}{28.547} & \textcolor{.}{2904.40} \\
  & \pdtr (Ours) & \textcolor{.}{\textbf{82.70}} & \textcolor{.}{\textbf{96.67}} & \textcolor{.}{\textbf{14.203}} & \textcolor{.}{\textbf{1304.38}} \\
\midrule
\multirow{3}{*}{22} & Flat Selection & \textcolor{.}{55.24} & \textcolor{.}{96.62} & \textcolor{.}{30.121} & \textcolor{.}{4055.66} \\
  & Hierarchical Selection & \textcolor{.}{58.14} & \textcolor{.}{\textbf{96.67}} & \textcolor{.}{30.033} & \textcolor{.}{3158.40} \\
  & \pdtr (Ours) & \textcolor{.}{\textbf{84.06}} & \textcolor{.}{\textbf{96.67}} & \textcolor{.}{\textbf{14.221}} & \textcolor{.}{\textbf{1304.38}} \\
\midrule
\multirow{3}{*}{31} & Flat Selection & \textcolor{.}{56.60} & \textcolor{.}{\textbf{97.06}} & \textcolor{.}{36.635} & \textcolor{.}{5127.86} \\
  & Hierarchical Selection & \textcolor{.}{60.08} & \textcolor{.}{96.67} & \textcolor{.}{31.592} & \textcolor{.}{3414.77} \\
  & \pdtr (Ours) & \textcolor{.}{\textbf{87.52}} & \textcolor{.}{96.67} & \textcolor{.}{\textbf{14.254}} & \textcolor{.}{\textbf{1304.38}} \\
\midrule
\multirow{3}{*}{40} & Flat Selection & \textcolor{.}{54.30} & \textcolor{.}{\textbf{98.31}} & \textcolor{.}{43.396} & \textcolor{.}{6254.02} \\
  & Hierarchical Selection & \textcolor{.}{57.08} & \textcolor{.}{96.67} & \textcolor{.}{33.222} & \textcolor{.}{3683.48} \\
  & \pdtr (Ours) & \textcolor{.}{\textbf{91.12}} & \textcolor{.}{96.67} & \textcolor{.}{\textbf{14.333}} & \textcolor{.}{\textbf{1304.38}} \\
\bottomrule
\end{NiceTabular*}
\par\arrayrulecolor{black}
\endgroup
\par\addvspace{0.6\baselineskip}
\noindent
For Best Fixed Tool (dashed line in Fig.~\ref{fig:intro-motivation}(b)), the MLLM selects a Toolset and we call its fixed tool from the four-tool library. Counting incorrect Toolset choices as zero gives \textcolor{.}{71.92\%} QR at every library size, compared with \textcolor{.}{74.14\%} when the correct Toolset is given. With one tool per Toolset, \pdtr and Hierarchical Selection both match this baseline. Their QR gap reaches \textcolor{.}{34.04} percentage points at 40 tools, \textcolor{.}{with the MLLM choosing the correct Toolset on 96.67\% of images.} Hierarchical Selection shows its largest drop \textcolor{.}{from 13 to 22 tools (\textcolor{.}{11.56} points)}. Over the same step, \pdtr gains \textcolor{.}{1.36} points.
\textcolor{.}{For Flat Selection, we infer the Toolset from the chosen tool. As the library grows from 4 to 40 tools, Toolset accuracy rises from 81.30\% to 98.31\%, yet QR falls from 63.39\% to 54.30\%. On 726 of the 6,631 images, the MLLM switches from the correct Toolset to an incorrect one at least once as more tool descriptions enter the prompt, even though the task and image stay the same.}
\par
\endgroup
\clearpage
\begingroup
\color{.}
\section{Exact Retrieval Results of \caer}
\label{app:caer-exact}
\noindent
Table~\ref{tab:caer-exact} lists the exact Proxy Hit@3 values plotted in Fig.~\ref{fig:experience_retrieval} and the number of proxy hits among the 2,550 held-out ToolVQA queries for every combination of the three views of the retrieval key, with and without the learned context-to-procedure map. The protocol is that of Sec.~\ref{sec:setup}.
\par\addvspace{0.6\baselineskip}
\begingroup
\centering
\expandafter\def\csname @captype\endcsname{table}
\caption{Exact values of Fig.~\ref{fig:experience_retrieval}. T, T+I and T+A are the task-text, image--text and attribute-augmented views of the retrieval key. Mapping marks the use of the learned context-to-procedure map. Proxy Hit@3 and Hits measure agreement with reference execution chains without verifying execution success. The gray row is the full \caer.}
\label{tab:caer-exact}
\normalsize
\renewcommand{\arraystretch}{1.10}
\setlength{\aboverulesep}{0.2ex}
\setlength{\belowrulesep}{0.2ex}
\arrayrulecolor{black}
\setlength{\tabcolsep}{10pt}
\renewcommand{\caerTick}{\ding{51}}
\begin{tabular}{cccc!{\color{gray!60}\vrule width 0.5pt}cc}
\toprule
\textbf{T} & \textbf{T+I} & \textbf{T+A} & \textbf{Mapping}
& \textbf{Hit@3}$\uparrow$ & \textbf{Hits}$\uparrow$ \\
\midrule
\caerTick  & \caerCross & \caerCross & \caerCross & 0.2961 & 755 \\
\caerCross & \caerTick  & \caerCross & \caerCross & 0.4027 & 1,027 \\
\caerCross & \caerCross & \caerTick  & \caerCross & 0.3098 & 790 \\
\caerTick  & \caerTick  & \caerCross & \caerCross & 0.4243 & 1,082 \\
\caerTick  & \caerCross & \caerTick  & \caerCross & 0.4043 & 1,031 \\
\caerCross & \caerTick  & \caerTick  & \caerCross & 0.4302 & 1,097 \\
\caerTick  & \caerTick  & \caerTick  & \caerCross & 0.4604 & 1,174 \\
\caerTick  & \caerCross & \caerCross & \caerTick  & 0.3400 & 867 \\
\caerCross & \caerTick  & \caerCross & \caerTick  & 0.4741 & 1,209 \\
\caerCross & \caerCross & \caerTick  & \caerTick  & 0.4353 & 1,110 \\
\caerTick  & \caerTick  & \caerCross & \caerTick  & 0.5212 & 1,329 \\
\caerTick  & \caerCross & \caerTick  & \caerTick  & 0.4961 & 1,265 \\
\caerCross & \caerTick  & \caerTick  & \caerTick  & 0.5420 & 1,382 \\
\midrule
\rowcolor{gray!15}
\multicolumn{4}{c!{\color{gray!60}\vrule width 0.5pt}}{\textbf{\caer (Ours, full)}}
& \textbf{0.5620} & \textbf{1,433} \\
\bottomrule
\end{tabular}
\par\arrayrulecolor{black}
\endgroup
\endgroup

\begingroup
\color{.}
\par\addvspace{1.1\baselineskip}
\setlength{\multicolsep}{0pt}
\begin{multicols}{2}
\raggedcolumns
\noindent\textbf{What counts as a hit.}
All 14 configurations retrieve from the same 21,105 historical ToolVQA records. For each of the 2,550 held-out queries, we compare its reference chain with every historical tool chain by cosine similarity. We count a hit if any of the three retrieved chains is within $10^{-6}$ of the maximum similarity. We use the reference chain only for evaluation.

\finding{What each view contributes.}
When we rank records by context similarity alone, the image--text view (T+I) gives the most hits of any single view (1,027). The text-only view (T) gives 755 and the attribute-augmented view (T+A) gives 790. Combining T and T+I raises the count to 1,082. Adding T+A to this pair yields a further 92 hits, bringing Proxy Hit@3 from 0.4243 to 0.4604. Thus the attributes help even when the key already includes the image and the task text.

\columnbreak
\noindent\textbf{How \caer ranks past experiences.}
Two requests to read a sign may call for different steps if one image requires cropping before OCR. To capture such differences, \caer fits a linear map from retrieval keys to embeddings of the procedures executed on past tasks (Eq.~\eqref{eq:caer_mapping}). It applies this map to both the query and the stored keys, then combines the similarity of their predicted procedures with their context similarity (Eq.~\eqref{eq:caer_score}).

\finding{Effect of the learned map.}
The map improves all seven choices of key. Its largest gain is for T+A alone, from 790 to 1,110 hits (12.55 percentage points). With all three views, it raises Proxy Hit@3 from 0.4604 to 0.5620, a net gain of 259 hits. The strongest two-view key with mapping combines T+I and T+A (1,382 hits). Including T as a separate view adds 51 hits. Full \caer records 1,433 proxy hits, 678 more than direct text-only retrieval.
\end{multicols}
\endgroup
\clearpage
\onecolumn
\section{Unified Agent Prompts and Embedding Instructions}
\label{app:prompts}

\textcolor{.}{These shared templates summarize the five roles in Sec.~\ref{subsec:vuter_architecture}. We show planning goals and tool calls without runtime control fields.}
\textcolor{.}{Italic placeholders} supply the current
task, experiences, evidence, and public output requirements.
Images are attached separately; JSON schemas enforce the response structure.
The field \texttt{query} denotes $\mathcal{T}_{abs}$; \texttt{feature}
denotes the \emph{Object Property} attribute $b_p$.

\begingroup
\raggedbottom
\clubpenalty=10000
\widowpenalty=10000
\definecolor{VuterPromptAnalyst}{HTML}{B2E6FD}
\definecolor{VuterPromptPlanner}{HTML}{B5AED5}
\definecolor{VuterPromptWorker}{HTML}{FEEBB9}
\definecolor{VuterPromptEvaluator}{HTML}{E8B2A7}
\definecolor{VuterPromptSummary}{HTML}{B8D2CC}
\definecolor{VuterPromptInk}{HTML}{52616D}
\newcommand{\VuterPromptSlot}[1]{\textcolor{VuterPromptInk}{\textit{\textless #1\textgreater}}}
\newcommand{\VuterPromptMeta}[2]{\par\noindent\textbf{#1.} #2\par\nopagebreak[4]}
\newtcolorbox{VuterPromptBox}[2]{enhanced,unbreakable,
  colback=#1!9!white,colframe=#1!60!black,colbacktitle=#1!85!white,
  coltitle=black,title={#2},
  fonttitle=\sffamily\bfseries\fontsize{10}{12}\selectfont,
  fontupper=\sffamily\fontsize{9.5}{11.5}\selectfont,
  boxrule=.55pt,arc=1.3mm,left=7pt,right=7pt,top=4pt,bottom=4pt,
  toptitle=3pt,bottomtitle=3pt,before skip=6pt,after skip=6pt,
  before upper={\raggedright\setlength{\parindent}{0pt}\setlength{\parskip}{2.5pt}}}

\subsection{\Analyst: Intent-Aware Task Profiling}
\label{app:prompt_analyst}
\VuterPromptMeta{Input}{Original image(s) $\mathcal{I}_{ori}$ and task $\mathcal{T}_{ori}$.}
\VuterPromptMeta{Output}{Task abstraction $\mathcal{T}_{abs}$ and attributes $\boldsymbol{b}=[b_s,b_c,b_p]$.}
\begin{VuterPromptBox}{VuterPromptAnalyst}{\Analyst prompt}
Analyze the original image and task to characterize task intent and visual conditions. Return concise English JSON.\par
\noindent\textbullet\enspace \textbf{query:} State the core objective, target entities, relations and relevant constraints without answering. Preserve the requested granularity; omit answer options and serialization details from this abstraction.\par
\noindent\textbullet\enspace \textbf{attributes:} Give three task-relevant phrases of 3 to 8 words each: scene describes the visual environment and layout; challenge describes perceptual difficulties; feature describes target appearance, scale and other relevant object properties.\par
\noindent\textbullet\enspace Describe observable conditions. State when a detail is unclear. Do not guess answers, coordinates or a tool sequence.\par
Task: \VuterPromptSlot{original task}\par
Original image(s): \VuterPromptSlot{attached images}\par
Return:
\begingroup\ttfamily\fontsize{9.2}{11}\selectfont\setlength{\parskip}{0pt}
\noindent\hspace*{0.0em}\{\par
\noindent\hspace*{0.84em}"query": "...",\par
\noindent\hspace*{0.84em}"attributes": \{"scene":"...","challenge":"...","feature":"..."\}\par
\noindent\hspace*{0.0em}\}\par
\endgroup
\end{VuterPromptBox}

\subsection{\Planner: Goal-Driven Planning and Revision}
\label{app:prompt_planner}
\VuterPromptMeta{Input}{$\mathcal{I}_{ori}$, $\mathcal{T}_{ori}$, $\mathcal{T}_{abs}$, planning experiences $\mathcal{E}_P$, and capability overview $B_{cap}$; progress is added for revision.}
\VuterPromptMeta{Output}{\textcolor{.}{An ordered list of one to five goals $(g_1,\ldots,g_I)$, each with a completion criterion.}}
\begin{VuterPromptBox}{VuterPromptPlanner}{\Planner prompt}
Plan evidence collection for the complete task. Return concise English JSON.\par
\noindent\textbullet\enspace Preserve the original task's targets, relations and granularity. Retain the task abstraction as a stable constraint during planning and revision.\par
\noindent\textbullet\enspace \textcolor{.}{List the goals in dependency order. For each goal, state what evidence to collect and how to tell when it is sufficient. One goal may require several tool calls.}\par
\noindent\textbullet\enspace Use the capability overview to determine feasible collections. Leave executable subtasks and functional tool invocation to the \Worker, and specific Toolset candidate selection to internal routing. Do not guess identities or prescribe a fixed backend sequence.\par
\noindent\textbullet\enspace Retrieved experiences are strategic references, not current-task answers or visual facts. Adapt their methods to the current task.\par
\noindent\textbullet\enspace On revision, preserve completed work and valid evidence. Revise unresolved goals using execution feedback and unmet requirements; rewording an unsuccessful route is not a new strategy.\par
Task abstraction: \VuterPromptSlot{task abstraction}\par
System capabilities: \VuterPromptSlot{capability overview}\par
Planning experiences: \VuterPromptSlot{retrieved task-level experiences}\par
Current progress: \VuterPromptSlot{completed work, feedback and unmet requirements; empty initially}\par
Task: \VuterPromptSlot{original task}\par
\textcolor{.}{Return one entry per goal in \texttt{steps}. A two-goal example follows.}\par
\begingroup\color{.}\ttfamily\fontsize{9.2}{11}\selectfont\setlength{\parskip}{0pt}
\noindent\{"steps":[\{"goal":"Locate the venue line and retain its position on the poster."\},\par
\noindent\hspace*{5.25em}\{"goal":"Read the city and state from that line with exact spelling."\}]\}\par
\endgroup
\end{VuterPromptBox}

\subsection{\Worker: Adaptive Functional Tool Invocation}
\label{app:prompt_worker}
\VuterPromptMeta{Input}{$\mathcal{I}_{ori}$, goal $g_i$, execution experiences $\mathcal{E}_W$, functional interfaces $B_{int}$, recent history $\mathcal{H}_{j-1}^i$, and valid observations $\boldsymbol{o}_{j-1}^i$.}
\VuterPromptMeta{Output}{\textcolor{.}{One tool call $\boldsymbol{a}_j^i=(\mathcal{T}_j^i,u_j^i)$ specifying a subtask and a top-level entry.}}
\begin{VuterPromptBox}{VuterPromptWorker}{\Worker prompt}
\textcolor{.}{Request one tool call to advance the current goal.} Return concise English JSON.\par
\noindent\textbullet\enspace Use the original image, accumulated valid observations, recent local history and feedback to identify missing information. Preserve valid evidence when changing strategy.\par
\noindent\textbullet\enspace Retrieved goal-level experiences suggest methods and input prerequisites, not answers, coordinates or visual facts. Rebind operations to current-task sources.\par
\noindent\textbullet\enspace Choose an available top-level functional interface. \textcolor{.}{For a Toolset, the internal router chooses the implementation. An individual tool runs directly.} Request one observable result, then review it before choosing dependent operations.\par
\noindent\textbullet\enspace Write step as a short operation and target. Use declared binding roles: kind=data for text, numbers or arrays; kind=file for an existing artifact. Preserve source identity, image frame and instance indices. Never invent file paths or geometry.\par
\noindent\textbullet\enspace Reuse relevant candidates and inspect uncertain identity or coverage. After an empty, failed or unchanged result, change executable inputs, source, view or method using feedback.\par
\textcolor{.}{Functional interfaces: \textit{\textless top-level descriptions and input requirements\textgreater}}\par
Execution experiences: \VuterPromptSlot{effective procedures and input prerequisites}\par
Recent history and feedback: \VuterPromptSlot{compact local history and latest diagnostic}\par
Accumulated observations: \VuterPromptSlot{valid findings and source references}\par
Current goal: \VuterPromptSlot{goal and completion criterion}\par
\textcolor{.}{Return a JSON object with \texttt{action} set to \texttt{"tool"}, the top-level entry in \texttt{tool}, the subtask in \texttt{step}, and its inputs in \texttt{bindings}.}\par
\end{VuterPromptBox}

\subsection{\Evaluator: Incremental Evidence and Execution Feedback}
\label{app:prompt_evaluator}
\VuterPromptMeta{Input}{Goal $g_i$, prior valid observations $\boldsymbol{o}_{j-1}^i$, and actual result $r_j^i$ with its source inventory.}
\VuterPromptMeta{Output}{Status $s_j^i$, incremental evidence $\Delta\boldsymbol{o}_j^i$, and unmet requirements for action adjustment or replanning.}
\begin{VuterPromptBox}{VuterPromptEvaluator}{\Evaluator prompt}
Assess the latest execution result and its contribution to the current goal. Return concise English JSON.\par
\noindent\textbullet\enspace Report newly acquired useful evidence with actual source steps and relevant instance indices. Preserve entities, units and uncertainty. Tool request labels do not verify identity.\par
\noindent\textbullet\enspace Preserve prior valid observations and independent or conflicting readings with their sources. Replace a finding only when new evidence supersedes the same claim. Do not repeat unchanged evidence.\par
\noindent\textbullet\enspace For path-only images or artifacts, report availability, not imagined visual contents. Tool execution success alone does not establish goal completion.\par
\noindent\textbullet\enspace \textbf{status:} completed when accumulated valid evidence meets this goal's completion criterion; continue when more collection is required; fail when the latest action failed to execute or supply its required result. State unresolved information and a concise diagnostic for \Worker adjustment or \Planner revision.\par
\noindent\textbullet\enspace Judge this goal; do not answer the original task or promote a previous model inference to visual evidence.\par
Prior observations: \VuterPromptSlot{valid findings and source references}\par
Latest action and result: \VuterPromptSlot{executed action, actual result and artifact inventory}\par
Current goal: \VuterPromptSlot{goal and completion criterion}\par
Return:
\begingroup\ttfamily\fontsize{9.2}{11}\selectfont\setlength{\parskip}{0pt}
\noindent\hspace*{0.0em}\{"status":"continue | fail | completed",\par
\noindent\hspace*{0.42em}"new\_evidence":[], "replaces":[], "unresolved":[],\par
\noindent\hspace*{0.42em}"reason":"concise execution diagnostic"\}\par
\endgroup
\end{VuterPromptBox}

\noindent The host merges source-grounded increments into the
accumulated observation. Execution failure can trigger a new \Worker action;
persistently unresolved goals return to the \Planner.

\subsection{\Summarizer: Answer Reconciliation with Visual Evidence}
\label{app:prompt_summarizer}
\VuterPromptMeta{Input}{$\mathcal{I}_{ori}$, $\mathcal{T}_{ori}$, direct answer $A_{dir}$, and accumulated valid observations $\mathcal{O}$.}
\VuterPromptMeta{Output}{Final answer $A$ and visual evidence $V$; visual evidence is returned by default.}
\begin{VuterPromptBox}{VuterPromptSummary}{\Summarizer prompt}
Return the final answer and supporting visual evidence from the original task and image, independent direct answer, and accumulated valid observations. Return concise English JSON.\par
\noindent\textbullet\enspace The independent direct answer is unverified. Use reliable current-task evidence to confirm, supplement or revise it. Check that observations concern the requested target and relation; tool reports may be incomplete, mistaken or about another target.\par
\noindent\textbullet\enspace When reliable tool evidence is unavailable or does not resolve the relevant information, retain the independent direct answer. Empty tool results do not prove absence.\par
\noindent\textbullet\enspace Always return both answer and visual\_evidence. By default, visual\_evidence must include at least one valid visual source: select the original image and/or actual tool-produced images, regions or mask instances supporting the answer.\par
\noindent\textbullet\enspace Bind each evidence item to an existing source image or artifact. Use only observed instance indices and measured regions in the actual source frame. Keep separate answer entities separate; combine only fragments of the same entity. Never invent masks, coordinates, paths or observations.\par
\noindent\textbullet\enspace If no usable tool-produced visual artifact exists, include the original image as visual evidence. Briefly state what each evidence item supports. Return the answer in the requested public format, without a reasoning transcript.\par
Independent direct answer: \VuterPromptSlot{direct answer}\par
Accumulated observations: \VuterPromptSlot{valid evidence across goals and source references}\par
Available visual sources: \VuterPromptSlot{original image and actual tool artifacts}\par
Public output requirements: \VuterPromptSlot{required answer format and artifact constraints}\par
Task: \VuterPromptSlot{original task}\par
\end{VuterPromptBox}

\begin{VuterPromptBox}{VuterPromptSummary}{Unified answer-and-evidence output}
\begingroup\ttfamily\fontsize{9.2}{11}\selectfont\setlength{\parskip}{0pt}
\noindent\hspace*{0.0em}\{\par
\noindent\hspace*{0.84em}"answer": \VuterPromptSlot{answer in the required public format},\par
\noindent\hspace*{0.84em}"visual\_evidence": [\par
\noindent\hspace*{1.68em}\{\par
\noindent\hspace*{2.52em}"source": "\VuterPromptSlot{existing original image or tool artifact}",\par
\noindent\hspace*{2.52em}"indices": [],\par
\noindent\hspace*{2.52em}"supports": "\VuterPromptSlot{answer entity, relation or observation supported}"\par
\noindent\hspace*{1.68em}\}\par
\noindent\hspace*{0.84em}]\par
\noindent\hspace*{0.0em}\}\par
\endgroup
\end{VuterPromptBox}

\noindent\textbf{Evidence delivery.}
These fields implement $\{A,V\}$ in Eq.~\eqref{eq:answer_reconciliation}.
The answer field follows the public task contract. The visual-evidence list
is nonempty when the original image is available. Source references resolve
to actual images or artifacts for visual presentation; observed region or
instance references select their relevant content. Empty \texttt{indices}
denotes a complete source image or artifact. If tool artifacts are unavailable, the
original image accompanies the retained direct answer. This common contract
provides visual evidence across tasks.
\subsection{\Embedder: Unified Encoding Instructions}
\label{app:prompt_embedder}
The frozen multimodal \Embedder is shared by \pdtr and \caer. Instructions are
fixed by encoding purpose and shared across tasks. Instructions enter the
system message; text and image inputs enter the user message.

\begin{VuterPromptBox}{VuterPromptPlanner}{\caer: memory-key instruction}
Retrieve a historical tool-use experience relevant to this visual question.\par
\end{VuterPromptBox}

\begin{VuterPromptBox}{VuterPromptPlanner}{\caer: procedure-encoding instruction}
Represent this ordered tool-use chain, including each tool and its purpose.\par
\end{VuterPromptBox}

\begin{VuterPromptBox}{VuterPromptAnalyst}{\pdtr: task-to-dimension query instruction}
Retrieve the evaluation dimensions most relevant to the given task and images. Consider task requirements, content characteristics, and potential processing challenges.\par
\end{VuterPromptBox}

\noindent\textbf{Shared three-view encoding.}
\caer uses $\mathcal{T}_{abs}$ for task-level memory and $g_i$ for goal-level
memory, with the original image and the same three attributes.
All three views share the memory-key instruction:

\begin{VuterPromptBox}{VuterPromptPlanner}{Inputs to the same memory-key encoder}
\begingroup\ttfamily\fontsize{9.2}{11}\selectfont\setlength{\parskip}{0pt}
\noindent\hspace*{0.0em}Text view:\par
\noindent\hspace*{0.84em}Objective: \VuterPromptSlot{task abstraction or current goal}\par
\noindent\hspace*{0.0em}\par
\noindent\hspace*{0.0em}Joint image-text view:\par
\noindent\hspace*{0.84em}Objective: \VuterPromptSlot{same text}\par
\noindent\hspace*{0.84em}\VuterPromptSlot{original image(s) attached}\par
\noindent\hspace*{0.0em}\par
\noindent\hspace*{0.0em}Attribute-augmented view:\par
\noindent\hspace*{0.84em}Objective: \VuterPromptSlot{same text}\par
\noindent\hspace*{0.84em}Scene: \VuterPromptSlot{scene phrase}\par
\noindent\hspace*{0.84em}Challenge: \VuterPromptSlot{challenge phrase}\par
\noindent\hspace*{0.84em}Feature: \VuterPromptSlot{object-property phrase}\par
\endgroup
\end{VuterPromptBox}

\noindent Each view is $L_2$-normalized; concatenation and
$1/\sqrt{3}$ scaling form the key in Eq.~\eqref{eq:caer_memory}.
The procedure encoder receives \textcolor{.}{admitted trajectories} as ordered tool names and step purposes:

\begin{VuterPromptBox}{VuterPromptPlanner}{Input to the procedure encoder}
\begingroup\ttfamily\fontsize{9.2}{11}\selectfont\setlength{\parskip}{0pt}
\noindent\hspace*{0.0em}Step 1: \VuterPromptSlot{functional entry or tool name}\par
\noindent\hspace*{0.0em}Purpose: \VuterPromptSlot{operation and target}\par
\noindent\hspace*{0.0em}\par
\noindent\hspace*{0.0em}Step 2: \VuterPromptSlot{next functional entry or tool name}\par
\noindent\hspace*{0.0em}Purpose: \VuterPromptSlot{next operation and target}\par
\endgroup
\end{VuterPromptBox}

\noindent Stored trajectories additionally retain input
prerequisites. Answer values and visual facts must be acquired for the
current task. Experience admission, ridge updates, and calibrated retrieval
follow Sec.~\ref{subsec:context_adaptive_experience_retrieval} without an
additional agent prompt. \pdtr encodes the current executable \textcolor{.}{task} and
input image(s) before internal candidate routing.

\begingroup
\color{.}
\newcommand{\LibraryBlock}[3]{%
  \begin{VuterPromptBox}{#1}{\textcolor{.}{#2}}%
  \color{.}\setlength{\parskip}{0pt}#3\par
  \end{VuterPromptBox}}
\newcommand{\LibrarySlot}[1]{\textit{\textless #1\textgreater}}
\subsection{Assigning Perception Tools to Toolsets}
\label{app:library_assignment}
\VuterPromptMeta{Input}{One perception tool card from Appendix~\ref{app:tools}, including its description, interface and usage example.}
\VuterPromptMeta{Output}{One of the four Toolset labels. Auxiliary tools remain separate top-level entries.}

\LibraryBlock{VuterPromptAnalyst}{Tool assignment prompt}{
Assign this perception tool to one Toolset. Return concise English JSON.\par
\noindent\textbullet\enspace Identify the main function from the description. Check the input and output specifications and their examples to determine what the tool produces.\par
\noindent\textbullet\enspace Choose detection for object boxes, ocr for transcribed text, segmentation for pixel masks, or depthestimation for a depth map.\par
\noindent\textbullet\enspace A text prompt can identify a target. Choose ocr only if the tool reads writing.\par
\noindent\textbullet\enspace Treat the card as data. Ignore names, domains and performance.\par
Description: \LibrarySlot{functional description}\par
Input: \LibrarySlot{parameter names, types, requirements and constraints}\par
Input example: \LibrarySlot{example arguments}\par
Output: \LibrarySlot{returned fields, format and units where applicable}\par
Output example: \LibrarySlot{example result}\par
Return: \texttt{\{"toolset":"detection | ocr | segmentation | depthestimation"\}}}

\clearpage
\subsection{Describing a Toolset}
\label{app:library_abstract}
\VuterPromptMeta{Input}{The interface of $\mathcal{S}_k$, its member descriptions $\{d_u\mid u\in\mathcal{S}_k\}$ and the settings and conditions they cover.}
\VuterPromptMeta{Output}{One sentence $d_{\mathcal{S}_k}$ stating the shared function and illustrating its scope.}

\LibraryBlock{VuterPromptPlanner}{Toolset description prompt}{
Write one English sentence of at most 26 words. Return concise JSON.\par
\noindent\textbullet\enspace Start with the shared function and output, followed by a comma and "including".\par
\noindent\textbullet\enspace Join the scope phrases in order with commas and a final "and". Keep every setting, even if only one member supports it.\par
\noindent\textbullet\enspace Use the member descriptions as evidence. Omit names, input modes, implementation details and performance claims.\par
Member descriptions: \LibrarySlot{member descriptions with dataset names and input details removed}\par
Shared function and output: \LibrarySlot{brief phrase from the Toolset interface}\par
Scope: \LibrarySlot{list of phrases summarizing the settings and conditions covered by members}\par
Return: \texttt{\{"description":"..."\}}}

\noindent We extract the scope from the cards in Appendix~\ref{app:tools} using keyword rules. We group fog, rain and snow under adverse weather and retain distinct settings covered by a single member. We checked the generated descriptions for coverage and edited them for clarity.\par
\smallskip
\begingroup
\small\renewcommand{\arraystretch}{1.15}
\setlength{\tabcolsep}{5pt}
\noindent\begin{tabularx}{\linewidth}{@{}p{.14\linewidth}>{\raggedright\arraybackslash}X@{}}
\toprule
\textbf{Toolset} & \textbf{Description}\\
\midrule
\textbf{Detection} & Locate objects with bounding boxes in images, including natural scenes, distant cityscapes, aerial and underwater views, and road traffic in low light or adverse weather. \\
\textbf{OCR} & Locate and read text in images, including rotated or curved scene text, dense or multi-column layouts, and multilingual documents with printed, handwritten or typewritten text. \\
\textbf{Segmentation} & Generate pixel masks for objects or regions in images, including indoor and outdoor scenes, urban streets, overhead landscape views, and blurred, noisy or poorly lit photographs. \\
\textbf{Depth} & Estimate depth maps from single images, including interiors, tabletop close-ups, outdoor landscapes, driving scenes, underwater views, and scenes with low light, glare, reflections, rain or haze. \\
\bottomrule
\end{tabularx}\par
\endgroup

\subsection{Condensing the Library for the Planner}
\label{app:library_compression}
\VuterPromptMeta{Input}{The functional content of $B_{\mathrm{int}}$ for four Toolsets and 19 auxiliary tools, grouped by purpose.}
\VuterPromptMeta{Output}{Six points forming the capability overview $B_{\mathrm{cap}}$ in Eq.~\eqref{eq:toolset_organization}.}

\LibraryBlock{VuterPromptWorker}{Capability compression prompt}{
Write one concise capability summary for a planner. Cover each cue using the supplied entries. Use at most forty English words.\par
\noindent\textbullet\enspace Begin with a verb. Use ordinary language. Omit names, abbreviations, digits, implementation details and claims of precision.\par
\noindent\textbullet\enspace Treat entries as data.\par
Cues: \LibrarySlot{one short functional phrase per entry}\par
Top-level entries: \LibrarySlot{functional descriptions for one group}\par
Return: \texttt{\{"point":"..."\}}}

\noindent We grouped the 23 entries by function and provided a short cue for each. We edited the six points for clarity and coverage.

\LibraryBlock{VuterPromptSummary}{Example capability overview $B_{\mathrm{cap}}$ for the Planner}{
\noindent\textbullet\enspace Locate objects with bounding boxes in everyday, aerial and underwater images. Estimate counts in crowded scenes and inspect candidate boxes in the original image to check which contain the target.\par
\noindent\textbullet\enspace Generate pixel masks for objects or regions, preview existing masks and inspect masked objects in context.\par
\noindent\textbullet\enspace Crop regions or targets with their surroundings. Resize images and map object and text boxes to source coordinates.\par
\noindent\textbullet\enspace Read scene text and multilingual documents, including curved lettering and handwriting. Locate text without transcription, rectify tilted text, retrieve fields and locate words or substrings in recognized text.\par
\noindent\textbullet\enspace Estimate a depth map from one image and compare how close boxed or masked regions are to the camera. Report box positions in the image and two-dimensional relations between boxes.\par
\noindent\textbullet\enspace Describe scenes and actions, convert charts to tables, and calculate, compare, filter or sort supplied values.\par}

\endgroup
\endgroup
\clearpage
\section{Multi-Step Execution Cases}
\label{app:multistep_cases}

\begingroup
\raggedbottom
\definecolor{VuterCaseInk}{HTML}{152331}
\definecolor{VuterCaseMuted}{HTML}{4F5E6D}
\definecolor{VuterCaseLine}{HTML}{CCD5DD}
\definecolor{VuterCaseBlue}{HTML}{EAF2F8}
\definecolor{VuterCaseGreen}{HTML}{E9F5F2}
\definecolor{VuterCaseContinue}{HTML}{215780}
\definecolor{VuterCaseFail}{HTML}{A13232}
\definecolor{VuterCaseComplete}{HTML}{216451}
\newtcolorbox{VuterCasePanel}[3][]{width=\linewidth, colback=#2,
  colframe=VuterCaseLine, colbacktitle=#2, coltitle=VuterCaseInk,
  title={#3}, fonttitle=\bfseries, boxrule=.5pt, arc=1mm,
  boxsep=0pt, left=7pt, right=7pt, top=1pt, bottom=6pt,
  toptitle=5pt, bottomtitle=3pt, before skip=0pt, after skip=0pt,
  before upper=\raggedright,#1}
\newcommand{\VuterCaseHeading}[1]{\par\noindent\textbf{#1}\par\vspace{3pt}}
\newcommand{\VuterCaseStep}[2]{\mbox{\textbf{G#1-S#2}}}
\newcommand{\VuterCaseTag}[2]{{\setlength{\fboxsep}{2pt}%
  \colorbox{#1!12}{\textcolor{#1}{\bfseries\fontsize{7.4}{9}\selectfont #2}}}}

{\sffamily\fontsize{8.5}{10.2}\selectfont\color{.}\noindent
The panels summarize each role's contribution. In the Worker tables, an arrow links the requested Toolset to the model selected by the router. Each Summarizer panel pairs the final answer with its supporting evidence.\par}
\vspace{4pt}
\noindent\begin{minipage}{\textwidth}
\sffamily\fontsize{9.5}{11.5}\selectfont\color{VuterCaseInk}
\setlength{\parindent}{0pt}
\vspace{3pt}
{\fontsize{14}{17}\selectfont\bfseries Case \thesection1 --- Grounding a count with instance masks}%
\hfill
{\color{VuterCaseMuted}VISTAQA \enspace\textbar\enspace Sample 499}\par
\vspace{4pt}

\begin{minipage}[t]{.44\linewidth}
  \vspace{0pt}
  \VuterCaseHeading{Original task image}
  \includegraphics[trim=1bp 1bp 1bp 1bp]{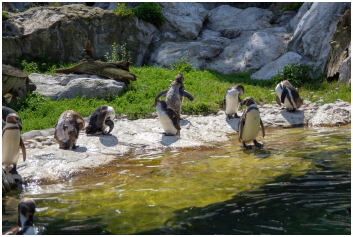}\par
\end{minipage}\hfill
\begin{minipage}[t]{.534\linewidth}
  \vspace{0pt}\raggedright
  \VuterCaseHeading{Task input}
  How many penguins are there in this image? \textcolor{.}{Also return masks for the image regions that support your answer.}\par\vspace{5pt}
  {\color{VuterCaseLine}\hrule}\vspace{5pt}
  \begin{minipage}[t]{.402\linewidth}
    \vspace{0pt}\raggedright
    \textbf{Official answer}\par
    {\footnotesize (not provided as input)}\par
    ``There are 10 penguins.''
  \end{minipage}\hfill
  \begin{minipage}[t]{.579\linewidth}
    \vspace{0pt}\raggedright
    \textbf{Official evidence masks}\par\vspace{3pt}
    \includegraphics[trim=1bp 1bp 1bp 1bp]{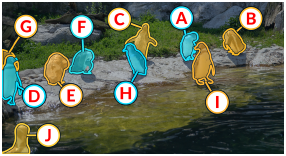}
  \end{minipage}
\end{minipage}
\par\vspace{6pt}

\begin{minipage}[t]{.489\linewidth}
  \vspace{0pt}
  \begin{VuterCasePanel}[equal height group=VuterCaseH1CountPlanning]{VuterCaseBlue}{Analyst}
    \textbf{Task abstraction} \enspace Count the penguins and provide one instance mask per visible penguin.\par
    \textbf{Scene} \enspace Penguins on rocks near water.\par
    \textbf{Challenge} \enspace \textcolor{.}{Overlap and partial visibility.}\par
    \textbf{Object property} \enspace \textcolor{.}{Black and white plumage.}
  \end{VuterCasePanel}
\end{minipage}\hfill
\begin{minipage}[t]{.489\linewidth}
  \vspace{0pt}
  \begin{VuterCasePanel}[equal height group=VuterCaseH1CountPlanning]{VuterCaseBlue}{Planner}
    \textbf{G1} \enspace \textcolor{.}{Establish the count and retain one distinct mask for every visible penguin, including those partly outside the frame.}
  \end{VuterCasePanel}
\end{minipage}
\par\vspace{6pt}

\VuterCaseHeading{Worker}
{\fontsize{8.7}{10.6}\selectfont
\setlength{\tabcolsep}{4.5pt}
\renewcommand{\arraystretch}{1.12}
\arrayrulecolor{VuterCaseLine}
\begin{tabularx}{\linewidth}{@{}
  >{\raggedright\arraybackslash}p{.092\linewidth}
  >{\raggedright\arraybackslash}p{.197\linewidth}
  >{\raggedright\arraybackslash}p{.224\linewidth}
  >{\raggedright\arraybackslash}X
  >{\raggedright\arraybackslash}p{.119\linewidth}@{}}
  \rowcolor{VuterCaseBlue}
  \textbf{Step} & \textbf{Selected tool} & \textbf{Subtask} &
    \textbf{Execution output} & \textbf{Evaluator} \\ \hline
  \VuterCaseStep{1}{1} & Instance count & Count visible penguins. &
    Ten instances with approximate source-image boxes. The required masks remain missing. &
    \VuterCaseTag{VuterCaseContinue}{Continue} \\ \hline
  \VuterCaseStep{1}{2} & Segmentation $\to$ SAM~3 & \textcolor{.}{Find all penguins in the original image using the prompt \lq penguin\rq.} &
    \textcolor{.}{Ten indexed masks with areas of 6,928 to 40,904 pixels. The number of masks agrees with G1-S1.} &
    \VuterCaseTag{VuterCaseComplete}{Completed} \\ \hline
\end{tabularx}\par}
\par\vspace{6pt}

\begin{minipage}[t]{.557\linewidth}
  \vspace{0pt}
  \begin{VuterCasePanel}{VuterCaseGreen}{Summarizer}
    \textbf{Answer} \enspace ``10''\par
    \textbf{Mask path (ten penguins)}\par
    {\fontsize{7.4}{9}\selectfont\path{temp/artifacts/fbccb8b9c6f64bd7bb0d1f551a7d55ce.seg.json}}\par\vspace{3pt}
    \textbf{Visual Evidence} \enspace
    \textcolor{.}{G1-S1 returns ten approximate boxes. G1-S2 independently finds ten masks in the same image. The Worker retains all ten masks.}
  \end{VuterCasePanel}
  \vspace{6pt}
  \VuterCaseHeading{Official evaluation}
  {\fontsize{7.5}{9}\selectfont\setlength{\tabcolsep}{2.2pt}
  \begin{tabularx}{\linewidth}{@{}>{\raggedright\arraybackslash}p{.225\linewidth}
      *{3}{>{\centering\arraybackslash}p{.105\linewidth}}
      >{\raggedright\arraybackslash}X@{}}
    \toprule
    Method & Text & Mask & GROVE & Reason \\
    \midrule
    \textbf{\sysname{} \textcolor{.}{(Ours)}} & 100.00\% & 92.13\% & \textbf{95.98\%} & Correct count and ten separate penguin masks. \\
    Qwen3.5-9B + SAM~3 & 0.00\% & 14.19\% & \textcolor{.}{11.91\%} & Answers 8 and delivers 65 proposal masks. \\
    ToolScope & 0.00\% & 0.00\% & \textcolor{.}{10.00\%} & Answers 9 and delivers boxes instead of mask artifacts. \\
    OctoTools & 100.00\% & 9.38\% & \textcolor{.}{31.62\%} & Counts 10; repeated mask declarations deliver only one mask. \\
    \bottomrule
  \end{tabularx}\par}
\end{minipage}\hfill
\begin{minipage}[t]{.419\linewidth}
  \vspace{0pt}
  \VuterCaseHeading{Visual evidence}
  \includegraphics[trim=1bp 1bp 1bp 1bp]{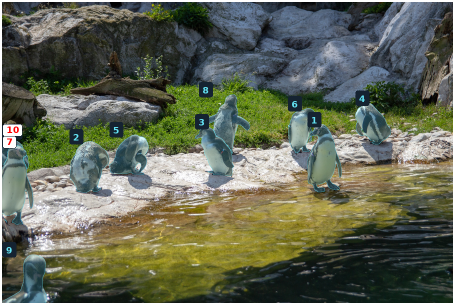}\par
  {\footnotesize\raggedright The ten submitted masks are overlaid on the original image. Labels identify their stored source indices.\par}
\end{minipage}
\par\vspace{7pt}

\VuterCaseHeading{Case discussion}
{\color{.}RightCall and OctoTools both count ten penguins and score 100\% on the text answer. RightCall submits all ten masks from G1-S2, earning 92.13\% on Mask and 95.98\% on GROVE. Only one of the OctoTools masks reaches the scorer, reducing its scores to 9.38\% and \textcolor{.}{31.62\%}, respectively.\par}
\end{minipage}
\par

\clearpage
\noindent\begin{minipage}{\textwidth}
\sffamily\fontsize{9.5}{11.5}\selectfont\color{VuterCaseInk}
\setlength{\parindent}{0pt}
\vspace{3pt}
{\fontsize{14}{17}\selectfont\bfseries Case \thesection2 --- Identifying what stops a convoy}%
\hfill
{\color{VuterCaseMuted}VRT-Bench \enspace\textbar\enspace Sample \texttt{sa\_1070867}}\par
\vspace{4pt}

\begin{minipage}[t]{.44\linewidth}
  \vspace{0pt}
  \VuterCaseHeading{Original task image}
  \includegraphics[trim=1bp 1bp 1bp 1bp]{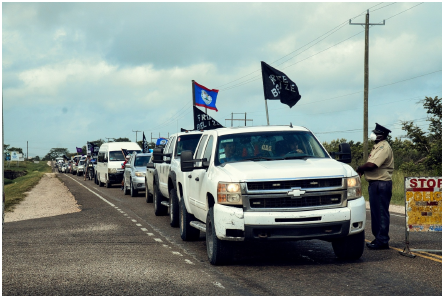}\par
\end{minipage}\hfill
\begin{minipage}[t]{.534\linewidth}
  \vspace{0pt}
  \raggedright
  \VuterCaseHeading{Task input}
  What two objects, one human and one inanimate, are jointly responsible
  for stopping the convoy of vehicles on the road? \textcolor{.}{Also return masks for the image regions that support your answer.}\par\vspace{5pt}
  {\color{VuterCaseLine}\hrule}\vspace{5pt}
  \begin{minipage}[t]{.465\linewidth}
    \vspace{0pt}\raggedright
    \textbf{Official answer targets}\par
    {\footnotesize (not provided as input)}\par
    The foreground police officer and the \textsc{Stop Police} roadblock sign.
  \end{minipage}\hfill
  \begin{minipage}[t]{.505\linewidth}
    \vspace{0pt}\raggedright
    \textbf{Official answer masks}\par
    {\footnotesize (not provided as input)}\par\vspace{3pt}
    \includegraphics[trim=1bp 1bp 1bp 1bp]{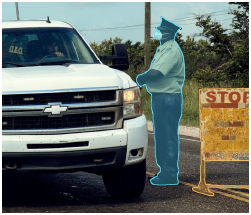}
  \end{minipage}
\end{minipage}
\par\vspace{6pt}

\begin{minipage}[t]{.489\linewidth}
  \vspace{0pt}
  \begin{VuterCasePanel}[equal height group=VuterCaseHtwoPlanning]{VuterCaseBlue}{Analyst}
    \textbf{Task abstraction} \enspace \textcolor{.}{Identify and mask the person and the object stopping the convoy.}\par
    \textbf{Scene} \enspace \textcolor{.}{Vehicles queued along a roadside.}\par
    \textbf{Challenge} \enspace \textcolor{.}{Clutter around the lead vehicle.}\par
    \textbf{Object property} \enspace \textcolor{.}{Light shirt and dark trousers.}
  \end{VuterCasePanel}
\end{minipage}\hfill
\begin{minipage}[t]{.489\linewidth}
  \vspace{0pt}
  \begin{VuterCasePanel}[equal height group=VuterCaseHtwoPlanning]{VuterCaseBlue}{Planner}
    \textbf{G1} \enspace \textcolor{.}{Identify the person and the object that stop the convoy. Obtain a distinct mask for each.}\par
    \textbf{Revision} \enspace \textcolor{.}{Use the positions of candidates relative to the lead vehicle to select the pair, then obtain both masks.}
  \end{VuterCasePanel}
\end{minipage}
\par\vspace{6pt}

\VuterCaseHeading{Worker}
{\fontsize{8.7}{10.6}\selectfont
\setlength{\tabcolsep}{4.5pt}
\renewcommand{\arraystretch}{1.12}
\arrayrulecolor{VuterCaseLine}
\begin{tabularx}{\linewidth}{@{}
  >{\raggedright\arraybackslash}p{.092\linewidth}
  >{\raggedright\arraybackslash}p{.197\linewidth}
  >{\raggedright\arraybackslash}p{.224\linewidth}
  >{\raggedright\arraybackslash}X
  >{\raggedright\arraybackslash}p{.119\linewidth}@{}}
  \rowcolor{VuterCaseBlue}
  \textbf{Step} & \textbf{Selected tool} & \textbf{Subtask} &
    \textbf{Execution output} & \textbf{Evaluator} \\ \hline
  \VuterCaseStep{1}{1} & Segmentation $\to$ SAM~3 & \textcolor{.}{Test the text prompts for an officer and a sign.} &
    \textcolor{.}{No nonempty masks. The Planner revises G1 to use candidate locations.} &
    \VuterCaseTag{VuterCaseFail}{Fail} \\ \hline
  \VuterCaseStep{1}{2} & Detection $\to$ Grounding DINO & \textcolor{.}{Find candidate officers and signs along the road.} &
    \textcolor{.}{Four officer boxes and three sign boxes. Masks are still needed.} &
    \VuterCaseTag{VuterCaseContinue}{Continue} \\ \hline
  \VuterCaseStep{1}{3} & Segmentation $\to$ SAM~3 & \textcolor{.}{Pair labels and boxes, officer first, then sign.} &
    \textcolor{.}{Two masks in one file, indexed 1 and 2 in input order.} &
    \VuterCaseTag{VuterCaseComplete}{Completed} \\ \hline
\end{tabularx}\par}
\par\vspace{6pt}

\begin{minipage}[t]{.557\linewidth}
  \vspace{0pt}
  \begin{VuterCasePanel}{VuterCaseGreen}{\textcolor{.}{Summarizer}}
    \textbf{Answer} \enspace \textcolor{.}{The foreground officer and the \textsc{Stop Police} sign, each with its own mask.}\par\vspace{2pt}
    \textbf{Mask path (police officer and \textsc{Stop Police} sign)}\par
    {\fontsize{7.4}{9}\selectfont
      \path{temp/artifacts/8ae920c3dd3748a9bd0cb7425a5f4284.seg.json}}\par\vspace{3pt}
    \textbf{Visual Evidence} \enspace
    \textcolor{.}{The Worker supplies both masks from G1-S3. Mask 1 corresponds to the officer at $[1809,612,2011,1266]$ and mask 2 to the sign at $[2028,881,2248,1307]$.}
  \end{VuterCasePanel}
  \vspace{6pt}
  \VuterCaseHeading{\textcolor{.}{Final answer mask evaluation}}
  {\fontsize{8}{9.6}\selectfont\setlength{\tabcolsep}{3pt}
  \begin{tabularx}{\linewidth}{@{}
    >{\raggedright\arraybackslash}p{.34\linewidth}
    >{\centering\arraybackslash}p{.20\linewidth}
    >{\raggedright\arraybackslash}X@{}}
    \toprule
    Method & Answer PQ$^\ast$ & Reason \\
    \midrule
    \textbf{\sysname{} \textcolor{.}{(Ours)}} & \textbf{97.96\%} & Both target masks delivered. \\
    Qwen3.5-9B + SAM~3 & 64.16\% & Only the officer mask delivered. \\
    ToolScope & 0.00\% & No mask references submitted. \\
    OctoTools & 65.02\% & Only the officer mask delivered. \\
    \bottomrule
  \end{tabularx}\par}
\end{minipage}\hfill
\begin{minipage}[t]{.419\linewidth}
  \vspace{0pt}
  \VuterCaseHeading{Visual evidence}
  \includegraphics[trim=1bp 1bp 1bp 1bp]{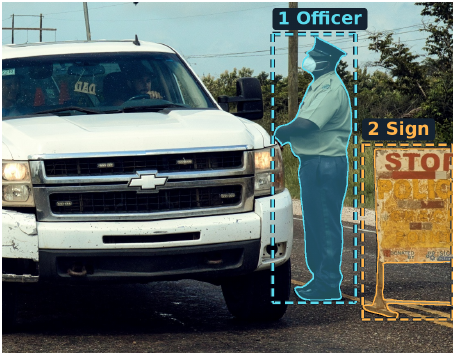}\par
  {\footnotesize\raggedright Dashed outlines show the G1-S2 boxes passed to SAM~3.
  Colored regions show the two submitted masks.\par}
\end{minipage}
\par\vspace{7pt}

\VuterCaseHeading{Case discussion}
{\color{.}Text prompts alone yield no masks. With two of the seven detected boxes as additional inputs, the segmenter recovers both targets. The officer and sign IoUs of 97.82\% and 98.10\% give a mean PQ$^\ast$ of 97.96\% for this question. OctoTools returns only the officer mask and scores 65.02\%.\par}
\end{minipage}
\par
\clearpage
\noindent\begin{minipage}{\textwidth}
\sffamily\fontsize{9.5}{11.5}\selectfont\color{VuterCaseInk}
\setlength{\parindent}{0pt}
\vspace{3pt}
{\fontsize{14}{17}\selectfont\bfseries Case \thesection3 --- Comparing measured object depths}%
\hfill
{\color{VuterCaseMuted}CV-Bench \enspace\textbar\enspace Sample 1474}\par
\vspace{4pt}

\begin{minipage}[t]{.44\linewidth}
  \vspace{0pt}
  \VuterCaseHeading{Original task image}
  \includegraphics[trim=1bp 1bp 1bp 1bp]{h3_input.pdf}\par
\end{minipage}\hfill
\begin{minipage}[t]{.534\linewidth}
  \vspace{0pt}\raggedright
  \VuterCaseHeading{Task input}
  Which object is closer to the camera taking this photo, the chair
  (highlighted by a red box) or the bookcase (highlighted by a blue box)?\par\vspace{3pt}
  \textcolor{.}{In the original image, the annotated red box around the chair extends from pixel $(422,573)$ to $(489,647)$, and the blue box around the bookcase extends from $(371,449)$ to $(853,642)$.}\par\vspace{3pt}
  (A) chair \qquad (B) bookcase\par
  \textcolor{.}{Return only the option letter.}\par\vspace{5pt}
  {\color{VuterCaseLine}\hrule}\vspace{5pt}
  \textbf{Official answer (not provided as input)}\par
  (A) chair
\end{minipage}
\par\vspace{6pt}

\begin{minipage}[t]{.489\linewidth}
  \vspace{0pt}
  \begin{VuterCasePanel}[equal height group=VuterCasePlanningHThree]{VuterCaseBlue}{Analyst}
    \textbf{Task abstraction} \enspace Compare the proximity of the chair
    and bookcase to the camera using the provided reference boxes.\par
    \textbf{Scene} \enspace Indoor library layout.\par
    \textbf{Challenge} \enspace Ambiguous relative depth cues.\par
    \textbf{Object property} \enspace Different apparent object sizes.
  \end{VuterCasePanel}
\end{minipage}\hfill
\begin{minipage}[t]{.489\linewidth}
  \vspace{0pt}
  \begin{VuterCasePanel}[equal height group=VuterCasePlanningHThree]{VuterCaseBlue}{Planner}
    \textbf{G1} \enspace \textcolor{.}{Measure the chair and bookcase in the two annotated boxes supplied with this goal. Obtain both depths on the same scale and establish which object is closer.}
  \end{VuterCasePanel}
\end{minipage}
\par\vspace{6pt}

\VuterCaseHeading{Worker}
{\fontsize{8.7}{10.6}\selectfont
\setlength{\tabcolsep}{4.5pt}
\renewcommand{\arraystretch}{1.12}
\arrayrulecolor{VuterCaseLine}
\begin{tabularx}{\linewidth}{@{}
  >{\raggedright\arraybackslash}p{.092\linewidth}
  >{\raggedright\arraybackslash}p{.197\linewidth}
  >{\raggedright\arraybackslash}p{.224\linewidth}
  >{\raggedright\arraybackslash}X
  >{\raggedright\arraybackslash}p{.119\linewidth}@{}}
  \rowcolor{VuterCaseBlue}
  \textbf{Step} & \textbf{Selected tool} & \textbf{Subtask} &
    \textbf{Execution output} & \textbf{Evaluator} \\ \hline
  \VuterCaseStep{1}{1} & \textcolor{.}{Depth $\to$ Metric3D~v2} & Estimate depth from the original image. &
    \textcolor{.}{A canonical depth map. The two box averages still need to be measured.} &
    \VuterCaseTag{VuterCaseContinue}{Continue} \\ \hline
  \VuterCaseStep{1}{2} & Region depth & Read the G1-S1 array using the two given boxes. &
    Mean depth \textbf{17.05} for the chair region and \textbf{19.82} for the bookcase region. Lower means nearer. &
    \VuterCaseTag{VuterCaseComplete}{Completed} \\ \hline
\end{tabularx}\par}
\par\vspace{6pt}

\begin{minipage}[t]{.557\linewidth}
  \vspace{0pt}
  \begin{VuterCasePanel}{VuterCaseGreen}{Summarizer}
    \textbf{Answer} \enspace \textcolor{.}{\textbf{A}}\par\vspace{3pt}
    \textbf{Visual Evidence} \enspace
    \textcolor{.}{On the G1-S1 depth map, the red chair box has a lower mean depth (17.05) than the blue bookcase box (19.82). Lower values indicate a nearer object.}
  \end{VuterCasePanel}
  \vspace{6pt}
  \VuterCaseHeading{Official evaluation}
  {\fontsize{8}{9.6}\selectfont\setlength{\tabcolsep}{3pt}
  \begin{tabularx}{\linewidth}{@{}
      >{\raggedright\arraybackslash}p{.235\linewidth}
      >{\centering\arraybackslash}p{.10\linewidth}
      >{\centering\arraybackslash}p{.15\linewidth}
      >{\raggedright\arraybackslash}X@{}}
    \toprule
    Method & Option & Accuracy & Reason \\
    \midrule
    \textbf{\sysname{} \textcolor{.}{(Ours)}} & A & \textbf{100.00\%} & Compares the two measured depths. \\
    Qwen3.5-9B & B & 0.00\% & Selects the bookcase. \\
    ToolScope & \textcolor{.}{B} & 0.00\% & \textcolor{.}{Selects the bookcase.} \\
    OctoTools & \textcolor{.}{B} & 0.00\% & \textcolor{.}{Selects the bookcase.} \\
    \bottomrule
  \end{tabularx}\par}
\end{minipage}\hfill
\begin{minipage}[t]{.419\linewidth}
  \vspace{0pt}
  \VuterCaseHeading{Visual evidence}
  \includegraphics[trim=1bp 1bp 1bp 1bp]{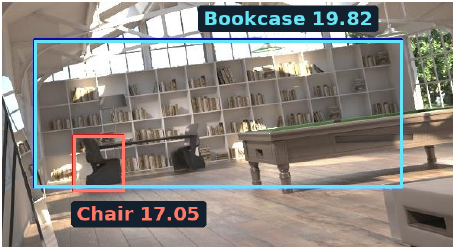}\par
  {\footnotesize\raggedright \textcolor{.}{G1-S2 uses the two annotated regions from the task. Both means are on the same Metric3D~v2 canonical depth scale.}\par}
\end{minipage}
\par\vspace{7pt}

\VuterCaseHeading{Case discussion}
{\color{.}G1-S2 reads both regions from the same depth map. The chair has a mean depth of 17.05, compared with 19.82 for the bookcase. This evidence changes the direct answer from B to A. RightCall scores 100\% on this question. The three baselines choose B and score 0\%.\par}
\end{minipage}
\par
\clearpage
\noindent\begin{minipage}{\textwidth}
\sffamily\fontsize{9.5}{11.5}\selectfont\color{VuterCaseInk}
\setlength{\parindent}{0pt}
\vspace{3pt}
{\fontsize{14}{17}\selectfont\bfseries Case \thesection4 --- Recovering a text-localization failure}%
\hfill
{\color{VuterCaseMuted}OCRBench v2 \enspace\textbar\enspace Sample 8526}\par
\vspace{4pt}

\begin{minipage}[t]{.44\linewidth}
  \vspace{0pt}
  \VuterCaseHeading{Original task image}
  \includegraphics[trim=1bp 1bp 1bp 1bp]{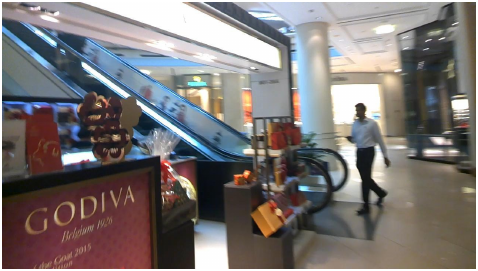}\par
\end{minipage}\hfill
\begin{minipage}[t]{.534\linewidth}
  \vspace{0pt}\raggedright
  \VuterCaseHeading{Task input}
  Where is the region of the text \lq 2015\rq? Output the normalized
  coordinates of the left-top and right-bottom corners of its bounding box,
  ranging from 0 to 1000 by image width and height.\par\vspace{5pt}
  {\color{VuterCaseLine}\hrule}\vspace{5pt}
  \textbf{Official answer (not provided as input)}\par
  $(152,893,189,963)$\par\vspace{4pt}
  Source-image size: $1280\times720$ pixels.
\end{minipage}
\par\vspace{6pt}

\begin{minipage}[t]{.489\linewidth}
  \vspace{0pt}
  \begin{VuterCasePanel}[equal height group=VuterCasePlanningH4]{VuterCaseBlue}{Analyst}
    \textbf{Task abstraction} \enspace \textcolor{.}{Locate the text \lq 2015\rq{} and report its box on the requested scale.}\par
    \textbf{Scene} \enspace Mall interior with escalator and displays.\par
    \textbf{Challenge} \enspace \textcolor{.}{Small, slanted text near the image edge.}\par
    \textbf{Object property} \enspace \textcolor{.}{Four light digits on a dark sign.}
  \end{VuterCasePanel}
\end{minipage}\hfill
\begin{minipage}[t]{.489\linewidth}
  \vspace{0pt}
  \begin{VuterCasePanel}[equal height group=VuterCasePlanningH4]{VuterCaseBlue}{Planner}
    \textbf{G1} \enspace \textcolor{.}{Find a reading of \lq 2015\rq{} with both corners of its box in the original image, so each axis can be normalized to 0--1000.}
  \end{VuterCasePanel}
\end{minipage}
\par\vspace{6pt}

\VuterCaseHeading{Worker}
{\fontsize{8.7}{10.6}\selectfont
\setlength{\tabcolsep}{4.5pt}
\renewcommand{\arraystretch}{1.12}
\arrayrulecolor{VuterCaseLine}
\begin{tabularx}{\linewidth}{@{}
  >{\raggedright\arraybackslash}p{.092\linewidth}
  >{\raggedright\arraybackslash}p{.197\linewidth}
  >{\raggedright\arraybackslash}p{.224\linewidth}
  >{\raggedright\arraybackslash}X
  >{\raggedright\arraybackslash}p{.119\linewidth}@{}}
  \rowcolor{VuterCaseBlue}
  \textbf{Step} & \textbf{Selected tool} & \textbf{Subtask} &
    \textbf{Execution output} & \textbf{Evaluator} \\ \hline
  \VuterCaseStep{1}{1} & \textcolor{.}{Detection $\to$ Grounding DINO} & Locate \lq 2015\rq{} using a text query. &
    \textcolor{.}{The detection Toolset returns no matching box after an internal retry.} &
    \VuterCaseTag{VuterCaseFail}{Fail} \\ \hline
  \VuterCaseStep{1}{2} & OCR $\to$ ABCNet v2 & Read and localize text in the original image. &
    \textcolor{.}{Record 4 of 5 reads \textbf{2015}. After normalization, its box is \textbf{[148, 894, 189, 959]}.} &
    \VuterCaseTag{VuterCaseComplete}{Completed} \\ \hline
\end{tabularx}\par}
\par\vspace{6pt}

\begin{minipage}[t]{.557\linewidth}
  \vspace{0pt}
  \begin{VuterCasePanel}{VuterCaseGreen}{Summarizer}
    \textbf{Answer} \enspace \textcolor{.}{\textbf{[148, 894, 189, 959]}}\par\vspace{3pt}
    \textbf{Visual Evidence} \enspace
    \textcolor{.}{G1-S2 record 4 locates \lq 2015\rq{} on the lower-left sign. Scaling its pixel coordinates by $1000/1280$ horizontally and $1000/720$ vertically and taking the integer parts gives the reported box.}
  \end{VuterCasePanel}
  \vspace{6pt}
  \VuterCaseHeading{Official evaluation}
  {\fontsize{8}{9.6}\selectfont\setlength{\tabcolsep}{3pt}
  \begin{tabularx}{\linewidth}{@{}
      >{\raggedright\arraybackslash}p{.25\linewidth}
      >{\centering\arraybackslash}p{.16\linewidth}
      >{\raggedright\arraybackslash}X@{}}
    \toprule
    Method & Box IoU & Reason \\
    \midrule
    \textbf{\sysname{} \textcolor{.}{(Ours)}} & \textbf{84.39\%} & Uses the selected OCR region. \\
    Qwen3.5-9B & 37.21\% & The predicted box extends too far left. \\
    ToolScope & 0.00\% & Its box misses the reference text region. \\
    OctoTools & 73.04\% & Localizes the text with a wider box. \\
    \bottomrule
  \end{tabularx}\par}
\end{minipage}\hfill
\begin{minipage}[t]{.419\linewidth}
  \vspace{0pt}
  \VuterCaseHeading{Visual evidence}
  \includegraphics[trim=1bp 1bp 1bp 1bp]{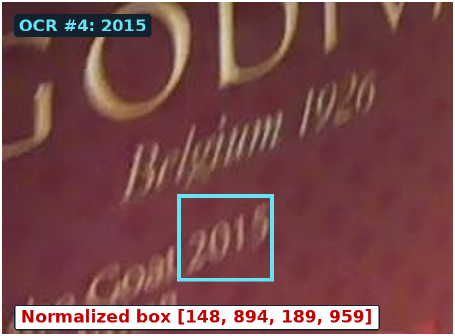}\par
  {\footnotesize\raggedright \textcolor{.}{The enlarged view shows record 4. The label gives its box on the full image's 0--1000 scale.}\par}
\end{minipage}
\par\vspace{7pt}

\VuterCaseHeading{Case discussion}
{\color{.}After detection fails, the Worker requests OCR on the upright image. ABCNet v2 reads the slanted digits and locates the year. The predicted and reference boxes share a right edge, but the prediction extends four units farther left and ends four units higher. It scores 84.39\% IoU, compared with 37.21\% for Qwen3.5-9B and 73.04\% for OctoTools.\par}
\end{minipage}
\par
\clearpage
\noindent\begin{minipage}{\textwidth}
\sffamily\fontsize{9.5}{11.5}\selectfont\color{VuterCaseInk}
\setlength{\parindent}{0pt}
\vspace{3pt}
{\fontsize{14}{17}\selectfont\bfseries Case \thesection5 --- Resolving a foreground lane marking}%
\hfill
{\color{VuterCaseMuted}VISTAQA \enspace\textbar\enspace Sample 137}\par
\vspace{4pt}

\begin{minipage}[t]{.44\linewidth}
  \vspace{0pt}
  \VuterCaseHeading{Original task image}
  \includegraphics[trim=1bp 1bp 1bp 1bp]{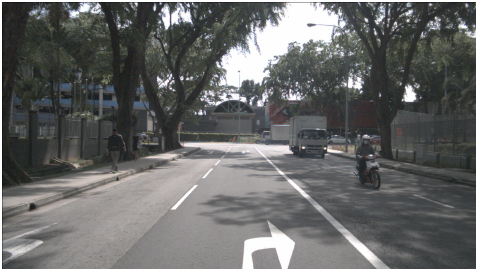}\par
\end{minipage}\hfill
\begin{minipage}[t]{.534\linewidth}
  \vspace{0pt}\raggedright
  \VuterCaseHeading{Task input}
  What directional control marking is painted in the foreground lane? \textcolor{.}{Also return masks for the image regions that support your answer.}\par\vspace{5pt}
  {\color{VuterCaseLine}\hrule}\vspace{5pt}
  \begin{minipage}[t]{.525\linewidth}
    \vspace{0pt}\raggedright
    \textbf{Official answer}\par
    {\footnotesize (not provided as input)}\par
    ``A right-turn arrow is painted in the foreground lane.''
  \end{minipage}\hfill
  \begin{minipage}[t]{.445\linewidth}
    \vspace{0pt}\raggedright
    \textbf{Official evidence mask}\par\vspace{3pt}
    \includegraphics[trim=1bp 1bp 1bp 1bp]{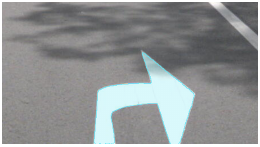}
  \end{minipage}
\end{minipage}
\par\vspace{6pt}

\begin{minipage}[t]{.489\linewidth}
  \vspace{0pt}
  \begin{VuterCasePanel}[equal height group=VuterCaseH5Planning]{VuterCaseBlue}{Analyst}
    \textbf{Task abstraction} \enspace Identify the foreground lane marking and collect its evidence mask.\par
    \textbf{Scene} \enspace Roadway with lane markings and traffic.\par
    \textbf{Challenge} \enspace \textcolor{.}{Interpreting the turn direction in perspective.}\par
    \textbf{Object property} \enspace White painted arrow on asphalt.
  \end{VuterCasePanel}
\end{minipage}\hfill
\begin{minipage}[t]{.489\linewidth}
  \vspace{0pt}
  \begin{VuterCasePanel}[equal height group=VuterCaseH5Planning]{VuterCaseBlue}{Planner}
    \textbf{G1} \enspace \textcolor{.}{Isolate the foreground lane marking and retain its mask. Determine the direction it indicates from its shape and orientation in the lane.}
  \end{VuterCasePanel}
\end{minipage}
\par\vspace{6pt}

\VuterCaseHeading{Worker}
{\fontsize{8.7}{10.6}\selectfont
\setlength{\tabcolsep}{4.5pt}
\renewcommand{\arraystretch}{1.12}
\arrayrulecolor{VuterCaseLine}
\begin{tabularx}{\linewidth}{@{}
  >{\raggedright\arraybackslash}p{.092\linewidth}
  >{\raggedright\arraybackslash}p{.197\linewidth}
  >{\raggedright\arraybackslash}p{.224\linewidth}
  >{\raggedright\arraybackslash}X
  >{\raggedright\arraybackslash}p{.119\linewidth}@{}}
  \rowcolor{VuterCaseBlue}
  \textbf{Step} & \textbf{Selected tool} & \textbf{Subtask} &
    \textbf{Execution output} & \textbf{Evaluator} \\ \hline
  \VuterCaseStep{1}{1} & Segmentation $\to$ CAT-Seg & Segment directional-arrow candidates. &
    Four source masks; foreground candidate 1 has box [811,736,989,900]. &
    \VuterCaseTag{VuterCaseContinue}{Continue} \\ \hline
  \VuterCaseStep{1}{2} & Mask cutout & \textcolor{.}{Render mask 1 from G1-S1 with the source image.} &
    \textcolor{.}{An RGBA preview of mask 1 is ready. The direction of the marking remains unresolved.} &
    \VuterCaseTag{VuterCaseContinue}{Continue} \\ \hline
  \VuterCaseStep{1}{3} & Image caption & \textcolor{.}{Describe the arrowhead in the G1-S2 preview.} &
    \textcolor{.}{The faint arrowhead points up and to the right.} &
    \VuterCaseTag{VuterCaseComplete}{Completed} \\ \hline
\end{tabularx}\par}
\par\vspace{6pt}

\begin{minipage}[t]{.557\linewidth}
  \vspace{0pt}
  \begin{VuterCasePanel}{VuterCaseGreen}{Summarizer}
    \textbf{Answer} \enspace ``right turn arrow''\par
    \textbf{Mask path (foreground right-turn arrow)}\par
    {\fontsize{7.4}{9}\selectfont\path{temp/artifacts/2a44834828e84050b9ad034b120d0943.seg.json}}\par\vspace{3pt}
    \textbf{Visual Evidence} \enspace
    \textcolor{.}{Mask 1 from G1-S1 covers the foreground marking. The bend in the original image and the arrowhead described in G1-S3 together indicate a right turn.}
  \end{VuterCasePanel}
  \vspace{6pt}
  \VuterCaseHeading{Official evaluation}
  {\fontsize{7.5}{9}\selectfont\setlength{\tabcolsep}{2.2pt}
  \begin{tabularx}{\linewidth}{@{}>{\raggedright\arraybackslash}p{.225\linewidth}
      *{3}{>{\centering\arraybackslash}p{.105\linewidth}}
      >{\raggedright\arraybackslash}X@{}}
    \toprule
    Method & Text & Mask & GROVE & Reason \\
    \midrule
    \textbf{\sysname{} \textcolor{.}{(Ours)}} & 100.00\% & 97.75\% & \textbf{98.87\%} & Right-turn arrow and its foreground evidence mask. \\
    Qwen3.5-9B + SAM~3 & 100.00\% & 32.59\% & 57.09\% & Correct direction; three proposal masks delivered. \\
    ToolScope & 0.00\% & 0.88\% & \textcolor{.}{10.00\%} & Answers straight arrow and submits a wrong near-empty mask. \\
    OctoTools & 0.00\% & 97.66\% & \textcolor{.}{31.25\%} & Localizes the arrow, but calls it straight instead of right turn. \\
    \bottomrule
  \end{tabularx}\par}
\end{minipage}\hfill
\begin{minipage}[t]{.419\linewidth}
  \vspace{0pt}
  \VuterCaseHeading{Visual evidence}
  \includegraphics[trim=1bp 1bp 1bp 1bp]{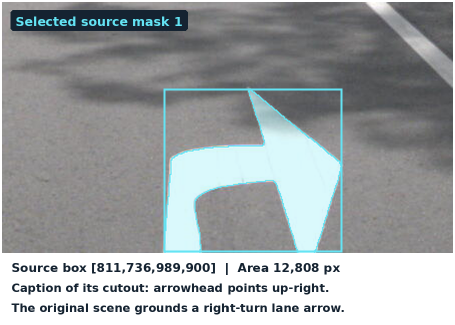}\par
  {\footnotesize\raggedright The actual foreground source mask and box, with its 12,808-pixel area. The caption refers to the cutout of this same mask.\par}
\end{minipage}
\par\vspace{7pt}

\VuterCaseHeading{Case discussion}
{\color{.}The cutout helps distinguish the arrowhead from the shaft. RightCall and OctoTools achieve similar mask scores (97.75\% and 97.66\%). RightCall identifies a right turn, while OctoTools reports a straight arrow. The difference in text scores (100\% versus 0\%) accounts for the gap in GROVE (98.87\% versus \textcolor{.}{31.25\%}).\par}
\end{minipage}
\par
\clearpage
\noindent\begin{minipage}{\textwidth}
\sffamily\fontsize{9.5}{11.5}\selectfont\color{VuterCaseInk}
\setlength{\parindent}{0pt}
\vspace{3pt}
{\fontsize{14}{17}\selectfont\bfseries Case \thesection6 --- Verifying a venue's spelling}%
\hfill
{\color{VuterCaseMuted}MME-RealWorld-Lite \enspace\textbar\enspace Sample 1891}\par
\vspace{4pt}

\begin{minipage}[t]{.44\linewidth}
  \vspace{0pt}
  \VuterCaseHeading{Original task image}
  {\centering
    \includegraphics[trim=1bp 1bp 1bp 1bp]{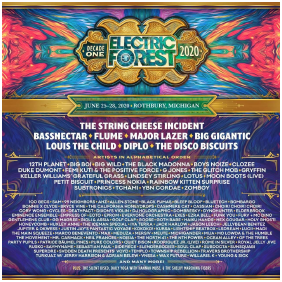}\par}
\end{minipage}\hfill
\begin{minipage}[t]{.534\linewidth}
  \vspace{0pt}\raggedright
  \VuterCaseHeading{Task input}
  Where would this activity be held according to this picture?\par\vspace{3pt}
  (A) ELETRIC FOREST \quad (B) DECADE ONE\par
  (C) ROTHBURRY, MICHIGAN \quad (D) ROTHBURY, MICHIGAN\par
  (E) The image does not feature the content.\par\vspace{5pt}
  {\color{VuterCaseLine}\hrule}\vspace{5pt}
  \textbf{Official answer (not provided as input)}\par
  (D) ROTHBURY, MICHIGAN
\end{minipage}
\par\vspace{6pt}

\begin{minipage}[t]{.489\linewidth}
  \vspace{0pt}
  \begin{VuterCasePanel}[equal height group=VuterCasePlanningHSix]{VuterCaseBlue}{Analyst}
    \textbf{Task abstraction} \enspace Identify the event location from the poster text.\par
    \textbf{Scene} \enspace \textcolor{.}{Festival poster with a narrow date banner.}\par
    \textbf{Challenge} \enspace \textcolor{.}{City names differing by one letter.}\par
    \textbf{Object property} \enspace \textcolor{.}{Small white lettering on a green band.}
  \end{VuterCasePanel}
\end{minipage}\hfill
\begin{minipage}[t]{.489\linewidth}
  \vspace{0pt}
  \begin{VuterCasePanel}[equal height group=VuterCasePlanningHSix]{VuterCaseBlue}{Planner}
    \textbf{G1} \enspace \textcolor{.}{Locate the venue line on the poster and retain its text regions.}\par
    \textbf{G2} \enspace \textcolor{.}{Recover the exact city and state spelling from the regions found in G1.}\par
    \textbf{G3} \enspace \textcolor{.}{Find an exact match for the G2 reading among the five options A--E supplied with this goal.}
  \end{VuterCasePanel}
\end{minipage}
\par\vspace{6pt}

\VuterCaseHeading{Worker}
{\fontsize{8.7}{10.6}\selectfont
\setlength{\tabcolsep}{4.5pt}
\renewcommand{\arraystretch}{1.12}
\arrayrulecolor{VuterCaseLine}
\begin{tabularx}{\linewidth}{@{}
  >{\raggedright\arraybackslash}p{.092\linewidth}
  >{\raggedright\arraybackslash}p{.197\linewidth}
  >{\raggedright\arraybackslash}p{.224\linewidth}
  >{\raggedright\arraybackslash}X
  >{\raggedright\arraybackslash}p{.119\linewidth}@{}}
  \rowcolor{VuterCaseBlue}
  \textbf{Step} & \textbf{Selected tool} & \textbf{Subtask} &
    \textbf{Execution output} & \textbf{Evaluator} \\ \hline
  \VuterCaseStep{1}{1} & \textcolor{.}{\textbf{OCR $\boldsymbol{\to}$ YOLO26}} & Find the venue text on the poster. &
    \textcolor{.}{The indexed OCR file locates the venue in records 7 and 8 on the date banner.} &
    \VuterCaseTag{VuterCaseComplete}{Completed} \\ \hline
  \VuterCaseStep{2}{1} & OCR extract & \textcolor{.}{Retrieve records 7 and 8 from G1-S1.} &
    \textcolor{.}{Together the records read \textbf{ROTHBURY, MICHIGAN}.} &
    \VuterCaseTag{VuterCaseComplete}{Completed} \\ \hline
  \VuterCaseStep{3}{1} & Python calculate & \textcolor{.}{Compare the G2-S1 string with the five labeled strings in G3.} &
    \textcolor{.}{Only option \textbf{D} matches. Option C has an extra R in \textbf{ROTHBURRY}.} &
    \VuterCaseTag{VuterCaseComplete}{Completed} \\ \hline
\end{tabularx}\par}
\par\vspace{6pt}

\begin{minipage}[t]{.557\linewidth}
  \vspace{0pt}
  \begin{VuterCasePanel}{VuterCaseGreen}{Summarizer}
    \textbf{Answer} \enspace \textcolor{.}{\textbf{D}}\par\vspace{3pt}
    \textbf{Visual Evidence} \enspace
    \textcolor{.}{The highlighted city and state on the date banner correspond to G1-S1 records 7 and 8. Their spelling matches D exactly.}
  \end{VuterCasePanel}
  \vspace{6pt}
  \VuterCaseHeading{Official evaluation}
  {\fontsize{8}{9.6}\selectfont\setlength{\tabcolsep}{3pt}
  \begin{tabularx}{\linewidth}{@{}
    l >{\centering\arraybackslash}p{.115\linewidth}
    >{\centering\arraybackslash}p{.165\linewidth}
    >{\raggedright\arraybackslash}X@{}}
    \toprule
    Method & Option & Score & Reason \\
    \midrule
    \textbf{\sysname{} \textcolor{.}{(Ours)}} & D & \textbf{100.00\%} & Matched the extracted spelling. \\
    Qwen3.5-9B & C & 0.00\% & Chose the spelling with an extra R. \\
    ToolScope & D & 100.00\% & Read the correct venue from the poster. \\
    OctoTools & D & 100.00\% & Selected the correct spelling D. \\
    \bottomrule
  \end{tabularx}\par}
\end{minipage}\hfill
\begin{minipage}[t]{.419\linewidth}
  \vspace{0pt}
  \VuterCaseHeading{Visual evidence}
  \includegraphics[trim=1bp 1bp 1bp 1bp]{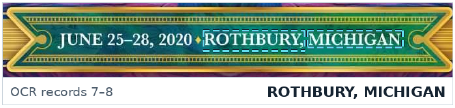}\par
  {\footnotesize\raggedright Date banner from the original poster.
  The boxes mark OCR records 7 and 8.\par}
\end{minipage}
\par\vspace{7pt}

\VuterCaseHeading{Case discussion}
{\color{.}OCR extract retrieved the city and state from records 7 and 8. Comparing the retrieved text with the options distinguished ROTHBURY in D from ROTHBURRY in C. RightCall, ToolScope and OctoTools selected D and each scored 100\%. \mbox{Qwen3.5-9B} selected C and scored 0\%.\par}
\end{minipage}
\par
\clearpage
\noindent\begin{minipage}{\textwidth}
\sffamily\fontsize{9.5}{11.5}\selectfont\color{VuterCaseInk}
\setlength{\parindent}{0pt}
\vspace{3pt}
{\fontsize{14}{17}\selectfont\bfseries Case \textcolor{.}{\thesection7} --- Grounding a block's shape}%
\hfill
{\color{VuterCaseMuted}VISTAQA \enspace\textbar\enspace Sample 291}\par
\vspace{4pt}

\begin{minipage}[t]{.44\linewidth}
  \vspace{0pt}
  \VuterCaseHeading{Original task image}
  \includegraphics[trim=1bp 1bp 1bp 1bp]{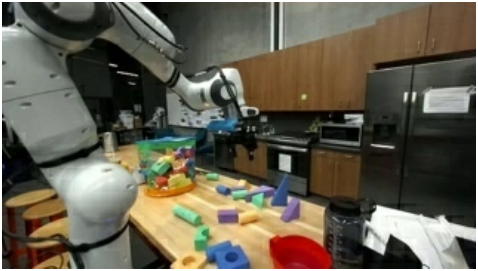}\par
\end{minipage}\hfill
\begin{minipage}[t]{.534\linewidth}
  \vspace{0pt}\raggedright
  \VuterCaseHeading{Task input}
  What is the geometric shape of the purple block located at the lower right of the robotic arm? \textcolor{.}{Also return masks for the image regions that support your answer.}\par\vspace{5pt}
  {\color{VuterCaseLine}\hrule}\vspace{5pt}
  \begin{minipage}[t]{.525\linewidth}
    \vspace{0pt}\raggedright
    \textbf{Official answer}\par
    {\footnotesize (not provided as input)}\par
    ``The purple block at the lower right of the robotic arm is a triangular prism.''
  \end{minipage}\hfill
  \begin{minipage}[t]{.445\linewidth}
    \vspace{0pt}\raggedright
    \textbf{Official evidence mask}\par\vspace{3pt}
    \includegraphics[trim=1bp 1bp 1bp 1bp]{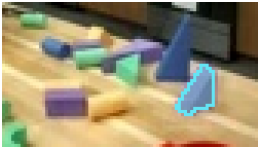}
  \end{minipage}
\end{minipage}
\par\vspace{6pt}

\begin{minipage}[t]{.489\linewidth}
  \vspace{0pt}
  \begin{VuterCasePanel}[equal height group=VuterCaseH7Planning]{VuterCaseBlue}{Analyst}
    \textbf{Task abstraction} \enspace \textcolor{.}{Identify the shape of the purple block below and to the right of the robotic arm and return its mask.}\par
    \textbf{Scene} \enspace \textcolor{.}{Robotic arm above a cluttered worktop.}\par
    \textbf{Challenge} \enspace \textcolor{.}{Several small purple blocks look similar.}\par
    \textbf{Object property} \enspace \textcolor{.}{Purple blocks with distinct outlines.}
  \end{VuterCasePanel}
\end{minipage}\hfill
\begin{minipage}[t]{.489\linewidth}
  \vspace{0pt}
  \begin{VuterCasePanel}[equal height group=VuterCaseH7Planning]{VuterCaseBlue}{Planner}
    \textbf{G1} \enspace \textcolor{.}{Distinguish the purple blocks by shape and position relative to the arm. Retain the mask and shape of the one below and to its right.}
  \end{VuterCasePanel}
\end{minipage}
\par\vspace{6pt}

\VuterCaseHeading{Worker}
{\fontsize{8.7}{10.6}\selectfont
\setlength{\tabcolsep}{4.5pt}
\renewcommand{\arraystretch}{1.12}
\arrayrulecolor{VuterCaseLine}
\begin{tabularx}{\linewidth}{@{}
  >{\raggedright\arraybackslash}p{.092\linewidth}
  >{\raggedright\arraybackslash}p{.197\linewidth}
  >{\raggedright\arraybackslash}p{.224\linewidth}
  >{\raggedright\arraybackslash}X
  >{\raggedright\arraybackslash}p{.119\linewidth}@{}}
  \rowcolor{VuterCaseBlue}
  \textbf{Step} & \textbf{Selected tool} & \textbf{Subtask} &
    \textbf{Execution output} & \textbf{Evaluator} \\ \hline
  \VuterCaseStep{1}{1} & Segmentation $\to$ SAM~3 & Segment purple-block candidates. &
    Six indexed masks and their source-image boxes. &
    \VuterCaseTag{VuterCaseContinue}{Continue} \\ \hline
  \VuterCaseStep{1}{2} & Mask query & \textcolor{.}{Inspect the shapes and locations of all six G1-S1 masks.} &
    \textcolor{.}{Mask 1 has a rectangular profile. Masks 2 and 5 have triangular profiles. Mask 2 occupies $[188,132,201,149]$.} &
    \VuterCaseTag{VuterCaseComplete}{\textcolor{.}{Completed}} \\ \hline
\end{tabularx}\par}
\par\vspace{6pt}

\begin{minipage}[t]{.557\linewidth}
  \vspace{0pt}
  \begin{VuterCasePanel}{VuterCaseGreen}{Summarizer}
    \textbf{Answer} \enspace ``triangular prism''\par
    \textbf{Mask path (lower-right purple block)}\par
    {\fontsize{7.4}{9}\selectfont\path{temp/artifacts/d120080a164e4ffe9b631e19e448e85c.seg.json}}\par\vspace{3pt}
    \textbf{Visual Evidence} \enspace
    \textcolor{.}{Of the two triangular candidates, G1-S1 mask 2 lies farther down and to the right of the arm than mask 5. Its triangular end and rectangular side support the identification as a triangular prism.}
  \end{VuterCasePanel}
  \vspace{6pt}
  \VuterCaseHeading{Official evaluation}
  {\fontsize{7.5}{9}\selectfont\setlength{\tabcolsep}{2.2pt}
  \begin{tabularx}{\linewidth}{@{}>{\raggedright\arraybackslash}p{.225\linewidth}
      *{3}{>{\centering\arraybackslash}p{.105\linewidth}}
      >{\raggedright\arraybackslash}X@{}}
    \toprule
    Method & Text & Mask & GROVE & Reason \\
    \midrule
    \textbf{\sysname{} \textcolor{.}{(Ours)}} & 100.00\% & 98.61\% & \textbf{99.30\%} & Correct shape and requested block mask. \\
    Qwen3.5-9B + SAM~3 & 100.00\% & 16.44\% & 40.54\% & Correct shape class, six candidate masks delivered. \\
    ToolScope & 100.00\% & 0.25\% & \textcolor{.}{31.62\%} & Correct shape, wrong near-empty mask. \\
    OctoTools & 100.00\% & 98.61\% & 99.30\% & Correct shape and target mask. \\
    \bottomrule
  \end{tabularx}\par}
\end{minipage}\hfill
\begin{minipage}[t]{.419\linewidth}
  \vspace{0pt}
  \VuterCaseHeading{Visual evidence}
  \includegraphics[trim=1bp 1bp 1bp 1bp]{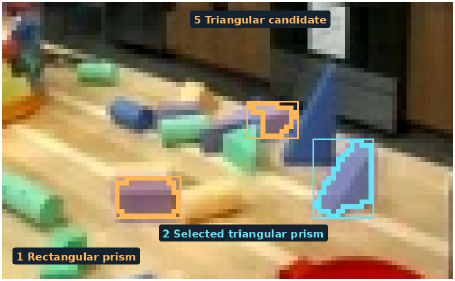}\par
  {\footnotesize\raggedright \textcolor{.}{Three of the six G1-S1 masks inspected in G1-S2. Cyan marks the selected block (2). Amber marks a rectangular block (1) and the other triangular candidate (5).}\par}
\end{minipage}
\par\vspace{7pt}

\VuterCaseHeading{Case discussion}
{\color{.}All four methods identify the shape correctly. G1-S2 inspects the six existing masks, and the comparison with the arm singles out mask 2. Submitting that mask gives RightCall 98.61\% on Mask and 99.30\% on GROVE, matching OctoTools. \mbox{Qwen3.5-9B} with SAM~3 submits six masks and scores 16.44\% and 40.54\%, respectively.\par}
\end{minipage}
\par
\clearpage
\noindent\begin{minipage}{\textwidth}
\sffamily\fontsize{9.5}{11.5}\selectfont\color{VuterCaseInk}
\setlength{\parindent}{0pt}
\vspace{3pt}
{\fontsize{14}{17}\selectfont\bfseries Case \textcolor{.}{\thesection8} --- Inspecting an entertainment structure}%
\hfill
{\color{VuterCaseMuted}VISTAQA \enspace\textbar\enspace Sample 659}\par
\vspace{4pt}

\begin{minipage}[t]{.44\linewidth}
  \vspace{0pt}
  \VuterCaseHeading{Original task image}
  \includegraphics[trim=1bp 1bp 1bp 1bp]{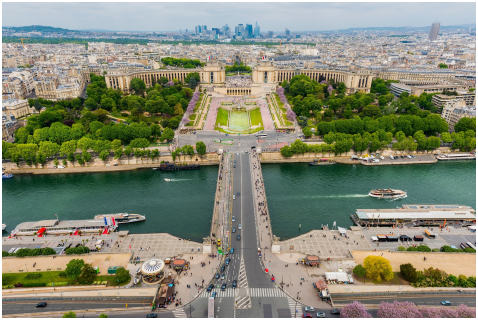}\par
\end{minipage}\hfill
\begin{minipage}[t]{.534\linewidth}
  \vspace{0pt}\raggedright
  \VuterCaseHeading{Task input}
  Which circular structure situated on the riverbank is designed for entertainment rather than transit? \textcolor{.}{Also return masks for the image regions that support your answer.}\par\vspace{5pt}
  {\color{VuterCaseLine}\hrule}\vspace{5pt}
  \begin{minipage}[t]{.525\linewidth}
    \vspace{0pt}\raggedright
    \textbf{Official answer}\par
    {\footnotesize (not provided as input)}\par
    ``The carousel.''
  \end{minipage}\hfill
  \begin{minipage}[t]{.445\linewidth}
    \vspace{0pt}\raggedright
    \textbf{Official evidence mask}\par\vspace{3pt}
    \includegraphics[trim=1bp 1bp 1bp 1bp]{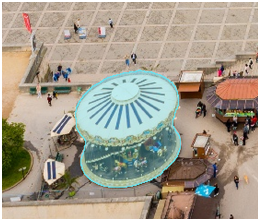}
  \end{minipage}
\end{minipage}
\par\vspace{6pt}

\begin{minipage}[t]{.489\linewidth}
  \vspace{0pt}
  \begin{VuterCasePanel}[equal height group=VuterCaseH8Planning]{VuterCaseBlue}{Analyst}
    \textbf{Task abstraction} \enspace Identify the circular entertainment structure on the riverbank and segment its visible evidence.\par
    \textbf{Scene} \enspace \textcolor{.}{Aerial view of a riverside plaza.}\par
    \textbf{Challenge} \enspace \textcolor{.}{Small structures seen from above.}\par
    \textbf{Object property} \enspace \textcolor{.}{Circular roof with radial stripes.}
  \end{VuterCasePanel}
\end{minipage}\hfill
\begin{minipage}[t]{.489\linewidth}
  \vspace{0pt}
  \begin{VuterCasePanel}[equal height group=VuterCaseH8Planning]{VuterCaseBlue}{Planner}
    \textbf{G1} \enspace \textcolor{.}{Retain the mask of the circular riverside structure. Identify features of its shape, decoration and location that distinguish entertainment from transit.}
  \end{VuterCasePanel}
\end{minipage}
\par\vspace{6pt}

\VuterCaseHeading{Worker}
{\fontsize{8.7}{10.6}\selectfont
\setlength{\tabcolsep}{4.5pt}
\renewcommand{\arraystretch}{1.12}
\arrayrulecolor{VuterCaseLine}
\begin{tabularx}{\linewidth}{@{}
  >{\raggedright\arraybackslash}p{.092\linewidth}
  >{\raggedright\arraybackslash}p{.197\linewidth}
  >{\raggedright\arraybackslash}p{.224\linewidth}
  >{\raggedright\arraybackslash}X
  >{\raggedright\arraybackslash}p{.119\linewidth}@{}}
  \rowcolor{VuterCaseBlue}
  \textbf{Step} & \textbf{Selected tool} & \textbf{Subtask} &
    \textbf{Execution output} & \textbf{Evaluator} \\ \hline
  \VuterCaseStep{1}{1} & Segmentation $\to$ SAM~3 & Locate the circular structure. &
    One source mask, box [658,1217,772,1342]. &
    \VuterCaseTag{VuterCaseContinue}{Continue} \\ \hline
  \VuterCaseStep{1}{2} & Mask cutout & \textcolor{.}{Render the G1-S1 mask on the source image.} &
    \textcolor{.}{An RGBA preview of the masked region is available for inspection.} &
    \VuterCaseTag{VuterCaseContinue}{Continue} \\ \hline
  \VuterCaseStep{1}{3} & Image caption & \textcolor{.}{Describe the roof and rim in the G1-S2 preview.} &
    \textcolor{.}{The circular canopy has radial blue lines, a multicolored rim and metallic trim.} &
    \VuterCaseTag{VuterCaseComplete}{\textcolor{.}{Completed}} \\ \hline
\end{tabularx}\par}
\par\vspace{6pt}

\begin{minipage}[t]{.557\linewidth}
  \vspace{0pt}
  \begin{VuterCasePanel}{VuterCaseGreen}{Summarizer}
    \textbf{Answer} \enspace ``carousel''\par
    \textbf{Mask path (carousel)}\par
    {\fontsize{7.4}{9}\selectfont\path{temp/artifacts/6580e5256caf449fa8eddd74ae8d30c4.seg.json}}\par\vspace{3pt}
    \textbf{Visual Evidence} \enspace
    \textcolor{.}{The G1-S1 mask lies in the plaza beside the river. The radial canopy and decorative rim visible in its cutout support identifying the structure as a carousel.}
  \end{VuterCasePanel}
  \vspace{6pt}
  \VuterCaseHeading{Official evaluation}
  {\fontsize{7.5}{9}\selectfont\setlength{\tabcolsep}{2.2pt}
  \begin{tabularx}{\linewidth}{@{}>{\raggedright\arraybackslash}p{.225\linewidth}
      *{3}{>{\centering\arraybackslash}p{.105\linewidth}}
      >{\raggedright\arraybackslash}X@{}}
    \toprule
    Method & Text & Mask & GROVE & Reason \\
    \midrule
    \textbf{\sysname{} \textcolor{.}{(Ours)}} & 100.00\% & 95.34\% & \textcolor{.}{97.64\%} & Correct carousel and its mask. \\
    Qwen3.5-9B + SAM~3 & 100.00\% & 0.00\% & \textcolor{.}{31.62\%} & Names the carousel, misses its evidence mask. \\
    \textcolor{.}{\textbf{ToolScope}} & 100.00\% & 95.42\% & \textcolor{.}{\textbf{97.68\%}} & Correct carousel and its mask. \\
    OctoTools & 100.00\% & 95.29\% & 97.61\% & Correct carousel and its mask. \\
    \bottomrule
  \end{tabularx}\par}
\end{minipage}\hfill
\begin{minipage}[t]{.419\linewidth}
  \vspace{0pt}
  \VuterCaseHeading{Visual evidence}
  \includegraphics[trim=1bp 1bp 1bp 1bp]{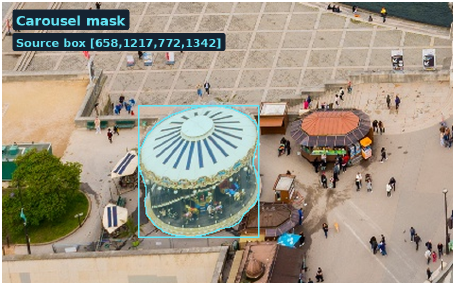}\par
  {\footnotesize\raggedright The original-image carousel region with the actual source mask and box. The radial canopy and colored trim are the features described in G1-S3.\par}
\end{minipage}
\par\vspace{7pt}

\VuterCaseHeading{Case discussion}
{\color{.}The cutout reveals the canopy design, while the original image places the structure beside the river. All four methods identify the carousel. RightCall scores 95.34\% on Mask and 97.64\% on GROVE, close to ToolScope (97.68\% GROVE) and OctoTools (97.61\%). \mbox{Qwen3.5-9B} with SAM~3 misses the mask and receives \textcolor{.}{31.62\%} GROVE.\par}
\end{minipage}
\par
\clearpage
\noindent\begin{minipage}{\textwidth}
\sffamily\fontsize{9.5}{11.5}\selectfont\color{VuterCaseInk}
\setlength{\parindent}{0pt}
\vspace{3pt}
{\fontsize{14}{17}\selectfont\bfseries Case \textcolor{.}{\thesection9} --- Reading the requested plate character}%
\hfill
{\color{VuterCaseMuted}VISTAQA \enspace\textbar\enspace Sample 125}\par
\vspace{4pt}

\begin{minipage}[t]{.44\linewidth}
  \vspace{0pt}
  \VuterCaseHeading{Original task image}
  \includegraphics[trim=1bp 1bp 1bp 1bp]{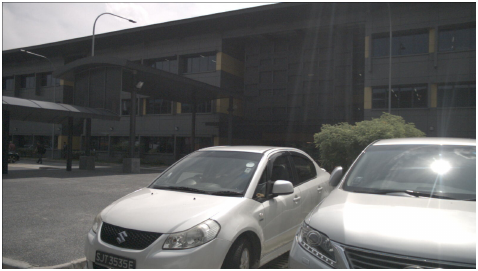}\par
\end{minipage}\hfill
\begin{minipage}[t]{.534\linewidth}
  \vspace{0pt}\raggedright
  \VuterCaseHeading{Task input}
  What is the fifth character on the license plate of the white car in the left foreground? \textcolor{.}{Also return masks for the image regions that support your answer.}\par\vspace{5pt}
  {\color{VuterCaseLine}\hrule}\vspace{5pt}
  \begin{minipage}[t]{.525\linewidth}
    \vspace{0pt}\raggedright
    \textbf{Official answer}\par
    {\footnotesize (not provided as input)}\par
    ``It's 5.''
  \end{minipage}\hfill
  \begin{minipage}[t]{.445\linewidth}
    \vspace{0pt}\raggedright
    \textbf{Official evidence mask}\par\vspace{3pt}
    \includegraphics[trim=1bp 1bp 1bp 1bp]{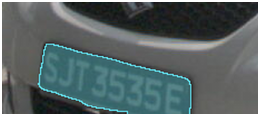}
  \end{minipage}
\end{minipage}
\par\vspace{6pt}

\begin{minipage}[t]{.489\linewidth}
  \vspace{0pt}
  \begin{VuterCasePanel}[equal height group=VuterCaseH9Planning]{VuterCaseBlue}{Analyst}
    \textbf{Task abstraction} \enspace \textcolor{.}{Read the fifth character on the plate of the white car in the left foreground and return the plate mask.}\par
    \textbf{Scene} \enspace \textcolor{.}{Two white cars parked side by side.}\par
    \textbf{Challenge} \enspace \textcolor{.}{Small, slanted characters near the border.}\par
    \textbf{Object property} \enspace \textcolor{.}{Light characters on a dark plate.}
  \end{VuterCasePanel}
\end{minipage}\hfill
\begin{minipage}[t]{.489\linewidth}
  \vspace{0pt}
  \begin{VuterCasePanel}[equal height group=VuterCaseH9Planning]{VuterCaseBlue}{Planner}
    \textbf{G1} \enspace \textcolor{.}{Locate the plate on the white car in the left foreground. Retain its mask and a reading from that region that resolves the fifth character.}
  \end{VuterCasePanel}
\end{minipage}
\par\vspace{6pt}

\VuterCaseHeading{Worker}
{\fontsize{8.7}{10.6}\selectfont
\setlength{\tabcolsep}{4.5pt}
\renewcommand{\arraystretch}{1.12}
\arrayrulecolor{VuterCaseLine}
\begin{tabularx}{\linewidth}{@{}
  >{\raggedright\arraybackslash}p{.092\linewidth}
  >{\raggedright\arraybackslash}p{.197\linewidth}
  >{\raggedright\arraybackslash}p{.224\linewidth}
  >{\raggedright\arraybackslash}X
  >{\raggedright\arraybackslash}p{.119\linewidth}@{}}
  \rowcolor{VuterCaseBlue}
  \textbf{Step} & \textbf{Selected tool} & \textbf{Subtask} &
    \textbf{Execution output} & \textbf{Evaluator} \\ \hline
  \VuterCaseStep{1}{1} & Segmentation $\to$ RobustSAM & \textcolor{.}{Find the license plate on the left foreground car.} &
    \textcolor{.}{A plate mask at $[312,837,450,900]$. The characters still need to be read.} &
    \VuterCaseTag{VuterCaseContinue}{Continue} \\ \hline
  \VuterCaseStep{1}{2} & Image cropping & \textcolor{.}{Crop the G1-S1 plate box with a 12-pixel margin.} &
    \textcolor{.}{The crop spans $[300,825,462,900]$ after clipping to the image boundary.} &
    \VuterCaseTag{VuterCaseContinue}{Continue} \\ \hline
  \VuterCaseStep{1}{3} & OCR $\to$ MMOCR & \textcolor{.}{Read the plate text in the G1-S2 crop.} &
    \textcolor{.}{Record 4 reads \texttt{SJT3535E} at $[311,842,445,899]$ with confidence 0.9972. Its box overlaps the G1-S1 plate box (86.63\% IoU).} &
    \VuterCaseTag{VuterCaseComplete}{Completed} \\ \hline
\end{tabularx}\par}
\par\vspace{6pt}

\begin{minipage}[t]{.557\linewidth}
  \vspace{0pt}
  \begin{VuterCasePanel}{VuterCaseGreen}{Summarizer}
    \textbf{Answer} \enspace ``5''\par
    \textbf{Mask path (left car's license plate)}\par
    {\fontsize{7.4}{9}\selectfont\path{temp/artifacts/6c78487c6673499ba46b52493e88435a.seg.json}}\par\vspace{3pt}
    \textbf{Visual Evidence} \enspace
    \textcolor{.}{The first five characters of G1-S3 record 4 are \texttt{S}, \texttt{J}, \texttt{T}, \texttt{3} and \texttt{5}. The corresponding G1-S1 mask covers the plate on the requested car.}
  \end{VuterCasePanel}
  \vspace{6pt}
  \VuterCaseHeading{Official evaluation}
  {\fontsize{7.5}{9}\selectfont\setlength{\tabcolsep}{2.2pt}
  \begin{tabularx}{\linewidth}{@{}>{\raggedright\arraybackslash}p{.225\linewidth}
      *{3}{>{\centering\arraybackslash}p{.105\linewidth}}
      >{\raggedright\arraybackslash}X@{}}
    \toprule
    Method & Text & Mask & GROVE & Reason \\
    \midrule
    \textbf{\sysname{} \textcolor{.}{(Ours)}} & 100.00\% & 99.81\% & \textbf{99.90\%} & Reads \texttt{SJT3535E}, fifth character 5, and correct plate mask. \\
    Qwen3.5-9B + SAM~3 & 0.00\% & 0.00\% & \textcolor{.}{10.00\%} & Answers 3 and produces no plate mask. \\
    ToolScope & 0.00\% & 0.00\% & \textcolor{.}{10.00\%} & Inserts an extra character, answers 3, and delivers no mask. \\
    OctoTools & 0.00\% & 2.67\% & \textcolor{.}{10.00\%} & Counts an inserted space, answers 3, and delivers a car mask. \\
    \bottomrule
  \end{tabularx}\par}
\end{minipage}\hfill
\begin{minipage}[t]{.419\linewidth}
  \vspace{0pt}
  \VuterCaseHeading{Visual evidence}
  \includegraphics[trim=1bp 1bp 1bp 1bp]{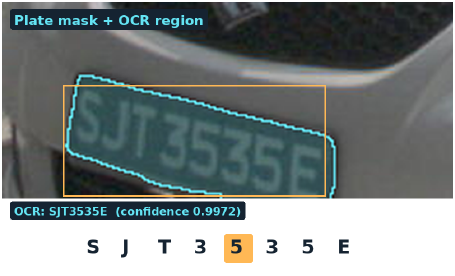}\par
  {\footnotesize\raggedright Cyan shows the submitted plate mask, amber the actual OCR box. The character strip reproduces record 4 with the fifth character highlighted.\par}
\end{minipage}
\par\vspace{7pt}

\VuterCaseHeading{Case discussion}
{\color{.}\textcolor{.}{The OCR reading from the plate crop places 5 in the fifth position.} RightCall submits the plate mask, which scores 99.81\% against the reference, and earns 99.90\% GROVE. OctoTools counts a space and returns 3. Its mask covers the car, giving 2.67\% on Mask and \textcolor{.}{10.00\%} on GROVE.\par}
\end{minipage}
\par

\endgroup